\documentclass[11pt]{article}

\usepackage{amsmath,amsthm,amssymb,amsfonts}
\usepackage{mathrsfs}
\usepackage{bm}
\usepackage[ruled,vlined]{algorithm2e}
\usepackage[margin=1in]{geometry}
\usepackage{enumerate}
\usepackage[authoryear,round]{natbib}
\usepackage{xcolor}
\usepackage[colorlinks=true,linkcolor=blue,citecolor=blue]{hyperref}
\allowdisplaybreaks

\newtheorem{theorem}{Theorem}[section]
\newtheorem{lemma}{Lemma}[section]
\newtheorem{proposition}{Proposition}[section]

\newtheorem{definition}{Definition}[section]
\newtheorem{assumption}{Assumption}[section]
\newtheorem{remark}{Remark}[section]

\DeclareMathOperator*{\argmin}{argmin}
\DeclareMathOperator{\Cov}{Cov}
\DeclareMathOperator{\Var}{Var}
\DeclareMathOperator{\tr}{tr}

\def\pj{\frac{\partial}{\partial x_j}}

\def \cB {\mathcal{B}}
\def \cC {\mathcal{C}}
\def \cD {\mathcal{D}}

\def \cF {\mathcal{F}}
\def \cG {\mathcal{G}}
\def \cH {\mathcal{H}}

\def \cK {\mathcal{K}}
\def \cL {\mathcal{L}}

\def \cN {\mathcal{N}}
\def \cO {\mathcal{O}}
\def \cP {\mathcal{P}}
\def \cQ {\mathcal{Q}}
\def \cV {\mathcal{V}}
\def \cR {\mathcal{R}}
\def \cS {\mathcal{S}}
\def \cT {\mathcal{T}}
\def \cW {\mathcal{W}}
\def \cX {\mathcal{X}}
\def \cZ {\mathcal{Z}}

\def\bE{\mathbb{E}}
\def\bP{\mathbb{P}}
\def\bR{\mathbb{R}}
\def\bN{\mathbb{N}}

\def\mx{\mathbf{x}}
\def\mz{\mathbf{z}}
\def\wh{\widehat}
\def\wt{\widetilde}
\def\ov{\overline}

\newcommand{\ns}{n_{\mathrm{s}}}
\newcommand{\bxi}{\boldsymbol{\xi}}
\newcommand{\bgam}{\boldsymbol{\gamma}}
\newcommand{\balp}{\boldsymbol{\alpha}}
\newcommand{\bl}{\boldsymbol{\ell}}
\newcommand{\bj}{\mathbf{j}}

\newcommand{\cJ}{\mathcal{J}}
\newcommand{\1}{\mathbf 1}

\newcommand{\given}{\,\middle|\,}

\makeatletter
\DeclareRobustCommand{\shi}[1]{{\color{blue}\let\default@color\current@color
  \hypersetup{linkcolor=blue,citecolor=blue,urlcolor=blue}#1}}
\DeclareRobustCommand{\dele}[1]{{\color{red}\let\default@color\current@color
  \hypersetup{linkcolor=red,citecolor=red,urlcolor=red}#1}}
\makeatother

\title{Flow-based Nonparametric Instrumental Variables Regression:
Estimation, Inference, and Structural Gradient Recovery}
\author{Lican Kang
\thanks{Institute for Math and AI, 
Hubei Key Laboratory of Computational Science,
School of Artificial Intelligence, Wuhan University, Wuhan, China.
Email: kanglican@whu.edu.cn}
\and
Junwei Liu
\thanks{
School of Mathematics and Statistics, Wuhan University, Wuhan, 430072, China.\\
Email: \mbox{liujunweimath@whu.edu.cn}
}
\and
Junjie Shi
\thanks{School of Mathematics and Statistics, Wuhan University, Wuhan, 430072,  China.
Email: shijunjie@whu.edu.cn}
}
\date{}

\begin{document}
\maketitle

\begin{abstract}
Nonparametric instrumental variables regression seeks a structural
function $f_0$ satisfying $\bE[f_0(\mx)\mid\mz]=\bE[y\mid\mz]$.
The left side involves an unknown conditional expectation operator
that must be evaluated as the candidate function changes.
Conditional flow matching learns the law of the endogenous covariates
$\mx$ given the instruments $\mz$, so a single batch of draws at each
$\mz$ serves to integrate every candidate. A second flow targets the
conditional outcome law. Its Wasserstein error controls the error in
the mean on the right.
Both flows are trained by least squares and sampled by finite Euler
schemes. We estimate the target  $f_0$ by minimizing a 
Sobolev-regularized
conditional-moment criterion over rectified power unit networks and
obtain its gradient by differentiating the fitted network.
Under the smoothness, approximation and link conditions, the
squared $L^2$ risks for the function and gradient have orders
$n^{-2\beta/(2\beta+2a+d)}$ and $n^{-2(\beta-1)/(2\beta+2a+d)}$
up to logarithmic factors, where $\beta>1$ is structural smoothness,
$a$ measures 
ill-posedness and $d$ is the covariate dimension.
Matching lower bounds on a fixed model class establish minimax
optimality in the outcome sample size $n$ with the specified
auxiliary samples and simulation budgets. We also obtain a minimax rate for the conditional outcome
law in Wasserstein distance up to logarithmic factors.
Furthermore, for pointwise inference on $f_0$, we average subsample refits of both
flows and the structural network. Under additional variance, ensemble
size and bias conditions, a corrected three-sample infinitesimal
jackknife yields asymptotically valid confidence intervals.

\vspace{0.3cm}
\noindent\textbf{KEY WORDS}:
Nonparametric instrumental variables; Conditional flow matching;
Pointwise inference; Minimax optimality; Structural gradient.
\end{abstract}

\section{Introduction}\label{sec:intro}

Nonparametric instrumental variables (NPIV) methods recover structural
relationships when covariates are correlated with unobserved determinants
of an outcome. In applications, interest often extends beyond the level
of the structural response to its sensitivity to changes in individual
covariates. Demand and Engel curve estimation, for example, require
flexible response functions, while elasticities and welfare analysis
involve their derivatives \citep{blundell2007semi,chen2018optimal}.
Confidence intervals are also needed to assess uncertainty about a
structural response. This paper develops a neural NPIV method for
structural function estimation, full-gradient recovery, and pointwise
inference for the structural function.

We consider the model
\begin{equation}\label{eq:npiv}
y=f_0(\mx)+u,\qquad \bE(u\mid\mz)=0,
\end{equation}
where $y\in\bR$ is the outcome, $\mx\in\bR^d$ denotes the endogenous
covariates, $\mz\in\bR^p$ denotes the instruments, and $f_0$ is the
unknown structural function. Since $u$ may be correlated with $\mx$,
the regression of $y$ on $\mx$ need not recover $f_0$. Conditioning on
$\mz$ gives the operator equation
\begin{equation}\label{eq:Tdef}
\cT f_0(\mz)=m_y(\mz),\qquad
\cT f(\mz):=\int f(\mx)\,P_{\mx\mid\mz}(\mathrm d\mx),
\qquad m_y(\mz):=\int s\,P_{y\mid\mz}(\mathrm ds).
\end{equation}
Both $\cT$ and $m_y$ are unknown \citep{chen2011rate,chen2018optimal}.
As the candidate function $f$ varies, evaluating $\cT f$ requires
integrating different functions against the same conditional law.
For nonlinear $f$, the conditional mean of $\mx$ alone generally
does not determine $\cT f$. Learning $P_{\mx\mid\mz}$ allows us to
reuse the same draws at each $\mz$ throughout structural estimation.
On the outcome side, only $m_y$ enters the equation, but we also seek
to estimate the conditional distribution of $y$.

Sieve IV estimators \citep{newey2003instrumental,chen2018optimal} approximate
$\cT f$ using one conditional mean per basis function.
For a full tensor product basis, the number of such means grows
exponentially in $d$ at fixed resolution per coordinate. Kernel IV
\citep{singh2019kernel} uses conditional mean embeddings, but its
full Gram matrices require storage that grows quadratically with
sample size. Deep Feature IV \citep{xu2021learning} learns covariate
features and alternates between stages because updating these features
changes the first-stage regression targets. Learning $P_{\mx\mid\mz}$
decouples the first stage from the choice of structural features.
For continuous treatments, DeepIV \citep{hartford2017deep} integrates
each candidate network against a fitted Gaussian mixture. Too few
components can miss distinct modes, while each additional component
requires estimating another weight, location, and scale.
Regularized DeepIV \citep{li2024regularized} allows a broader class
of densities but requires their evaluation to compute the likelihood.
In genetic studies, GAN-IV \citep{zhou2026ganiv} avoids density
evaluation by training a conditional generator against a discriminator.

We use conditional flow matching \citep{lipman2023flow,liu2023flow,chang2024deep}
to fit both samplers by least squares, avoiding likelihood evaluation
and adversarial training. Since \eqref{eq:Tdef} involves only the
conditional marginals, we train the flows on separate samples of
$(\mx,\mz)$ and $(y,\mz)$. Each regression predicts the displacement
from a Gaussian draw to an observation given an intermediate point
on the line joining them, the interpolation time, and $\mz$.
At each instrument value in a third independent sample, we generate
covariates and outcomes by explicit Euler integration. Holding these
draws fixed, we compare the average of $f$ over the projected
covariate draws with the clipped average of the outcome draws.
Conditional averaging can suppress oscillations in $f$ that
differentiation amplifies \citep{hall2005nonparametric,chen2011rate,chen2018optimal}.
We therefore minimize the squared discrepancy over rectified power
unit (RePU) networks with a Sobolev penalty on the function and its
higher-order partial derivatives. Differentiating the fitted network
gives the full gradient estimate. We trace how the Wasserstein errors
of both finite-step samplers and the Monte Carlo errors in both
averages affect structural recovery. Under the stated assumptions, sample
allocations, and simulation budgets, the function and gradient estimators
attain minimax rates in the outcome sample size up to logarithmic factors.
For inference at a fixed $\mx_0$, we account for sampling variation
in the estimates of both $\cT$ and $m_y$. We adapt the subsampling
approach of \citet{meng2026inference} to three independent samples.
Each refit trains the two flows on their respective subsamples and
fits the structural network on a third subsample using fresh
conditional draws. The pointwise interval is centered at the average
of these refitted predictions. A corrected three-sample infinitesimal
jackknife estimates the standard error of this average. Coverage at
$f_0(\mx_0)$ additionally requires the bias of a single refit to be
negligible on that standard-error scale.

\subsection{Contributions}

Our main contributions are as follows.
\begin{itemize}
\item \textbf{Minimax-optimal structural function and gradient recovery.}
We establish simultaneous convergence rates for a structural
function and its full gradient, both obtained from the same fitted
RePU network. Let $\beta>1$ be the structural smoothness, let $a$
be the common forward and reverse link exponent. Under the
assumptions and tuning of Theorem
\ref{thm:grad},
\begin{align*}
\bE\|\cT(\wh f_n^\lambda-f_0)\|_{L^2(P_{\mz})}^2
&\lesssim n^{-\frac{2(\beta+a)}{2\beta+2a+d}}(\log n)^7,\\
\bE\|\wh f_n^\lambda-f_0\|_{L^2(P_{\mx})}^2
&\lesssim n^{-\frac{2\beta}{2\beta+2a+d}}(\log n)^7,\\
\bE\|\nabla\wh f_n^\lambda-\nabla f_0\|_{L^2(P_{\mx})}^2
&\lesssim n^{-\frac{2(\beta-1)}{2\beta+2a+d}}(\log n)^7.
\end{align*}
Under the fixed-model and richness conditions of Theorem
\ref{thm:lower}, matching lower bounds show that all three rates
are \emph{minimax optimal up to logarithmic factors} in the number
$n$ of outcome observations, with the auxiliary covariate samples
and finite simulation budgets used for Theorem \ref{thm:grad}.
The exponents display the effect of ill-posedness through $a$.

\item \textbf{Conditional-flow estimation with finite-sample guarantees.}
We construct finite-step flow samplers and use finitely many generated
particles to evaluate the conditional moments. The oracle inequality
accounts for conditional-law estimation, early stopping, Euler
and Monte Carlo errors, empirical sampling, approximation, and derivative
regularization over the full constrained RePU class. An exact spline
comparator and function-space supremum-norm covers for network values and derivatives
connect these errors to structural recovery. The structural network
chosen in Theorem \ref{thm:grad} has depth $d$ and
$\cO(n^{\frac{d}{2\beta+2a+d}})$ nonzero parameters.
Theorems \ref{thm:yflow}--\ref{thm:xflow} and the squared bounds
\eqref{eq:flow-squared-main} give, under their stated assumptions and tuning,
\begin{align*}
\bE_{\cD_{\mx}}\bE_{\mz}
W_2^2(\wh P_{\mx\mid\mz},P_{\mx\mid\mz})
&\lesssim m^{-\frac{2\beta_{\mx}}{2\beta_{\mx}+d+p}}(\log m)^6,\\
\bE_{\cD_y}\bE_{\mz}
W_2^2(\wh P_{y\mid\mz},P_{y\mid\mz})
&\lesssim n^{-\frac{2\beta_y}{2\beta_y+p}}(\log n)^7.
\end{align*}
These are guarantees for the laws generated by the finite Euler
samplers. The outcome model permits an unbounded response with an
independent Gaussian noise component; Proposition
\ref{prop:yflow-lower} supplies a matching lower rate for expected
Wasserstein distance on its fixed model class.

\item \textbf{Pointwise inference for the structural function.}
We construct an ensemble that refits the complete estimator on subsamples from all three data groups. A corrected three-sample infinitesimal jackknife estimates the first-order variance contributed by the two conditional-flow fits and the structural fit. Under first-order dominance, ensemble-size, and pointwise-centering conditions, we establish asymptotic normality at $f_0(\mx_0)$, consistency of the jackknife standard error, and asymptotically nominal coverage of the studentized confidence interval.
\end{itemize}

\subsection{Related Work}

\paragraph{Nonparametric IV estimation and inference.}
The NPIV literature addresses both the identification of a structural
function from conditional moments and its recovery from estimated
moments. Completeness conditions yield identification
\citep{newey2003instrumental}; sieve and operator regularization methods
control the instability of inversion
\citep{ai2003efficient,hall2005nonparametric,darolles2011nonparametric,chen2012estimation}.
\citet{chen2011rate} characterize optimal $L^2$ rates through structural
smoothness and ill-posedness, showing how the information lost under
conditional averaging affects statistical accuracy. Neural and kernel
methods extend the representations used to estimate or enforce the
conditional moment restriction. One approach constructs an estimated conditional
integration operator: DeepIV integrates a neural structural function
against a fitted conditional density \citep{hartford2017deep}, kernel IV
uses conditional mean embeddings in reproducing kernel Hilbert spaces
\citep{singh2019kernel}, and deep feature IV estimates conditional
expectations between learned nonlinear feature spaces
\citep{xu2021learning}. Their theoretical development includes
regularization and model selection for DeepIV
\citep{li2024regularized}, minimax rates for kernel IV
\citep{meunier2024kernel}, and optimality and adaptivity of neural
features over Besov classes \citep{kim2025optimality}. Another approach
expresses the restriction through unconditional moments against test
functions and estimates the structural function by an adversarial
criterion \citep{bennett2019deep,dikkala2020minimax,liao2020minimax,bennett2023source}.
Density-based integration uses an estimated law across candidate
structural functions, feature methods express integration through their
chosen feature maps, and adversarial methods measure moment violations
through a test-function class. These choices determine how conditional
information enters the regularized structural criterion. Our conditional samplers give a common
estimated integration rule over the structural network class, whose
distributional and simulation errors are explicitly included in the
structural analysis.

Inference for NPIV estimators has been studied in the sieve literature \citep{chen2018optimal,chen2025adaptive}. We focus on pointwise confidence intervals for the structural function. Our pointwise estimator is an ensemble formed by subsampling and refitting both conditional flows and the structural network, drawing on subsampling and infinitesimal-jackknife inference for ensemble estimators \citep{mentch2016quantifying,wager2014confidence,meng2026inference}. Refitting the conditional laws incorporates their sampling variation into the pointwise procedure. This complements our estimation guarantees for the structural function and its full gradient.

\paragraph{Neural approximation and derivative estimation.}
Neural nonparametric regression provides flexible estimators of a
regression surface with statistical guarantees under smoothness
conditions. \citet{jiao2023regression} establish nonasymptotic prediction
bounds with polynomial dimension dependence in the prefactors and
examine how low-dimensional covariate support affects estimation rates.
For derivative estimation, the regularity of the fitted function also
matters. ReLU networks represent piecewise-linear functions, whereas
rectified-power activations permit networks with continuous derivatives
of higher orders. \citet{li2020better,li2020powernet} develop exact
polynomial representations by RePU networks and approximation results
for smooth functions in Sobolev spaces.
\citet{belomestny2023simultaneous,shen2024repu} establish simultaneous
approximation results for smooth functions and their derivatives;
\citet{shen2024repu} also characterize derivatives through networks
with mixed rectified-power activations. These representation results address smooth functions and their
derivatives, while statistical derivative estimation also requires
guarantees for a network fitted from noisy observations.
\citet{jiao2024convergence} study this problem through
Sobolev-regularized ReQU regression. They establish convergence rates
for the regression estimator and its plug-in gradient, and use
unlabeled covariates to evaluate the gradient penalty, including when
the labeled and unlabeled covariate distributions differ. Their method
estimates the gradient by differentiating a fitted regression function,
without requiring observations of the target derivatives.
Their target is a regression function identified by the conditional
mean given the covariates. With endogenous covariates, that conditional
mean generally differs from the structural response, as do their
gradients. Thus, derivative guarantees for direct regression do not by
themselves establish recovery of structural marginal effects.
The present paper estimates the structural function and its
full gradient from an instrumental conditional-moment restriction.
Its regularized neural estimator addresses both the recovery
of derivatives and the instability of the inverse problem, with
function and gradient rates depending on structural smoothness and
ill-posedness.

\paragraph{Conditional generative learning and flow matching.}
Conditional generative learning estimates a distribution through a map
that transforms reference noise together with the conditioning variable
into a sample. \citet{zhou2023deep} formulate this construction through
noise outsourcing and learn a neural conditional generator by matching
joint distributions. Their consistency results concern the conditional
law itself, allowing the generated samples to describe aspects of the
response distribution beyond a conditional mean.
Flow and diffusion models construct generators through time-dependent
dynamics. \citet{lipman2023flow} introduce flow matching through
regression of vector fields along chosen probability paths, while
\citet{liu2023flow} develop rectified flow from linear interpolations
between source and target samples. In both formulations, the learned
velocity determines an ordinary differential equation for sampling.
\citet{gao2024gaussian} establish regularity and well-posedness of
Gaussian interpolation flows, and \citet{gao2024convergence} study their
statistical estimation from finite samples.
For conditional distributions, \citet{chang2024deep} incorporate the
conditioning variables into a neural velocity field and construct a
conditional F\"ollmer sampler through Euler discretization.
Score-based diffusion provides another dynamic construction, with
statistical guarantees developed for unconditional distribution
estimation by \citet{oko2023diffusion} and for conditional distribution
estimation by \citet{tang2025conditional}. The latter study how the
conditional law varies with its covariates and obtain minimax-optimal
rates under their smoothness conditions, together with adaptation to
low-dimensional structures in both the response and the covariates.
Generative conditional models have also been used to evaluate
instrumental-variable moment restrictions. \citet{feng2026conditional}
estimate the joint conditional covariate--outcome law by conditional
diffusion and use generated pairs in a smoothed quantile-moment
criterion. That restriction contains an indicator involving both the
outcome and a candidate function of the endogenous covariates. In the additive mean
model considered here, the conditional moment separates into an
integral of the structural function against the covariate law and an
integral of the outcome against its law. We therefore learn the two
conditional marginals by flows and use them to estimate the structural
function, its gradient, and pointwise uncertainty about the structural
function.

\subsection{Notations}\label{subsec:notations}

We introduce the notations used throughout this paper.
Let $\bR$ be the real line, $\bN=\{1,2,\ldots\}$,
$\bN_0=\bN\cup\{0\}$, and $[k]=\{1,\ldots,k\}$ for
$k\in\bN$. For $a,b\in\bR$, write
$a\vee b=\max\{a,b\}$, $a\wedge b=\min\{a,b\}$, and
$a_+=\max\{a,0\}$. The symbols $\lfloor a\rfloor$ and
$\lceil a\rceil$ denote the floor and ceiling of $a$.
For a vector $x\in\bR^r$, $\|x\|_2$ and $\|x\|_\infty$
are its Euclidean and maximum norms, and
$\langle x,y\rangle$ is the Euclidean inner product. The matrix
$I_r$ is the $r\times r$ identity. For a function $g$ on a set
$K$, $\|g\|_{L^\infty(K)}=\sup_{x\in K}\|g(x)\|_\infty$,
with absolute value used for scalar $g$; the domain is omitted
when clear. For a probability measure $P$,
$\|g\|_{L^2(P)}=(\int\|g(x)\|_2^2P(\mathrm dx))^{1/2}$.
The notation $L^2(\mathrm dx)$ refers to Lebesgue measure.

For a multi-index $\bgam=(\gamma_1,\ldots,\gamma_r)\in\bN_0^r$,
let $|\bgam|_1=\sum_{j=1}^r\gamma_j$ and
$\partial^{\bgam}=\partial_1^{\gamma_1}\cdots
\partial_r^{\gamma_r}$. We write $\partial_j^k$ for a pure
partial derivative and $\nabla g$ for the gradient, taken with
respect to the covariate unless specified otherwise.
The symbols $\bE$, $\mathbb P$, and $\1$ denote expectation,
probability, and the indicator function. Subscripts on $\bE$
specify the randomness being averaged; in particular,
$\bE_{\mathrm{MC}}$ averages the simulated particles conditional
on the fitted samplers and the design. We write
$\bE_k g=k^{-1}\sum_{i=1}^k g(Z_i)$ for an empirical average.
The laws of $\mx$ and $\mz$ are $P_{\mx}$ and $P_{\mz}$,
and conditional laws are denoted by $P_{\mx\mid\mz}$ and
$P_{y\mid\mz}$. In conditional distribution bounds,
$\bE_{\mz}$ integrates over a fresh instrument with law $P_{\mz}$.

For nonnegative sequences, $a_n\lesssim b_n$ means
$a_n\le Cb_n$ for some constant $C>0$. The reverse
relation is denoted by $\gtrsim$, and $a_n\asymp b_n$ means
both relations hold. We use $\cO(\cdot)$ for an upper bound
up to a constant and $\widetilde{\cO}(\cdot)$ when logarithmic
factors are suppressed. All unqualified logarithms are natural.
The symbol $\Longrightarrow$ denotes convergence in distribution.
Throughout, $d$ is the covariate dimension, $p$ is the instrument
dimension, and $q$ is the RePU activation order.

\subsection{Paper Organization}

The remainder of the paper is organized as follows.
Section \ref{sec:prelim} introduces the function classes,
networks, conditional flows, and complexity measures.
Section \ref{sec:method} presents the estimator and
the pointwise inference procedure. Section \ref{sec:theory}
establishes conditional distribution rates, structural function
and gradient recovery rates, minimax lower bounds, and
pointwise inference results. Section \ref{sec:proofsketch}
outlines the main proof arguments, and Section \ref{sec:conclusion}
concludes. The Appendix contains
the network constructions, approximation results, and proofs.

\section{Preliminaries}\label{sec:prelim}

We introduce the smoothness classes, neural networks, probability
distances, and complexity measures used in the method and its analysis.

\begin{definition}[H\"older class]\label{sec:prelim-holder}
Let $\cX\subseteq\bR^{d_0}$ be convex with nonempty interior,
let $\beta>0$, and set $s=\lceil\beta\rceil-1$, so that
$\beta-s\in(0,1]$. For a function $f:\cX\to\bR$ with
continuous partial derivatives through order $s$, define
\[
\|f\|_{\cH^\beta(\cX)}
:=\max\Bigl\{\max_{|\bgam|_1\le s}\sup_{\mx\in\cX}|\partial^{\bgam}f(\mx)|,\;
\max_{|\bgam|_1=s}
\sup_{\substack{\mx,\mx'\in\cX\\ \mx\ne\mx'}}
\frac{|\partial^{\bgam}f(\mx)-\partial^{\bgam}f(\mx')|}
{\|\mx-\mx'\|_2^{\beta-s}}\Bigr\}.
\]
The H\"older space $\cH^\beta(\cX)$ consists of such functions
with finite norm. For a radius $B>0$, the H\"older ball is
\[
\cH^\beta(\cX,B)
:=\{f\in\cH^\beta(\cX):\|f\|_{\cH^\beta(\cX)}\le B\}.
\]
At an integer index $\beta=k$, this convention requires
Lipschitz derivatives of order $k-1$.
\end{definition}

\begin{definition}[RePU and Mixed RePUs networks]
\label{sec:prelim-networks}
For an integer $q\ge2$, let $\sigma_q(u)=(u_+)^q$ and
$\sigma_1(u)=u_+$. A RePU network with $\cD$ hidden layers is
\begin{equation}\label{eq:repu-mlp}
f_\theta(\mx)=\cL_{\cD}\circ\sigma_q\circ\cL_{\cD-1}\circ\cdots\circ
\sigma_q\circ\cL_0(\mx),\qquad \mx\in\bR^{d_0},
\end{equation}
where $\sigma_q$ acts componentwise and
$\cL_i(x)=W_ix+b_i$, with
$W_i\in\bR^{d_{i+1}\times d_i}$ and
$b_i\in\bR^{d_{i+1}}$ for $0\le i\le\cD$.
The input and output dimensions are $d_0$ and $d_{\cD+1}$.
Write $\theta$ for the vector of all weights and biases and
$P=\sum_{i=0}^{\cD}d_{i+1}(d_i+1)$ for its ambient dimension.
Define the width and size by
\begin{equation}\label{eq:descriptors}
\begin{aligned}
\cW&=\max_{1\le i\le\cD}d_i,\\
\cS&=\|\theta\|_0
=\sum_{i=0}^{\cD}\bigl\{\|\operatorname{vec}(W_i)\|_0+\|b_i\|_0\bigr\}.
\end{aligned}
\end{equation}
Thus the size counts nonzero weights and biases. The parameter bound is
\[
\|\theta\|_\infty
=\max_{0\le i\le\cD}
\bigl\{\|\operatorname{vec}(W_i)\|_\infty,\|b_i\|_\infty\bigr\}
\le \cB_\theta.
\]
A network class has parameters $(\cD,\cW,\cS,\cB_\theta)$, with
$\cS$ a common sparsity budget satisfying $\|\theta\|_0\le\cS$.
A Mixed RePUs network allows each hidden unit to use a fixed activation
from $\{\sigma_r:1\le r\le q\}$ and has an affine output layer.
\end{definition}

A hidden-preactivation budget $H_{\mathrm{pre}}$ on a domain $\cK$
bounds every coordinate entering a hidden activation, uniformly over
inputs in $\cK$. This budget and $\cB_\theta$ are distinct from a bound
on the network output.

RePU networks and their derivative representations are studied in
\citet{li2020better,li2020powernet,shen2024repu}. Since
$\sigma_q\in C^{q-1}(\bR)$, a pure RePU network has classical
derivatives through order $q-1$.

\begin{definition}[Structural network class]\label{sec:repuclass}
Let $f_\theta:[-1,1]^d\to\bR$ be RePU $\sigma_q$ networks with fixed
layer widths and network parameters $(\cD,\cW,\cS,\cB_{\theta,f})$.
For $\beta>1$, $k_\beta=\lceil\beta\rceil$, $q\ge k_\beta+1$,
resolution $N_f\in\bN$ and positive envelopes, let
\[
\cF_n:=\left\{f_\theta:\begin{array}{l}
\|\theta\|_0\le\cS,\quad\|\theta\|_\infty\le \cB_{\theta,f},\quad \|f_\theta\|_\infty\le\cB,\\[2pt]
\displaystyle\max_j\|\partial_jf_\theta\|_\infty\le\cB',\quad
\displaystyle\max_j\|\partial_j^{k_\beta}f_\theta\|_\infty
\le\cB''N_f^{k_\beta}
\end{array}\right\}.
\]
All function norms are on $[-1,1]^d$.
\end{definition}

For $N\in\bN$, let $\cV_N$ denote the tensor-product spline space on
$[-1,1]^d$ obtained from the univariate splines of degree at most $q$
on the uniform partition into $N$ intervals, with $q-1$ continuous
derivatives and no boundary conditions. Write $\cQ_N$ for its
orthogonal projector in $L^2([-1,1]^d,\mathrm d\mx)$.

\begin{definition}[Conditional interpolation and flow matching]
\label{sec:prelim-flows}
Let $V\in\bR^r$ have a finite second moment and let
$G\sim N(0,I_r)$ be independent of $(V,\mz)$. The linear
interpolation and its conditional velocity are
\[
V_t=(1-t)G+tV,\qquad
v^*(t,u,\mz)=\bE[V-G\mid V_t=u,\mz],\qquad 0\le t<1.
\]
For $T\in(0,1)$ and an independent
$t\sim\operatorname{Unif}[0,T]$, the population flow-matching
loss of a velocity $v$ is
\[
\cL_T^{\rm FM}(v)
:=\bE\|v(t,V_t,\mz)-(V-G)\|_2^2.
\]
The associated conditional flow solves
$\mathrm dZ_t=v(t,Z_t,\mz)\,\mathrm dt$ from an independent
$Z_0\sim N(0,I_r)$.
\end{definition}

This construction turns velocity learning into squared-loss
regression \citep{lipman2023flow,liu2023flow}. Section
\ref{sec:method} applies it separately to $\mx\mid\mz$
and $y\mid\mz$ and specifies the finite-step samplers.

\begin{definition}[Quadratic Wasserstein distance]
\label{sec:prelim-wasserstein}
For probability measures $P,Q$ on $\bR^r$ with finite second
moments, let $\Gamma(P,Q)$ be the set of probability measures
on $\bR^r\times\bR^r$ with marginals $P$ and $Q$.
Their quadratic Wasserstein distance is
\[
W_2(P,Q):=\inf_{\pi\in\Gamma(P,Q)}
\left\{\int\|u-v\|_2^2\,\pi(\mathrm du,\mathrm dv)\right\}^{1/2}.
\]
\end{definition}


\begin{definition}[Function-space covering number]\label{def:ucover}
Let $\cH$ be a class of bounded functions on a domain $\cZ$, and set
$\|h-g\|_\infty=\sup_{z\in\cZ}\|h(z)-g(z)\|_\infty$,
using absolute values for scalar functions. For $\delta>0$, define
\[
\cN(\delta,\cH,\|\cdot\|_\infty)
:=\min\left\{|C|:C\subseteq\cH,\quad
\sup_{h\in\cH}\min_{g\in C}\|h-g\|_\infty\le\delta\right\},
\]
with value $\infty$ if no finite cover exists. The centers belong to
the function class, and the norm is taken on the entire domain.
\end{definition}


\section{Method}\label{sec:method}\label{sec:samples}

Recall that the NPIV restriction is $\cT f_0=m_y$. We learn the
conditional laws defining $\cT$ and $m_y$ by conditional flows and use
generated samples to minimize a Sobolev-regularized conditional-moment
criterion. Throughout the construction, the covariates and instruments
are scaled to $[-1,1]^d$ and $[-1,1]^p$, respectively.

Use three mutually independent samples,
\[
\cD_{\mx}:=\{(\wt\mx_i,\wt\mz_i):1\le i\le m\},\qquad
\cD_y:=\{(\breve y_i,\breve\mz_i):1\le i\le n\},\qquad
\cD_{\mathrm{s}}:=\{(\mx_i,\mz_i):1\le i\le\ns\}.
\]
Within each sample the observations are i.i.d. from the corresponding
pair law. The samples $\cD_{\mx}$ and $\cD_y$ train the two conditional
flows; $\cD_{\mathrm{s}}$ supplies the design and covariates for the
regularized criterion. Only $\cD_y$ contains outcome observations,
and its size $n$ indexes the structural rates. The two other sample
sizes may differ from $n$. We include the independent time and source
draws used in velocity fitting in $\cD_{\mx}$ and $\cD_y$, write
$\cD_{\mathrm{flow}}:=(\cD_{\mx},\cD_y)$ for their combined randomness,
and use $\mathrm{MC}$ for the subsequent particle simulation.

\subsection{Conditional flow distribution learning}\label{sec:stage1method}

Let $\bxi_{\mx}\sim N(\mathbf{0},I_d)$ and $\xi_y\sim N(0,1)$
be independent of the observations and of each other.
Define the linear interpolations
\begin{equation}\label{eq:interp}
\mathbf{X}_t=(1-t)\bxi_{\mx}+t\mx,
\qquad
Y_t=(1-t)\xi_y+t y,
\qquad t\in[0,1],
\end{equation}
and the population velocity fields
\begin{equation}\label{eq:velo}
v_{\mx}^*(t,\mathbf u,\mz):=\bE[\mx-\bxi_{\mx}\mid\mathbf{X}_t=\mathbf u,\mz],
\qquad
v_y^*(t,u,\mz):=\bE[y-\xi_y\mid Y_t=u,\mz].
\end{equation}
For terminal times $T_{\mx},T_y\in(0,1)$, the
population flow-matching losses and excess risks are
\begin{align}
\cL_{\mx}(v)
&:=\frac1{T_{\mx}}\int_0^{T_{\mx}}
\bE\bigl\|v(t,\mathbf{X}_t,\mz)-(\mx-\bxi_{\mx})\bigr\|_2^2\,\mathrm{d}t,
\label{eq:popx}\\
\cL_{\mx}(v)-\cL_{\mx}(v_{\mx}^*)
&=\frac1{T_{\mx}}\int_0^{T_{\mx}}
\bE\bigl\|v(t,\mathbf{X}_t,\mz)
-v_{\mx}^*(t,\mathbf{X}_t,\mz)\bigr\|_2^2\,\mathrm{d}t,
\label{eq:excx}
\end{align}
and
\begin{align}
\cL_y(v)
&:=\frac1{T_y}\int_0^{T_y}
\bE\bigl|v(t,Y_t,\mz)-(y-\xi_y)\bigr|^2\,\mathrm{d}t,
\label{eq:popy}\\
\cL_y(v)-\cL_y(v_y^*)
&=\frac1{T_y}\int_0^{T_y}
\bE\bigl|v(t,Y_t,\mz)-v_y^*(t,Y_t,\mz)\bigr|^2\,\mathrm{d}t.
\label{eq:excy}
\end{align}
The equalities follow from the conditional-expectation property of
the population velocities.

Let $t_i^{\mx}$, $1\le i\le m$, be i.i.d.\ $\mathrm{Unif}([0,T_{\mx}])$,
let $t_i^{y}$, $1\le i\le n$, be i.i.d.\ $\mathrm{Unif}([0,T_y])$, let
$\bxi_{\mx,i}$, $1\le i\le m$, be i.i.d.\ $N(\mathbf 0,I_d)$, and let
$\xi_{y,i}$, $1\le i\le n$, be i.i.d.\ $N(0,1)$.  These four
sequences are mutually independent and independent of the three
observed samples.  One source and one time draw is used for each
observed pair $(\wt\mx_i,\wt\mz_i)$ of $\cD_{\mx}$ (respectively
$(\breve y_i,\breve\mz_i)$ of $\cD_{y}$), so these draws are part of
the i.i.d.\ outer loss.  The empirical losses are
\begin{equation}\label{eq:empx}
\wh\cL_{\mx}(v)
:=\frac1{m}\sum_{i=1}^{m}
\Bigl\|v\bigl(t_i^{\mx},
(1-t_i^{\mx})\bxi_{\mx,i}+t_i^{\mx}\wt\mx_i,\wt\mz_i\bigr)
-(\wt\mx_i-\bxi_{\mx,i})\Bigr\|_2^2,
\end{equation}
\begin{equation}\label{eq:empy}
\wh\cL_y(v)
:=\frac1{n}\sum_{i=1}^{n}
\Bigl|v\bigl(t_i^{y},(1-t_i^{y})\xi_{y,i}+t_i^{y}\breve y_i,\breve\mz_i\bigr)
-(\breve y_i-\xi_{y,i})\Bigr|^2,
\end{equation}
and the velocity estimators are
\begin{equation}\label{eq:erm-velocity}
\wh v_{\mx}\in\argmin_{v\in\cF_{v,\mx}}\wh\cL_{\mx}(v),
\qquad
\wh v_y\in\argmin_{v\in\cF_{v,y}}\wh\cL_y(v),
\end{equation}
where $\cF_{v,\mx}$ and $\cF_{v,y}$ are Mixed RePUs classes.

\paragraph{Finite-step samplers and learned laws.}\label{sec:sampler}

Both channels use the explicit Euler scheme with uniform grids.  For the
$\mx$-channel, let $K_{\mx}^{\rm eu}\in\bN$, $h_{\mx}=T_{\mx}/K_{\mx}^{\rm
eu}$, and $t_{\mx,k}=k h_{\mx}$ for $0\le k\le K_{\mx}^{\rm eu}$.  For the
$y$-channel, let $K_{y}^{\rm eu}\in\bN$, $h_{y}=T_{y}/K_{y}^{\rm eu}$, and
$t_{y,k}=k h_{y}$.  Given $\mz\in[-1,1]^p$, define
\begin{equation}\label{eq:euler}
\begin{aligned}
\wt{\mathbf{X}}^{(0)}_{\mz}&=\bxi_{\mx}, &
\wt{\mathbf{X}}^{(k+1)}_{\mz}
&=\wt{\mathbf{X}}^{(k)}_{\mz}
+h_{\mx}\,\wh v_{\mx}\bigl(t_{\mx,k},\wt{\mathbf{X}}^{(k)}_{\mz},\mz\bigr),
&0\le k<K_{\mx}^{\rm eu},\\
\wt Y^{(0)}_{\mz}&=\xi_y, &
\wt Y^{(k+1)}_{\mz}
&=\wt Y^{(k)}_{\mz}
+h_{y}\,\wh v_y\bigl(t_{y,k},\wt Y^{(k)}_{\mz},\mz\bigr),
&0\le k<K_{y}^{\rm eu}.
\end{aligned}
\end{equation}
Conditional on the fitted velocities, define the learned laws by
\[
\wh P_{\mx\mid\mz}:=\operatorname{Law}\bigl(\wt{\mathbf X}^{(K_{\mx}^{\rm eu})}_{\mz}\bigr),
\qquad
\wh P_{y\mid\mz}:=\operatorname{Law}\bigl(\wt Y^{(K_y^{\rm eu})}_{\mz}\bigr).
\]
A generated covariate can lie outside $[-1,1]^d$, so structural-network
evaluations use its coordinatewise projection $\Pi_{[-1,1]^d}$.
Define the learned-law population plug-ins
\begin{equation}\label{eq:Tbar}
(\ov\cT f)(\mz):=\int f\bigl(\Pi_{[-1,1]^d}(\mx)\bigr)
\,\wh P_{\mx\mid\mz}(\mathrm{d}\mx),
\qquad
\ov m_y(\mz):=\int u\,\wh P_{y\mid\mz}(\mathrm{d}u).
\end{equation}
For each $\mz$, draw directly from these finite-step endpoint laws:
\begin{equation}\label{eq:particles-x}
\wh\mx_{1,\mz},\ldots,\wh\mx_{M_{\mx},\mz}
\overset{\mathrm{i.i.d.}}{\sim}\wh P_{\mx\mid\mz},
\end{equation}
\begin{equation}\label{eq:particles-y}
\wh y_{1,\mz},\ldots,\wh y_{M_y,\mz}
\overset{\mathrm{i.i.d.}}{\sim}\wh P_{y\mid\mz},
\end{equation}
with the two displayed particle families independent.  Conditional on the
fitted conditional samplers, the particles entering the structural empirical loss
satisfy
\[
\wh\mx_{i1},\ldots,\wh\mx_{iM_{\mx}}\mid\mz_i
\overset{\mathrm{i.i.d.}}{\sim}\wh P_{\mx\mid\mz_i},
\qquad
\wh y_{i1},\ldots,\wh y_{iM_y}\mid\mz_i
\overset{\mathrm{i.i.d.}}{\sim}\wh P_{y\mid\mz_i},
\qquad 1\le i\le\ns,
\]
with the collections independent across $i$ and between the two channels.
Define the finite-Monte-Carlo plug-ins once by
\begin{equation}\label{eq:MCplug}
\begin{aligned}
\wt\cT f(\mz)
&:=\frac1{M_{\mx}}\sum_{j=1}^{M_{\mx}}
f\bigl(\Pi_{[-1,1]^d}(\wh\mx_{j,\mz})\bigr),\\
\wt m_y(\mz)
&:=\frac1{M_y}\sum_{j=1}^{M_y}\wh y_{j,\mz},\qquad
\wt m_y^\Pi(\mz):=\Pi_{[-\bar C_y,\bar C_y]}
\bigl(\wt m_y(\mz)\bigr).
\end{aligned}
\end{equation}
Here, $\bar C_y$ is a fixed bound on $\|m_y\|_\infty$; in the
outcome model analyzed below we take $\bar C_y=R$.
Write $\ov m_y^\Pi:=\Pi_{[-\bar C_y,\bar C_y]}\circ\ov m_y$.
The projections keep covariates and estimated conditional means within
the ranges used by the structural criterion.
Algorithm \ref{alg:flow} summarizes velocity fitting and sampling.

\begin{algorithm}[H]
\caption{Conditional flow training and finite-step sampling}
\label{alg:flow}
\DontPrintSemicolon
\LinesNumbered

\nl \textbf{Input:} mutually independent samples
$\cD_{\mx}=\{(\wt\mx_i,\wt\mz_i)\}_{i=1}^{m}$ and
$\cD_{y}=\{(\breve y_i,\breve\mz_i)\}_{i=1}^{n}$;
terminal times $T_{\mx},T_y\in(0,1)$; velocity classes
$\cF_{v,\mx}$ and $\cF_{v,y}$; Euler step counts
$K^{\rm eu}_{\mx},K^{\rm eu}_y\in\bN$; time draws
$t_i^{\mx}\sim\mathrm{Unif}([0,T_{\mx}])$ and source draws
$\bxi_{\mx,i}\sim N(\mathbf 0,I_d)$ ($1\le i\le m$); time draws
$t_i^{y}\sim\mathrm{Unif}([0,T_y])$ and source draws
$\xi_{y,i}\sim N(0,1)$ ($1\le i\le n$); all draws
mutually independent.\;

\nl \textbf{Velocity estimation:} obtain $\wh v_{\mx}$ and $\wh v_y$
by the empirical risk minimization \eqref{eq:erm-velocity} with the
losses \eqref{eq:empx}--\eqref{eq:empy}.\;

\nl \textbf{Sampling procedure:} given $\mz\in[-1,1]^p$, draw
$\wt{\mathbf X}^{(0)}_{\mz}=\bxi_{\mx}\sim N(\mathbf 0,I_d)$ and
$\wt Y^{(0)}_{\mz}=\xi_y\sim N(0,1)$, and set
$h_{\mx}=T_{\mx}/K^{\rm eu}_{\mx}$, $h_y=T_y/K^{\rm eu}_y$.\;

\For{$k=0,1,\ldots,K^{\rm eu}_{\mx}-1$
(resp.\ $k=0,1,\ldots,K^{\rm eu}_{y}-1$)}{
Update, as in \eqref{eq:euler},
\[
\wt{\mathbf X}^{(k+1)}_{\mz}
=\wt{\mathbf X}^{(k)}_{\mz}
+h_{\mx}\,\wh v_{\mx}\bigl(t_{\mx,k},\wt{\mathbf X}^{(k)}_{\mz},
\mz\bigr),
\qquad
\wt Y^{(k+1)}_{\mz}
=\wt Y^{(k)}_{\mz}
+h_{y}\,\wh v_{y}\bigl(t_{y,k},\wt Y^{(k)}_{\mz},\mz\bigr).
\]
}

\nl \textbf{Output:} the endpoints
$\wh\mx_{\mz}:=\wt{\mathbf X}^{(K^{\rm eu}_{\mx})}_{\mz}
\sim\wh P_{\mx\mid\mz}$ and
$\wh y_{\mz}:=\wt Y^{(K^{\rm eu}_{y})}_{\mz}\sim\wh P_{y\mid\mz}$;
independent replications of the sampling procedure yield i.i.d.\
particles \eqref{eq:particles-x}--\eqref{eq:particles-y}.\;
\end{algorithm}

\subsection{Sobolev-regularized RePU estimation}\label{sec:stage2method}

Let $k_\beta=\lceil\beta\rceil$, $q\ge k_\beta+1$, and
$\alpha>0$.
On the class $\cF_n$ defined in Section \ref{sec:prelim},
use the population and empirical Sobolev penalties
\begin{equation}\label{eq:sobolev}
\cR(f):=\bE_{\mx}|f(\mx)|^2
+\alpha\sum_{j=1}^{d}\bE_{\mx}\bigl|\partial_j^{k_\beta}f(\mx)\bigr|^2,
\qquad
\wh\cR(f):=\frac1{\ns}\sum_{i=1}^{\ns}|f(\mx_i)|^2
+\frac{\alpha}{\ns}\sum_{i=1}^{\ns}\sum_{j=1}^{d}
\bigl|\partial_j^{k_\beta}f(\mx_i)\bigr|^2 .
\end{equation}
The derivatives are classical and can be evaluated by automatic
differentiation. For $f\in\cF_n$ and $\lambda\ge0$, define the
penalized risks
\begin{align}
\cL_{\cT}^{\lambda}(f)
&:=\bE_{\mz}|\cT f(\mz)-m_y(\mz)|^2+\lambda\cR(f),
\label{eq:risk1}\\
\ov\cL_{\cT}^{\lambda}(f)
&:=\bE_{\mz}|\ov\cT f(\mz)-\ov m_y^\Pi(\mz)|^2+\lambda\cR(f),
\label{eq:risk2}\\
\wt\cL_{\cT}^{\lambda}(f)
&:=\bE_{\mz}\bE_{\mathrm{MC}}
\bigl|\wt\cT f(\mz)-\wt m_y^\Pi(\mz)\bigr|^2+\lambda\cR(f),
\label{eq:risk3}\\
\wh\cL_{\cT}^{\lambda}(f)
&:=\frac1{\ns}\sum_{i=1}^{\ns}
\bigl|\wt\cT f(\mz_i)-\wt m_y^\Pi(\mz_i)\bigr|^2
+\lambda\wh\cR(f).
\label{eq:risk4}
\end{align}
The first two risks integrate under the true and fitted conditional
laws, respectively. In \eqref{eq:risk3}, $\bE_{\mathrm{MC}}$ averages
over fresh draws given the fitted samplers and $\mz$. In
\eqref{eq:risk4}, we use one particle batch per observation and keep
it fixed across candidates. We estimate $f_0$ by an exact minimizer of
the penalized empirical risk,
\begin{equation}\label{eq:erm2}
\wh f_n^\lambda
\in\argmin_{f\in\cF_n}
\wh\cL_{\cT}^{\lambda}(f),
\end{equation}
and use $\nabla\wh f_n^\lambda$ to estimate $\nabla f_0$.

\begin{samepage}
We omit the superscript $\lambda$ to denote the squared loss alone.
For any bounded measurable $f$ on $[-1,1]^d$, \eqref{eq:Tdef} gives
\begin{equation}\label{eq:target-identity}
\begin{aligned}
\cL_{\cT}(f_0)
&=\bE_{\mz}|\cT f_0(\mz)-m_y(\mz)|^2=0,\\
\cL_{\cT}(f)-\cL_{\cT}(f_0)
&=\bE_{\mz}|\cT f(\mz)-m_y(\mz)|^2\\
&=\bE_{\mz}|\cT f(\mz)-\cT f_0(\mz)|^2
=\|\cT(f-f_0)\|_{L^2(P_{\mz})}^2.
\end{aligned}
\end{equation}
\end{samepage}
The fitted samplers remain fixed throughout structural optimization.
Conditional on the fitted flows and the design points $\{\mz_i\}_{i=1}^{n_{\mathrm s}}$, particle batches are independent
across design observations and between channels. Algorithm
\ref{alg:flow-based} summarizes the complete estimator.

\begin{algorithm}[H]
\caption{Flow-based NPIV estimation with Sobolev-regularized RePU
networks}
\label{alg:flow-based}
\DontPrintSemicolon
\SetKwInput{KwIn}{Input}
\SetKwInput{KwOut}{Output}

\KwIn{%
Three mutually independent i.i.d.\ samples
$\cD_{\mx}=\{(\wt\mx_i,\wt\mz_i)\}_{i=1}^{m}$,
$\cD_{y}=\{(\breve y_i,\breve\mz_i)\}_{i=1}^{n}$, and
$\cD_{\mathrm{s}}=\{(\mx_i,\mz_i)\}_{i=1}^{\ns}$;
Monte Carlo sizes $M_{\mx},M_y\in\bN$;
structural class $\cF_n$ defined in Section \ref{sec:prelim};
regularization parameters $\lambda\ge0$ and $\alpha>0$.
}
\KwOut{Estimator $\wh f_n^\lambda\in\cF_n$ of
the structural function $f_0$ and its closed-form gradient
$\nabla_{\mx}\wh f_n^\lambda$, the estimator of the structural
gradient $\nabla f_0$.}

\textbf{Conditional flow fitting.}
Run Algorithm \ref{alg:flow} to obtain $\wh v_{\mx}$, $\wh v_y$ and
the finite-step samplers of the learned conditional laws
$\wh P_{\mx\mid\mz}$ and $\wh P_{y\mid\mz}$.\;

\textbf{Conditional-moment criterion.}\;
\For{$i=1,\dots,\ns$}{%
Sample
$\wh\mx_{i1},\ldots,\wh\mx_{iM_{\mx}}
\overset{\mathrm{i.i.d.}}{\sim}\wh P_{\mx\mid\mz_i}$
and
$\wh y_{i1},\ldots,\wh y_{iM_y}
\overset{\mathrm{i.i.d.}}{\sim}\wh P_{y\mid\mz_i}$
by the sampling procedure of Algorithm \ref{alg:flow}.\;
Compute $\wt m_y^\Pi(\mz_i)$ and the map
$f\mapsto\wt\cT f(\mz_i)$ by \eqref{eq:MCplug}.\;
}
Form the empirical criterion
$\wh\cL_{\cT}^{\lambda}(f)$ of \eqref{eq:risk4}, the
derivatives $\partial_j^{k_\beta}f$, $1\le j\le d$, in
$\wh\cR(f)$ being evaluated by differentiation, and compute
$\wh f_n^\lambda$ by
\eqref{eq:erm2}.\;

\textbf{Structural gradient.}
Evaluate the gradient of the fitted network,
\[
\nabla_{\mx}\wh f_n^\lambda(\mx),
\qquad \mx\in[-1,1]^d,
\]
using $\sigma_q'=q\sigma_{q-1}$ and the chain rule.\;

\Return{$\wh f_n^\lambda$ and $\nabla_{\mx}\wh f_n^\lambda$.}
\end{algorithm}

\subsection{Pointwise Inference Procedure}\label{sec:inference-method}

We now construct a point estimator and standard error for $f_0(\mx_0)$ at a fixed, nonrandom $\mx_0\in[-1,1]^d$. The procedure repeatedly subsamples the three independent data groups, refits the full pipeline, and estimates the variance from the covariances between subset inclusion and the resulting predictions. To make the three sampling units explicit, write
\begin{equation}\label{eq:samples}
  \cD_k=\{\mathsf O_i^{(k)}:1\le i\le n_k\},\qquad k=1,2,3,
\end{equation}
where
\[
 \mathsf O_i^{(1)}=(\wt\mx_i,\wt\mz_i,t_i^{\mx},\bxi_{\mx,i}),\qquad
 \mathsf O_i^{(2)}=(\breve y_i,\breve\mz_i,t_i^y,\xi_{y,i}),\qquad
 \mathsf O_i^{(3)}=(\mx_i,\mz_i),
\]
and
\begin{equation}\label{eq:sizes}
  \boldsymbol n=(n_1,n_2,n_3)=(m,n,n_{\mathrm s}),\qquad
  \boldsymbol n^{\rm sub}=(n_1^{\rm sub},n_2^{\rm sub},n_3^{\rm sub})
  =(m^{\rm sub},n^{\rm sub},
    n_{\mathrm{s}}^{\rm sub}).
\end{equation}
Groups 1 and 2 contain the observed pair together with the time and Gaussian source used in the corresponding empirical flow loss; group 3
contains the design pair used in the structural criterion. Thus a
subsample triple determines the three training samples for one complete
refit. Take $2\le n_k^{\rm sub}<n_k$ for $k=1,2$ and $1\le n_3^{\rm sub}<n_3$. The three parent sample sizes tend to infinity jointly, and the subsample sizes may vary across groups subject to the conditions in Section~\ref{sec:inference}.

For given parent sample sizes, the subsample sizes and all tuning inputs are deterministic and are held fixed across refits. Because the prescribed stopping times depend on the flow training sizes, the selected parent-sample times must be mapped to the refit intervals. If $t_i^\mx\sim{\rm Unif}[0,T_\mx(m)]$ and $t_i^y\sim{\rm Unif}[0,T_y(n)]$, use
\[
 \frac{T_\mx(n_1^{\rm sub})}{T_\mx(m)}t_i^\mx\sim{\rm Unif}[0,T_\mx(n_1^{\rm sub})],
 \qquad
 \frac{T_y(n_2^{\rm sub})}{T_y(n)}t_i^y\sim{\rm Unif}[0,T_y(n_2^{\rm sub})]
\]
in the covariate- and outcome-flow refit losses, respectively. These deterministic rescalings have the required uniform laws, while each selected observation retains the Gaussian source in \eqref{eq:samples}.

\paragraph{Ensemble point estimator.}
The ensemble estimator is obtained as follows. For each ensemble replicate $b=1,\ldots,B_{\mathrm{ens}}$, independently draw $I_{kb}$ uniformly from the size-$n_k^{\rm sub}$ subsets of $[n_k]$, independently over $k$ and $b$.  Retrain the complete NPIV pipeline on $(I_{1b},I_{2b},I_{3b})$, using independent algorithmic randomness $\omega_b$, and denote its evaluation at $\mx_0$ by $\wh f^{(b)}(\mx_0)$.  The point estimator is the incomplete
three-sample ensemble
\begin{equation}\label{eq:incomplete-U}
  \wh f_{B_{\mathrm{ens}}}(\mx_0)
  :=\frac1{B_{\mathrm{ens}}}\sum_{b=1}^{B_{\mathrm{ens}}}\wh f^{(b)}(\mx_0).
\end{equation}
Conditional on the parent samples, the replicates use independent subset triples, fresh particle batches, and independent randomization for any randomized choice of a minimizer.

\paragraph{IJ variance estimator and confidence interval.}
The same refits also yield a finite-ensemble bias-corrected infinitesimal-jackknife variance estimator.
For $k=1,2,3$, $b=1,\ldots,B_{\mathrm{ens}}$, and $i=1,\ldots,n_k$, let
\begin{equation}\label{eq:J}
  J_{kbi}:=\1\{i\in I_{kb}\},\qquad
  \ov J_{ki}:=\frac1{B_{\mathrm{ens}}}\sum_{b=1}^{B_{\mathrm{ens}}}J_{kbi},
\end{equation}
and define
\begin{align}
  \chi_{kbi}(\mx_0)
  &:=(J_{kbi}-\ov J_{ki})
  \left(\wh f^{(b)}(\mx_0)-\wh f_{B_{\mathrm{ens}}}(\mx_0)\right),\label{eq:Z}\\
  \wh C_{ki}(\mx_0)
  &:=\frac1{B_{\mathrm{ens}}}\sum_{b=1}^{B_{\mathrm{ens}}}
  \chi_{kbi}(\mx_0).\label{eq:Mhat}
\end{align}
The corrected contribution of group $k$ to the IJ variance estimate is
\begin{equation}\label{eq:IJ-k}
\begin{split}
  \wh{\mathcal V}_k(\mx_0)
  &:=\frac{n_k(n_k-1)}{(n_k-n_k^{\rm sub})^2}
  \sum_{i=1}^{n_k}\wh C_{ki}^2(\mx_0)\\
  &\quad-\frac{n_k(n_k-1)}{(n_k-n_k^{\rm sub})^2}
  \frac{1}{B_{\mathrm{ens}}(B_{\mathrm{ens}}-1)}
  \sum_{i=1}^{n_k}\sum_{b=1}^{B_{\mathrm{ens}}}
  \left(\chi_{kbi}(\mx_0)-\wh C_{ki}(\mx_0)\right)^2.
\end{split}
\end{equation}
The second term in \eqref{eq:IJ-k} removes the leading upward bias caused by squaring finite-ensemble inclusion covariances. The first-order projections from the three independent groups have additive
variances. For a finite ensemble, a corrected contribution and even the sum
can be negative. We take the positive part only after summation and compute
the standard error as
\begin{equation}\label{eq:IJ-total}
  \wh{\mathcal V}_{\mathrm{IJ}}(\mx_0)
  :=\sum_{k=1}^3\wh{\mathcal V}_k(\mx_0),\qquad
  \wh\sigma_{\mathrm{IJ}}(\mx_0)
  :=\sqrt{\bigl(\wh{\mathcal V}_{\mathrm{IJ}}(\mx_0)\bigr)_+}.
\end{equation}
For $0<\delta<1$, the resulting pointwise confidence interval is
\begin{equation}\label{eq:CI}
  \mathrm{CI}_{1-\delta}(\mx_0)
  :=\left[
  \wh f_{B_{\mathrm{ens}}}(\mx_0)
  -z_{1-\delta/2}\wh\sigma_{\mathrm{IJ}}(\mx_0),\;
  \wh f_{B_{\mathrm{ens}}}(\mx_0)
  +z_{1-\delta/2}\wh\sigma_{\mathrm{IJ}}(\mx_0)
  \right],
\end{equation}
where $z_{1-\delta/2}$ is the $(1-\delta/2)$ quantile of the standard
normal distribution.  Algorithm~\ref{alg:inference} summarizes the
complete computational procedure.

\begin{algorithm}[H]
\caption{Pointwise inference for the flow-based NPIV estimator}
\label{alg:inference}
\DontPrintSemicolon
\SetKwInput{KwIn}{Input}
\SetKwInput{KwOut}{Output}

\KwIn{The three independent samples $\cD_1,\cD_2,\cD_3$ in
\eqref{eq:samples}; subsample sizes
$(n_1^{\rm sub},n_2^{\rm sub},n_3^{\rm sub})$ in
\eqref{eq:sizes}; evaluation point $\mx_0$; ensemble size
$B_{\mathrm{ens}}\ge2$; confidence level $1-\delta$; and all flow and
structural estimation tuning inputs required by Algorithms~\ref{alg:flow} and
\ref{alg:flow-based}.}
\KwOut{Point estimator $\wh f_{B_{\mathrm{ens}}}(\mx_0)$, corrected IJ
standard error $\wh\sigma_{\mathrm{IJ}}(\mx_0)$, and confidence
interval $\mathrm{CI}_{1-\delta}(\mx_0)$.}

\For{$b=1,\ldots,B_{\mathrm{ens}}$}{
Independently draw $I_{kb}\subset[n_k]$ uniformly subject to
$|I_{kb}|=n_k^{\rm sub}$ for $k=1,2,3$.\;
For $i\in I_{1b}$, use training time $(T_{\mx}(n_1^{\rm sub})/T_{\mx}(m))t_i^{\mx}$ and source $\bxi_{\mx,i}$. For $i\in I_{2b}$, use training time $(T_y(n_2^{\rm sub})/T_y(n))t_i^y$ and source $\xi_{y,i}$.\;
Refit both flows with these inputs and fit the structural network on $I_{3b}$, using fresh randomness $\omega_b$ for particle simulation and any randomized choice of minimizers. Store the prediction $\wh f^{(b)}(\mx_0)$.\;
Store $J_{kbi}=\1\{i\in I_{kb}\}$ for every parent observation.\;
}
Compute $\wh f_{B_{\mathrm{ens}}}(\mx_0)$ by \eqref{eq:incomplete-U}.\;
Compute $\ov J_{ki}$, $\chi_{kbi}(\mx_0)$, and $\wh C_{ki}(\mx_0)$
by \eqref{eq:J}--\eqref{eq:Mhat}.\;
\For{$k=1,2,3$}{
Compute the finite-ensemble bias-corrected contribution
$\wh{\mathcal V}_k(\mx_0)$ by \eqref{eq:IJ-k}.\;
}
Compute $\wh{\mathcal V}_{\mathrm{IJ}}(\mx_0)$ and
$\wh\sigma_{\mathrm{IJ}}(\mx_0)$ by \eqref{eq:IJ-total}, then
$\mathrm{CI}_{1-\delta}(\mx_0)$ by \eqref{eq:CI}.

\Return{$\wh f_{B_{\mathrm{ens}}}(\mx_0)$,
$\wh\sigma_{\mathrm{IJ}}(\mx_0)$, and
$\mathrm{CI}_{1-\delta}(\mx_0)$.}
\end{algorithm}%

\section{Theory}\label{sec:theory}

We first control the two fitted conditional laws and then propagate
these errors through the conditional-moment criterion to recover the
structural function and its gradient. By \eqref{eq:target-identity},
the projected risk is
\[
\cL_{\cT}(\wh f_n^\lambda)
=\cL_{\cT}(\wh f_n^\lambda)-\cL_{\cT}(f_0)
=\|\cT(\wh f_n^\lambda-f_0)\|_{L^2(P_{\mz})}^2.
\]
The link conditions translate this risk into structural and gradient
risks.  Section \ref{sec:proofsketch} outlines the arguments, with
complete proofs in the Appendix.

\subsection{Convergence Rates for the Conditional Flows}
\label{sec:main-flows}

Fix a H\"older radius $B\ge1$ and a network order $q\ge2$.
The following conditions describe the covariate and outcome laws.

\begin{assumption}\label{ass:x}
For every $\mz\in[-1,1]^p$, the conditional law of $\mx$ is supported
on $[-1,1]^d$ and has a density satisfying
\[
0<C_x\le p(\mx\mid\mz)\le C_u<\infty,
\qquad \mx\in[-1,1]^d.
\]
\end{assumption}

\begin{assumption}\label{ass:xsmooth}
The conditional density belongs to
$\cH^{\beta_{\mx}}([-1,1]^d\times[-1,1]^p,B)$, where
$\beta_{\mx}>1$.  For every $\mz$, it is also twice continuously
differentiable in $\mx\in(-1,1)^d$, and, for a fixed $H_2\ge1$,
\[
\sup_{\mz\in[-1,1]^p}\sup_{\mx\in(-1,1)^d}
\lambda_{\max}\{\nabla_{\mx}^2\log p(\mx\mid\mz)\}\le H_2.
\]
We write
$H:=\sup_{\mx,\mz}\|\nabla_{\mx}p(\mx\mid\mz)\|_2\le\sqrt d B$.
\end{assumption}

\begin{assumption}\label{ass:y}
There are $\sigma_\varepsilon>0$, $R\ge B$, $0<C_\ell\le1$,
$\beta_y>0$, a probability measure $\pi_0$ on $[-R,R]$, and a
measurable $\varrho:[-R,R]\times[-1,1]^p\to[C_\ell,B]$ such that
\begin{enumerate}[(i)]
\item $y=w+\sigma_\varepsilon\varepsilon$, where $|w|\le R$ and
$\varepsilon\sim N(0,1)$ is independent of $(w,\mz)$;
\item the conditional law of $w$ is
$\rho_{\mz}(\mathrm dw)=\varrho(w\mid\mz)\pi_0(\mathrm dw)$;
\item $\varrho(w\mid\cdot)\in\cH^{\beta_y}([-1,1]^p,B)$ for every
$w\in[-R,R]$.
\end{enumerate}
\end{assumption}

Writing $\varphi_s(u)=(2\pi s^2)^{-1/2}e^{-u^2/(2s^2)}$, these
conditions give
\begin{equation}\label{eq:y-density}
p(y\mid\mz)=\int\varphi_{\sigma_\varepsilon}(y-w)\rho_{\mz}(\mathrm dw),
\qquad
m_y(\mz)=\int w\rho_{\mz}(\mathrm dw).
\end{equation}
Thus the outcome has unbounded support; only its mixing variable is
bounded.

The next two assumptions specify the velocity classes and their
approximation bounds along the chosen stopping-time sequences.
Write $\cF_{v,\mx}$ and $\cF_{v,y}$ for the corresponding classes
at each training size.

\begin{assumption}\label{ass:appx}
Let $\gamma_{\mx},\lambda_{\mx},A_{\mx}\ge1$. For every training size $\wt n\ge2$, let
$T_{\mx}=T_{\mx}(\wt n)\in(0,1)$ be the stopping time,
let $N_{\mx}=N_{\mx}(\wt n)\ge2$ be an integer resolution,
and let $R_{\mx}=R_{\mx}(\wt n)\ge2$, $K_{\mx}=K_{\mx}(\wt n)>0$
and $\eta_{\mx}=\eta_{\mx}(\wt n)>0$ be bounds.
Let $\cB_{\theta,\mx}(\wt n),H_{\mathrm{pre},\mx}(\wt n)\ge1$
be parameter and hidden-preactivation bounds.
The class $\cF_{v,\mx}$ satisfies the
following conditions.
\begin{enumerate}[(i)]
\item It consists of the clipped Mixed RePUs fields satisfying (ii),
\[
v_\theta(t,\mathbf u,\mz)=\wt v_\theta
(t,\Pi_{[-R_{\mx},R_{\mx}]^d}\mathbf u,\mz),
\qquad (t,\mathbf u,\mz)\in[0,T_{\mx}]\times\bR^d\times[-1,1]^p,
\]
where $\wt v_\theta$ is a Mixed RePUs network with fixed layer widths
and activations, input/output dimensions $(1+d+p,d)$, and parameters
satisfying
$\|\theta\|_0\le\cS_v$ and $\|\theta\|_\infty\le \cB_{\theta,\mx}$.
Every hidden preactivation of $\wt v_\theta$ is bounded by
$H_{\mathrm{pre},\mx}$ on $[0,T_{\mx}]\times[-R_{\mx},R_{\mx}]^d\times[-1,1]^p$.
\item Every $v\in\cF_{v,\mx}$ satisfies
\begin{align*}
\|v(t,\mathbf u,\mz)\|_\infty&\le K_{\mx},\\
\|v(t,\mathbf u_1,\mz)-v(t,\mathbf u_2,\mz)\|_2
&\le\frac{\gamma_{\mx}}{1-t}\|\mathbf u_1-\mathbf u_2\|_2,\\
\langle v(t,\mathbf u_1,\mz)-v(t,\mathbf u_2,\mz),\mathbf u_1-\mathbf u_2\rangle
&\le\lambda_{\mx}\|\mathbf u_1-\mathbf u_2\|_2^2,\\
\|v(t_1,\mathbf u,\mz)-v(t_2,\mathbf u,\mz)\|_2
&\le\eta_{\mx}|t_1-t_2|.
\end{align*}
\item The approximation error satisfies
\[
\inf_{v\in\cF_{v,\mx}}\bigl\{\cL_{\mx}(v)-\cL_{\mx}(v_{\mx}^*)\bigr\}
\le A_{\mx}^2N_{\mx}^{-2\beta_{\mx}}.
\]
\end{enumerate}
\end{assumption}

\begin{assumption}\label{ass:appy}
Let $\gamma_y,A_y\ge1$. For every training size $\wt n\ge2$, let
$T_y=T_y(\wt n)\in(0,1)$ be the stopping time,
let $N_y=N_y(\wt n)\ge2$ be an integer resolution,
and let $R_y=R_y(\wt n)\ge2$, $K_y=K_y(\wt n)>0$
and $\eta_y=\eta_y(\wt n)>0$ be bounds.
Let $\cB_{\theta,y}(\wt n),H_{\mathrm{pre},y}(\wt n)\ge1$
be parameter and hidden-preactivation bounds.
The class $\cF_{v,y}$ satisfies the
following conditions.
\begin{enumerate}[(i)]
\item It consists of the clipped Mixed RePUs fields satisfying (ii),
\[
v_\theta(t,u,\mz)=\wt v_\theta(t,\Pi_{[-R_y,R_y]}u,\mz),
\qquad (t,u,\mz)\in[0,T_y]\times\bR\times[-1,1]^p,
\]
where $\wt v_\theta$ is a Mixed RePUs network with fixed layer widths
and activations, input/output dimensions $(2+p,1)$, and parameters
satisfying
$\|\theta\|_0\le\cS_v^y$ and $\|\theta\|_\infty\le \cB_{\theta,y}$.
Every hidden preactivation of $\wt v_\theta$ is bounded by
$H_{\mathrm{pre},y}$ on $[0,T_y]\times[-R_y,R_y]\times[-1,1]^p$.
\item Every $v\in\cF_{v,y}$ satisfies
\begin{align*}
|v(t,u,\mz)|&\le K_y,\\
|v(t,u_1,\mz)-v(t,u_2,\mz)|&\le\gamma_y|u_1-u_2|,\\
|v(t_1,u,\mz)-v(t_2,u,\mz)|&\le\eta_y|t_1-t_2|.
\end{align*}
\item The approximation error satisfies
\[
\inf_{v\in\cF_{v,y}}\bigl\{\cL_y(v)-\cL_y(v_y^*)\bigr\}
\le A_y^2N_y^{-2\beta_y}.
\]
\end{enumerate}
\end{assumption}

Under Assumptions \ref{ass:x}--\ref{ass:appy}, the following two
theorems give convergence rates for the learned conditional outcome
and covariate distributions.
\begin{theorem}[$y$-flow rate]\label{thm:yflow}
Suppose Assumptions \ref{ass:y} and \ref{ass:appy} hold for the
network classes below.
Choose the network parameters in Assumption \ref{ass:appy} as
follows:
\[
\cD_v^y=\cO(\log n),\quad
\cW_v^y=\cO\bigl(n^{\frac{p}{2\beta_y+p}}(\log n)^2\bigr),\quad
\cS_v^y=\cO\bigl(n^{\frac{p}{2\beta_y+p}}(\log n)^3\bigr),\quad
\cB_{\theta,y}=\cO\bigl(n^{\frac{p}{2\beta_y+p}}\bigr).
\]
Let $\wh v_y$ be the empirical minimizer \eqref{eq:erm-velocity}
over $\cF_{v,y}$ and let $\wh P_{y\mid\mz}$ be its
finite-step endpoint law from Algorithm \ref{alg:flow}.  For all
sufficiently large $n$,
\[
\bE_{\cD_y}\bE_{\mz}W_2(\wh P_{y\mid\mz},P_{y\mid\mz})
\lesssim n^{-\frac{\beta_y}{2\beta_y+p}}(\log n)^{7/2}.
\]
\end{theorem}

\begin{theorem}[$\mx$-flow rate]\label{thm:xflow}
Suppose Assumptions \ref{ass:x}, \ref{ass:xsmooth}, and
\ref{ass:appx} hold for the network classes below.
Choose the network parameters in Assumption \ref{ass:appx} as
follows:
\[
\cD_v=\cO(\log m),\quad
\cW_v=\cO\bigl(m^{\frac{d+p}{2\beta_{\mx}+d+p}}\log m\bigr),\quad
\cS_v=\cO\bigl(m^{\frac{d+p}{2\beta_{\mx}+d+p}}(\log m)^2\bigr),\quad
\cB_{\theta,\mx}=\cO\bigl(m^{\frac{d+p}{2\beta_{\mx}+d+p}}\bigr).
\]
Let $\wh v_{\mx}$ be the empirical minimizer
\eqref{eq:erm-velocity} over $\cF_{v,\mx}$ and let
$\wh P_{\mx\mid\mz}$ be its finite-step endpoint law from
Algorithm \ref{alg:flow}.  For all sufficiently large $m$,
\[
\bE_{\cD_{\mx}}\bE_{\mz}
W_2(\wh P_{\mx\mid\mz},P_{\mx\mid\mz})
\lesssim m^{-\frac{\beta_{\mx}}{2\beta_{\mx}+d+p}}(\log m)^3.
\]
\end{theorem}

\begin{remark}\label{rem:assumptions}\label{rem:interfaces}
Assumptions \ref{ass:x} and \ref{ass:xsmooth} describe smooth
conditional covariate densities on a compact domain. The density
bounds also give equivalence between the marginal $L^2(P_{\mx})$
norm and the Lebesgue $L^2$ norm. The log-Hessian condition is the
bounded-support semi-log-concavity condition in
\citet[Definition 2.1 and Assumption 2.2(ii)]{gao2024gaussian},
which allows multimodal densities. Assumption \ref{ass:y} permits
Gaussian mixtures with instrument-dependent mixing laws and unbounded
outcomes; its Gaussian-convolution structure is studied in
\citet[Assumption 2.2(iii)]{gao2024gaussian}.
Assumptions \ref{ass:appx} and \ref{ass:appy} impose integrated
squared approximation error and regularity bounds on the velocity
classes. A similar separation of approximation and regularity
conditions appears in
\citet[Assumptions 4.2--4.3]{cheng2026conditionalflow}.
The state regularity controls propagation of velocity errors, while
the time regularity controls Euler discretization; related
conditional-flow analyses are given by \citet{chang2024deep}.

Theorems \ref{thm:yflow} and \ref{thm:xflow} bound the expected
Wasserstein error of the finite-step samplers by balancing velocity
estimation, early stopping, and numerical discretization.
The proofs also give the squared-distance bounds
\begin{equation}\label{eq:flow-squared-main}
\begin{aligned}
\bE_{\cD_{\mx}}\bE_{\mz}W_2^2(\wh P_{\mx\mid\mz},P_{\mx\mid\mz})
&\lesssim m^{-\frac{2\beta_{\mx}}{2\beta_{\mx}+d+p}}(\log m)^6,\\
\bE_{\cD_y}\bE_{\mz}W_2^2(\wh P_{y\mid\mz},P_{y\mid\mz})
&\lesssim n^{-\frac{2\beta_y}{2\beta_y+p}}(\log n)^7,
\end{aligned}
\end{equation}
which control the errors in the learned conditional operator and mean.
The outcome bound is proved in Lemma \ref{prop:flows-sq}; the covariate
bound follows by the same argument.
\end{remark}

For a matching outcome-law lower bound, consider a fixed small
submodel.  Let $R_0=R/2$, fix $C_\ell<1<B$, and put
\begin{equation}\label{eq:tilt-radius}
0<\delta_y\le\frac{R_0}{12}\min\{1,1-C_\ell,B-1\},
\qquad \cG_y:=\cH^{\beta_y}([-1,1]^p,\delta_y).
\end{equation}
For $g\in\cG_y$ and a fixed marginal $P_{\mz}$, define $P_g$ by
\begin{equation}\label{eq:tilt-model}
\mz\sim P_{\mz},\qquad
\rho_{g,\mz}(\mathrm dw)=
\left(1+\frac{3w}{R_0^2}g(\mz)\right)
\frac{\1_{[-R_0,R_0]}(w)}{2R_0}\,\mathrm dw,
\qquad y=w+\sigma_\varepsilon\varepsilon,
\end{equation}
where $\varepsilon\sim N(0,1)$ is independent of $(w,\mz)$.
These laws satisfy Assumption \ref{ass:y} and have conditional mean
$g$ by Lemma \ref{lem:tilt-model}. Write $v_g^*$ for the conditional
velocity under $P_g$. For the lower-bound analysis, fix the outcome
network classes and tuning of Theorem \ref{thm:yflow}. In particular,
at training size $\wt n\ge2$, the stopping time is
$T_y=T_y(\wt n)=1-\wt n^{-\beta_y/(2\beta_y+p)}$.

\begin{assumption}\label{ass:outcome-richness}
For the fixed $P_{\mz}$ and $\delta_y$ in \eqref{eq:tilt-radius},
every $g\in\cG_y$ admits a finite $A_g\ge1$ such that
\begin{equation}\label{eq:tilt-pointwise}
\inf_{v\in\cF_{v,y}}\frac1{T_y}\int_0^{T_y}\bE_{P_g}\bigl|v(t,Y_t,\mz)-v_g^*(t,Y_t,\mz)\bigr|^2\,\mathrm dt
\le A_g^2N_y(\wt n)^{-2\beta_y},
\qquad \wt n\ge2.
\end{equation}
\end{assumption}

For a fixed $A_y\ge1$, let $\cP_y^\star(P_{\mz},A_y)$ denote the laws
with marginal $P_{\mz}$ satisfying Assumptions \ref{ass:y} and
\ref{ass:appy} for these classes.

\begin{proposition}[Lower bound for the $y$-flow]\label{prop:yflow-lower}
Let $P_{\mz}$ have a density bounded above and away from zero on
$[-1,1]^p$.  Fix the constants in Assumption \ref{ass:y}, with
$C_\ell<1<B$, and the network classes and tuning defining
$\cP_y^\star(P_{\mz},A_y)$. Suppose Assumption
\ref{ass:outcome-richness} holds for these classes.  There is a
finite threshold $A_{y,\star}$ such that, for every fixed
$A_y\ge A_{y,\star}$, 
\[
\inf_{\wh P}\sup_{P\in\cP_y^\star(P_{\mz},A_y)}
\bE_P\bE_{\mz}W_2(\wh P_{y\mid\mz},P_{y\mid\mz})
\gtrsim n^{-\frac{\beta_y}{2\beta_y+p}}.
\]
The infimum is over all possibly randomized conditional-law estimators
based on $n$ i.i.d.\ copies of $(y,\mz)$.
\end{proposition}

\begin{remark}\label{rem:flow-rates}\label{rem:outcome-richness}
Theorem \ref{thm:yflow} and Proposition \ref{prop:yflow-lower}
match the outcome exponent on the same fixed class, up to
$(\log n)^{7/2}$, with finite Euler sampling included in the upper
bound. The covariate rate determines the auxiliary sample size
for conditional-operator estimation.

For comparison, \citet[Theorem 1 and Remarks 3--4]{tang2025conditional}
obtain the regression exponent in $W_1$ for a scalar response under
their conditional diffusion model.  Here the same polynomial
exponent is established in $W_2$ under the Gaussian-mixture and
constrained approximation assumptions, and its squared form
controls the conditional-mean error in structural recovery.
\end{remark}

\subsection{Structural Function and Gradient Recovery}
\label{sec:main-result}

In addition to the conditional-law assumptions of
Section \ref{sec:main-flows}, we impose the following structural
smoothness, network and operator conditions.

\begin{assumption}\label{ass:f0}
$f_0\in\cH^\beta([-1,1]^d,B)$ with $\beta>1$.
\end{assumption}

Put
\begin{equation}\label{eq:kbeta-def}
k_\beta:=\lceil\beta\rceil\ge2.
\end{equation}
Retain the spline space $\cV_N$ and its Lebesgue orthogonal
projection $\cQ_N$ from Section \ref{sec:prelim}.

\begin{assumption}\label{ass:stage2class}
The RePU order satisfies $q\ge k_\beta+1$. At resolution $N_f$,
the class $\cF_n$ of Definition \ref{sec:repuclass} has envelopes
\[
\|f\|_\infty\le\cB=2B,\qquad
\max_j\|\partial_jf\|_\infty\le\cB'=B+1,\qquad
\max_j\|\partial_j^{k_\beta}f\|_\infty
\le\cB''N_f^{k_\beta}.
\]
Choose $\cB''\ge c_{\rm inv}^{k_\beta}\cB$, where $c_{\rm inv}$
is defined in Lemma \ref{lem:inverse}.
\end{assumption}

The network parameters in Theorem \ref{thm:grad} admit the exact spline
representations constructed in Lemma \ref{thm:represent}.

The next two conditions use a common degree of ill-posedness $a$.

\begin{assumption}\label{ass:link}
There are $a\ge0$ and $c_{\cT}\ge1$ such that, for every integer
$N\ge1$ and every $f\in\cH^\beta([-1,1]^d)$,
\[
\|\cT(f-\cQ_Nf)\|_{L^2(P_{\mz})}
\le c_{\cT}N^{-a}\|f-\cQ_Nf\|_{L^2(P_{\mx})}.
\]
\end{assumption}

\begin{assumption}\label{ass:reverse}
There is $\tau_\star\ge1$ such that, with the same exponent $a$,
\[
\|v\|_{L^2(P_{\mx})}\le\tau_\star N^a
\|\cT v\|_{L^2(P_{\mz})},
\qquad v\in\cV_N,\quad N\ge1.
\]
\end{assumption}

\begin{assumption}\label{ass:Tsmooth}
There is a fixed $C_{\cT,\mz}\ge1$ such that, for every $B'>0$,
\[
\cT[\cH^\beta([-1,1]^d,B')]
\subseteq\cH^{\beta_y}([-1,1]^p,C_{\cT,\mz}B'),
\]
and
\begin{equation}\label{eq:maxsmooth-ineq}
\frac{\beta_y}{p}\ge\frac{\beta+a}{d}.
\end{equation}
\end{assumption}

\begin{remark}\label{rem:stage2class}\label{rem:budget}
\label{rem:link}\label{rem:Tsmooth}
The order $q\ge k_\beta+1$ ensures that the penalized derivatives
are classical. The Sobolev penalty controls the fitted network's
distance to the spline sieve, and the third envelope bounds the
empirical penalty at resolution $N_f$. With the network parameters
of Theorem \ref{thm:grad}, the spline projection of $f_0$ belongs to
$\cF_n$ for sufficiently large $N_f$ by
Lemmas \ref{thm:represent} and \ref{thm:comparator-gr}.

The link and image conditions are H\"older analogues of
\citet[Assumptions 3--5]{kim2025optimality}.
Under Assumptions \ref{ass:x}--\ref{ass:xsmooth} and
\ref{ass:f0}--\ref{ass:Tsmooth}, Lemmas \ref{lem:link-cap} and
\ref{lem:compat} give the necessary restrictions
\begin{equation}\label{eq:link-range}
d+\max\{1,d/p\}\beta_{\mx}\le a\le q+1
\end{equation}
and
\begin{equation}\label{eq:maxsmooth}
\frac{\beta_y}{p}=\frac{\beta+a}{d},
\qquad
\frac{2\beta_y}{2\beta_y+p}=
\frac{2\beta+2a}{2\beta+2a+d}.
\end{equation}
Equality in \eqref{eq:maxsmooth} specifies the maximal image-smoothness
regime and aligns the outcome-law squared-error rate with the projected risk.
\end{remark}

\begin{theorem}[Structural function and gradient recovery]\label{thm:grad}
Suppose Assumptions \ref{ass:x}--\ref{ass:appy} and
\ref{ass:f0}--\ref{ass:Tsmooth} hold. Let $\wh f_n^\lambda$ be the
estimator \eqref{eq:erm2}, with the auxiliary parameters chosen as in
Appendix \ref{sec:grad-proof}.
Fix $\vartheta_{\mx}>\frac{(\beta+a)(2\beta_{\mx}+d+p)}{\beta_{\mx}(2\beta+2a+d)}$,
use $\ns\ge n$ independent observations for the structural
criterion, and choose
\[
\lambda=n^{-\frac{2(k_\beta+a)}{2\beta+2a+d}},
\qquad m=\lceil n^{\vartheta_{\mx}}\rceil,
\]
with the conditional-flow tuning of Theorem \ref{thm:xflow} at $m$
and Theorem \ref{thm:yflow} at $n$.
Choose the structural networks specified in Section \ref{sec:represent},
with network parameters
\[
\cD=\cO(\log n),\quad
\cW=\cO\bigl(n^{\frac{d}{2\beta+2a+d}}\bigr),\quad
\cS=\cO\bigl(n^{\frac{d}{2\beta+2a+d}}\bigr),\quad
\cB_{\theta,f}
=\cO\bigl(n^{\frac{1}{2\beta+2a+d}}\bigr).
\]
Then,  we have
\begin{align}
\bE_{\cD_{\mathrm{flow}},\cD_{\mathrm{s}}}\bE_{\mathrm{MC}}
\|\cT(\wh f_n^\lambda-f_0)\|_{L^2(P_{\mz})}^2
&\lesssim n^{-\frac{2\beta+2a}{2\beta+2a+d}}(\log n)^7,
\label{eq:grad-proj}\\*
\bE_{\cD_{\mathrm{flow}},\cD_{\mathrm{s}}}\bE_{\mathrm{MC}}
\|\wh f_n^\lambda-f_0\|_{L^2(P_{\mx})}^2
&\lesssim\tau_\star^2 n^{-\frac{2\beta}{2\beta+2a+d}}(\log n)^7,
\label{eq:grad-L2}\\*
\bE_{\cD_{\mathrm{flow}},\cD_{\mathrm{s}}}\bE_{\mathrm{MC}}
\|\nabla\wh f_n^\lambda-\nabla f_0\|_{L^2(P_{\mx})}^2
&\lesssim\tau_\star^2 n^{-\frac{2(\beta-1)}{2\beta+2a+d}}(\log n)^7.
\label{eq:grad-grad}
\end{align}
\end{theorem}

The following theorem gives matching minimax lower bounds.

\begin{theorem}[Minimax lower bounds]\label{thm:lower}
Fix the constants of Assumptions \ref{ass:x}--\ref{ass:appy} and
\ref{ass:f0}--\ref{ass:Tsmooth}, with $C_\ell<1<B$.
Fix the covariate velocity classes and tuning of Theorem \ref{thm:xflow}
and a joint law $P_{\mx\mz}$ satisfying Assumptions \ref{ass:x},
\ref{ass:xsmooth} and \ref{ass:appx}, whose operator $\cT$ satisfies
Assumptions \ref{ass:link}, \ref{ass:reverse} and \ref{ass:Tsmooth}.
Fix the outcome velocity classes used in $\cP_y^\star(P_{\mz},A_y)$,
and suppose Assumption \ref{ass:outcome-richness} holds for these classes
and $P_{\mz}$.
There is a finite threshold $A_{f,\star}$ such that the following
holds for every fixed $A_y\ge A_{f,\star}$.

Let $\cP^\star$ be the class of laws of $(\mx,y,\mz)$ with marginal
$P_{\mx\mz}$, with $(y,\mz)$-marginal in
$\cP_y^\star(P_{\mz},A_y)$, and satisfying \eqref{eq:npiv} for
some $f_0\in\cH^\beta([-1,1]^d,B)$.  Denote its unique structural
function by $f_{0,P}$.  For all sufficiently large $n$ and every
$m,\ns\in\bN$,
\begin{align}
\inf_{\wh m_y}\sup_{P\in\cP^\star}
\bE_P\|\wh m_y-\cT f_{0,P}\|_{L^2(P_{\mz})}^2
&\gtrsim n^{-\frac{2\beta+2a}{2\beta+2a+d}},
\label{eq:lower-proj}\\
\inf_{\wt f}\sup_{P\in\cP^\star}
\bE_P\|\wt f-f_{0,P}\|_{L^2(P_{\mx})}^2
&\gtrsim n^{-\frac{2\beta}{2\beta+2a+d}},
\label{eq:lower-L2}\\
\inf_{\wt g}\sup_{P\in\cP^\star}
\bE_P\|\wt g-\nabla f_{0,P}\|_{L^2(P_{\mx})}^2
&\gtrsim n^{-\frac{2(\beta-1)}{2\beta+2a+d}}.
\label{eq:lower-grad}
\end{align}
The infima are over all possibly randomized estimators based on
the three samples in Section \ref{sec:samples}.
\end{theorem}

\begin{remark}\label{rem:rates}\label{rem:comparison}
Theorems \ref{thm:grad} and \ref{thm:lower} match all three
polynomial exponents on the same fixed class, up to $(\log n)^7$.
This is minimax optimality in the outcome sample size $n$: the
lower bounds hold for every auxiliary sample size, while the
upper bounds use the stated allocation of covariate observations
and simulation budgets.  One fitted network recovers both $f_0$
and its gradient for every $\beta>1$ satisfying the remaining
conditions.

The structural exponent agrees with the mildly ill-posed NPIV
rate of \citet[Theorem 3.5 and Corollary 3.6]{chen2011rate};
the derivative exponent agrees with the corresponding Sobolev
rate in \citet[Appendix B]{chen2018optimal}.
\citet[Theorems 3.1 and 3.5]{kim2025optimality} obtain projected
and structural rates under matching links and maximal image
smoothness.  Our bounds preserve these polynomial exponents after
conditional-distribution estimation, finite Euler and Monte Carlo
sampling, and empirical high-order derivative regularization, and
also control the expected squared gradient error.
\end{remark}

\subsection{Pointwise Inference Theory}\label{sec:inference}

We now establish the validity of the procedure in Section~\ref{sec:inference-method}.
Fix a nonrandom $\mx_0\in[-1,1]^d$ and assume that the refit prediction at $\mx_0$ is measurable. For almost every realization of the three training samples, assume that permuting the observations within any group preserves the distribution of this prediction over the particle draws and any randomized choice of minimizers.

For the population quantities, fix $I_k=[n_k^{\rm sub}]$ for $k=1,2,3$.
Let $\wh f_{I_1,I_2,I_3}(\mx_0;\omega)$ be the prediction from these
fixed rows, using the time rescaling in Section~\ref{sec:inference-method}
and independent refit randomness $\omega$. Thus $\mathsf O_1^{(k)}$
in \eqref{eq:samples} is always included in this refit. Define
\begin{align}
 \bar f_{\rm ens,\boldsymbol n^{\rm sub}}(\mx_0)
 &:=\bE[\wh f_{I_1,I_2,I_3}(\mx_0;\omega)]
   =\bE[\wh f^{(b)}(\mx_0)],\label{eq:theta}\\
 \tau_{k;\boldsymbol n^{\rm sub}}^2(\mx_0)
 &:=\Var\!\left(\bE[\wh f_{I_1,I_2,I_3}(\mx_0;\omega)
                \mid\mathsf O_1^{(k)}]\right),
 \qquad k=1,2,3.\label{eq:first-variance}
\end{align}
The equality in \eqref{eq:theta} follows from i.i.d.\ sampling within each
group. Equation~\eqref{eq:first-variance} conditions on a training row.
Appendix~\ref{app:proof-hoeffding} derives the corresponding formula for a
random subset.
The three groups are independent, so the variance of the sum of the first-order Hoeffding projections is
\begin{equation}\label{eq:linear-variance}
 \sigma_{\boldsymbol n}^2(\mx_0)
 :=\sum_{k=1}^3\frac{(n_k^{\rm sub})^2}{n_k}
 \tau_{k;\boldsymbol n^{\rm sub}}^2(\mx_0).
\end{equation}
By Assumption~\ref{ass:stage2class}, every refit satisfies $\lvert\widehat f^{(b)}(\mx_0)\rvert\le\mathcal B$ almost surely. The following three assumptions respectively control the Hoeffding remainder, the Monte Carlo error from using finitely many refits, and the centering of the refit mean.

\begin{assumption}\label{ass:first-order}
Let
\begin{equation}\label{eq:subsample-fraction}
 \varrho_{\rm sub}:=\max_{1\le k\le3}\frac{n_k^{\rm sub}}{n_k}
 =\max\left\{\frac{n_1^{\rm sub}}{m},\;\frac{n_2^{\rm sub}}{n},\;\frac{n_3^{\rm sub}}{n_{\mathrm s}}\right\}.
\end{equation}
At the fixed point $\mx_0$,
\begin{equation}\label{eq:first-order-condition}
 \varrho_{\rm sub}\longrightarrow0,\qquad
 \varrho_{\rm sub}^2=o\left(\sigma_{\boldsymbol n}^2(\mx_0)\right).
\end{equation}
\end{assumption}

\begin{assumption}\label{ass:B}
The ensemble size tends to infinity and satisfies
\begin{equation}\label{eq:B-condition}
 B_{\mathrm{ens}}\sigma_{\boldsymbol n}^2(\mx_0)\longrightarrow\infty,
\end{equation}
and
\begin{equation}\label{eq:B-IJ-condition}
 \sum_{k=1}^3\left\{
 \frac{(n_k^{\rm sub})^{3/2}}{n_k\sqrt{B_{\mathrm{ens}}}}
 +\frac{n_k^{\rm sub}}{B_{\mathrm{ens}}^{3/2}}
 \right\}=o\left(\sigma_{\boldsymbol n}^2(\mx_0)\right).
\end{equation}
\end{assumption}

\begin{assumption}\label{ass:bias-rate}
At the fixed point $\mx_0$, the mean of a single refit at $(n_1^{\rm sub},n_2^{\rm sub},n_3^{\rm sub})$ satisfies
\begin{equation}\label{eq:bias-rate}
\begin{gathered}
    \frac{\bar f_{\mathrm{ens},\boldsymbol n^{\rm sub}}(\mx_0)-f_0(\mx_0)}{\sigma_{\boldsymbol n}(\mx_0)}
    \longrightarrow0.
\end{gathered}
\end{equation}
\end{assumption}
\begin{remark}[Role of the inference assumptions]
Assumption~\ref{ass:first-order} makes the linear Hoeffding projection dominate the higher-order terms. Assumption~\ref{ass:B} makes both finite-ensemble approximations negligible, so the ensemble is asymptotically normal about $\bar f_{\mathrm{ens},\boldsymbol n^{\rm sub}}(\mx_0)$ and the corrected IJ consistently estimates $\sigma_{\boldsymbol n}(\mx_0)$. Assumption~\ref{ass:bias-rate} then replaces the refit mean by $f_0(\mx_0)$ on this standard-error scale. Together, the three conditions yield the studentized limit and coverage conclusion below.
\end{remark}

\begin{remark}[Pointwise bias condition]
Assumption~\ref{ass:bias-rate} requires the bias of a single refit
at $\mx_0$ to be of smaller order than the first-order standard error. Proposition~3.6 of \citet{meng2026inference} assumes that the pointwise
bias is bounded by a constant times the best pointwise approximation
error and imposes additional rate conditions. Here \eqref{eq:bias-rate}
is a separate condition on the mean of the refit in \eqref{eq:theta}.
Theorem~\ref{thm:structural-clt} shows exactly when the limiting
distribution can be centered at $f_0(\mx_0)$.
\end{remark}

\begin{theorem}[Studentized pointwise flow-based NPIV inference]
\label{thm:studentized}
Consider the three-sample procedure of Section~\ref{sec:inference-method} at a fixed $\mx_0$, with the measurable, bounded refit and within-group permutation symmetry specified above. Under Assumptions~\ref{ass:first-order}, \ref{ass:B}, and \ref{ass:bias-rate},
\begin{equation}\label{eq:studentized}
 \frac{\wh f_{B_{\mathrm{ens}}}(\mx_0)-f_0(\mx_0)}
      {\wh\sigma_{\mathrm{IJ}}(\mx_0)}
 \ \Longrightarrow\ N(0,1).
\end{equation}
Moreover, for each fixed $0<\delta<1$, the interval in
\eqref{eq:CI} satisfies
\begin{equation}\label{eq:coverage}
 \bP\left(f_0(\mx_0)\in\mathrm{CI}_{1-\delta}(\mx_0)\right)
 \longrightarrow 1-\delta.
\end{equation}
\end{theorem}

\section{Proof Sketch}\label{sec:proofsketch}

We outline the arguments for estimation and pointwise inference. We first control the conditional sampling error by separating velocity estimation, numerical discretization, and early stopping. We then compare the structural estimator's empirical criterion with the population conditional-moment loss.
This comparison gives a projected-risk bound and a Sobolev-penalty bound. Approximate inversion uses both bounds to recover the structural function, and interpolation gives its gradient.
The inference argument then uses a three-sample Hoeffding decomposition and a corrected jackknife variance estimate. The full proofs are in Appendices~\ref{sec:stage1}, \ref{sec:proofs_stage2}, and~\ref{sec:proofs-inference}.

\subsection{Conditional-flow rates}\label{sec:ps-flows}

We describe the proof of Theorem \ref{thm:yflow}. Conditional on the
fitted velocity and an instrument value $\mz$, let $\wh Z_t^y$ be
the continuous flow driven by $\wh v_y$, coupled to the Euler sampler
through the same Gaussian source. Let
$P_{y,T_y\mid\mz}=\mathrm{Law}(Y_{T_y}\mid\mz)$ be the interpolation
law at the stopping time. The triangle inequality gives
\begin{equation}\label{eq:w2-sketch}
W_2^2(\wh P_{y\mid\mz},P_{y\mid\mz})
\lesssim
\underbrace{W_2^2(\wh P_{y\mid\mz},
\mathrm{Law}(\wh Z^y_{T_y}\mid\mz))}_{\text{Euler discretization}}
+\underbrace{W_2^2(\mathrm{Law}(\wh Z^y_{T_y}\mid\mz),
P_{y,T_y\mid\mz})}_{\text{velocity estimation}}
+\underbrace{W_2^2(P_{y,T_y\mid\mz},P_{y\mid\mz})}_{\text{early stopping}}.
\end{equation}
The intermediate continuous flow separates learning error from
simulation error; the interpolation law separates both from the
bias caused by stopping before time one.

\paragraph{Velocity estimation.}
The conditional-expectation identity for the target velocity gives
\[
\cL_y(v)-\cL_y(v_y^*)
=\frac1{T_y}\int_0^{T_y}
\bE|v(t,Y_t,\mz)-v_y^*(t,Y_t,\mz)|^2\,\mathrm dt.
\]
Thus excess prediction risk in flow matching is exactly the
integrated velocity error needed for transport. The least-squares
basic inequality separates this error into approximation error and
empirical fluctuations. Because the response $y-\xi_y$ is unbounded,
we first truncate it at $\Lambda_y$, apply the offset and multiplier
bounds to the bounded response, and control the discarded tail using
the Gaussian component of the outcome model. Lemmas
\ref{lem:y-covers}, \ref{lem:multiplier}, and \ref{prop:sto-y} yield
\begin{equation}\label{eq:ps-flow-risk}
\begin{aligned}
&\bE_{\cD_y}\{\cL_y(\wh v_y)-\cL_y(v_y^*)\}\\
&\quad\lesssim
\underbrace{\frac{(K_y+\Lambda_y)^2}{n}
\left\{1+\log\cN\bigl(n^{-1},\cF_{v,y},
\|\cdot\|_{L^\infty([0,T_y]\times\bR\times[-1,1]^p)}\bigr)\right\}}_{\text{statistical error}}\\
&\quad+
\underbrace{\inf_{v\in\cF_{v,y}}
\{\cL_y(v)-\cL_y(v_y^*)\}}_{\text{approximation error}}.
\end{aligned}
\end{equation}
At the truncation level of Lemma \ref{lem:y-covers}, the remainder
is absorbed into the statistical term.
The covering number is taken in the function-space supremum norm
over the full input domain. A grid of bounded network parameters,
combined with layerwise perturbation bounds and the common input
clipping, constructs this cover (Lemma \ref{lem:network-cover}).
Assumption \ref{ass:appy} controls the second term. These are the two
distinct inputs to the velocity-estimation bound.

\paragraph{Transport, discretization, and stopping errors.}
Let $Z_t^y$ be the true flow, coupled to $\wh Z_t^y$ through the
same source. Its marginal law is the interpolation law. The
state-Lipschitz bound on $\wh v_y$ gives
\[
\frac{\mathrm d}{\mathrm dt}
\bE(|\wh Z_t^y-Z_t^y|^2\mid\mz)
\le(2\gamma_y+1)\bE(|\wh Z_t^y-Z_t^y|^2\mid\mz)
+\bE\{|\wh v_y(t,Z_t^y,\mz)-v_y^*(t,Z_t^y,\mz)|^2\mid\mz\}.
\]
The two flows agree at time zero. Gr\"onwall's inequality therefore
transfers the integrated velocity error to their endpoint laws:
\[
\bE_{\mz}W_2^2(\mathrm{Law}(\wh Z^y_{T_y}\mid\mz),
P_{y,T_y\mid\mz})
\lesssim\cL_y(\wh v_y)-\cL_y(v_y^*).
\]
For the Euler term, the state- and time-Lipschitz bounds control the
error accumulated within each numerical step. For the stopping
term, the identity $Y_{T_y}-y=(1-T_y)(\xi_y-y)$ supplies an explicit
coupling. Consequently,
\[
W_2^2(\wh P_{y\mid\mz},\mathrm{Law}(\wh Z^y_{T_y}\mid\mz))
\lesssim\frac{K_y^2+\eta_y^2}{(K_y^{\rm eu})^2},
\qquad
W_2^2(P_{y,T_y\mid\mz},P_{y\mid\mz})\lesssim(1-T_y)^2.
\]
Combining these estimates with \eqref{eq:w2-sketch} and
\eqref{eq:ps-flow-risk} identifies four sources of conditional-law
error: statistical estimation, velocity approximation, numerical
discretization, and early stopping. The choices in Appendix
\ref{sec:stage1-assembly} give the squared-distance bound
\eqref{eq:flow-squared-main}; Cauchy--Schwarz gives its expected-$W_2$
bound. Theorem \ref{thm:xflow} follows by the same proof techniques.

\paragraph{Outcome-law lower bound.}
The inequality $W_2(P,Q)\ge|\int u\,P(\mathrm du)-\int u\,Q(\mathrm du)|$
reduces distributional separation to separation of conditional
means. Lemma \ref{lem:tilt-local} supplies a H\"older neighborhood
with a common approximation bound for the fixed outcome velocity
classes. Smooth bumps in the instrument coordinates then yield a
packing whose mean separation is of order $N^{-\beta_y}$,
log-cardinality is of order $N^p$, and sample divergence is bounded
by $nN^{-2\beta_y}$. Fano's inequality converts these properties into
the outcome-law lower bound; see Section \ref{sec:yflow-lower-proof}.

\subsection{Structural function and gradient recovery}\label{sec:ps}

Work under the hypotheses of Theorem \ref{thm:grad}. Condition on
$\cD_{\mathrm{flow}}$ initially, and write $\bE_{\rm all}$ for
unconditional expectation.
Omitting the penalties in \eqref{eq:risk1}--\eqref{eq:risk3} gives
$\cL_{\cT}$, $\ov\cL_{\cT}$ and $\wt\cL_{\cT}$, respectively.
These risks use the true conditional laws, exact integration under
the fitted laws, and finite samples from the fitted laws.

\paragraph{Three comparisons leading to the projected risk.}
The identity
\begin{equation}\label{eq:ps-decomp}
\bE\cL_{\cT}(\wh f_n^\lambda)
=\underbrace{\bE[\cL_{\cT}(\wh f_n^\lambda)
-2\ov\cL_{\cT}(\wh f_n^\lambda)]}_{\text{Term I}}
+2\underbrace{\bE[\ov\cL_{\cT}(\wh f_n^\lambda)
-2\wt\cL_{\cT}(\wh f_n^\lambda)]}_{\text{Term II}}
+4\underbrace{\bE\wt\cL_{\cT}(\wh f_n^\lambda)}_{\text{Term III}}
\end{equation}
separates conditional-law replacement, finite-particle replacement,
and estimation under the simulated criterion. The factors of two
allow the first two differences to be bounded by squared replacement
errors. Those comparisons hold for every $f\in\cF_n$, and hence also
for the fitted network; empirical minimization controls Term III.

\paragraph{Term I: replacing the conditional laws.}
The gradient envelope makes $f\circ\Pi_{[-1,1]^d}$ Lipschitz with
constant $\sqrt d\,\cB'$. Coupling the fitted and true laws and using
the contraction of the projected outcome mean gives
\[
|\ov\cT f(\mz)-\cT f(\mz)|
\le\sqrt d\,\cB'W_2(\wh P_{\mx\mid\mz},P_{\mx\mid\mz}),
\qquad
|\ov m_y^\Pi(\mz)-m_y(\mz)|
\le W_2(\wh P_{y\mid\mz},P_{y\mid\mz}).
\]
These inequalities control the two parts of the conditional-moment
equation: the unknown operator and its right-hand side. The
difference-of-loss comparison in Lemma \ref{lem:op-gap} yields
\begin{equation}\label{eq:ps-gamma}
\begin{aligned}
\max\{\cL_{\cT}(f)-2\ov\cL_{\cT}(f),
\ov\cL_{\cT}(f)-2\cL_{\cT}(f)\}
&\le4d(\cB')^2\bE_{\mz}W_2^2(\wh P_{\mx\mid\mz},P_{\mx\mid\mz})+4\bE_{\mz}W_2^2(\wh P_{y\mid\mz},P_{y\mid\mz}).
\end{aligned}
\end{equation}
Thus the squared conditional-flow bounds enter the structural
analysis through Term I. The reverse comparison will also be used
for a deterministic comparator.

\paragraph{Term II: replacing integrals by particle averages.}
Given the fitted flows and $\mz$, the covariate evaluations are
independent and bounded by $\cB$. The outcome Euler sampler has
conditional second moment bounded by $2+2K_y^2$. Conditional variance
bounds and the contraction of the outcome-mean projection give
\[
\bE_{\mathrm{MC}}\{|\wt\cT f-\ov\cT f|^2\mid\mz\}
\le\frac{\cB^2}{M_{\mx}},
\qquad
\bE_{\mathrm{MC}}\{|\wt m_y^\Pi-\ov m_y^\Pi|^2\mid\mz\}
\le\frac{2+2K_y^2}{M_y}.
\]
Consequently, Lemma \ref{lem:mc-gap} gives
\[
\max\{\ov\cL_{\cT}(f)-2\wt\cL_{\cT}(f),
\wt\cL_{\cT}(f)-2\ov\cL_{\cT}(f)\}
\lesssim\frac{\cB^2}{M_{\mx}}+\frac{1+K_y^2}{M_y}.
\]
This is the simulation error in Term II. It is distinct from the
error in estimating the conditional laws and remains even if those
laws are known exactly.

\paragraph{Term III: empirical loss and penalty deviations.}
By \eqref{eq:risk4} and \eqref{eq:erm2}, the estimator minimizes
$\wh\cL_{\cT}^{\lambda}(f)=\wh\cL_{\cT}(f)+\lambda\wh\cR(f)$.
For any fixed
$\bar f\in\cF_n$, the minimizing inequality implies
\begin{equation}\label{eq:ps-III}
\begin{aligned}
&\wt\cL_{\cT}(\wh f_n^\lambda)+\lambda\cR(\wh f_n^\lambda)\\
&\quad\le
\underbrace{\sup_{f\in\cF_n}
\{\wt\cL_{\cT}(f)-2\wh\cL_{\cT}(f)\}}_{\text{loss deviation}}
+\lambda\underbrace{\sup_{f\in\cF_n}
\{\cR(f)-2\wh\cR(f)\}}_{\text{penalty deviation}}
+2\{\wh\cL_{\cT}(\bar f)+\lambda\wh\cR(\bar f)\}.
\end{aligned}
\end{equation}
The instrument--particle collections are independent across
observations, conditional on the fitted flows. The two deviations
are therefore controlled by applying Lemma \ref{lem:offset}
separately to the bounded nonnegative loss and penalty classes.
Their summands have respective envelopes
$(\cB+\bar C_y)^2$ and
$\cB^2+\alpha d(\cB'')^2N_f^{2k_\beta}$.

The same function-space cover controls both classes.
For $0<\delta\le1$, Lemma \ref{lem:deriv-net} constructs centers
$g_1,\ldots,g_{J_\delta}\in\cF_n$ such that each $f\in\cF_n$
has a center satisfying
\[
\max_{1\le j\le d}\max_{0\le r\le k_\beta}
\|\partial_j^r(f-g_i)\|_{L^\infty([-1,1]^d)}\le\delta,
\qquad
\log J_\delta\lesssim
N_f^d\log\!\left(2+\frac{N_f+1}{\delta}\right).
\]
Uniform approximation of $f$ controls every particle average;
uniform approximation of its pure $k_\beta$th derivatives controls
the penalty. The difference-of-squares identity transfers these
bounds to the two classes (Lemmas \ref{lem:stage2-covers} and
\ref{lem:pen-covers}). Taking expectations in \eqref{eq:ps-III}
therefore yields
\begin{equation}\label{eq:ps-statistical}
\begin{aligned}
\bE\{\wt\cL_{\cT}(\wh f_n^\lambda)+\lambda\cR(\wh f_n^\lambda)\}
&\lesssim
\left[(\cB+\bar C_y)^2
+\lambda\{\cB^2+\alpha d(\cB'')^2N_f^{2k_\beta}\}\right]
\frac{N_f^d\log\{2+\ns(N_f+1)\}}{\ns}\\
&\quad+\wt\cL_{\cT}(\bar f)+\lambda\cR(\bar f).
\end{aligned}
\end{equation}
Controlling the penalty deviation is necessary here: it converts
the empirical regularization in the estimator into a population
derivative bound used for inversion and gradient recovery.

\paragraph{Approximation by an admissible network.}
Choose the orthogonal spline projection
$\bar f_n^{\rm gr}=\cQ_{N_f}f_0$. Lemmas \ref{thm:represent} and
\ref{thm:comparator-gr} give its exact representation in the structural
class for sufficiently large $N_f$. To
obtain the needed approximation estimates, first approximate $f_0$
by the tensor-product quasi-interpolant, and then use projection
stability and spline inverse inequalities to transfer its function
and derivative estimates to $\cQ_{N_f}f_0$.
Lemma \ref{thm:comparator-gr} gives
\[
\|\bar f_n^{\rm gr}-f_0\|_{L^2(P_{\mx})}\lesssim BN_f^{-\beta},
\qquad
\|\nabla\bar f_n^{\rm gr}-\nabla f_0\|_{L^2(P_{\mx})}
\lesssim BN_f^{-(\beta-1)}.
\]
The uniform function and derivative estimates verify membership in
$\cF_n$. The use of the orthogonal projection also makes its
residual compatible with the forward link. Hence
\begin{equation}\label{eq:ps-comp}
\begin{aligned}
\cL_{\cT}(\bar f_n^{\rm gr})
&=\|\cT(I-\cQ_{N_f})f_0\|_{L^2(P_{\mz})}^2
\lesssim B^2N_f^{-2(\beta+a)},\\
\cR(\bar f_n^{\rm gr})
&\lesssim\cB^2+\alpha dB^2N_f^{2(k_\beta-\beta)}.
\end{aligned}
\end{equation}
The first bound is the approximation error measured by the
conditional-moment equation; the second is the regularization cost
of using this comparator.

\paragraph{The combined error bound.}
Apply the two replacement comparisons to both the fitted network
and the comparator, then use \eqref{eq:ps-statistical} and
\eqref{eq:ps-comp}. Averaging over the flow-training samples gives
the oracle bound in Lemma \ref{thm:oracle}:
\begin{equation}\label{eq:ps-oracle}
\begin{aligned}
&\bE_{\rm all}\{\cL_{\cT}(\wh f_n^\lambda)
+\lambda\cR(\wh f_n^\lambda)\}\\
&\quad\lesssim
\underbrace{d(\cB')^2\bE_{\cD_{\mx}}\bE_{\mz}
W_2^2(\wh P_{\mx\mid\mz},P_{\mx\mid\mz})
+\bE_{\cD_y}\bE_{\mz}
W_2^2(\wh P_{y\mid\mz},P_{y\mid\mz})}_{\text{conditional-law estimation}}
+\underbrace{\frac{\cB^2}{M_{\mx}}+\frac{1+K_y^2}{M_y}}_{\text{finite-particle integration}}\\
&\qquad+
\underbrace{(\cB+\bar C_y)^2
\frac{N_f^d\log\{2+\ns(N_f+1)\}}{\ns}}_{\text{empirical loss}}
+\underbrace{B^2N_f^{-2(\beta+a)}}_{\text{projected approximation}}\\
&\qquad+
\underbrace{\lambda\{\cB^2+\alpha dB^2N_f^{2(k_\beta-\beta)}\}}_{\text{comparator penalty}}
+\underbrace{\lambda\{\cB^2+\alpha d(\cB'')^2N_f^{2k_\beta}\}
\frac{N_f^d\log\{2+\ns(N_f+1)\}}{\ns}}_{\text{empirical penalty}}.
\end{aligned}
\end{equation}
Each term corresponds to one step of the argument above. In
particular, learning the laws and simulating from them give separate
errors, while the empirical process contributes both a loss error
and a penalty error. Under the choices of Theorem \ref{thm:grad},
the bound has the two consequences
\begin{equation}\label{eq:grad-gen-pen}
\bE_{\rm all}\cL_{\cT}(\wh f_n^\lambda)
\lesssim n^{-\frac{2\beta+2a}{2\beta+2a+d}}(\log n)^7,
\qquad
\bE_{\rm all}\cR(\wh f_n^\lambda)
\lesssim N_f^{2(k_\beta-\beta)}(\log n)^7.
\end{equation}
The first proves projected recovery; the second controls the
high-order derivatives needed in the remaining steps. The parameter
calculations are given in Section \ref{sec:grad-proof}.

\paragraph{Structural recovery by approximate inversion.}
The fitted network need not lie in the spline space. Decompose its
difference from the comparator into its spline projection and
projection remainder. The reverse link controls the projected
component through its image under $\cT$. The forward link controls
the image of the remainder, and the spline tail estimate bounds the
remainder by the pure $k_\beta$th derivatives. These steps give
\[
\begin{aligned}
\|\wh f_n^\lambda-\bar f_n^{\rm gr}\|_{L^2(P_{\mx})}^2
&\lesssim\tau_\star^2\Bigl[
N_f^{2a}\|\cT(\wh f_n^\lambda-\bar f_n^{\rm gr})\|_{L^2(P_{\mz})}^2
+N_f^{-2k_\beta}
\{\cR(\wh f_n^\lambda)+\cR(\bar f_n^{\rm gr})\}\Bigr].
\end{aligned}
\]
This is Lemma \ref{prop:inversion} applied to the network difference,
with norm equivalence and the derivative penalty controlling its
tail. The oracle and comparator bounds control the two terms on the
right. Adding the comparator's approximation error yields
\[
\bE_{\rm all}\|\wh f_n^\lambda-f_0\|_{L^2(P_{\mx})}^2
\lesssim\tau_\star^2n^{-\frac{2\beta}{2\beta+2a+d}}(\log n)^7.
\]
Thus the derivative penalty supplies the control needed outside the
finite-dimensional spline space, while the reverse link accounts
for the amplification caused by operator inversion.

\paragraph{Gradient recovery by interpolation.}
Apply the directional interpolation inequality of Lemma
\ref{lem:grad-interpolation} to the same network difference. Taking
expectations and using H\"older's inequality gives
\[
\begin{aligned}
&\bE_{\rm all}\|\nabla(\wh f_n^\lambda-\bar f_n^{\rm gr})\|_{L^2(P_{\mx})}^2\\
&\quad\lesssim
\left\{\bE_{\rm all}
\|\wh f_n^\lambda-\bar f_n^{\rm gr}\|_{L^2(\mathrm d\mx)}^2\right\}^{1-1/k_\beta}
\left\{\bE_{\rm all}\sum_{j=1}^d
\|\partial_j^{k_\beta}(\wh f_n^\lambda-\bar f_n^{\rm gr})\|_{L^2(\mathrm d\mx)}^2\right\}^{1/k_\beta}\\
&\qquad+\bE_{\rm all}
\|\wh f_n^\lambda-\bar f_n^{\rm gr}\|_{L^2(\mathrm d\mx)}^2.
\end{aligned}
\]
The structural error controls the first factor; the population
Sobolev bound controls the second. Adding the comparator's gradient
approximation error gives \eqref{eq:grad-grad}. This step uses the
same pure derivatives that appear in the regularizer, and explains
why one fitted network yields both function and gradient recovery.

\paragraph{Matching lower bounds in a fixed model.}
Fix $P_{\mx\mz}$ and the operator $\cT$. Lemma
\ref{lem:tilt-local} provides a structural H\"older neighborhood
with a common outcome approximation bound. Smooth cellwise bumps
produce hypotheses $f_\omega$ whose pairwise differences are
orthogonal to $\cV_N$. A Hamming packing with log-cardinality of
order $N^d$ then has
\[
\|f_\omega-f_{\omega'}\|_{L^2(P_{\mx})}^2\gtrsim N^{-2\beta},
\qquad
\|\nabla f_\omega-\nabla f_{\omega'}\|_{L^2(P_{\mx})}^2
\gtrsim N^{-2(\beta-1)}.
\]
For the outcome submodel, conditional-mean separation controls
the Kullback--Leibler divergence. Orthogonality and the forward
link imply, for the full observation laws,
\[
K(Q_\omega,Q_{\omega'})
=nK(P_\omega^{y\mz},P_{\omega'}^{y\mz})
\lesssim n\|\cT(f_\omega-f_{\omega'})\|_{L^2(P_{\mz})}^2
\lesssim nN^{-2(\beta+a)}.
\]
The covariate--instrument observations and independent simulation
randomness have identical laws across hypotheses and add no
divergence. To obtain projected-risk separation, approximate each
hypothesis difference in a spline space at a fixed finer resolution.
Jackson approximation makes its remainder smaller than its
$L^2(P_{\mx})$ separation, so the forward and reverse links give
\[
\|\cT(f_\omega-f_{\omega'})\|_{L^2(P_{\mz})}^2
\gtrsim N^{-2(\beta+a)}.
\]
Fano's inequality applied to these three separations proves the
projected, structural, and gradient lower bounds in Theorem
\ref{thm:lower}.

\subsection{Pointwise inference}

We outline the proof of Theorem~\ref{thm:studentized}. The argument
first replaces the finite randomized ensemble by its complete
three-sample U-statistic, then identifies the first-order Hoeffding
projection, and finally shows that the corrected IJ consistently
estimates the variance of this projection. Complete details are given in
Appendix~\ref{sec:proofs-inference}.

\paragraph{Complete ensemble and first-order approximation.}
Conditional on $\cD_1,\cD_2,\cD_3$, the expected ensemble prediction is the complete three-sample statistic $U_{\boldsymbol n}(\mx_0)$ in \eqref{eq:complete-U}. It averages over every subset triple and over the particle and fitting randomness. Adding and subtracting this statistic and its mean gives
\[
\begin{aligned}
 \wh f_{B_{\mathrm{ens}}}(\mx_0)-f_0(\mx_0)
 &=\underbrace{\wh f_{B_{\mathrm{ens}}}(\mx_0)-U_{\boldsymbol n}(\mx_0)}
               _{\text{finite-ensemble error}}
   +\underbrace{U_{\boldsymbol n}(\mx_0)-\bar f_{\mathrm{ens},\boldsymbol n^{\rm sub}}(\mx_0)}
               _{\text{sampling fluctuation}}\\
 &\quad+\underbrace{\bar f_{\mathrm{ens},\boldsymbol n^{\rm sub}}(\mx_0)-f_0(\mx_0)}
               _{\text{pointwise refit bias}} .
\end{aligned}
\]
The multi-sample Hoeffding decomposition of $U_{\boldsymbol n}(\mx_0)$ has first-order component
\begin{equation*}
U_{\boldsymbol n}^{(1)}(\mx_0)
=\sum_{k=1}^3\frac{n_k^{\rm sub}}{n_k}
  \sum_{i=1}^{n_k}
  \mathrm{IF}_{k;\boldsymbol n^{\rm sub}}(\mathsf O_i^{(k)};\mx_0),
\end{equation*}
whose variance is $\sigma_{\boldsymbol n}^2(\mx_0)$ by \eqref{eq:linear-variance}. For group $k$, $\mathrm{IF}_{k;\boldsymbol n^{\rm sub}}(\mathsf O_i^{(k)};\mx_0)$ defined in \eqref{eq:first-projection} is the change from the mean refit to its conditional mean when one training observation is fixed at $\mathsf O_i^{(k)}$. Orthogonality of the Hoeffding components and boundedness of the refit kernel give
\[
\begin{aligned}
 \bE\!\left|U_{\boldsymbol n}(\mx_0)-\bar f_{\mathrm{ens},\boldsymbol n^{\rm sub}}(\mx_0)-U_{\boldsymbol n}^{(1)}(\mx_0)\right|^2
 &\le \mathcal B^2\varrho_{\rm sub}^2.
\end{aligned}
\]
By Assumption~\ref{ass:first-order}, the preceding second moment is $o(\sigma_{\boldsymbol n}^2(\mx_0))$, so the higher-order remainder is $o_p(\sigma_{\boldsymbol n}(\mx_0))$. The independent, centered summands of $U_{\boldsymbol n}^{(1)}(\mx_0)$ have total variance $\sigma_{\boldsymbol n}^2(\mx_0)$ and satisfy
\[
\max_{\substack{1\le k\le 3\\1\le i\le n_k}}
\frac{n_k^{\rm sub}}{n_k}
\frac{\bigl|\mathrm{IF}_{k;\boldsymbol n^{\rm sub}}
       (\mathsf O_i^{(k)};\mx_0)\bigr|}
     {\sigma_{\boldsymbol n}(\mx_0)}
\le
\frac{2\mathcal B\varrho_{\rm sub}}{\sigma_{\boldsymbol n}(\mx_0)}
\longrightarrow 0.
\]
The Lindeberg condition thus holds. Applying the Lindeberg--Feller theorem to the first-order sum and adding the negligible remainder makes the standardized sampling fluctuation converge to $N(0,1)$, i.e.
\[
\frac{U_{\boldsymbol n}(\mx_0)
      -\bar f_{\mathrm{ens},\boldsymbol n^{\rm sub}}(\mx_0)}
     {\sigma_{\boldsymbol n}(\mx_0)}
\ \Longrightarrow\ N(0,1).
\]

\paragraph{Finite ensemble and change of center.}
Conditional on the parent samples, the $B_{\rm ens}$ refits are independent, bounded draws with mean $U_{\boldsymbol n}(\mx_0)$. Hence
\[
 \bE\!\left[\left(\wh f_{B_{\mathrm{ens}}}(\mx_0)-U_{\boldsymbol n}(\mx_0)\right)^2
          \mid\cD_1,\cD_2,\cD_3\right]
 \le \frac{4\mathcal B^2}{B_{\mathrm{ens}}}.
\]
The first condition in Assumption~\ref{ass:B} therefore makes the finite-ensemble error negligible on the $\sigma_{\boldsymbol n}(\mx_0)$ scale. This proves asymptotic normality about $\bar f_{\rm ens,\boldsymbol n^{\rm sub}}(\mx_0)$; adding the deterministic shift in Assumption~\ref{ass:bias-rate} centers the limit at $f_0(\mx_0)$.

\paragraph{Infinitesimal-jackknife approximation and coverage.}
Recall that $J_{kbi}$ indicates whether observation $i$ from group $k$ is used in refit $b$. Hence $\widehat C_{ki}(\mx_0)$ in \eqref{eq:Mhat} is the empirical covariance, across refits, between the inclusion of this observation and the resulting prediction at $\mx_0$. A positive $\widehat C_{ki}(\mx_0)$ means that the average prediction is higher among refits that include observation $i$ from group $k$ than among those that omit it. Let $C_{ki}(\mx_0)$ denote the corresponding infinite-ensemble covariance, obtained by averaging over a fresh subset triple and its fitting randomness conditional on the parent samples. The Hoeffding decomposition gives
\begin{equation*}
C_{ki}(\mx_0)
=
\frac{n_k^{\rm sub}(n_k-n_k^{\rm sub})}
     {n_k(n_k-1)}
\left(
\mathrm{IF}_{k;\boldsymbol n^{\rm sub}}
   (\mathsf O_i^{(k)};\mx_0)
-
\ov{\mathrm{IF}}_{k;\boldsymbol n^{\rm sub}}(\mx_0)
\right)
+\mathrm{Rem}_{ki}(\mx_0).
\end{equation*}
The multiplier in \eqref{eq:IJ-k} converts the squared first-order term into the empirical variance of the first-order projection. Assumption~\ref{ass:first-order} makes the squared remainder and the corresponding cross term negligible, and therefore
\begin{equation*}
\sum_{k=1}^3
\frac{n_k(n_k-1)}{(n_k-n_k^{\rm sub})^2}
\sum_{i=1}^{n_k}C_{ki}^2(\mx_0)
=
\sigma_{\boldsymbol n}^2(\mx_0)
+o_p\!\left(\sigma_{\boldsymbol n}^2(\mx_0)\right).
\end{equation*}
For finite $B_{\rm ens}$, $\widehat C_{ki}(\mx_0)$ replaces $C_{ki}(\mx_0)$. Squaring this empirical covariance introduces an upward finite-ensemble bias; the second term in \eqref{eq:IJ-k} removes its leading part. The second condition in Assumption~\ref{ass:B} makes the remaining finite-ensemble error $o_p(\sigma_{\boldsymbol n}^2(\mx_0))$. Consequently,
\begin{equation*}
\frac{\wh{\mathcal V}_{\mathrm{IJ}}(\mx_0)}
     {\sigma_{\boldsymbol n}^2(\mx_0)}
\xrightarrow{p}1,\qquad
\frac{\wh\sigma_{\mathrm{IJ}}(\mx_0)}{\sigma_{\boldsymbol n}(\mx_0)}
=\sqrt{\left(
\frac{\wh{\mathcal V}_{\mathrm{IJ}}(\mx_0)}
     {\sigma_{\boldsymbol n}^2(\mx_0)}
\right)_+}\xrightarrow{p}1.
\end{equation*}
Combining this variance consistency with the centered central limit theorem and applying Slutsky's theorem proves \eqref{eq:studentized}; the normal quantiles in \eqref{eq:CI} then give \eqref{eq:coverage}.

\section{Conclusion}\label{sec:conclusion}

We have developed a flow-based method for nonparametric instrumental variables regression that recovers a structural function and its full gradient from one fitted RePU network. Conditional flow matching learns the covariate and outcome laws given the instruments, and finite Euler samplers provide the conditional moments used by an empirical Sobolev-regularized criterion. The analysis accounts for conditional-law estimation, early stopping, numerical discretization, finite Monte Carlo sampling, and empirical regularization. Under the stated smoothness, constrained approximation, and link conditions, with the network parameters and tuning of Theorem \ref{thm:grad}, the structural function and its gradient attain squared $L^2(P_{\mx})$ rates $n^{-2\beta/(2\beta+2a+d)}$ and $n^{-2(\beta-1)/(2\beta+2a+d)}$, up to logarithmic factors, with the specified auxiliary samples and simulation budgets. Matching lower bounds hold on the specified fixed model class. The proof combines Wasserstein control of conditional integration, exact spline representation by RePU networks, and derivative regularization that controls the fitted network's residual outside the spline space. The conditional outcome sampler also has a matching Wasserstein lower rate under its stated richness condition. 

The pointwise inference procedure refits the full estimator on subsamples and uses a corrected three-sample infinitesimal jackknife to account for variation in the conditional-law and structural fits. Under the stated conditions on the first-order variance, ensemble size, and pointwise bias, the confidence interval formed from the ensemble estimate and its jackknife standard error attains the nominal coverage probability asymptotically at the fixed point $\mx_0$. 

Further work could study data-driven choices of network resolution and regularization, adaptation to unknown smoothness and ill-posedness, and simultaneous confidence bands for structural functions and their gradients.

\section*{Appendix}\label{sec:ap}
In this appendix, we prove the theoretical results in the main context.
Appendix \ref{sec:stage1} proves the conditional-flow results in
Sections \ref{sec:main-flows} and \ref{sec:ps-flows}, with full proofs
for the outcome channel and the covariate conclusions obtained
analogously. It includes uniform network covers, velocity regularity,
empirical-risk control, and numerical sampling bounds.
Appendix \ref{sec:proofs_stage2} proves the structural
and gradient results in Sections \ref{sec:main-result} and \ref{sec:ps};
it establishes function-space covers for pure derivatives, exact
tensor-product B-spline representation, spline approximation and
projection estimates, population bridges, oracle inequality, and
lower-bound constructions. Appendix \ref{sec:proofs-inference} contains
the inference proofs. Appendix \ref{sec:aux} collects auxiliary network
constructions and probability inequalities, with
references for the standard results and a short proof of the clipping
composition.

\appendix

\section{Proofs of Sections \ref{sec:main-flows} and \ref{sec:ps-flows}}\label{sec:stage1}

\subsection{Uniform covering of the velocity classes}\label{sec:covers}

We extend the parameter-discretization argument of
\citet[Lemma 20]{feng2024covariateshift} to Mixed RePUs networks
with bounded hidden preactivations.

\begin{lemma}\label{lem:network-cover}
Let $K\subseteq[-R,R]^{d_0}$ be compact, $R\ge1$, and fix the
layer widths $(d_0,d_1,\ldots,d_{\cD+1})$ of a Mixed RePUs network
with $\cD\ge1$ hidden layers and width $\cW$.  Each hidden unit has a
fixed activation $\sigma_r$, $1\le r\le q$, where $q\ge2$ is an
integer.  The output may be vector-valued; its supremum norm is
the maximum of its coordinate supremum norms.  Write
\[
P=\sum_{l=0}^{\cD}d_{l+1}(d_l+1)
\]
for the number of possible weight and bias coordinates, and collect
them in $\theta\in\bR^P$.  For integers $1\le\cS\le P$, suppose
that the nonempty admissible parameter set satisfies
\[
\Theta\subseteq\{\theta\in[-\cB_{\theta},\cB_{\theta}]^P:
\|\theta\|_0\le\cS\},\qquad
\cB_{\theta}\ge1,
\]
and, writing $a_{u,\theta}$ for the affine input to hidden unit $u$,
\[
\sup_{\theta\in\Theta}\sup_{x\in K}
\max_{\text{hidden units }u}|a_{u,\theta}(x)|
\le H_{\mathrm{pre}},\qquad H_{\mathrm{pre}}\ge1.
\]
Put
\[
\begin{gathered}
\cW_\star=\max\{1,d_0,\cW\},\qquad
Q=\max\{1,R,H_{\mathrm{pre}}^q\},\\
A=q(\cW_\star+1)(\cB_{\theta}+1)H_{\mathrm{pre}}^{q-1},
\qquad L=(\cD+1)QA^{\cD+1}.
\end{gathered}
\]
Then, for every $\theta,\theta'\in\Theta$,
\begin{equation}\label{eq:network-parameter-lipschitz}
\|f_\theta-f_{\theta'}\|_{L^\infty(K)}
\le L\|\theta-\theta'\|_\infty.
\end{equation}
Consequently, for $\cF=\{f_\theta:\theta\in\Theta\}$ and $\delta>0$,
\begin{equation}\label{eq:network-cover}
\log\cN(\delta,\cF,\|\cdot\|_{L^\infty(K)})
\le\cS\log\left(\frac{eP}{\cS}\right)
+\cS\log\left(1+\frac{2\cB_{\theta}L}{\delta}\right).
\end{equation}
All covering centers belong to $\cF$.  For any fixed map
$g:\cX\to K$, the same bound covers
$\{f\circ g:f\in\cF\}$ in the supremum norm on $\cX$.
Additional fixed zero entries and other constraints on $\Theta$
are permitted.
\end{lemma}

\begin{proof}
Let $(d_0,d_1,\ldots,d_{\cD},d_{\cD+1})$ be the fixed layer
widths.  For $\theta\in\Theta$, write the network as
\[
\begin{aligned}
h_{0,\theta}(x)&=x,\\
a_{l,\theta}(x)&=W_{l-1,\theta}h_{l-1,\theta}(x)+b_{l-1,\theta},
&&1\le l\le\cD,\\
h_{l,\theta,j}(x)&=\sigma_{r_{l,j}}(a_{l,\theta,j}(x)),
&&1\le j\le d_l,\quad1\le l\le\cD,\\
f_\theta(x)&=W_{\cD,\theta}h_{\cD,\theta}(x)+b_{\cD,\theta}.
\end{aligned}
\]
Each row of the weight matrices has at most $\cW_\star$ entries.

Fix $\theta,\theta'\in\Theta$ and set
$\varepsilon=\|\theta-\theta'\|_\infty$.
The hidden-input constraint implies
\[
\|h_{l,\theta}(x)\|_\infty\vee
\|h_{l,\theta'}(x)\|_\infty\le H_{\mathrm{pre}}^q\le Q,
\qquad x\in K,\quad1\le l\le\cD,
\]
and the same bound with $Q$ holds for $l=0$ since $\|x\|_\infty\le R$.
For $a,b\in[-H_{\mathrm{pre}},H_{\mathrm{pre}}]$ and $1\le r\le q$,
the factorization of $a_+^r-b_+^r$ gives
\begin{equation}\label{eq:network-activation-lipschitz}
|\sigma_r(a)-\sigma_r(b)|
\le rH_{\mathrm{pre}}^{r-1}|a_+-b_+|
\le qH_{\mathrm{pre}}^{q-1}|a-b|.
\end{equation}
This includes $r=1$ and activation inputs equal to zero.

Define the layer discrepancies
\[
e_l:=\sup_{x\in K}
\|h_{l,\theta}(x)-h_{l,\theta'}(x)\|_\infty,
\qquad 0\le l\le\cD,
\]
so that $e_0=0$.  Adding and subtracting
$W_{l-1,\theta}h_{l-1,\theta'}$ separates the two sources of
affine perturbation:
\begin{align*}
a_{l,\theta}-a_{l,\theta'}
&=W_{l-1,\theta}(h_{l-1,\theta}-h_{l-1,\theta'})\\
&\quad+(W_{l-1,\theta}-W_{l-1,\theta'})h_{l-1,\theta'}
+b_{l-1,\theta}-b_{l-1,\theta'}.
\end{align*}
For every $x\in K$, the first term is at most
$\cW_\star \cB_{\theta}e_{l-1}$ in maximum-coordinate norm;
the other two terms are bounded by $\cW_\star Q\varepsilon$
and $\varepsilon$, respectively.  Therefore
\begin{equation}\label{eq:network-affine-perturbation}
\sup_{x\in K}\|a_{l,\theta}(x)-a_{l,\theta'}(x)\|_\infty
\le\cW_\star \cB_{\theta}e_{l-1}
+(\cW_\star Q+1)\varepsilon.
\end{equation}
Applying \eqref{eq:network-activation-lipschitz} coordinatewise and
using the definition of $A$ yields
\[
e_l\le qH_{\mathrm{pre}}^{q-1}
\{\cW_\star \cB_{\theta}e_{l-1}
+(\cW_\star Q+1)\varepsilon\}
\le A e_{l-1}+AQ\varepsilon.
\]
Since $A\ge1$, iterating from $e_0=0$ gives the explicit bound
\begin{equation}\label{eq:network-layer-recursion}
e_l\le Q\varepsilon\sum_{j=1}^{l}A^j
\le lQA^l\varepsilon,\qquad1\le l\le\cD.
\end{equation}
Applying \eqref{eq:network-affine-perturbation} and
\eqref{eq:network-layer-recursion} to the affine output layer gives
\begin{align*}
\|f_\theta-f_{\theta'}\|_{L^\infty(K)}
&\le\cW_\star \cB_{\theta}e_{\cD}
+(\cW_\star Q+1)\varepsilon\\
&\le A e_{\cD}+AQ\varepsilon\\
&\le\{\cD QA^{\cD+1}+AQ\}\varepsilon
\le(\cD+1)QA^{\cD+1}\varepsilon.
\end{align*}
This proves \eqref{eq:network-parameter-lipschitz}.

To construct an internal cover, first account for the possible
parameter supports.  Let
\[
\mathcal I_{\cS}:=\{I\subseteq\{1,\ldots,P\}:|I|=\cS\},
\qquad
\Theta_I:=\{\theta\in\Theta:\theta_j=0\text{ for }j\notin I\}.
\]
Every support of size at most $\cS$ is contained in a set of size
$\cS$, so $\Theta=\bigcup_{I\in\mathcal I_{\cS}}\Theta_I$.
This includes networks with fewer than $\cS$ nonzero parameters;
coordinates in $I$ are allowed to vanish.  The number of sets in
this union obeys
\begin{equation}\label{eq:network-support-count}
|\mathcal I_{\cS}|=\binom{P}{\cS}
\le\left(\frac{eP}{\cS}\right)^{\cS},
\end{equation}
using $\binom{P}{\cS}\le P^{\cS}/\cS!$ and
$\cS!\ge(\cS/e)^{\cS}$.

Put $\rho=\delta/L$ and partition each interval
$[-\cB_{\theta},\cB_{\theta}]$ into
$J=\lceil2\cB_{\theta}/\rho\rceil$ intervals of length at most
$\rho$.  For each $I\in\mathcal I_{\cS}$, partition the
$\cS$ coordinates indexed by $I$, keeping all remaining coordinates
equal to zero.  This produces at most
\[
J^{\cS}\le
\left(1+\frac{2\cB_{\theta}L}{\delta}\right)^{\cS}
\]
cells on this coordinate subspace.  From every cell $C$ meeting
$\Theta_I$, choose one representative
$\theta_{I,C}\in C\cap\Theta_I$.  Given $\theta\in\Theta$,
choose $I$ containing its support and the cell containing its
coordinates indexed by $I$.  The selected representative satisfies
\[
\|\theta-\theta_{I,C}\|_\infty\le\rho,
\qquad
\|f_\theta-f_{\theta_{I,C}}\|_{L^\infty(K)}\le L\rho=\delta.
\]
The union of these realizations is a $\delta$-net of $\cF$ of
cardinality at most $\binom{P}{\cS}J^{\cS}$.
Taking logarithms and applying \eqref{eq:network-support-count}
proves \eqref{eq:network-cover}. The selected centers belong to
$\Theta$ and are independent of the observations.  If a single support of size at most $\cS$ is
fixed, only that coordinate subspace is needed and the first
term on the right of \eqref{eq:network-cover} may be omitted.

Finally, the same centers after composition obey
\[
\sup_{x\in\cX}\|f_\theta(g(x))-f_{\theta_{I,C}}(g(x))\|_\infty
\le\sup_{z\in K}\|f_\theta(z)-f_{\theta_{I,C}}(z)\|_\infty
\le\delta.
\]
They belong to $\{f\circ g:f\in\cF\}$, proving the last assertion.
In particular, composing with the fixed input projection transfers
the cover from the compact clipped-input domain to the entire
state domain of each velocity field.
\end{proof}

For fixed $q$, the displayed value of $L$ also gives
\begin{equation}\label{eq:network-log-lipschitz}
\log L\lesssim(\cD+1)
\log\{(\cW_\star+1)(\cB_{\theta}+1)(H_{\mathrm{pre}}+1)(R+1)\}.
\end{equation}
Indeed, expand $\log L=\log(\cD+1)+\log Q+(\cD+1)\log A$
and use $\log Q\le\log(R+1)+q\log(H_{\mathrm{pre}}+1)$.

\subsection{Outcome velocity: representation and regularity}\label{sec:velocity-forms}

The outcome velocity has an explicit representation under Assumption
\ref{ass:y}.  Write $y=w+\sigma_\varepsilon\varepsilon$, where
$|w|\le R$ and $\varepsilon\sim N(0,1)$ is independent of $(w,\mz)$.
The source $\xi_y\sim N(0,1)$ is independent of
$(w,\varepsilon,\mz)$.  The Gaussian part of the interpolation has
variance
\begin{equation}\label{eq:st-def}
s_t^2:=(1-t)^2+t^2\sigma_\varepsilon^2,
\qquad t\in[0,1],
\end{equation}
and
\begin{equation}\label{eq:Yt-decomp}
Y_t=tw+(1-t)\xi_y+t\sigma_\varepsilon\varepsilon,
\qquad y-\xi_y=w+\sigma_\varepsilon\varepsilon-\xi_y.
\end{equation}
The pair $((1-t)\xi_y+t\sigma_\varepsilon\varepsilon,
\sigma_\varepsilon\varepsilon-\xi_y)$ is centered Gaussian,
independent of $(w,\mz)$, with covariance
$t\sigma_\varepsilon^2-(1-t)$.  Minimizing the quadratic in
\eqref{eq:st-def} gives
\begin{equation}\label{eq:st-bounds}
\frac{\sigma_\varepsilon^2}{1+\sigma_\varepsilon^2}
\le s_t^2\le\max\{1,\sigma_\varepsilon^2\},
\qquad 0\le t\le1.
\end{equation}
The Gaussian regression formula therefore yields
\begin{equation}\label{eq:at-bt}
\bE[\sigma_\varepsilon\varepsilon-\xi_y\mid Y_t=u,w,\mz]
=\frac{t\sigma_\varepsilon^2-(1-t)}{s_t^2}(u-tw).
\end{equation}
Taking the conditional expectation once more, and using
$1-t\{t\sigma_\varepsilon^2-(1-t)\}/s_t^2=(1-t)/s_t^2$, gives
\begin{equation}\label{eq:vy-J3}
\begin{aligned}
v_y^*(t,u,\mz)
&=\bE\!\left[w+
\frac{t\sigma_\varepsilon^2-(1-t)}{s_t^2}(u-tw)
\,\middle|\,Y_t=u,\mz\right]\\
&=\frac{t\sigma_\varepsilon^2-(1-t)}{s_t^2}u
+\frac{1-t}{s_t^2}\bE[w\mid Y_t=u,\mz].
\end{aligned}
\end{equation}
Let $\rho_{\mz}$ be the conditional law of $w$ given $\mz$, and
let $\varphi_s$ denote the density of $N(0,s^2)$.  The conditional
law of $(w,Y_t)$ is
$\rho_{\mz}(\mathrm dw)\varphi_{s_t}(u-tw)\,\mathrm du$, so
\begin{equation}\label{eq:Jr}
\bE[w\mid Y_t=u,\mz]
=\frac{\int w\varphi_{s_t}(u-tw)\rho_{\mz}(\mathrm dw)}
{\int\varphi_{s_t}(u-tw)\rho_{\mz}(\mathrm dw)}.
\end{equation}
The denominator is strictly positive. Since $|w|\le R$ and
\eqref{eq:st-bounds} holds, differentiation under these integrals
is justified on every compact set of $(t,u)\in[0,1]\times\bR$.
Differentiating the quotient in \eqref{eq:Jr} gives
\begin{equation}\label{eq:gradv-y-J3}
\begin{aligned}
\partial_u\bE[w\mid Y_t=u,\mz]
&=\Cov\!\left(w,-\frac{u-tw}{s_t^2}\,\middle|\,Y_t=u,\mz\right)
=\frac{t}{s_t^2}\Var(w\mid Y_t=u,\mz),\\
\partial_uv_y^*(t,u,\mz)
&=\frac{t\sigma_\varepsilon^2-(1-t)}{s_t^2}
+\frac{t(1-t)}{s_t^4}\Var(w\mid Y_t=u,\mz).
\end{aligned}
\end{equation}

\begin{lemma}\label{prop:vy-reg}
Let Assumption \ref{ass:y} hold. Then:
\begin{enumerate}[(i)]
\item $\sup_{\mz\in[-1,1]^p}|v_y^*(t,u,\mz)|\lesssim1+|u|$ for
$(t,u)\in[0,1]\times\bR$;
\item $\sup_{\mz\in[-1,1]^p}\sup_{t\in[0,1]}\sup_{u\in\bR}
|\partial_uv_y^*(t,u,\mz)|\lesssim1$;
\item For every $\mz\in[-1,1]^p$, $v_y^*(\cdot,\cdot,\mz)$ is continuously differentiable
on $[0,1]\times\bR$.
\end{enumerate}
\end{lemma}

\begin{proof}
Since $|w|\le R$, the conditional mean has absolute value at most
$R$, and its conditional variance is at most $R^2$.  The variance
bound \eqref{eq:st-bounds} implies
\begin{equation}\label{eq:atbt-bounds}
\sup_{0\le t\le1}\left\{
\left|\frac{t\sigma_\varepsilon^2-(1-t)}{s_t^2}\right|
+\frac{1-t}{s_t^2}+\frac{t(1-t)}{s_t^4}\right\}\lesssim1.
\end{equation}
Equations \eqref{eq:vy-J3} and \eqref{eq:gradv-y-J3} now give
\[
|v_y^*(t,u,\mz)|\lesssim |u|+R,
\qquad |\partial_uv_y^*(t,u,\mz)|\lesssim1+R^2,
\]
which prove (i) and (ii).

The differentiated integrals in \eqref{eq:Jr} are continuous,
and its denominator is positive, establishing the asserted
continuous differentiability.
\end{proof}

\begin{lemma}\label{lem:mbound}
Let Assumption \ref{ass:y} hold.  Then for every $\mz\in[-1,1]^p$:
(i) $|m_y(\mz)|\le\bar C_y:=R$;
(ii) $\bE[y^2\mid\mz]\le\sigma_y^2:=R^2+\sigma_\varepsilon^2$;
(iii) the regression response of the $y$-channel satisfies
$y-\xi_y=w+(\sigma_\varepsilon\varepsilon-\xi_y)$, where
$|w|\le R$ and $\sigma_\varepsilon\varepsilon-\xi_y\sim
N(0,1+\sigma_\varepsilon^2)$ is independent of $(w,\mz)$.
\end{lemma}

\begin{proof}
By Assumption \ref{ass:y}(i), $\varepsilon$ is centered and independent of
$(w,\mz)$, so
\begin{align*}
|m_y(\mz)|&=\bigl|\bE[w\mid\mz]+\sigma_\varepsilon\bE[\varepsilon]\bigr|
=\bigl|\bE[w\mid\mz]\bigr|\le R,\\
\bE[y^2\mid\mz]&=\bE[w^2\mid\mz]+2\sigma_\varepsilon\bE[w\mid\mz]\bE[\varepsilon]+\sigma_\varepsilon^2\bE[\varepsilon^2]
\le R^2+\sigma_\varepsilon^2 ,
\end{align*}
and (iii) is \eqref{eq:st-def}--\eqref{eq:Yt-decomp}.
\end{proof}

\subsection{Early stopping}\label{sec:earlystop}

\begin{lemma}\label{lem:early}
For every $\mz\in[-1,1]^p$ and $T_y\in(0,1)$,
\[
W_2^2(P_{y,T_y\mid\mz},P_{y\mid\mz})
\le(1-T_y)^2\bE[|y-\xi_y|^2\mid\mz]
\le2(\sigma_y^2+1)(1-T_y)^2,
\]
where $P_{y,T\mid\mz}$ is the conditional interpolation law and
$\sigma_y^2$ is defined in Lemma \ref{lem:mbound}(ii).
\end{lemma}

\begin{proof}
Conditionally on $\mz$, the pair $(Y_{T_y},y)$ couples the two
outcome laws.  Since $Y_{T_y}-y=(1-T_y)(\xi_y-y)$,
\[
W_2^2(P_{y,T_y\mid\mz},P_{y\mid\mz})
\le\bE[|Y_{T_y}-y|^2\mid\mz]
=(1-T_y)^2\bE[|\xi_y-y|^2\mid\mz].
\]
The moment bounds $\bE[y^2\mid\mz]\le\sigma_y^2$ and
$\bE\xi_y^2=1$ prove the assertion.
\end{proof}

\subsection{The excess-risk identity}\label{sec:excess}

\begin{lemma}\label{lem:excess-identity}
For every $v$ with
$\int_0^{T_y}\bE|v(t,Y_t,\mz)|^2\mathrm dt<\infty$,
\[
\cL_y(v)-\cL_y(v_y^*)
=\frac1{T_y}\int_0^{T_y}
\bE|v(t,Y_t,\mz)-v_y^*(t,Y_t,\mz)|^2\,\mathrm dt.
\]
\end{lemma}

\begin{proof}
Conditional Jensen and Lemma \ref{lem:mbound} give finite second
moments. Since $v_y^*(t,Y_t,\mz)=\bE[y-\xi_y\mid Y_t,\mz]$,
\begin{align*}
&\bE\bigl[(v(t,Y_t,\mz)-v_y^*(t,Y_t,\mz))
\{v_y^*(t,Y_t,\mz)-(y-\xi_y)\}\bigr]\\
&\quad=\bE\bigl[(v(t,Y_t,\mz)-v_y^*(t,Y_t,\mz))
\bE[v_y^*(t,Y_t,\mz)-(y-\xi_y)\mid Y_t,\mz]\bigr]=0.
\end{align*}
Expanding the squares gives
\begin{align*}
&\bE|v(t,Y_t,\mz)-(y-\xi_y)|^2
-\bE|v_y^*(t,Y_t,\mz)-(y-\xi_y)|^2=\bE|v(t,Y_t,\mz)-v_y^*(t,Y_t,\mz)|^2.
\end{align*}
Integration over $[0,T_y]$ and division by $T_y$ prove the identity.
\end{proof}

\subsection{Statistical error for the conditional outcome flow}
\label{sec:sto-y}\label{sec:ls-generic}

For the outcome sample and its independent training draws, write
\[
U_i:=\bigl(t_i^y,(1-t_i^y)\xi_{y,i}+t_i^y\breve y_i,\breve\mz_i\bigr),
\qquad Y_i:=\breve y_i-\xi_{y,i},\qquad 1\le i\le n.
\]
Let $(U,Y)$ be an independent copy of $(U_i,Y_i)$. Then
$v_y^*(U)=\bE[Y\mid U]$, and Lemma \ref{lem:excess-identity} gives
\[
\cL_y(v)-\cL_y(v_y^*)=\bE_U|v(U)-v_y^*(U)|^2.
\]
\begin{lemma}\label{lem:y-covers}
Let Assumption \ref{ass:y} hold and fix the velocity class in
Assumption \ref{ass:appy}. Write
$(\cD_v^y,\cW_v^y,\cS_v^y,\cB_{\theta,y})$ for its network
parameters before clipping. For layer widths
$(d_0^y,\ldots,d_{\cD_v^y+1}^y)$, let
\[
P_v^y=\sum_{\ell=0}^{\cD_v^y}d_{\ell+1}^y(d_\ell^y+1),
\qquad d_0^y=p+2,\qquad d_{\cD_v^y+1}^y=1.
\]
There is a parameter Lipschitz factor $L_{\theta,y}\ge1$ such that
\begin{equation}\label{eq:y-flow-entropy}
\begin{aligned}
&\log\cN\bigl(\epsilon,\cF_{v,y},
\|\cdot\|_{L^\infty([0,T_y]\times\bR\times[-1,1]^p)}\bigr)\\
&\quad\le\cS_v^y\log\left(\frac{eP_v^y}{\cS_v^y}\right)
+\cS_v^y\log\left(1+\frac{2\cB_{\theta,y}L_{\theta,y}}{\epsilon}\right),\\
&\log L_{\theta,y}\lesssim(\cD_v^y+1)
\log\bigl((q+1)(\cW_v^y+p+4)(\cB_{\theta,y}+1)
(H_{\mathrm{pre},y}+1)(R_y+1)\bigr).
\end{aligned}
\end{equation}
For $n\ge2$, take
$\Lambda_y=R+2\sqrt{(1+\sigma_\varepsilon^2)\log n}$ and
$Y^{\Lambda_y}=\Pi_{[-\Lambda_y,\Lambda_y]}Y$. Then
\[
\bE|Y-Y^{\Lambda_y}|^2\le2\Lambda_y^2n^{-2}.
\]
\end{lemma}

\begin{proof}
Apply Lemma \ref{lem:network-cover} on
$[0,T_y]\times[-R_y,R_y]\times[-1,1]^p$. Its parameter grid
and support count give \eqref{eq:y-flow-entropy}, since extension
by the same state clipping map preserves the uniform error:
\begin{align*}
&\sup_{(t,u,\mz)\in[0,T_y]\times\bR\times[-1,1]^p}
|v_\theta(t,u,\mz)-v_{\theta'}(t,u,\mz)|\\
&\quad=\sup_{(t,u,\mz)\in[0,T_y]\times[-R_y,R_y]\times[-1,1]^p}
|\wt v_\theta(t,u,\mz)-\wt v_{\theta'}(t,u,\mz)|.
\end{align*}
For $g\sim N(0,1)$, integration by parts and the Gaussian tail
bound give, for every $a\ge1$,
\begin{equation}\label{eq:gauss-tail2}
\bE(|g|-a)_+^2
\le\bE[g^2\mathbf1\{|g|>a\}]
=2a\varphi_1(a)+2\bP(g>a)\le2ae^{-a^2/2}.
\end{equation}
Lemma \ref{lem:mbound}(iii) gives
$Y\overset d=w+\sqrt{1+\sigma_\varepsilon^2}\,g$, with
$|w|\le R$ and $g$ independent of $w$. Therefore
\begin{align*}
\bE|Y-Y^{\Lambda_y}|^2
&=\bE(|Y|-\Lambda_y)_+^2\\
&\le(1+\sigma_\varepsilon^2)
\bE\bigl(|g|-2\sqrt{\log n}\bigr)_+^2\\
&\le4(1+\sigma_\varepsilon^2)\sqrt{\log n}\,n^{-2}
\le2\Lambda_y^2n^{-2}.
\end{align*}
The last inequality uses $2\sqrt{\log n}\ge1$ and
$\Lambda_y\ge2\sqrt{(1+\sigma_\varepsilon^2)\log n}$.
\end{proof}

Use a Borel version of $\bE[Y^{\Lambda_y}\mid U=\mathbf u]$
bounded by $\Lambda_y$ on the whole input domain, setting it to
zero on any exceptional null set. Conditional on $U_1,\ldots,U_n$,
the centered truncated responses are independent and satisfy
\begin{equation}\label{eq:ls-noise}
\bE[Y_i^{\Lambda_y}-\bE(Y_i^{\Lambda_y}\mid U_i)\mid U_i]=0,
\qquad
|Y_i^{\Lambda_y}-\bE(Y_i^{\Lambda_y}\mid U_i)|\le2\Lambda_y.
\end{equation}

\begin{lemma}\label{lem:multiplier}
Let $\cC_\delta\subseteq\cF_{v,y}$ be a finite deterministic
internal $\delta$-net in
$L^\infty([0,T_y]\times\bR\times[-1,1]^p)$.
For any measurable $\cF_{v,y}$-valued estimator $\widetilde v_y$,
\begin{align*}
&\bE_{\cD_y}\left[\frac2n\sum_{i=1}^n
\{\widetilde v_y(U_i)-\bE[Y_i^{\Lambda_y}\mid U_i]\}
\{Y_i^{\Lambda_y}-\bE[Y_i^{\Lambda_y}\mid U_i]\}
-\frac1{2n}\sum_{i=1}^n
|\widetilde v_y(U_i)-\bE[Y_i^{\Lambda_y}\mid U_i]|^2\right]\\
&\qquad\lesssim
\frac{\Lambda_y^2(1+\log|\cC_\delta|)}{n}
+\Lambda_y\delta+\delta^2.
\end{align*}
\end{lemma}

\begin{proof}
Condition on $U_1,\ldots,U_n$. For each $c\in\cC_\delta$,
the centered sum normalized by its coefficient norm satisfies
\begin{align*}
&\bE\!\left[\left.
\exp\!\left\{
\frac{s\sum_{i=1}^n
\{c(U_i)-\bE[Y_i^{\Lambda_y}\mid U_i]\}
\{Y_i^{\Lambda_y}-\bE[Y_i^{\Lambda_y}\mid U_i]\}}
{\left(\sum_{i=1}^n|c(U_i)-\bE[Y_i^{\Lambda_y}\mid U_i]|^2\right)^{1/2}}
\right\}\right|U_1,\ldots,U_n\right]\le e^{2s^2\Lambda_y^2}.
\end{align*}
A ratio with zero denominator is interpreted as zero. To verify
the inequality, apply the bound
$\bE[e^{sX}]\le e^{s^2a^2/2}$ for centered $|X|\le a$ to each
conditional summand and multiply the resulting bounds. The
normalized squared coefficients sum to one. Thus Lemma
\ref{lem:maxsg} implies
\begin{equation}\label{eq:mult-max}
\bE\!\left[\left.
\max_{c\in\cC_\delta}
\frac{\left[\sum_{i=1}^n
\{c(U_i)-\bE[Y_i^{\Lambda_y}\mid U_i]\}
\{Y_i^{\Lambda_y}-\bE[Y_i^{\Lambda_y}\mid U_i]\}\right]^2}
{\sum_{i=1}^n|c(U_i)-\bE[Y_i^{\Lambda_y}\mid U_i]|^2}
\right|U_1,\ldots,U_n\right]
\lesssim\Lambda_y^2(1+\log|\cC_\delta|).
\end{equation}
For $v\in\cF_{v,y}$, choose a center $c$ with uniform error at
most $\delta$. Replacing $v$ by $c$ in the multiplier sum costs
at most $4\Lambda_y\delta$, and the Euclidean triangle inequality
gives
\[
\left(\sum_{i=1}^n|c(U_i)-\bE[Y_i^{\Lambda_y}\mid U_i]|^2\right)^{1/2}
\le\left(\sum_{i=1}^n|v(U_i)-\bE[Y_i^{\Lambda_y}\mid U_i]|^2\right)^{1/2}
+\sqrt n\,\delta.
\]
Applying Young's inequality to the normalized multiplier product
therefore yields, simultaneously for all $v\in\cF_{v,y}$,
\begin{align*}
&\frac2n\sum_{i=1}^n\{v(U_i)-\bE[Y_i^{\Lambda_y}\mid U_i]\}
\{Y_i^{\Lambda_y}-\bE[Y_i^{\Lambda_y}\mid U_i]\}\\
&\quad\le\frac1{2n}\sum_{i=1}^n
|v(U_i)-\bE[Y_i^{\Lambda_y}\mid U_i]|^2
+4\Lambda_y\delta+\delta^2\\
&\qquad+\frac3n\max_{c\in\cC_\delta}
\frac{\left[\sum_{i=1}^n
\{c(U_i)-\bE[Y_i^{\Lambda_y}\mid U_i]\}
\{Y_i^{\Lambda_y}-\bE[Y_i^{\Lambda_y}\mid U_i]\}\right]^2}
{\sum_{i=1}^n|c(U_i)-\bE[Y_i^{\Lambda_y}\mid U_i]|^2}.
\end{align*}
Substitute $v=\widetilde v_y$, take expectations, and use
\eqref{eq:mult-max}.
\end{proof}

\begin{lemma}\label{prop:sto-y}
Let Assumption \ref{ass:y} hold, let $\cF_{v,y}$ be the class
of Assumption \ref{ass:appy}, and let $\wh v_y$ be a measurable
empirical risk minimizer \eqref{eq:erm-velocity}. For $n\ge2$,
$K_y\ge1$, and every fixed $\bar v_y\in\cF_{v,y}$,
\begin{align*}
\bE_{\cD_y}\{\cL_y(\wh v_y)-\cL_y(v_y^*)\}
&\lesssim\cL_y(\bar v_y)-\cL_y(v_y^*)\\
&\quad+\frac{(K_y+\Lambda_y)^2}{n}
\left[1+\log\cN\!\left(n^{-1},\cF_{v,y},
\|\cdot\|_{L^\infty([0,T_y]\times\bR\times[-1,1]^p)}\right)\right].
\end{align*}
\end{lemma}

\begin{proof}
\noindent\textbf{Truncation and the quadratic term.}
Conditional Jensen gives
\[
\bE_U|\bE[Y^{\Lambda_y}\mid U]-v_y^*(U)|^2
=\bE_U|\bE[Y^{\Lambda_y}-Y\mid U]|^2
\le\bE|Y^{\Lambda_y}-Y|^2.
\]
Consequently, for every $v\in\cF_{v,y}$,
\begin{equation}\label{eq:ls-trunc}
\begin{aligned}
\cL_y(v)-\cL_y(v_y^*)
&\le2\bE_U|v(U)-\bE[Y^{\Lambda_y}\mid U]|^2
+2\bE|Y-Y^{\Lambda_y}|^2,\\
\bE_U|v(U)-\bE[Y^{\Lambda_y}\mid U]|^2
&\le2\{\cL_y(v)-\cL_y(v_y^*)\}
+2\bE|Y-Y^{\Lambda_y}|^2.
\end{aligned}
\end{equation}
Take $\delta=n^{-1}$ and a deterministic internal net
$\cC_\delta\subseteq\cF_{v,y}$ such that
\begin{equation}\label{eq:ls-cover}
\sup_{(t,u,\mz)\in[0,T_y]\times\bR\times[-1,1]^p}
|v(t,u,\mz)-c(t,u,\mz)|\le\delta
\end{equation}
for a center $c$ corresponding to each $v$, and
\begin{equation}\label{eq:ls-Ln}
|\cC_\delta|=\cN\!\left(n^{-1},\cF_{v,y},
\|\cdot\|_{L^\infty([0,T_y]\times\bR\times[-1,1]^p)}\right).
\end{equation}
The squared functions
$\mathbf u\mapsto|v(\mathbf u)-\bE[Y^{\Lambda_y}\mid U=\mathbf u]|^2$
are bounded by $(K_y+\Lambda_y)^2$. By factoring a difference of
squares, their error under the same cover is bounded by
\[
\sup_{\mathbf u\in[0,T_y]\times\bR\times[-1,1]^p}
\left||v(\mathbf u)-\bE[Y^{\Lambda_y}\mid U=\mathbf u]|^2
-|c(\mathbf u)-\bE[Y^{\Lambda_y}\mid U=\mathbf u]|^2\right|
\le2(K_y+\Lambda_y)\delta.
\]
Applying Lemma \ref{lem:offset} to this class gives
\begin{equation}\label{eq:ls-quad}
\begin{aligned}
&\bE_{\cD_y}\bE_U
|\wh v_y(U)-\bE[Y^{\Lambda_y}\mid U]|^2\\
&\quad\le\frac2n\bE_{\cD_y}\sum_{i=1}^n
|\wh v_y(U_i)-\bE[Y_i^{\Lambda_y}\mid U_i]|^2+C\left\{
\frac{(K_y+\Lambda_y)^2(1+\log|\cC_\delta|)}{n}
+(K_y+\Lambda_y)\delta\right\}.
\end{aligned}
\end{equation}
Finite covers at radii tending to zero give a countable uniformly
dense subset, so the relevant suprema are measurable.

\noindent\textbf{The least-squares inequality and centered multiplier.}
Expand both empirical losses around
$\bE[Y_i^{\Lambda_y}\mid U_i]$. The empirical minimizing
property and cancellation of the common squared response term give
\begin{equation}\label{eq:ls-basic0}
\begin{aligned}
&\frac1n\sum_{i=1}^n|\wh v_y(U_i)-\bE[Y_i^{\Lambda_y}\mid U_i]|^2\\
&\quad\le\frac1n\sum_{i=1}^n|\bar v_y(U_i)-\bE[Y_i^{\Lambda_y}\mid U_i]|^2\\
&\qquad+\frac2n\sum_{i=1}^n
\{\wh v_y(U_i)-\bE[Y_i^{\Lambda_y}\mid U_i]\}
\{Y_i^{\Lambda_y}-\bE[Y_i^{\Lambda_y}\mid U_i]\}\\
&\qquad-\frac2n\sum_{i=1}^n
\{\bar v_y(U_i)-\bE[Y_i^{\Lambda_y}\mid U_i]\}
\{Y_i^{\Lambda_y}-\bE[Y_i^{\Lambda_y}\mid U_i]\}\\
&\qquad+\frac2n\sum_{i=1}^n
\{\wh v_y(U_i)-\bar v_y(U_i)\}(Y_i-Y_i^{\Lambda_y}).
\end{aligned}
\end{equation}
For the fixed comparator, conditioning on $U_i$ gives
\[
\bE\left[
\{\bar v_y(U_i)-\bE[Y_i^{\Lambda_y}\mid U_i]\}
\{Y_i^{\Lambda_y}-\bE[Y_i^{\Lambda_y}\mid U_i]\}\right]=0.
\]
The last term in \eqref{eq:ls-basic0} is controlled by the
velocity envelope and Cauchy--Schwarz:
\[
\bE_{\cD_y}\left[\frac2n\sum_{i=1}^n
\{\wh v_y(U_i)-\bar v_y(U_i)\}(Y_i-Y_i^{\Lambda_y})\right]
\le4K_y\bE|Y-Y^{\Lambda_y}|
\le4K_y\{\bE|Y-Y^{\Lambda_y}|^2\}^{1/2}.
\]
Apply Lemma \ref{lem:multiplier} to the fitted multiplier term,
take expectations in \eqref{eq:ls-basic0}, and absorb one half
of the empirical squared error. Since the comparator is fixed,
its expected empirical error equals its population error. Hence
\begin{equation}\label{eq:ls-basic}
\begin{aligned}
&\bE_{\cD_y}\frac1n\sum_{i=1}^n
|\wh v_y(U_i)-\bE[Y_i^{\Lambda_y}\mid U_i]|^2\\
&\quad\lesssim\bE_U|\bar v_y(U)-\bE[Y^{\Lambda_y}\mid U]|^2
+\frac{\Lambda_y^2(1+\log|\cC_\delta|)}{n}+\Lambda_y\delta+\delta^2
+K_y\{\bE|Y-Y^{\Lambda_y}|^2\}^{1/2}.
\end{aligned}
\end{equation}

\noindent\textbf{Transfer to the original response.}
Combine \eqref{eq:ls-trunc}, \eqref{eq:ls-quad}, and
\eqref{eq:ls-basic}. Since $\delta=n^{-1}$ and
$K_y,\Lambda_y\ge1$, the covering remainder is at most a constant
times $(K_y+\Lambda_y)^2/n$. Thus
\begin{equation}\label{eq:stoy-1}
\begin{aligned}
\bE_{\cD_y}\{\cL_y(\wh v_y)-\cL_y(v_y^*)\}
&\lesssim\cL_y(\bar v_y)-\cL_y(v_y^*)
+\frac{(K_y+\Lambda_y)^2(1+\log|\cC_\delta|)}{n}\\
&\quad+\bE|Y-Y^{\Lambda_y}|^2
+K_y\{\bE|Y-Y^{\Lambda_y}|^2\}^{1/2}.
\end{aligned}
\end{equation}
By Lemma \ref{lem:y-covers}, the last two terms obey
\[
\bE|Y-Y^{\Lambda_y}|^2
+K_y\{\bE|Y-Y^{\Lambda_y}|^2\}^{1/2}
\lesssim\Lambda_y^2n^{-2}+K_y\Lambda_yn^{-1}
\lesssim\frac{(K_y+\Lambda_y)^2}{n}.
\]
Use \eqref{eq:ls-Ln} to conclude.
\end{proof}

\subsection{Perturbation and discretization}\label{sec:perturb}

Fix $\mz$ and let the true flow solve
\[
\mathrm dZ_t^y=v_y^*(t,Z_t^y,\mz)\,\mathrm dt,
\qquad Z_0^y=\xi_y,
\]
on $[0,T_y]$. The state-Lipschitz and linear-growth bounds of
Lemma \ref{prop:vy-reg} give existence and uniqueness on this interval.
For each smooth compactly supported test function, differentiating
its expectation along the linear interpolation gives the continuity
equation with the conditional-expectation velocity. Uniqueness by
ODE characteristics therefore identifies the marginals:
\begin{equation}\label{eq:marginal-id}
Z_t^y\overset d=Y_t\ \text{given }\mz,
\qquad t\in[0,T_y].
\end{equation}

\begin{lemma}\label{lem:perturb}
Fix $\mz$. Let $\wh Z_t^y$ be driven by a class element
$\wh v_y\in\cF_{v,y}$ with $\wh Z_0^y=Z_0^y=\xi_y$. Then
\[
\bE[|\wh Z_{T_y}^y-Z_{T_y}^y|^2\mid\mz]
\le e^{(1+2\gamma_y)T_y}\int_0^{T_y}
\bE[|\wh v_y(t,Z_t^y,\mz)-v_y^*(t,Z_t^y,\mz)|^2\mid\mz]\,\mathrm dt.
\]
The fitted flow exists uniquely. In particular,
\[
\bE_{\mz}\bE[|\wh Z_{T_y}^y-Z_{T_y}^y|^2\mid\mz]
\le e^{1+2\gamma_y}T_y\bigl\{\cL_y(\wh v_y)-\cL_y(v_y^*)\bigr\}.
\]
\end{lemma}

\begin{proof}
The state-Lipschitz and envelope constraints ensure existence and
uniqueness and justify differentiation under the expectation.
Adding and subtracting $\wh v_y(t,Z_t^y,\mz)$ gives
\begin{align*}
\frac{\mathrm d}{\mathrm dt}
\bE[|\wh Z_t^y-Z_t^y|^2\mid\mz]
&=2\bE\bigl[(\wh Z_t^y-Z_t^y)
\{\wh v_y(t,\wh Z_t^y,\mz)-\wh v_y(t,Z_t^y,\mz)\}\mid\mz\bigr]\\
&\quad+2\bE\bigl[(\wh Z_t^y-Z_t^y)
\{\wh v_y(t,Z_t^y,\mz)-v_y^*(t,Z_t^y,\mz)\}\mid\mz\bigr]\\
&\le(2\gamma_y+1)\bE[|\wh Z_t^y-Z_t^y|^2\mid\mz]
+\bE[|\wh v_y(t,Z_t^y,\mz)-v_y^*(t,Z_t^y,\mz)|^2\mid\mz].
\end{align*}
The last line uses the fitted velocity's state-Lipschitz bound
and $2ab\le a^2+b^2$.  Both processes start at $\xi_y$, so
Gr\"onwall's inequality yields
\begin{align*}
\bE[|\wh Z_{T_y}^y-Z_{T_y}^y|^2\mid\mz]
&\le\int_0^{T_y}e^{(2\gamma_y+1)(T_y-t)}
\bE[|\wh v_y(t,Z_t^y,\mz)-v_y^*(t,Z_t^y,\mz)|^2\mid\mz]\,\mathrm dt\\
&\le e^{(2\gamma_y+1)T_y}\int_0^{T_y}
\bE[|\wh v_y(t,Z_t^y,\mz)-v_y^*(t,Z_t^y,\mz)|^2\mid\mz]\,\mathrm dt.
\end{align*}
Use \eqref{eq:marginal-id}, average over $\mz$, and apply
\eqref{eq:excy} to obtain the second assertion. The factor $T_y$
comes from the normalization of the population loss.
\end{proof}

\begin{lemma}\label{lem:euler}
Fix $\mz$ and $\wh v_y\in\cF_{v,y}$.  Couple its continuous flow
$\wh Z_t^y$ and Euler iterates from \eqref{eq:euler} with the same
initial draw $\xi_y$.  For $t\in[t_{y,k},t_{y,k+1}]$, define
\[
\wt Z_t^y:=\wt Z^{y,(k)}+(t-t_{y,k})
\wh v_y(t_{y,k},\wt Z^{y,(k)},\mz).
\]
Then
\[
\bE[|\wt Z_{T_y}^y-\wh Z_{T_y}^y|^2\mid\mz]
\le\tfrac13 e^{2(\gamma_y+1)}(\gamma_y^2K_y^2+\eta_y^2)K_y^{\rm eu}h_y^3
\le e^{2(\gamma_y+1)}(\gamma_y^2K_y^2+\eta_y^2)(K_y^{\rm eu})^{-2}.
\]
\end{lemma}

\begin{proof}
On a grid interval $[t_{y,k},t_{y,k+1}]$, add and subtract the
velocities at $(t,\wt Z_t^y,\mz)$ and
$(t,\wt Z_{t_{y,k}}^y,\mz)$ to obtain
\begin{align*}
\frac{\mathrm d}{\mathrm dt}(\wt Z_t^y-\wh Z_t^y)
&=\wh v_y(t,\wt Z_t^y,\mz)-\wh v_y(t,\wh Z_t^y,\mz)\\
&\quad+\wh v_y(t,\wt Z_{t_{y,k}}^y,\mz)-\wh v_y(t,\wt Z_t^y,\mz)\\
&\quad+\wh v_y(t_{y,k},\wt Z_{t_{y,k}}^y,\mz)
-\wh v_y(t,\wt Z_{t_{y,k}}^y,\mz).
\end{align*}
The first difference is the propagation of the current state
error; the other two are the state and time increments within the
Euler step. The velocity constraints give
\begin{align}
|\wh v_y(t,\wt Z_t^y,\mz)-\wh v_y(t,\wh Z_t^y,\mz)|
&\le\gamma_y|\wt Z_t^y-\wh Z_t^y|,\label{eq:eul1y}\\
|\wh v_y(t,\wt Z_{t_{y,k}}^y,\mz)-\wh v_y(t,\wt Z_t^y,\mz)|
&\le\gamma_yK_y(t-t_{y,k}),\label{eq:eul2y}\\
|\wh v_y(t_{y,k},\wt Z_{t_{y,k}}^y,\mz)
-\wh v_y(t,\wt Z_{t_{y,k}}^y,\mz)|
&\le\eta_y(t-t_{y,k}),\label{eq:eul3y}
\end{align}
where the second bound uses
$|\wt Z_t^y-\wt Z_{t_{y,k}}^y|\le K_y(t-t_{y,k})$.
Multiplying the preceding decomposition by
$2(\wt Z_t^y-\wh Z_t^y)$, taking conditional expectations, and
applying $2ab\le a^2+b^2$ to the last two products gives
\begin{align*}
\frac{\mathrm d}{\mathrm dt}\bE[|\wt Z_t^y-\wh Z_t^y|^2\mid\mz]
&\le(2\gamma_y+2)\bE[|\wt Z_t^y-\wh Z_t^y|^2\mid\mz]\\
&\quad+(\gamma_y^2K_y^2+\eta_y^2)(t-t_{y,k})^2.
\end{align*}
The error starts at zero, and the interpolation is continuous and
piecewise differentiable. Lemma \ref{lem:gronwall}(ii) therefore
yields
\begin{align*}
\bE[|\wt Z_{T_y}^y-\wh Z_{T_y}^y|^2\mid\mz]
&\le e^{(2\gamma_y+2)T_y}(\gamma_y^2K_y^2+\eta_y^2)
\sum_{k=0}^{K_y^{\rm eu}-1}
\int_{t_{y,k}}^{t_{y,k+1}}(t-t_{y,k})^2\,\mathrm dt\\
&=\tfrac13e^{(2\gamma_y+2)T_y}
(\gamma_y^2K_y^2+\eta_y^2)K_y^{\rm eu}h_y^3.
\end{align*}
Finally, $K_y^{\rm eu}h_y^3=T_y^3(K_y^{\rm eu})^{-2}$ and
$T_y<1$ give both stated bounds.
\end{proof}

\subsection{Proof of Theorem \ref{thm:yflow}}
\label{sec:stage1-assembly}

For the outcome sample of size $n$, take
\begin{equation}\label{eq:flow-assembly-tuning}
N_y=\lceil n^{1/(2\beta_y+p)}\rceil,
\qquad 1-T_y=n^{-\beta_y/(2\beta_y+p)},
\qquad K_y^{\rm eu}\ge n^2.
\end{equation}
Choose
\[
K_y\asymp1+R_y,\qquad \eta_y\asymp n,\qquad
R_y=R+2(1\vee\sigma_\varepsilon)\sqrt{(1+2\beta_y)\log n},
\]
and
\[
H_{\mathrm{pre},y}
=\bigl[(q+1)(\cW_v^y+p+4)(\cB_{\theta,y}+1)(R_y+1)\bigr]^{\log(en)}.
\]
Take the network parameters as in Theorem \ref{thm:yflow}. Since
$\log(1+\cB_{\theta,y})\lesssim\log n$,
$\log H_{\mathrm{pre},y}\lesssim(\log n)^2$, and
$\cD_v^y\lesssim\log n$, Lemma
\ref{lem:y-covers} gives $\log L_{\theta,y}\lesssim(\log n)^3$
and
\begin{equation}\label{eq:flow-assembly-complexity}
\cS_v^y\log\left(\frac{eP_v^y}{\cS_v^y}\right)
+\cS_v^y\log(1+2n\cB_{\theta,y}L_{\theta,y})
\lesssim N_y^p(\log n)^6.
\end{equation}
The velocity budgets and Euler step count satisfy
\begin{equation}\label{eq:flow-assembly-budgets}
1\le K_y^2\lesssim\log n,
\qquad\eta_y\lesssim n,
\qquad K_y^{\rm eu}\ge n^2.
\end{equation}
The stopping choice gives
\begin{equation}\label{eq:early-exact}
(1-T_y)^2=n^{-2\beta_y/(2\beta_y+p)},
\end{equation}
and $T_y=1-n^{-\beta_y/(2\beta_y+p)}\in(0,1)$ for every $n\ge2$.

\begin{lemma}\label{prop:flows-sq}
Under Assumptions \ref{ass:y} and \ref{ass:appy}, and the choices
\eqref{eq:flow-assembly-tuning}--\eqref{eq:flow-assembly-budgets},
\[
\bE_{\cD_y}\bE_{\mz}W_2^2(\wh P_{y\mid\mz},P_{y\mid\mz})
\lesssim n^{-2\beta_y/(2\beta_y+p)}(\log n)^7.
\]
The bound holds for all sufficiently large $n$.
\end{lemma}

\begin{proof}[Proof of Lemma \ref{prop:flows-sq}]
Condition on $\cD_y$ and fix $\mz$. Couple the Euler process,
fitted continuous flow, and true continuous flow with the same
source draw $\xi_y$. Their endpoint second moments are finite by
the velocity envelope and Lemma \ref{lem:mbound}. The triangle
inequality and $(a+b+c)^2\le3(a^2+b^2+c^2)$ give
\begin{equation}\label{eq:w2-split-y}
\begin{aligned}
W_2^2(\wh P_{y\mid\mz},P_{y\mid\mz})
&\le3W_2^2\bigl(\wh P_{y\mid\mz},
\mathrm{Law}(\wh Z_{T_y}^y\mid\mz)\bigr)\\
&\quad+3W_2^2\bigl(\mathrm{Law}(\wh Z_{T_y}^y\mid\mz),
P_{y,T_y\mid\mz}\bigr)
+3W_2^2(P_{y,T_y\mid\mz},P_{y\mid\mz}).
\end{aligned}
\end{equation}
These are the discretization, velocity estimation, and early
stopping errors, respectively. Lemmas \ref{lem:euler},
\ref{lem:perturb}, and \ref{lem:early} imply
\begin{align}
W_2^2\bigl(\wh P_{y\mid\mz},
\mathrm{Law}(\wh Z_{T_y}^y\mid\mz)\bigr)
&\lesssim(K_y^2+\eta_y^2)(K_y^{\rm eu})^{-2},\label{eq:b1}\\
\bE_{\mz}W_2^2\bigl(\mathrm{Law}(\wh Z_{T_y}^y\mid\mz),
P_{y,T_y\mid\mz}\bigr)
&\lesssim\cL_y(\wh v_y)-\cL_y(v_y^*),\label{eq:b2}\\
W_2^2(P_{y,T_y\mid\mz},P_{y\mid\mz})
&\lesssim(1-T_y)^2.\label{eq:b3}
\end{align}
Averaging \eqref{eq:w2-split-y} over $\mz$ and $\cD_y$ yields
\begin{equation}\label{eq:yflow-master}
\begin{aligned}
\bE_{\cD_y}\bE_{\mz}W_2^2(\wh P_{y\mid\mz},P_{y\mid\mz})
&\lesssim(K_y^2+\eta_y^2)n^{-4}
+\bE_{\cD_y}\{\cL_y(\wh v_y)-\cL_y(v_y^*)\}\\
&\quad+n^{-2\beta_y/(2\beta_y+p)}.
\end{aligned}
\end{equation}

\noindent\textbf{Statistical and approximation errors.}
Take a deterministic $\bar v_y\in\cF_{v,y}$ whose excess risk is
within $n^{-1}$ of the class infimum. Assumption \ref{ass:appy}
and Lemma \ref{prop:sto-y} give
\begin{equation}\label{eq:sto-y-used}
\begin{aligned}
\bE_{\cD_y}\{\cL_y(\wh v_y)-\cL_y(v_y^*)\}
&\lesssim\frac{(K_y+\Lambda_y)^2}{n}
\left[1+\log\cN\!\left(n^{-1},\cF_{v,y},
\|\cdot\|_{L^\infty([0,T_y]\times\bR\times[-1,1]^p)}\right)\right]\\
&\quad+A_y^2N_y^{-2\beta_y}+n^{-1}.
\end{aligned}
\end{equation}
The response truncation level in Lemma \ref{lem:y-covers} and
\eqref{eq:flow-assembly-budgets} imply
\begin{equation}\label{eq:y-sizes}
(K_y+\Lambda_y)^2\lesssim\log n.
\end{equation}
By \eqref{eq:y-flow-entropy} and
\eqref{eq:flow-assembly-complexity},
\begin{equation}\label{eq:logNy-size}
\log\cN\!\left(n^{-1},\cF_{v,y},
\|\cdot\|_{L^\infty([0,T_y]\times\bR\times[-1,1]^p)}\right)
\lesssim N_y^p(\log n)^6.
\end{equation}
Consequently,
\begin{equation}\label{eq:sto-size-y}
\frac{(K_y+\Lambda_y)^2}{n}
\left[1+\log\cN\!\left(n^{-1},\cF_{v,y},
\|\cdot\|_{L^\infty([0,T_y]\times\bR\times[-1,1]^p)}\right)\right]
\lesssim n^{-2\beta_y/(2\beta_y+p)}(\log n)^7,
\end{equation}
and
\begin{equation}\label{eq:appy-rate}
A_y^2N_y^{-2\beta_y}+n^{-1}
\lesssim n^{-2\beta_y/(2\beta_y+p)}.
\end{equation}

\noindent\textbf{Discretization and conclusion.}
The remaining term satisfies
\begin{equation}\label{eq:euler-rate-y}
(K_y^2+\eta_y^2)n^{-4}\lesssim n^{-2}
\le n^{-2\beta_y/(2\beta_y+p)}.
\end{equation}
Combining \eqref{eq:yflow-master}--\eqref{eq:euler-rate-y} proves
the stated bound.
\end{proof}

\begin{proof}[Proof of Theorem \ref{thm:yflow}]
The selected parameters satisfy
$\cS_v^y\lesssim N_y^p(\log n)^3$ and
$\cD_v^y\lesssim\log n$. The choice of $H_{\mathrm{pre},y}$ gives
\[
\begin{aligned}
\log H_{\mathrm{pre},y}
&=\log(en)\log\bigl[(q+1)(\cW_v^y+p+4)
(\cB_{\theta,y}+1)(R_y+1)\bigr]\\
&\lesssim(\log n)^2.
\end{aligned}
\]
Equation \eqref{eq:y-flow-entropy} therefore yields
\[
\log L_{\theta,y}
\lesssim(\cD_v^y+1)
\{\log n+\log(H_{\mathrm{pre},y}+1)\}
\lesssim(\log n)^3.
\]
Also,
$P_v^y\le(\cD_v^y+1)(\cW_v^y+p+3)^2$, and hence
$\log P_v^y\lesssim\log n$. These estimates verify
\eqref{eq:flow-assembly-complexity}; the other choices verify
\eqref{eq:flow-assembly-tuning} and
\eqref{eq:flow-assembly-budgets}. Lemma \ref{prop:flows-sq} and
Cauchy--Schwarz therefore imply
\begin{align*}
\bE_{\cD_y}\bE_{\mz}W_2(\wh P_{y\mid\mz},P_{y\mid\mz})
&\le\{\bE_{\cD_y}\bE_{\mz}
W_2^2(\wh P_{y\mid\mz},P_{y\mid\mz})\}^{1/2}\lesssim n^{-\beta_y/(2\beta_y+p)}(\log n)^{7/2}.
\end{align*}
\end{proof}

For the covariate sample of size $m$, take
\[
N_{\mx}=\bigl\lceil m^{1/(2\beta_{\mx}+d+p)}\bigr\rceil,
\qquad 1-T_{\mx}=m^{-\beta_{\mx}/(2\beta_{\mx}+d+p)},
\qquad K^{\rm eu}_{\mx}\ge m^2.
\]
Choose
\[
K_{\mx}\asymp\sqrt{\log m},\qquad
\eta_{\mx}\asymp m,\qquad
R_{\mx}=2+\sqrt{2(1+2\beta_{\mx})\log m},
\]
and
\[
H_{\mathrm{pre},\mx}
=\bigl[(q+1)(\cW_v+d+p+3)(\cB_{\theta,\mx}+1)(R_{\mx}+1)\bigr]^{\log(em)}.
\]
With these choices, Theorem \ref{thm:xflow} follows by the same argument.

\subsection{Proof of Proposition \ref{prop:yflow-lower}}
\label{sec:yflow-lower-proof}

\begin{proof}[Proof of Proposition \ref{prop:yflow-lower}]
Write $0<c_{\mz}\le p_{\mz}(\mz)\le C_{\mz}<\infty$ for the
fixed marginal density bounds in the proposition. Fix the velocity
classes defining $\cP_y^\star(P_{\mz},A_y)$ along the stopping-time
sequence in \eqref{eq:flow-assembly-tuning}.
\noindent\textbf{Reduction to estimation of the conditional mean.}
If probability measures $\mu,\nu$ have finite second moments,
then every coupling $\pi\in\Gamma(\mu,\nu)$ satisfies
\begin{align*}
\left|\int y\,\mu(\mathrm dy)-\int y'\,\nu(\mathrm dy')\right|
&=\left|\int(y-y')\,\pi(\mathrm dy,\mathrm dy')\right|\\*
&\le\int|y-y'|\,\pi(\mathrm dy,\mathrm dy')\\*
&\le\left\{\int|y-y'|^2\,\pi(\mathrm dy,\mathrm dy')\right\}^{1/2}.
\end{align*}
Taking the infimum over $\pi$ bounds the left side by $W_2(\mu,\nu)$.
Write $m_{y,P}(\mz)=\bE_P[y\mid\mz]$ and let $\widehat m_y(\mz)$ be the estimated mean when the estimated
law has finite second moment, and zero otherwise.
In the latter case its $W_2$ distance from the true law is infinite,
so the same lower inequality remains valid.
Consequently,
\begin{equation}\label{eq:ylb-reduction}
\begin{aligned}
\bE_{\mz}W_2(\wh P_{y\mid\mz},P_{y\mid\mz})
&\ge\int|\widehat m_y(\mz)-m_{y,P}(\mz)|p_{\mz}(\mz)\,\mathrm d\mz\\
&\ge c_{\mz}\int|\widehat m_y(\mz)-m_{y,P}(\mz)|\,\mathrm d\mz
=c_{\mz}\|\widehat m_y-m_{y,P}\|_{L^1(\mathrm d\mz)}.
\end{aligned}
\end{equation}

\noindent\textbf{A fixed family of smooth conditional means.}
Fix $g_\circ,\delta_{y,\circ},A_{y,\star}$ from
\eqref{eq:local-y-interface} in Lemma \ref{lem:tilt-local}.
Choose a nonzero $\eta_0\in C^\infty(\bR)$, positive on $(0,1)$,
supported on $[0,1]$, and flat at its endpoints, and set
\begin{align*}
\phi_1(\mathbf t)&:=\prod_{l=1}^p\eta_0(t_l),
\qquad s_y:=\lceil\beta_y\rceil-1,\\*
A_1&:=\max\{1,\max_{|\bgam|_1\le s_y+1}
\|\partial^{\bgam}\phi_1\|_\infty\},\\*
\nu_{1,1}&:=\int_{[0,1]^p}|\phi_1(\mathbf t)|\,\mathrm d\mathbf t>0,
\qquad
\nu_{1,2}:=\int_{[0,1]^p}\phi_1(\mathbf t)^2\,\mathrm d\mathbf t>0.
\end{align*}
For an integer $M\ge1$, partition the cube into $M^p$ cells of
side $h=2/M$ with lower corners $\mz_{\mathbf k}$, and put
\[
b_{\omega,M}(\mz):=\epsilon_1M^{-\beta_y}
\sum_{\mathbf k\in\{0,\ldots,M-1\}^p}\omega_{\mathbf k}
\phi_1((\mz-\mz_{\mathbf k})/h),
\qquad g_\omega:=g_\circ+b_{\omega,M},
\quad\omega\in\{0,1\}^{M^p}.
\]
For $|\bgam|_1\le s_y+1$, disjointness of the interiors gives
\begin{align*}
\partial^{\bgam}b_{\omega,M}(\mz)
&=\epsilon_1M^{-\beta_y}h^{-|\bgam|_1}
\sum_{\mathbf k\in\{0,\ldots,M-1\}^p}\omega_{\mathbf k}
(\partial^{\bgam}\phi_1)((\mz-\mz_{\mathbf k})/h),\\*
\|\partial^{\bgam}b_{\omega,M}\|_\infty
&\le\epsilon_1M^{-\beta_y}(M/2)^{|\bgam|_1}A_1
\le\epsilon_1A_1M^{|\bgam|_1-\beta_y}.
\end{align*}
Lemma \ref{lem:bump-holder} implies
\begin{equation}\label{eq:ylb-holder}
\|b_{\omega,M}\|_{\cH^{\beta_y}}\le2\sqrt p A_1\epsilon_1.
\end{equation}
By changing variables separately on each cell,
\begin{align*}
\|g_\omega-g_{\omega'}\|_{L^1(\mathrm d\mz)}
&=\epsilon_1M^{-\beta_y}
\sum_{\mathbf k\in\{0,\ldots,M-1\}^p}|\omega_{\mathbf k}-\omega'_{\mathbf k}|
\int_{I_{M,\mathbf k}}|\phi_1((\mz-\mz_{\mathbf k})/h)|\,\mathrm d\mz\\
&=\epsilon_1M^{-\beta_y}h^p\nu_{1,1}\rho_H(\omega,\omega')\\
&=2^p\nu_{1,1}\epsilon_1M^{-\beta_y-p}\rho_H(\omega,\omega'),\\
\|g_\omega-g_{\omega'}\|_{L^2(P_{\mz})}^2
&\le C_{\mz}\epsilon_1^2M^{-2\beta_y}h^p\nu_{1,2}
\rho_H(\omega,\omega')\\
&\le C_{\mz}2^p\nu_{1,2}\epsilon_1^2M^{-2\beta_y-p}M^p
=C_{\mz}2^p\nu_{1,2}\epsilon_1^2M^{-2\beta_y}.
\end{align*}
In particular,
\begin{equation}\label{eq:ylb-norms}
\|g_\omega-g_{\omega'}\|_{L^1(\mathrm d\mz)}
=2^p\nu_{1,1}\epsilon_1M^{-\beta_y-p}\rho_H(\omega,\omega'),
\quad
\|g_\omega-g_{\omega'}\|_{L^2(P_{\mz})}^2
\le C_{\mz}2^p\nu_{1,2}\epsilon_1^2M^{-2\beta_y}.
\end{equation}
Choose
\begin{align*}
C'_{\rm KL}&:=\frac{3C_{\mz}2^p\nu_{1,2}}{C_\ell R_0^2},\\*
\epsilon_1&:=\min\left\{1,\frac{\delta_{y,\circ}}{2\sqrt p A_1},
\left(\frac{\log2}{128C'_{\rm KL}}\right)^{1/2}\right\}>0.
\end{align*}
Equations \eqref{eq:ylb-holder} and \eqref{eq:local-y-interface}
give, for every $M,\omega$,
\begin{align*}
\|g_\omega-g_\circ\|_{\cH^{\beta_y}}
&=\|b_{\omega,M}\|_{\cH^{\beta_y}}
\le2\sqrt p A_1\epsilon_1\le\delta_{y,\circ},\\*
\|g_\omega\|_{\cH^{\beta_y}}
&\le\|g_\circ\|_{\cH^{\beta_y}}+\delta_{y,\circ}\le\delta_y.
\end{align*}
For every $\wt n\ge2$, put $T_y=T_y(\wt n)$.
Lemma \ref{lem:tilt-local} gives, for this same $P_{g_\omega}$,
\begin{align*}
\inf_{v\in\cF_{v,y}}\frac1{T_y}\int_0^{T_y}\bE_{P_{g_\omega}}\bigl|v(t,Y_t,\mz)-v_{g_\omega}^*(t,Y_t,\mz)\bigr|^2\,\mathrm dt
&\le A_{\mathrm{app},y}(g_\omega)^2N_y(\wt n)^{-2\beta_y}\\*
&\le A_{y,\star}^2N_y(\wt n)^{-2\beta_y}
\le A_y^2N_y(\wt n)^{-2\beta_y}.
\end{align*}
Thus all $P_{g_\omega}$ belong to the same fixed class
$\cP_y^\star$ defined above, with conditional means $g_\omega$,
and Lemma \ref{lem:tilt-model} yields
\begin{equation}\label{eq:ylb-KL}
\begin{aligned}
K(P_{g_\omega},P_{g_{\omega'}})
&\le\frac3{C_\ell R_0^2}
\|g_\omega-g_{\omega'}\|_{L^2(P_{\mz})}^2\\
&\le C'_{\rm KL}\epsilon_1^2M^{-2\beta_y}.
\end{aligned}
\end{equation}

\noindent\textbf{Testing inequality and risk.}
Take $M=\lceil n^{1/(2\beta_y+p)}\rceil$ and choose $n_y$ so that
$M^p\ge32$ for $n\ge n_y$.
By Lemma \ref{lem:vg}, there are
$\omega^{(0)}=0,\ldots,\omega^{(J)}$ with pairwise Hamming distance
at least $M^p/8$ and $\log J\ge M^p\log2/8$.
Their means are separated in $L^1(\mathrm d\mz)$ by at least
\[
\varepsilon_M:=2^{p-3}\nu_{1,1}\epsilon_1M^{-\beta_y}.
\]
Let $V$ be uniform on $\{0,\ldots,J\}$. Write $S$ for the $n$
outcome--instrument observations and an independent random seed $U$, and let its
conditional law given $V=j$ be $Q_j$, the law under
$P_{g_{\omega^{(j)}}}$.
Put $\bar Q=(J+1)^{-1}\sum_{j=0}^JQ_j$.  The independent common
law of $U$, product additivity of KL, and the identity
$(J+1)^{-1}\sum_{j=0}^JK(Q_j,Q_0)=I(V;S)+K(\bar Q,Q_0)$ give
\begin{align*}
K(Q_j,Q_0)
&=nK(P_{g_{\omega^{(j)}}},P_{g_{\omega^{(0)}}})
\le nC'_{\rm KL}\epsilon_1^2M^{-2\beta_y},\\
I(V;S)
&\le\frac1{J+1}\sum_{j=0}^J K(Q_j,Q_0)\\
&\le nC'_{\rm KL}\epsilon_1^2M^{-2\beta_y}
\le\frac1{16}\log(J+1),\\
\frac{\log2}{\log(J+1)}&\le\frac14.
\end{align*}
If $\widehat m_y$ has infinite $L^1$ error with positive probability
under some hypothesis, the required supremum risk is infinite by
\eqref{eq:ylb-reduction}.  Otherwise choose $\widehat V$ by nearest
mean in $L^1(\mathrm d\mz)$, with ties resolved by index.
On $\{\widehat V\ne j\}$,
\begin{align*}
\varepsilon_M
&\le\|g_{\omega^{(\widehat V)}}-g_{\omega^{(j)}}\|_{L^1(\mathrm d\mz)}\\*
&\le\|g_{\omega^{(\widehat V)}}-\widehat m_y\|_{L^1(\mathrm d\mz)}
+\|\widehat m_y-g_{\omega^{(j)}}\|_{L^1(\mathrm d\mz)}\\*
&\le2\|\widehat m_y-g_{\omega^{(j)}}\|_{L^1(\mathrm d\mz)}.
\end{align*}
Combining this implication with \eqref{eq:ylb-reduction} and Fano's
inequality yields
\begin{align*}
&\sup_{P\in\cP_y^\star}\bE_P\bE_{\mz}
W_2(\wh P_{y\mid\mz},P_{y\mid\mz})\\
&\quad\ge\frac1{J+1}\sum_{j=0}^J\bE_{Q_j}\bE_{\mz}
W_2(\wh P_{y\mid\mz},P_{g_{\omega^{(j)}},y\mid\mz})\\
&\quad\ge\frac{c_{\mz}}{J+1}\sum_{j=0}^J\bE_{Q_j}
\|\widehat m_y-g_{\omega^{(j)}}\|_{L^1(\mathrm d\mz)}\\
&\quad\ge\frac{c_{\mz}\varepsilon_M}{2(J+1)}
\sum_{j=0}^JQ_j(\widehat V\ne j)
=\frac{c_{\mz}\varepsilon_M}{2}\bP(\widehat V\ne V)\\
&\quad\ge\frac{c_{\mz}\varepsilon_M}{2}
\left\{1-\frac{I(V;S)+\log2}{\log(J+1)}\right\}\\
&\quad\ge\frac{c_{\mz}\varepsilon_M}{2}(1-1/16-1/4)
\ge\frac{c_{\mz}\varepsilon_M}{4}\\
&\quad=c_{\mz}2^{p-5}\nu_{1,1}\epsilon_1M^{-\beta_y}
\ge c_{\mz}2^{p-5-\beta_y}\nu_{1,1}\epsilon_1
n^{-\beta_y/(2\beta_y+p)}.
\end{align*}
Taking the infimum proves the claim.
\end{proof}

\section{Proofs of Sections \ref{sec:main-result} and \ref{sec:ps}}\label{sec:proofs_stage2}\label{sec:proofs_grad}

\subsection{Smoothness and complexity of structural-network derivatives}
\label{sec:deriv}

For integer $q\ge2$, the RePU activation belongs to $C^{q-1}(\bR)$ and
\begin{equation}\label{eq:sigmader}
\sigma_q'(u)=q\sigma_{q-1}(u),\qquad u\in\bR.
\end{equation}
More generally, for $1\le j\le q-1$,
\begin{equation}\label{eq:derivhigh}
\sigma_q^{(j)}(u)=\frac{q!}{(q-j)!}\sigma_{q-j}(u),\qquad u\in\bR.
\end{equation}
The chain rule therefore gives continuous derivatives through order
$q-1$ for every pure RePU $\sigma_q$ network. In particular,
$q\ge k_\beta+1$ makes the derivatives in \eqref{eq:sobolev} classical,
including at activation knots. The following result controls their uniform covering numbers by
discretizing the original network parameters.

\begin{lemma}
\label{lem:deriv-net}
Fix integers $q\ge2$, $\cD\ge1$, and $0\le k\le q-1$.
Let $f_\theta$ be a scalar-output pure RePU $\sigma_q$ network with
fixed layer widths $(d_0,d_1,\ldots,d_{\cD},1)$, with $\cD$ hidden
layers and width $\cW$. Let
\[
P:=\sum_{i=0}^{\cD}d_{i+1}(d_i+1),\qquad d_{\cD+1}=1,
\]
be the number of coordinates in the full weight-and-bias vector
$\theta\in\bR^P$. Let $K\subseteq[-R,R]^{d_0}$ be compact,
with $R\ge1$, and let $\partial_j^0h=h$. Set
$\cW_\star=\max\{1,d_0,\cW\}$ and let $\cB_{\theta}\ge1$.
There is $L_k\ge1$ such that, for all
$\theta,\theta'\in[-\cB_{\theta},\cB_{\theta}]^P$,
\begin{equation}\label{eq:deriv-parameter-lipschitz}
\max_{1\le j\le d_0}\max_{0\le r\le k}
\|\partial_j^r f_\theta-\partial_j^r f_{\theta'}\|_{L^\infty(K)}
\le L_k\|\theta-\theta'\|_\infty,
\qquad
\log L_k\lesssim
\log\bigl\{(\cW_\star+1)(\cB_{\theta}+1)(R+1)\bigr\}.
\end{equation}
Consequently, let $1\le\cS\le P$ be an integer and let
$\Theta\subseteq\{\theta\in[-\cB_{\theta},\cB_{\theta}]^P:
\|\theta\|_0\le\cS\}$ be nonempty. For every $\delta>0$, there
are $\theta_1,\ldots,\theta_{J_\delta}\in\Theta$ such that every
$\theta\in\Theta$ admits an $s\in\{1,\ldots,J_\delta\}$ with
\[
\max_{1\le j\le d_0}\max_{0\le r\le k}
\|\partial_j^r f_\theta-\partial_j^r f_{\theta_s}\|_{L^\infty(K)}
\le\delta,
\]
and
\begin{equation}\label{eq:deriv-cover}
\log J_\delta
\le\cS\log\left(\frac{eP}{\cS}\right)
+\cS\log\left(1+\frac{2\cB_{\theta} L_k}{\delta}\right).
\end{equation}
The same centers approximate the functions and all specified pure
partial derivatives in $L^\infty(K)$, while satisfying the original
constraints.
\end{lemma}

\begin{proof}
We compare the hidden layers and then discretize the original
parameters.

\emph{Step 1: composition estimates for pure derivatives.}
Let $u,w$ be $C^k$ functions on a neighborhood of $K$, satisfying
\[
\max_{1\le j\le d_0}\max_{0\le r\le k}
\max\bigl\{\|\partial_j^r u\|_{L^\infty(K)},
\|\partial_j^r w\|_{L^\infty(K)}\bigr\}\le H
\]
for some $H\ge1$. For $0\le a\le k$, the identity
\[
\sigma_q^{(a)}(t)=\frac{q!}{(q-a)!}(t_+)^{q-a}
\]
implies, for $s,t\in[-H,H]$,
\begin{equation}\label{eq:repu-activation-bounds}
|\sigma_q^{(a)}(t)|\lesssim H^{q-a},
\qquad
|\sigma_q^{(a)}(s)-\sigma_q^{(a)}(t)|
\lesssim H^{q-a-1}|s-t|.
\end{equation}
These inequalities include $a=q-1$, since $t\mapsto t_+$ is
Lipschitz. Thus they hold across the activation knot at zero.

For $1\le r\le k$, write
\[
\mathcal M_r=\left\{\nu\in\mathbb N_0^r:
\sum_{s=1}^r s\nu_s=r\right\},\qquad
a(\nu)=\sum_{s=1}^r\nu_s,\qquad
Q_\nu(u)=\prod_{s=1}^r(\partial_j^s u)^{\nu_s}.
\]
The univariate Fa\`a di Bruno formula along coordinate $j$ gives
\begin{equation}\label{eq:repu-pure-chain}
\partial_j^r\{\sigma_q(u)\}
=\sum_{\nu\in\mathcal M_r}
\frac{r!}{\prod_{s=1}^r\nu_s!(s!)^{\nu_s}}
\sigma_q^{(a(\nu))}(u)Q_\nu(u).
\end{equation}
For a fixed $\nu$, the product $Q_\nu$ has $a=a(\nu)$ factors,
each bounded in absolute value by $H$. Subtracting the products one
factor at a time yields
\[
\|Q_\nu(u)\|_{L^\infty(K)}\le H^a,
\qquad
\|Q_\nu(u)-Q_\nu(w)\|_{L^\infty(K)}
\le aH^{a-1}\max_{0\le s\le k}
\|\partial_j^s(u-w)\|_{L^\infty(K)}.
\]
Consequently, the difference of the corresponding summands in
\eqref{eq:repu-pure-chain} satisfies
\begin{align*}
&\|\sigma_q^{(a)}(u)Q_\nu(u)
       -\sigma_q^{(a)}(w)Q_\nu(w)\|_{L^\infty(K)}\\
&\quad\le
\|\sigma_q^{(a)}(u)-\sigma_q^{(a)}(w)\|_{L^\infty(K)}
\|Q_\nu(u)\|_{L^\infty(K)}\\
&\qquad+
\|\sigma_q^{(a)}(w)\|_{L^\infty(K)}
\|Q_\nu(u)-Q_\nu(w)\|_{L^\infty(K)}
\lesssim H^{q-1}\max_{0\le s\le k}
\|\partial_j^s(u-w)\|_{L^\infty(K)}.
\end{align*}
The absolute value of each summand is similarly
$\lesssim H^q$. The number and coefficients of the summands
depend only on $k$; for $r=0$, the same bounds follow directly from
\eqref{eq:repu-activation-bounds} with $a=0$. Taking the maximum over
$j$ and $r$, we may therefore choose a single $C_{q,k}\ge1$ such that
\begin{equation}\label{eq:repu-jet-composition}
\begin{aligned}
\max_{1\le j\le d_0}\max_{0\le r\le k}
\|\partial_j^r\{\sigma_q(u)\}\|_{L^\infty(K)}
&\le C_{q,k}H^q,\\
\max_{1\le j\le d_0}\max_{0\le r\le k}
\|\partial_j^r\{\sigma_q(u)-\sigma_q(w)\}\|_{L^\infty(K)}
&\le C_{q,k}H^{q-1}
\max_{1\le j\le d_0}\max_{0\le r\le k}
\|\partial_j^r(u-w)\|_{L^\infty(K)}.
\end{aligned}
\end{equation}

\emph{Step 2: propagation through the hidden layers.}
Using the indexing in \eqref{eq:repu-mlp} and
Lemma \ref{lem:network-cover}, we have, for $\eta\in\{\theta,\theta'\}$,
\[
\begin{aligned}
h_{0,\eta}(\mx)&=\mx,\\
a_{l,\eta}&=W_{l-1,\eta}h_{l-1,\eta}+b_{l-1,\eta},\qquad
h_{l,\eta}=\sigma_q(a_{l,\eta}),\quad 1\le l\le\cD,\\
f_\eta&=W_{\cD,\eta}h_{\cD,\eta}+b_{\cD,\eta}.
\end{aligned}
\]
Set $M_0=R+1$ and, for $0\le l\le\cD$, let
\[
E_l=\max_{1\le j\le d_0}\max_{0\le r\le k}
\|\partial_j^r(h_{l,\theta}-h_{l,\theta'})\|_{L^\infty(K)}.
\]
Since $h_{0,\theta}=h_{0,\theta'}$, we have $E_0=0$ and
\[
\max_{\eta\in\{\theta,\theta'\}}\max_{1\le j\le d_0}\max_{0\le r\le k}
\|\partial_j^r h_{0,\eta}\|_{L^\infty(K)}
\le\max\{R,1\}\le M_0.
\]
For $1\le l\le\cD$, suppose that $M_{l-1}\ge1$ satisfies
\[
\max_{\eta\in\{\theta,\theta'\}}
\max_{1\le j\le d_0}\max_{0\le r\le k}
\|\partial_j^r h_{l-1,\eta}\|_{L^\infty(K)}\le M_{l-1}.
\]
For $1\le j\le d_0$ and $0\le r\le k$, differentiation gives
\begin{align*}
\partial_j^r a_{l,\eta}
&=W_{l-1,\eta}\partial_j^r h_{l-1,\eta}
  +\1_{\{r=0\}}b_{l-1,\eta},\\
\|\partial_j^r a_{l,\eta}\|_{L^\infty(K)}
&\le d_{l-1}\cB_\theta M_{l-1}+\1_{\{r=0\}}\cB_\theta\\
&\le(\cW_\star+1)(\cB_\theta+1)M_{l-1}.
\end{align*}
Subtracting the two derivatives yields
\begin{align*}
\partial_j^r(a_{l,\theta}-a_{l,\theta'})
&=W_{l-1,\theta}\partial_j^r(h_{l-1,\theta}-h_{l-1,\theta'})\\
&\quad +(W_{l-1,\theta}-W_{l-1,\theta'})\partial_j^r h_{l-1,\theta'}\\
&\quad +\1_{\{r=0\}}(b_{l-1,\theta}-b_{l-1,\theta'}).
\end{align*}
Since $d_{l-1}\le\cW_\star$, we obtain
\begin{equation}\label{eq:repu-affine-perturbation}
\begin{aligned}
&\|\partial_j^r(a_{l,\theta}-a_{l,\theta'})\|_{L^\infty(K)}\\
&\quad\le d_{l-1}\cB_\theta E_{l-1}
       +(d_{l-1}M_{l-1}+\1_{\{r=0\}})\|\theta-\theta'\|_\infty\\
&\quad\le(\cW_\star+1)(\cB_\theta+1)E_{l-1}
       +(\cW_\star+1)M_{l-1}\|\theta-\theta'\|_\infty.
\end{aligned}
\end{equation}
Applying \eqref{eq:repu-jet-composition} coordinatewise with
$H=(\cW_\star+1)(\cB_\theta+1)M_{l-1}$ gives
\begin{equation}\label{eq:repu-layer-recursion}
\begin{gathered}
\max_{\eta\in\{\theta,\theta'\}}\max_{1\le j\le d_0}\max_{0\le r\le k}
\|\partial_j^r h_{l,\eta}\|_{L^\infty(K)}
\le C_{q,k}H^q=:M_l,\\
\begin{aligned}
E_l
&\le C_{q,k}H^{q-1}
\max_{1\le j\le d_0}\max_{0\le r\le k}
\|\partial_j^r(a_{l,\theta}-a_{l,\theta'})\|_{L^\infty(K)}\\
&\le C_{q,k}H^q
\left\{\frac{E_{l-1}}{M_{l-1}}+
\frac{\|\theta-\theta'\|_\infty}{\cB_\theta+1}\right\}.
\end{aligned}
\end{gathered}
\end{equation}
Thus for $1\le l\le\cD$,
\begin{align*}
M_l&=C_{q,k}\bigl\{(\cW_\star+1)(\cB_\theta+1)\bigr\}^{q} M_{l-1}^q\\
&=\bigl\{C_{q,k}(\cW_\star+1)^q(\cB_\theta+1)^q\bigr\}^{(q^l-1)/(q-1)}
 (R+1)^{q^l},\\
\frac{E_l}{M_l}
&\le\frac{E_{l-1}}{M_{l-1}}
  +\frac{\|\theta-\theta'\|_\infty}{\cB_\theta+1}
 \le\frac{E_0}{M_0}+\frac{l\|\theta-\theta'\|_\infty}{\cB_\theta+1}.
\end{align*}
It follows from $E_0=0$ that
\begin{equation}\label{eq:repu-layer-error}
E_l\le\frac{l}{\cB_{\theta}+1}M_l\|\theta-\theta'\|_\infty,
\qquad 0\le l\le\cD.
\end{equation}

\emph{Step 3: the output layer and the parameter Lipschitz bound.}
For $1\le j\le d_0$ and $0\le r\le k$, the affine output satisfies
\begin{align*}
\partial_j^r(f_\theta-f_{\theta'})
&=W_{\cD,\theta}\partial_j^r(h_{\cD,\theta}-h_{\cD,\theta'})\\
&\quad +(W_{\cD,\theta}-W_{\cD,\theta'})\partial_j^r h_{\cD,\theta'}\\
&\quad +\1_{\{r=0\}}(b_{\cD,\theta}-b_{\cD,\theta'}).
\end{align*}
By $d_{\cD}\le\cW_\star$ and \eqref{eq:repu-layer-error},
\begin{align*}
&\max_{1\le j\le d_0}\max_{0\le r\le k}
\|\partial_j^r(f_\theta-f_{\theta'})\|_{L^\infty(K)}\\
&\quad\le d_{\cD}\cB_\theta E_{\cD}
   +(d_{\cD}M_{\cD}+1)\|\theta-\theta'\|_\infty\\
&\quad\le (\cW_\star+1)(\cB_{\theta}+1)E_{\cD}
+(\cW_\star+1)M_{\cD}\|\theta-\theta'\|_\infty\\
&\quad\le(\cD+1)(\cW_\star+1)M_{\cD}\|\theta-\theta'\|_\infty.
\end{align*}
We can thus take
\[
L_k=(\cD+1)(\cW_\star+1)
(C_{q,k}(\cW_\star+1)^q(\cB_{\theta}+1)^q)^{(q^{\cD}-1)/(q-1)}(R+1)^{q^{\cD}}.
\]
In particular,
\begin{align*}
\log L_k
&=\log(\cD+1)+\log(\cW_\star+1)
  +\frac{q^{\cD}-1}{q-1}\{\log C_{q,k}+q\log\{(\cW_\star+1)(\cB_{\theta}+1)\}\}
  +q^{\cD}\log(R+1)\\*
&\lesssim
\log\{(\cW_\star+1)(\cB_{\theta}+1)(R+1)\}.
\end{align*}
This proves \eqref{eq:deriv-parameter-lipschitz}.

\emph{Step 4: a cover with centers in the constrained class.}
First fix a set $J\subseteq\{1,\ldots,P\}$
of cardinality $\cS$ and put
\[
\Theta_J:=\{\theta\in\Theta:\operatorname{supp}(\theta)\subseteq J\}.
\]
Every admissible parameter belongs to some $\Theta_J$, because a
support of cardinality at most $\cS$ can be enlarged to one of
cardinality $\cS$. On $J$, partition each coordinate interval
$[-\cB_{\theta},\cB_{\theta}]$ into at most
$1+2\cB_{\theta}L_k/\delta$ intervals of length at most
$\delta/L_k$; all coordinates outside $J$ are zero. From each
product cell intersecting $\Theta_J$, choose one parameter in that
intersection. Two parameters in a cell differ by at most
$\delta/L_k$ in the full parameter supnorm, so
\eqref{eq:deriv-parameter-lipschitz} ensures that the selected center
approximates the function and every specified pure derivative within
$\delta$ in $L^\infty(K)$. Taking the union of the selected parameters
over all supports $J$ gives $\theta_1,\ldots,\theta_{J_\delta}$ with
\[
J_\delta
\le\binom{P}{\cS}
\left(1+\frac{2\cB_{\theta}L_k}{\delta}\right)^{\cS}.
\]
The inequality $\binom{P}{\cS}\le(eP/\cS)^{\cS}$ proves
\eqref{eq:deriv-cover}. The centers belong to $\Theta$, and the cover
is uniform on $K$.
\end{proof}

\subsection{Tensor-product B-splines and their exact
representation}\label{sec:represent}

For $q\ge2$, the cardinal B-spline of degree $q$ is
\begin{equation}\label{eq:bspline}
\iota_q(t):=\frac1{q!}\sum_{i=0}^{q+1}(-1)^i\binom{q+1}{i}
\sigma_q(t-i).
\end{equation}
At resolution $N\in\bN$, write $h_N=2/N$,
$t_{N,j}=-1+jh_N$, and
\begin{equation}\label{eq:bspline-scaled}
\iota_{q,N,j}(x):=\iota_q\bigl(N(x+1)/2-j\bigr),
\qquad j\in\mathbb Z.
\end{equation}
The B-spline functions, their tensor-product span, and the grid cells are
\begin{equation}\label{eq:tensor-bspline}
\omega_{N,\bl}(\mx):=\prod_{l=1}^d\iota_{q,N,\ell_l}(x_l),
\qquad J_N:=\{-q,\ldots,N-1\}^d,\qquad
\cV_N=\operatorname{span}\{\omega_{N,\bl}|_{[-1,1]^d}:\bl\in J_N\},
\end{equation}
\begin{equation}\label{eq:cells}
I_{N,\bj}:=\prod_{l=1}^d[t_{N,j_l},t_{N,j_l+1}],
\qquad \bj\in\{0,\ldots,N-1\}^d.
\end{equation}
For the univariate spaces, write
\[
\Pi_q:=\operatorname{span}\{1,x,\ldots,x^q\},\qquad
J_N^1:=\{-q,\ldots,N-1\},\qquad
I_{N,i}^1:=[t_{N,i},t_{N,i+1}],
\]
and let $\cV_N^1$ be the restrictions to $[-1,1]$ of the span of
$\iota_{q,N,j}$, $j\in J_N^1$. 
The basis identification with the spline space defined in Section
\ref{sec:prelim} is verified in Lemma \ref{lem:bspline-calc}. We then
identify each spline with its B-spline extension to $\bR^d$; all
statistical norms and orthogonal projections remain on $[-1,1]^d$.

\begin{lemma}\label{lem:bspline-basic}
Let $q\ge2$ and $N\in\bN$, and let $\iota_q$, $\iota_{q,N,j}$,
$\omega_{N,\bl}$, $\cV_N$ and the cells $I_{N,\bj}$ be as in
\eqref{eq:bspline}--\eqref{eq:cells}.
\begin{enumerate}[(i)]
\item $\iota_q\in C^{q-1}(\bR)$; $\iota_q(t)=0$ for $t\le0$ and for
$t\ge q+1$; and on each interval $[i_0,i_0+1]$, $i_0\in\mathbb{Z}$, the
function $\iota_q$ coincides with a polynomial of degree at most $q$.
\item For every $j\in\mathbb{Z}$, $\iota_{q,N,j}\in C^{q-1}(\bR)$
vanishes outside $(t_{N,j},t_{N,j+q+1})$ and coincides on each
interval $[t_{N,i},t_{N,i+1}]$, $i\in\mathbb{Z}$, with a polynomial of
degree at most $q$.
\item Every finite linear combination $v$ of the functions
$\omega_{N,\bl}$ belongs to $C^{q-1}(\bR^{d})$, and for every
multi-index $\bgam$ with $|\bgam|_1\le q-1$ the derivative
$\partial^{\bgam}v$ is continuous on $\bR^{d}$ and coincides on every
cell $I_{N,\bj}$ with a polynomial of degree at most $q$ in each of the
variables $x_1,\ldots,x_d$.
\end{enumerate}
\end{lemma}

\begin{proof}
\noindent\textbf{(i)}
By Identity \eqref{eq:derivhigh}, $\sigma_q\in C^{q-1}(\bR)$, hence so is
each translate $t\mapsto\sigma_q(t-i)$, and $\iota_q$, a finite linear
combination of such translates by \eqref{eq:bspline}, belongs to
$C^{q-1}(\bR)$.

\noindent\textbf{Vanishing for $t\le0$.}  If $t\le0$, then $t-i\le0$ for
every $0\le i\le q+1$, so $\sigma_q(t-i)=0$ for every term of
\eqref{eq:bspline} and
\begin{align*}
\iota_q(t)
&=\frac1{q!}\sum_{i=0}^{q+1}(-1)^{i}\binom{q+1}{i}\cdot0
=0 .
\end{align*}

\noindent\textbf{Vanishing for $t\ge q+1$.}  If $t\ge q+1$, then
$t-i\ge0$ for every $0\le i\le q+1$, so $\sigma_q(t-i)=(t-i)^{q}$ and
\begin{align}\label{eq:iota-large}
q!\,\iota_q(t)
&=\sum_{i=0}^{q+1}(-1)^{i}\binom{q+1}{i}(t-i)^{q}
=\sum_{i=0}^{q+1}(-1)^{i}\binom{q+1}{i}P_t(i),
\qquad P_t(u):=(t-u)^{q},
\end{align}
where $P_t$ is a polynomial in $u$ of degree at most $q$.  For a
function $P:\bR\to\bR$ define the forward difference
$\Delta P(u):=P(u+1)-P(u)$ and its iterates $\Delta^{m}:=\Delta\circ\Delta^{m-1}$,
$\Delta^{0}P:=P$.  We claim that
\begin{align}\label{eq:fwd-diff}
\Delta^{m}P(u)=\sum_{i=0}^{m}(-1)^{m-i}\binom{m}{i}P(u+i),
\qquad m\in\bN_0 .
\end{align}
For $m=0$ both sides equal $P(u)$.  If \eqref{eq:fwd-diff} holds for
some $m\ge0$, then, by the definition of $\Delta$, the induction
hypothesis, the index shift $i\mapsto i-1$ in the first sum, and
Pascal's rule $\binom{m}{i-1}+\binom{m}{i}=\binom{m+1}{i}$ with the
conventions $\binom{m}{-1}=\binom{m}{m+1}=0$,
\begin{align*}
\Delta^{m+1}P(u)
&=\Delta^{m}P(u+1)-\Delta^{m}P(u)\\
&=\sum_{i=0}^{m}(-1)^{m-i}\binom{m}{i}P(u+i+1)
-\sum_{i=0}^{m}(-1)^{m-i}\binom{m}{i}P(u+i)\\
&=\sum_{i=1}^{m+1}(-1)^{m+1-i}\binom{m}{i-1}P(u+i)
+\sum_{i=0}^{m}(-1)^{m+1-i}\binom{m}{i}P(u+i)\\
&=\sum_{i=0}^{m+1}(-1)^{m+1-i}
\Bigl[\binom{m}{i-1}+\binom{m}{i}\Bigr]P(u+i)
=\sum_{i=0}^{m+1}(-1)^{m+1-i}\binom{m+1}{i}P(u+i),
\end{align*}
which is \eqref{eq:fwd-diff} at $m+1$.  Next, if $P$ is a polynomial
of degree at most $r$ with $r\ge1$, say $P(u)=\sum_{k=0}^{r}a_ku^{k}$,
then, by the binomial theorem,
\begin{align*}
\Delta P(u)
&=\sum_{k=0}^{r}a_k\bigl\{(u+1)^{k}-u^{k}\bigr\}
=\sum_{k=1}^{r}a_k\sum_{l=0}^{k-1}\binom{k}{l}u^{l}
\end{align*}
is a polynomial of degree at most $r-1$, and if $P$ is constant then
$\Delta P\equiv0$.  Applying this $q+1$ times to $P_t$, of degree at
most $q$, gives $\Delta^{q+1}P_t\equiv0$.  Evaluating
\eqref{eq:fwd-diff} at $m=q+1$ and $u=0$ and comparing with
\eqref{eq:iota-large},
\begin{align*}
0
&=\Delta^{q+1}P_t(0)
=\sum_{i=0}^{q+1}(-1)^{q+1-i}\binom{q+1}{i}P_t(i)
=(-1)^{q+1}\sum_{i=0}^{q+1}(-1)^{i}\binom{q+1}{i}P_t(i)
=(-1)^{q+1}\,q!\,\iota_q(t),
\end{align*}
where the third equality uses $(-1)^{q+1-i}=(-1)^{q+1}(-1)^{-i}
=(-1)^{q+1}(-1)^{i}$; hence $\iota_q(t)=0$.

\noindent\textbf{Polynomial pieces.}  Fix $i_0\in\mathbb{Z}$ and
$t\in[i_0,i_0+1]$.  For $0\le i\le\min\{i_0,q+1\}$ one has
$t-i\ge i_0-i\ge0$, hence $\sigma_q(t-i)=(t-i)^{q}$; for
$i_0+1\le i\le q+1$ one has $t-i\le i_0+1-i\le0$, hence
$\sigma_q(t-i)=0$.  Therefore, on $[i_0,i_0+1]$,
\begin{align*}
\iota_q(t)
&=\frac1{q!}\sum_{i=0}^{q+1}(-1)^{i}\binom{q+1}{i}\sigma_q(t-i)
=\frac1{q!}\sum_{0\le i\le\min\{i_0,q+1\}}(-1)^{i}\binom{q+1}{i}(t-i)^{q},
\end{align*}
a polynomial in $t$ of degree at most $q$ (the empty sum, equal to
$0$, when $i_0<0$).

\noindent\textbf{(ii)}
By \eqref{eq:bspline-scaled},
\[
\iota_{q,N,j}(x)=\iota_q\left(\frac{x-t_{N,j}}{h_N}\right),
\qquad \frac{t_{N,i}-t_{N,j}}{h_N}=i-j.
\]
Affine composition preserves $C^{q-1}$ regularity. Furthermore,
\[
\frac{x-t_{N,j}}{h_N}\le0\iff x\le t_{N,j},\qquad
\frac{x-t_{N,j}}{h_N}\ge q+1\iff x\ge t_{N,j+q+1},
\]
so (i) gives the asserted support. The affine change of variable maps
$[t_{N,i},t_{N,i+1}]$ onto $[i-j,i-j+1]$; the polynomial-piece
assertion therefore follows from (i), with degree unchanged.

\noindent\textbf{(iii)}
Each $\omega_{N,\bl}$ is a product of $d$ functions of separate
variables, each in $C^{q-1}(\bR)$ by (ii), hence
$\omega_{N,\bl}\in C^{q-1}(\bR^{d})$ and, for $|\bgam|_1\le q-1$ (so
that each $\gamma_l\le q-1$),
\begin{align*}
\partial^{\bgam}\omega_{N,\bl}(\mx)
&=\prod_{l=1}^{d}\iota_{q,N,\ell_l}^{(\gamma_l)}(x_l),
\end{align*}
a continuous function on $\bR^{d}$.  On a cell $I_{N,\bj}$, each
factor $\iota_{q,N,\ell_l}$ coincides, by (ii) on
$[t_{N,j_l},t_{N,j_l+1}]$, with a polynomial $p_l$ of degree at most
$q$ in $x_l$, and its derivative $\iota_{q,N,\ell_l}^{(\gamma_l)}$
coincides there with $p_l^{(\gamma_l)}$, again of degree at most $q$;
hence $\partial^{\bgam}\omega_{N,\bl}$ coincides on $I_{N,\bj}$ with
$\prod_{l=1}^{d}p_l^{(\gamma_l)}(x_l)$, a polynomial of degree at most
$q$ in each variable.  Both properties are preserved under finite
linear combinations, which gives (iii).
\end{proof}

\begin{lemma}\label{lem:bspline-calc}
For each $N$, $\cV_N^1$ is the full space of degree-$q$ polynomial
splines with simple interior knots $t_{N,1},\ldots,t_{N,N-1}$ and
continuity through order $q-1$. Moreover,
\begin{enumerate}[(i)]
\item $0\le\iota_q\le1$, $\iota_q>0$ on $(0,q+1)$, and
$\sum_{j\in\mathbb Z}\iota_q(t-j)=1$ for $t\in\mathbb R$;
\item $\Pi_q\subseteq\cV_N^1$;
\item the functions $\iota_{q,N,j}|_{[-1,1]}$, $j\in J_N^1$, form a
basis of $\cV_N^1$;
\item the functions $\omega_{N,\bl}|_{[-1,1]^d}$, $\bl\in J_N$, form
a basis of $\cV_N$, and $\dim\cV_N=(N+q)^d$.
\end{enumerate}
\end{lemma}

\begin{proof}
Apply \citet[Theorems~4.9 and 4.17, pp.~116--117 and
121--122]{schumaker2007spline} with order $q+1$ and extended knots
$t_{N,-q},\ldots,t_{N,N+q}$. To identify their normalized B-splines
with the functions in \eqref{eq:bspline-scaled}, the equally spaced
divided-difference formula gives
\begin{align*}
&(-1)^{q+1}(t_{N,j+q+1}-t_{N,j})
[t_{N,j},\ldots,t_{N,j+q+1}]_y(x-y)_+^q\\
&\quad=
\frac{(-1)^{q+1}(q+1)h_N}{h_N^{q+1}(q+1)!}
\sum_{r=0}^{q+1}(-1)^{q+1-r}\binom{q+1}{r}
(x-t_{N,j+r})_+^q\\
&\quad=\frac1{q!}\sum_{r=0}^{q+1}(-1)^r\binom{q+1}{r}
\left(\frac{x-t_{N,j}}{h_N}-r\right)_+^q\\
&\quad=\iota_q\left(\frac{x-t_{N,j}}{h_N}\right)
=\iota_{q,N,j}(x).
\end{align*}
The full-space basis, positivity, support, and partition of unity
now follow from the cited theorems. They apply to every integer translate of the uniform knot
sequence, which proves (i). The full spline space contains $\Pi_q$,
so (ii) follows. Its univariate dimension is
$(q+1)+(N-1)=N+q$, proving (iii). The tensor-product basis result of
\citet[Section~12.2, pp.~484--489]{schumaker2007spline} gives (iv).
\end{proof}

\begin{lemma}\label{thm:represent}
Fix $q\ge2$ and $d\in\bN$. For $n\ge2$ and $N\in\bN$,
there are parallel RePU $\sigma_q$ networks with a common architecture
and parameter budgets
\begin{equation}\label{eq:spline-parameter-bound}
\cD\lesssim\log n,\qquad
\cW\lesssim N^d,\qquad
\cS\lesssim N^d,\qquad
\cB_{\theta,f}\lesssim N,
\end{equation}
such that every spline
\[
v=\sum_{\bl\in J_N}c_{\bl}\,\omega_{N,\bl}\in\cV_N ,
\qquad \|v\|_{L^\infty([-1,1]^d)}\le2B,
\]
has an exact representation on $\bR^d$ within these budgets.
\end{lemma}

\begin{proof}
For a fixed $\bl\in J_N$, we construct a RePU $\sigma_q$
perceptron with $d$ hidden layers of widths $\varpi_1,\ldots,\varpi_d$
that computes $c_{\bl}\omega_{N,\bl}$ exactly on $\bR^{d}$, where
\begin{equation}\label{eq:spl-widths}
\varpi_1=d(q+2),\qquad
\varpi_j=2q(d-j+2),\quad 2\le j\le d.
\end{equation}
Put $\varpi_0=d$ and $\varpi_{d+1}=1$. Paralleling these networks
over $\bl\in J_N$ gives the representation of $v$. We use the
polynomial identities of \citet[Section 2.1]{li2020powernet}.
Throughout, $\otimes$ is the Kronecker product, so that for
column vectors $a\in\bR^{m}$ and $b\in\bR^{n}$ the vector
$a\otimes b\in\bR^{mn}$ is $(a_1b^\top,\ldots,a_mb^\top)^\top$, and
$I_m\otimes b\in\bR^{mn\times m}$ is the block-diagonal matrix with $m$
diagonal blocks $b$; $\mathbf 1_m$ is the all-ones vector of $\bR^{m}$
and $e_l$ the $l$-th standard basis vector.

\noindent\textbf{Three one-hidden-layer modules.}  Fix $\bl\in J_N$
and write $u_l(\mx):=\iota_{q,N,\ell_l}(x_l)$, $1\le l\le d$, so that
$\omega_{N,\bl}=u_1u_2\cdots u_d$.  By \eqref{eq:bspline} and
\eqref{eq:bspline-scaled},
\begin{align}\label{eq:ul-units}
u_l(\mx)
=\sum_{i=0}^{q+1}c_i\,
\sigma_q\Bigl(\frac N2\,x_l+\frac N2-\ell_l-i\Bigr)
=\gamma_{\rm sp}^\top\sigma_q\bigl(\alpha_{\rm sp}\,x_l+\beta_{{\rm sp},l}\bigr),
\qquad \mx\in\bR^{d},
\end{align}
where $c_i:=(-1)^{i}\binom{q+1}{i}/q!$ and, with
$\mathbf i:=(0,1,\ldots,q+1)^\top$,
\begin{align*}
\alpha_{\rm sp}:=\frac N2\mathbf 1_{q+2},
\qquad
\beta_{{\rm sp},l}:=\Bigl(\frac N2-\ell_l\Bigr)\mathbf 1_{q+2}-\mathbf i,
\qquad
\gamma_{\rm sp}:=(c_0,c_1,\ldots,c_{q+1})^\top\in\bR^{q+2}.
\end{align*}
For distinct fixed $t_1,\ldots,t_q$, the shifted-power representation
of \citet[Section 2.1]{li2020powernet} gives, for $1\le r\le q$,
\begin{equation}\label{eq:monomial}
u^r=\sum_{i=1}^q\nu_i^{(r)}
\{\sigma_q(u+t_i)+(-1)^q\sigma_q(-u-t_i)\}+\nu_0^{(r)},
\qquad u\in\bR,
\end{equation}
where the coefficients depend only on $q,r$ and the fixed shifts.
Here $a^q=\sigma_q(a)+(-1)^q\sigma_q(-a)$.
Applying \eqref{eq:monomial} with $r=1,2$ and using
$uw=\{(u+w)^2-(u-w)^2\}/4$ yields the identity and multiplication
modules. With
$\mathbf t:=(t_1,\ldots,t_q)^\top$,
$\boldsymbol\nu^{(1)}:=(\nu^{(1)}_1,\ldots,\nu^{(1)}_q)^\top$ and
$\boldsymbol\nu^{(2)}:=(\nu^{(2)}_1,\ldots,\nu^{(2)}_q)^\top$, they
read
\begin{align}
u=\gamma_{\rm id}^\top\sigma_q\bigl(\alpha_{\rm id}\,u+\beta_{\rm id}\bigr)+\nu^{(1)}_0,
\qquad
uw=\gamma_{\rm prod}^\top\sigma_q\Bigl(A_{\rm prod}\binom{u}{w}+\beta_{\rm prod}\Bigr),
\qquad u,w\in\bR,
\label{eq:modules}
\end{align}
with the module vectors and matrices
\begin{align}
\alpha_{\rm id}&:=\mathbf 1_q\otimes\binom{1}{-1},
\qquad
\beta_{\rm id}:=\mathbf t\otimes\binom{1}{-1},
\qquad
\gamma_{\rm id}:=\boldsymbol\nu^{(1)}\otimes\binom{1}{(-1)^{q}},
\label{eq:id-module}\\
A_{\rm prod}&:=\mathbf 1_q\otimes
\begin{bmatrix}1&1\\-1&-1\\1&-1\\-1&1\end{bmatrix},
\qquad
\beta_{\rm prod}:=\mathbf t\otimes
\begin{bmatrix}1\\-1\\1\\-1\end{bmatrix},
\qquad
\gamma_{\rm prod}:=\frac{\boldsymbol\nu^{(2)}}{4}\otimes
\begin{bmatrix}1\\(-1)^{q}\\-1\\(-1)^{q+1}\end{bmatrix}.
\label{eq:prod-module}
\end{align}
Indeed, the $2q$ entries of $\sigma_q(\alpha_{\rm id}u+\beta_{\rm id})$
are $\sigma_q(u+t_i)$ and $\sigma_q(-u-t_i)$, and the $4q$ entries of
$\sigma_q(A_{\rm prod}(u,w)^\top+\beta_{\rm prod})$ are $\sigma_q(u+w+t_i)$,
$\sigma_q(-u-w-t_i)$, $\sigma_q(u-w+t_i)$ and $\sigma_q(-u+w-t_i)$,
$1\le i\le q$. Thus \eqref{eq:monomial} and the polarization identity
give \eqref{eq:modules}.  Here $\alpha_{\rm id},\beta_{\rm id},\gamma_{\rm id}\in\bR^{2q}$,
$A_{\rm prod}\in\bR^{4q\times2}$ and $\beta_{\rm prod},\gamma_{\rm prod}\in\bR^{4q}$
depend only on $q$ and the nodes $t_1,\ldots,t_q$.

\noindent\textbf{The first hidden layer.}  Let $a^{(j)}(\mx)\in\bR^{\varpi_j}$
denote the vector of activations of the $j$-th hidden layer.  The first
hidden layer has $\varpi_1=d(q+2)$ units, with
\begin{align}\label{eq:layer1-matrices}
W^{(\bl)}_0:=I_d\otimes\alpha_{\rm sp}
=\frac N2\left[
\begin{array}{cccc}
\mathbf 1_{q+2}&\mathbf 0&\cdots&\mathbf 0\\
\mathbf 0&\mathbf 1_{q+2}&\cdots&\mathbf 0\\
\vdots&\vdots&\ddots&\vdots\\
\mathbf 0&\mathbf 0&\cdots&\mathbf 1_{q+2}
\end{array}\right]\in\bR^{d(q+2)\times d},
\qquad
b^{(\bl)}_0:=\left[
\begin{array}{c}
\beta_{{\rm sp},1}\\ \beta_{{\rm sp},2}\\ \vdots\\ \beta_{{\rm sp},d}
\end{array}\right]\in\bR^{d(q+2)},
\end{align}
so that $a^{(1)}=\sigma_q(W^{(\bl)}_0\mx+b^{(\bl)}_0)$ consists of the
$d$ blocks $\sigma_q(\alpha_{\rm sp}x_l+\beta_{{\rm sp},l})$,
$1\le l\le d$.  By \eqref{eq:ul-units},
\begin{align}\label{eq:layer1-readout}
u_l=\bigl(\rho^{(1)}_l\bigr)^\top a^{(1)},
\qquad
\rho^{(1)}_l:=e_l\otimes\gamma_{\rm sp}\in\bR^{\varpi_1},
\qquad 1\le l\le d .
\end{align}
If $d=1$, the output layer $W^{(\bl)}_1:=c_{\bl}(\rho^{(1)}_1)^\top$,
$b^{(\bl)}_1:=0$ gives $c_{\bl}u_1=c_{\bl}\omega_{N,\bl}$ on $\bR$.

\noindent\textbf{The hidden layers $2\le j\le d$.}  Let $d\ge2$ and
write $P_j:=u_1u_2\cdots u_j$, so that $P_1=u_1$ and
$P_d=\omega_{N,\bl}$.  We construct layers $2,\ldots,d$ so that the
following holds for every $1\le j\le d$:
\begin{align}\label{eq:invariant}
P_j=\bigl(\pi^{(j)}\bigr)^\top a^{(j)}+\pi^{(j)}_0,
\qquad
u_r=\bigl(\rho^{(j)}_r\bigr)^\top a^{(j)}+\rho^{(j)}_{r,0},
\quad j+1\le r\le d,
\end{align}
for explicit vectors $\pi^{(j)},\rho^{(j)}_r\in\bR^{\varpi_j}$ and
scalars $\pi^{(j)}_0,\rho^{(j)}_{r,0}$.  For $j=1$,
\eqref{eq:invariant} is \eqref{eq:layer1-readout} with
$\pi^{(1)}:=\rho^{(1)}_1$, $\pi^{(1)}_0:=0$ and $\rho^{(1)}_{r,0}:=0$.
Let $2\le j\le d$ and suppose \eqref{eq:invariant} holds for $j-1$.
Layer $j$ consists of one multiplication module
\eqref{eq:prod-module} applied to $(P_{j-1},u_j)$, followed by $d-j$
identity modules \eqref{eq:id-module} applied to $u_{j+1},\ldots,u_d$;
substituting \eqref{eq:invariant} for $j-1$ into the arguments of the
modules gives the weight matrix and bias vector
\begin{align}\label{eq:layerj-matrices}
W^{(\bl)}_{j-1}:=\left[
\begin{array}{c}
A_{\rm prod}
\begin{bmatrix}
(\pi^{(j-1)})^\top\\ (\rho^{(j-1)}_j)^\top
\end{bmatrix}\\[2ex]
\alpha_{\rm id}\,(\rho^{(j-1)}_{j+1})^\top\\
\vdots\\
\alpha_{\rm id}\,(\rho^{(j-1)}_{d})^\top
\end{array}\right]\in\bR^{\varpi_j\times\varpi_{j-1}},
\qquad
b^{(\bl)}_{j-1}:=\left[
\begin{array}{c}
A_{\rm prod}
\begin{bmatrix}
\pi^{(j-1)}_0\\ \rho^{(j-1)}_{j,0}
\end{bmatrix}+\beta_{\rm prod}\\[2ex]
\alpha_{\rm id}\,\rho^{(j-1)}_{j+1,0}+\beta_{\rm id}\\
\vdots\\
\alpha_{\rm id}\,\rho^{(j-1)}_{d,0}+\beta_{\rm id}
\end{array}\right]\in\bR^{\varpi_j},
\end{align}
with $4q+2q(d-j)=2q(d-j+2)=\varpi_j$ rows; for $j=d$ the identity
blocks are absent and $W^{(\bl)}_{d-1}$, $b^{(\bl)}_{d-1}$ consist of
the multiplication block alone, with $4q=\varpi_d$ rows.  By
\eqref{eq:invariant} for $j-1$, the pre-activation
$W^{(\bl)}_{j-1}a^{(j-1)}+b^{(\bl)}_{j-1}$ has first block
$A_{\rm prod}(P_{j-1},u_j)^\top+\beta_{\rm prod}$ and, for $j+1\le r\le d$,
the block $\alpha_{\rm id}u_r+\beta_{\rm id}$ in the position of $u_r$;
hence $a^{(j)}=\sigma_q(W^{(\bl)}_{j-1}a^{(j-1)}+b^{(\bl)}_{j-1})$ and
the module identities \eqref{eq:modules} give, for every
$\mx\in\bR^{d}$,
\begin{align}
P_j=P_{j-1}u_j&=\bigl(\pi^{(j)}\bigr)^\top a^{(j)}+\pi^{(j)}_0,
&\pi^{(j)}&:=\begin{bmatrix}\gamma_{\rm prod}\\ \mathbf 0_{2q(d-j)}\end{bmatrix},
&\pi^{(j)}_0&:=0,
\label{eq:readout-update}\\
u_r&=\bigl(\rho^{(j)}_r\bigr)^\top a^{(j)}+\rho^{(j)}_{r,0},
&\rho^{(j)}_r&:=\begin{bmatrix}\mathbf 0_{4q}\\ e_{r-j}\otimes\gamma_{\rm id}\end{bmatrix},
&\rho^{(j)}_{r,0}&:=\nu^{(1)}_0,
\qquad j+1\le r\le d,
\notag
\end{align}
where $e_{r-j}\in\bR^{d-j}$ selects the identity block of $u_r$.  This is \eqref{eq:invariant} for $j$.  By induction,
\eqref{eq:invariant} holds for $j=d$, that is,
$\omega_{N,\bl}=P_d=\gamma_{\rm prod}^\top a^{(d)}$ on all of $\bR^{d}$.

\noindent\textbf{The output layer for $d\ge2$.}  With
$W^{(\bl)}_d:=c_{\bl}\gamma_{\rm prod}^\top\in\bR^{1\times\varpi_d}$ and
$b^{(\bl)}_d:=0$, the perceptron
\eqref{eq:repu-mlp} with the matrices
\eqref{eq:layer1-matrices}, \eqref{eq:layerj-matrices} and
$(W^{(\bl)}_d,b^{(\bl)}_d)$ has layer widths
$(d,\varpi_1,\ldots,\varpi_d,1)$ and computes
$c_{\bl}P_d=c_{\bl}\omega_{N,\bl}$ on all of $\bR^{d}$, since every
identity used (\eqref{eq:ul-units} and \eqref{eq:modules}) holds
for all real arguments. These matrices and vectors constitute a
parameter assignment of the fully connected block; zero entries do
not contribute to its nonzero size.

\noindent\textbf{Paralleling.} Stack the first-layer matrices, place
subsequent hidden-layer matrices on block diagonals, and concatenate
the scalar output rows, as in \citet[equation (2.7)]{li2020powernet}.
The resulting network computes
$\sum_{\bl\in J_N}c_{\bl}\omega_{N,\bl}=v$ on $\bR^d$, with output
bias $\sum_{\bl\in J_N}0=0$.

\noindent\textbf{Network parameters.}
Every block has the layer widths $(d,\varpi_1,\ldots,\varpi_d,1)$.
Stacking the input layers and placing subsequent layers on block
diagonals preserve the depth and add the widths. Each block has
$\sum_{i=0}^{d}\varpi_{i+1}(\varpi_i+1)$ weight and bias coordinates;
its scalar output bias is replaced by the shared output bias.
The parallel network retains the $d$ hidden layers of each block.
Consequently,
\begin{equation}\label{eq:stage2class}
\begin{aligned}
\cD&\lesssim\log n,\qquad
\cW=\max_{1\le i\le d}\sum_{\bl\in J_N}\varpi_i
=(N+q)^d\max_{1\le i\le d}\varpi_i,\\
\cS&\le\sum_{\bl\in J_N}
\left\{\sum_{i=0}^{d}\varpi_{i+1}(\varpi_i+1)-1\right\}+1
=(N+q)^d\left\{\sum_{i=0}^{d}\varpi_{i+1}(\varpi_i+1)-1\right\}+1.
\end{aligned}
\end{equation}
Since $q,d$ are fixed, these counts give
\begin{equation}\label{eq:stage2class-bounds}
\cW\lesssim N^d,\qquad\cS\lesssim N^d.
\end{equation}

\noindent\textbf{Parameter bound.}
For $\bl\in J_N$ and $0\le i\le q+1$, we have
$-q\le\ell_l+i\le N+q$. Thus \eqref{eq:layer1-matrices} gives
\[
\max_{a,b}|(W^{(\bl)}_0)_{ab}|=\frac N2,
\qquad
\max_a|(b^{(\bl)}_0)_a|
=\max_{\substack{1\le l\le d\\0\le i\le q+1}}
\left|\frac N2-\ell_l-i\right|
\le\frac N2+q.
\]
Choose $t_i=i$ in the identity and multiplication modules. Their
fixed coefficients satisfy
\[
\|\gamma_{\rm sp}\|_\infty
=\max_{0\le i\le q+1}\frac{\binom{q+1}{i}}{q!}\lesssim1,
\qquad
\|\gamma_{\rm id}\|_\infty+\|\gamma_{\rm prod}\|_\infty
+|\nu^{(1)}_0|\lesssim1.
\]
The vectors in \eqref{eq:layer1-readout} and
\eqref{eq:readout-update} copy these coefficients and add zeros;
moreover, $\pi^{(j)}_0=0$ and
$\rho^{(j)}_{r,0}\in\{0,\nu^{(1)}_0\}$.
Each multiplication row of \eqref{eq:layerj-matrices} is a signed
sum of $\pi^{(j-1)}$ and $\rho_j^{(j-1)}$, and each identity row
is a signed copy of $\rho_r^{(j-1)}$. Hence, for $2\le j\le d$,
\begin{align*}
\max_{a,b}|(W^{(\bl)}_{j-1})_{ab}|
&\le\|\pi^{(j-1)}\|_\infty
+\max_{j\le r\le d}\|\rho_r^{(j-1)}\|_\infty\lesssim1,\\
\max_a|(b^{(\bl)}_{j-1})_a|
&\le|\nu^{(1)}_0|+\max_{1\le i\le q}|t_i|
=|\nu^{(1)}_0|+q\lesssim1.
\end{align*}
For the output row, the constructions for $d=1$ and $d\ge2$ give
\[
\max_b|(W^{(\bl)}_d)_{1b}|
\le|c_{\bl}|\max\{\|\gamma_{\rm sp}\|_\infty,
\|\gamma_{\rm prod}\|_\infty\}
\lesssim|c_{\bl}|,
\qquad b^{(\bl)}_d=0.
\]
Paralleling stacks the first-layer matrices, places the hidden
matrices on block diagonals, and concatenates the output rows.
It therefore preserves the maximum absolute entry. Lemma
\ref{lem:bspline-coefficients} gives
\[
\max_{\bl\in J_N}|c_{\bl}|
\lesssim\|v\|_{L^\infty([-1,1]^d)}\le2B.
\]
The layerwise bounds therefore allow a common parameter budget
satisfying
\[
\|\theta_v\|_\infty\le\cB_{\theta,f}
\lesssim N+2B\lesssim N,
\]
which completes the proof of \eqref{eq:spline-parameter-bound}.
\end{proof}

\subsection{Spline approximation and projection estimates}\label{sec:approx}

We use the quasi-interpolant and simultaneous approximation estimates
of \citet{schumaker2007spline}, together with the projection theorem
of \citet{shadrin2001projector}. The finite point-value
quasi-interpolant takes values in the present spline sieve. Its
tensor-product estimates pass directly to the Lebesgue orthogonal
projection through its range inclusion, the uniform projection bound,
and the spline inverse inequalities. We give the parameter
specialization and tensor-product arguments needed by Lemma
\ref{thm:comparator-gr}.
Throughout this subsection, $h_N=2/N$, the knots and cells are those
of \eqref{eq:cells}, and all unweighted $L^2$ norms are with respect
to Lebesgue measure. The Taylor estimate below is also used in the
lower-bound construction. Write $\mx^{(l\leftarrow u)}=(x_1,\ldots,x_{l-1},u,x_{l+1},\ldots,x_d)$
for coordinate substitution.

\begin{lemma}\label{lem:taylor}
Let $\cX\subseteq\bR^{d}$ be convex, let $m\in\bN_0$,
$\alpha\in(0,1]$ and $M\ge0$, and let $g:\cX\to\bR$ have continuous
partial derivatives through order $m$ on $\cX$ with
\[
\bigl|\partial^{\bgam}g(\mx)-\partial^{\bgam}g(\mx')\bigr|
\le M\|\mx-\mx'\|_2^{\alpha}
\qquad\text{for all }|\bgam|_1=m\text{ and all }\mx,\mx'\in\cX .
\]
For $\mx'\in\cX$ let
$T^{m}_{\mx'}g(\mx):=\sum_{|\boldsymbol\delta|_1\le m}
\frac{\partial^{\boldsymbol\delta}g(\mx')}{\boldsymbol\delta!}
(\mx-\mx')^{\boldsymbol\delta}$ be the Taylor polynomial of order $m$
of $g$ at $\mx'$.  Then for every multi-index $\bgam$ with
$|\bgam|_1\le m$ and every $\mx\in\cX$,
\begin{equation}\label{eq:taylor}
\bigl|\partial^{\bgam}\bigl(g-T^{m}_{\mx'}g\bigr)(\mx)\bigr|
\le\frac{d^{\,m-|\bgam|_1}}{(m-|\bgam|_1)!}\,M\,
\|\mx-\mx'\|_2^{\,m+\alpha-|\bgam|_1} .
\end{equation}
\end{lemma}

\begin{proof}
Fix $\bgam$ with $|\bgam|_1\le m$ and put $r:=m-|\bgam|_1\ge0$.

\noindent\textbf{Differentiating the Taylor polynomial.}
For a monomial, $\partial^{\bgam}\bigl[(\mx-\mx')^{\boldsymbol\delta}/\boldsymbol\delta!\bigr]
=(\mx-\mx')^{\boldsymbol\delta-\bgam}/(\boldsymbol\delta-\bgam)!$ if
$\boldsymbol\delta\ge\bgam$ componentwise and $=0$ otherwise.
Substituting $\boldsymbol\delta=\bgam+\boldsymbol\delta'$ in the
surviving terms, for which $|\boldsymbol\delta'|_1=|\boldsymbol\delta|_1-|\bgam|_1\le r$,
\begin{align}\label{eq:taylor-diff}
\partial^{\bgam}T^{m}_{\mx'}g(\mx)
&=\sum_{|\boldsymbol\delta|_1\le m,\ \boldsymbol\delta\ge\bgam}
\frac{\partial^{\boldsymbol\delta}g(\mx')}{(\boldsymbol\delta-\bgam)!}
(\mx-\mx')^{\boldsymbol\delta-\bgam}
=\sum_{|\boldsymbol\delta'|_1\le r}
\frac{\partial^{\bgam+\boldsymbol\delta'}g(\mx')}{\boldsymbol\delta'!}
(\mx-\mx')^{\boldsymbol\delta'}
=T^{r}_{\mx'}\bigl(\partial^{\bgam}g\bigr)(\mx),
\end{align}
the Taylor polynomial of order $r$ of $\partial^{\bgam}g$ at $\mx'$.

\noindent\textbf{The case $r=0$.}  Then $|\bgam|_1=m$,
$T^{0}_{\mx'}(\partial^{\bgam}g)\equiv\partial^{\bgam}g(\mx')$, and
\eqref{eq:taylor-diff} and the hypothesis give
\begin{align*}
\bigl|\partial^{\bgam}\bigl(g-T^{m}_{\mx'}g\bigr)(\mx)\bigr|
&=\bigl|\partial^{\bgam}g(\mx)-\partial^{\bgam}g(\mx')\bigr|
\le M\|\mx-\mx'\|_2^{\alpha}
=\frac{d^{\,0}}{0!}\,M\,\|\mx-\mx'\|_2^{\,m+\alpha-|\bgam|_1},
\end{align*}
which is \eqref{eq:taylor}.

\noindent\textbf{The case $r\ge1$.}  Since $\cX$ is convex, the
segment $\{\mx'+u(\mx-\mx'):u\in[0,1]\}$ lies in $\cX$, and the
function $\phi(u):=\partial^{\bgam}g(\mx'+u(\mx-\mx'))$ has continuous
derivatives through order $r$ on $[0,1]$.  Taylor's theorem with
integral remainder for $\phi$ at $u=0$, evaluated at $u=1$ and
expanded by the multinomial theorem, gives
\begin{align*}
\partial^{\bgam}g(\mx)-T^{r}_{\mx'}\bigl(\partial^{\bgam}g\bigr)(\mx)
&=\sum_{|\boldsymbol\delta|_1=r}
\frac{r}{\boldsymbol\delta!}(\mx-\mx')^{\boldsymbol\delta}
\int_0^1(1-u)^{r-1}\Bigl\{
\partial^{\bgam+\boldsymbol\delta}g\bigl(\mx'+u(\mx-\mx')\bigr)
-\partial^{\bgam+\boldsymbol\delta}g(\mx')\Bigr\}\,\mathrm{d}u ,
\end{align*}
Here the order-$r$ terms are included in $T^r_{\mx'}$ because
\[
\int_0^1r(1-u)^{r-1}\,\mathrm du=1.
\]
Hence, by \eqref{eq:taylor-diff},
\begin{align*}
\bigl|\partial^{\bgam}\bigl(g-T^{m}_{\mx'}g\bigr)(\mx)\bigr|
&=\Bigl|\partial^{\bgam}g(\mx)-T^{r}_{\mx'}\bigl(\partial^{\bgam}g\bigr)(\mx)\Bigr|
\\
&\le\sum_{|\boldsymbol\delta|_1=r}
\frac{r}{\boldsymbol\delta!}\,\bigl|(\mx-\mx')^{\boldsymbol\delta}\bigr|
\int_0^1(1-u)^{r-1}
\Bigl|\partial^{\bgam+\boldsymbol\delta}g\bigl(\mx'+u(\mx-\mx')\bigr)
-\partial^{\bgam+\boldsymbol\delta}g(\mx')\Bigr|\,\mathrm{d}u
\\
&\le\sum_{|\boldsymbol\delta|_1=r}
\frac{r}{\boldsymbol\delta!}\,\|\mx-\mx'\|_2^{r}
\int_0^1(1-u)^{r-1}\,M\,\bigl(u\|\mx-\mx'\|_2\bigr)^{\alpha}
\,\mathrm{d}u
\\
&=\Bigl(\sum_{|\boldsymbol\delta|_1=r}\frac{1}{\boldsymbol\delta!}\Bigr)
M\,\|\mx-\mx'\|_2^{\,r+\alpha}
\int_0^1r(1-u)^{r-1}u^{\alpha}\,\mathrm{d}u
\\
&\le\Bigl(\sum_{|\boldsymbol\delta|_1=r}\frac{1}{\boldsymbol\delta!}\Bigr)
M\,\|\mx-\mx'\|_2^{\,r+\alpha}
=\frac{d^{\,r}}{r!}\,M\,\|\mx-\mx'\|_2^{\,m+\alpha-|\bgam|_1},
\end{align*}
where the first inequality is the triangle inequality, the second uses
$|(\mx-\mx')^{\boldsymbol\delta}|\le\|\mx-\mx'\|_2^{|\boldsymbol\delta|_1}$
and the H\"older hypothesis at order $|\bgam+\boldsymbol\delta|_1=m$
for the two points $\mx'+u(\mx-\mx')$ and $\mx'$ of $\cX$, at
distance $u\|\mx-\mx'\|_2$, the third uses $u^{\alpha}\le1$ and
$\int_0^1r(1-u)^{r-1}\,\mathrm{d}u=1$, and the last equality is the
multinomial identity $\sum_{|\boldsymbol\delta|_1=r}1/\boldsymbol\delta!=d^{\,r}/r!$
together with $r+\alpha=m+\alpha-|\bgam|_1$.
\end{proof}

\begin{lemma}\label{lem:inverse}
There is $c_{\rm inv}\ge1$ such that, on any cell $I=I_{N,\bj}$, every tensor polynomial of coordinatewise
degree at most $q$ satisfies
\begin{equation}\label{eq:inverse}
\|\partial_l v\|_{L^\infty(I)}\le c_{\rm inv}N\|v\|_{L^\infty(I)},
\qquad
\|\partial_l v\|_{L^2(I)}\le c_{\rm inv}N\|v\|_{L^2(I)}.
\end{equation}
For $p\in\{2,\infty\}$, $v\in\cV_N$, and $0\le r\le q-1$,
\begin{equation}\label{eq:inverse-global}
\|\partial_l^rv\|_{L^p([-1,1]^d)}
\le(c_{\rm inv}N)^r\|v\|_{L^p([-1,1]^d)}.
\end{equation}
For a multi-index $\bgam$ with $|\bgam|_1\le q-1$ the corresponding
supremum bound is
\[
\|\partial^{\bgam}v\|_\infty\le(c_{\rm inv}N)^{|\bgam|_1}\|v\|_\infty.
\]
\end{lemma}

\begin{proof}
By \citet[Theorem~3.3, inequalities (3.2)--(3.3), p.~85]{schumaker2007spline},
with polynomial order $q+1$, a polynomial $w$ of degree at most $q$
on an interval $J$ of length $h_N$ satisfies
\begin{align*}
\|w'\|_{L^\infty(J)}
&\le 2(q+2)^2h_N^{-1}\|w\|_{L^\infty(J)},\\
\|w\|_{L^t(J)}
&\le\{6(q+2)^2h_N^{-1}\}^{1/2-1/t}\|w\|_{L^2(J)},
\qquad 2<t<\infty.
\end{align*}
To pass to the endpoint, continuity of $w$ on $J$ gives, for every
$\varepsilon\in(0,\|w\|_{L^\infty(J)})$, a set
$E_\varepsilon=\{x\in J:|w(x)|>\|w\|_{L^\infty(J)}-\varepsilon\}$
of positive measure. Hence
\begin{align*}
|E_\varepsilon|^{1/t}
(\|w\|_{L^\infty(J)}-\varepsilon)
&\le\|w\|_{L^t(J)}
\le h_N^{1/t}\|w\|_{L^\infty(J)},\\
\|w\|_{L^\infty(J)}-\varepsilon
&\le\liminf_{t\to\infty}\|w\|_{L^t(J)}
\le\limsup_{t\to\infty}\|w\|_{L^t(J)}
\le\|w\|_{L^\infty(J)}.
\end{align*}
Letting $\varepsilon\downarrow0$ proves convergence of these norms;
for $w=0$ it is immediate. The endpoint estimate and the derivative
bound therefore imply
\[
\|w\|_{L^\infty(J)}\lesssim h_N^{-1/2}\|w\|_{L^2(J)},\qquad
\|w'\|_{L^2(J)}
\le h_N^{1/2}\|w'\|_{L^\infty(J)}
\lesssim h_N^{-1/2}\|w\|_{L^\infty(J)}
\lesssim h_N^{-1}\|w\|_{L^2(J)}.
\]

Write $I=\prod_{j=1}^d I_{N,i_j}^1$ and
$I_{-l}=\prod_{j\ne l}I_{N,i_j}^1$. For fixed $\mx_{-l}\in I_{-l}$,
the polynomial section $u\mapsto v(\mx^{(l\leftarrow u)})$ has
degree at most $q$. Applying the univariate bounds and using Fubini,
\begin{align*}
\|\partial_lv\|_{L^\infty(I)}
&=\sup_{\mx_{-l}\in I_{-l}}
\sup_{u\in I_{N,i_l}^1}|\partial_lv(\mx^{(l\leftarrow u)})|\\
&\lesssim h_N^{-1}\sup_{\mx_{-l}\in I_{-l}}
\sup_{u\in I_{N,i_l}^1}|v(\mx^{(l\leftarrow u)})|\\
&=h_N^{-1}\|v\|_{L^\infty(I)},\\
\|\partial_lv\|_{L^2(I)}^2
&=\int_{I_{-l}}\int_{I_{N,i_l}^1}
|\partial_lv(\mx^{(l\leftarrow u)})|^2
\,\mathrm du\,\mathrm d\mx_{-l}\\
&\lesssim h_N^{-2}
\int_{I_{-l}}\int_{I_{N,i_l}^1}
|v(\mx^{(l\leftarrow u)})|^2
\,\mathrm du\,\mathrm d\mx_{-l}\\
&=h_N^{-2}\|v\|_{L^2(I)}^2.
\end{align*}
Since $h_N^{-1}=N/2$, these prove \eqref{eq:inverse}.

Every derivative of a cellwise tensor polynomial is again such a
polynomial. For $r\ge1$, induction on $r$ therefore gives
\begin{align*}
\|\partial_l^rv\|_{L^p(I)}
&=\|\partial_l(\partial_l^{r-1}v)\|_{L^p(I)}\\
&\le c_{\rm inv}N\|\partial_l^{r-1}v\|_{L^p(I)}\\
&\le(c_{\rm inv}N)^r\|v\|_{L^p(I)},
\qquad p\in\{2,\infty\}.
\end{align*}
The induction starts at $r=0$, when the two sides are equal. For
$v\in\cV_N$, continuity through order $q-1$ and disjoint cell
interiors then yield
\begin{align*}
\|\partial_l^rv\|_\infty
&=\max_{\bj}\|\partial_l^rv\|_{L^\infty(I_{N,\bj})}\\
&\le(c_{\rm inv}N)^r
\max_{\bj}\|v\|_{L^\infty(I_{N,\bj})}
=(c_{\rm inv}N)^r\|v\|_\infty,\\
\|\partial_l^rv\|_{L^2(\mathrm d\mx)}^2
&=\sum_{\bj\in\{0,\ldots,N-1\}^d}\|\partial_l^rv\|_{L^2(I_{N,\bj})}^2\\
&\le(c_{\rm inv}N)^{2r}\sum_{\bj\in\{0,\ldots,N-1\}^d}\|v\|_{L^2(I_{N,\bj})}^2\\
&=(c_{\rm inv}N)^{2r}\|v\|_{L^2(\mathrm d\mx)}^2.
\end{align*}
For a multi-index $\bgam\ne0$, choose $l$ with $\gamma_l\ge1$.
Induction on $|\bgam|_1$ gives on each cell
\begin{align*}
\|\partial^{\bgam}v\|_{L^\infty(I)}
&=\|\partial_l(\partial^{\bgam-e_l}v)\|_{L^\infty(I)}\\
&\le c_{\rm inv}N\|\partial^{\bgam-e_l}v\|_{L^\infty(I)}\\
&\le(c_{\rm inv}N)^{|\bgam|_1}\|v\|_{L^\infty(I)}.
\end{align*}
Taking the maximum over cells proves the last assertion.
\end{proof}

\begin{lemma}\label{lem:qi}
There is a linear operator $A_N^1:C([-1,1])\to\cV_N^1$ such that
\[
A_N^1p=p\quad(p\in\Pi_q),\qquad
\|A_N^1u\|_\infty\lesssim\|u\|_\infty.
\]
It has a finite point-value representation
\begin{equation}\label{eq:qi-point}
A_N^1u(x)=\sum_{\nu=1}^{M_N}\psi_{N,\nu}(x)u(\xi_{N,\nu}),
\qquad \xi_{N,\nu}\in[-1,1],\quad \psi_{N,\nu}\in\cV_N^1.
\end{equation}
For $g\in C([-1,1]^d)$, let $A_N^{(l)}$ act as $A_N^1$ in
coordinate $l$, and put
\[
A_N:=\prod_{l=1}^d A_N^{(l)},\qquad
A_N^{(-l)}:=\prod_{j\ne l}A_N^{(j)}.
\]
The coordinate operators commute and satisfy
\[
\|A_N^{(l)}g\|_\infty\lesssim\|g\|_\infty,
\qquad A_Ng\in\cV_N,
\qquad \|A_Ng\|_\infty\lesssim\|g\|_\infty.
\]
Empty products denote the identity.
\end{lemma}

\begin{proof}
Apply \citet[Theorems~6.18 and 6.22, pp.~224--228]{schumaker2007spline}
with order $m=q+1$ and partition
$\Delta_N=\{t_{N,i}:0\le i\le N\}$ of $[-1,1]$.
Theorem~6.18 gives a linear quasi-interpolant whose image is contained in the
order-$m$ spline space on a thinned partition
$\Delta_N^*\subseteq\Delta_N$. A spline on $\Delta_N^*$ is a
degree-$q$, $C^{q-1}$ spline on $\Delta_N$: on each additional knot
the adjacent polynomial pieces are restrictions of the same
polynomial. Lemma \ref{lem:bspline-calc} therefore identifies the
image as a subspace of $\cV_N^1$. The polynomial reproduction in
that theorem is reproduction of degree at most $m-1=q$, and
Theorem~6.22 gives
\[
\|A_N^1u\|_\infty\lesssim\|u\|_\infty.
\]
The functionals in the construction of Theorem~6.18 are finite
linear combinations of divided differences at distinct points in
$[-1,1]$. Each divided difference is a finite linear combination
of evaluations at those points. Collecting the finitely many
evaluations gives \eqref{eq:qi-point}.

For $l\ne r$, \eqref{eq:qi-point} yields
\begin{align*}
A_N^{(l)}A_N^{(r)}g(\mx)
&=\sum_{\nu=1}^{M_N}\sum_{\kappa=1}^{M_N}
\psi_{N,\nu}(x_l)\psi_{N,\kappa}(x_r)
g(\mx^{(l\leftarrow\xi_{N,\nu},\,r\leftarrow\xi_{N,\kappa})})\\
&=\sum_{\kappa=1}^{M_N}\sum_{\nu=1}^{M_N}
\psi_{N,\kappa}(x_r)\psi_{N,\nu}(x_l)
g(\mx^{(l\leftarrow\xi_{N,\nu},\,r\leftarrow\xi_{N,\kappa})})\\
&=A_N^{(r)}A_N^{(l)}g(\mx).
\end{align*}
The univariate stability bound applies uniformly to every continuous
section $u\mapsto g(\mx^{(l\leftarrow u)})$. Taking the supremum over the other coordinates
and then iterating over $l$ gives
\[
\|A_N^{(l)}g\|_\infty\lesssim\|g\|_\infty,
\qquad \|A_Ng\|_\infty\lesssim\|g\|_\infty.
\]
Expanding the finite point-value representations in all coordinates gives
\begin{align*}
A_Ng(\mx)
&=\sum_{\nu_1=1}^{M_N}\cdots\sum_{\nu_d=1}^{M_N}
g(\xi_{N,\nu_1},\ldots,\xi_{N,\nu_d})
\prod_{l=1}^d\psi_{N,\nu_l}(x_l).
\end{align*}
By Lemma \ref{lem:bspline-calc}(iii), each
$\psi_{N,\nu}\in\cV_N^1$ has an expansion
\[
\psi_{N,\nu}(x)=\sum_{j\in J_N^1}b_{N,\nu,j}\iota_{q,N,j}(x),
\qquad b_{N,\nu,j}\in\bR.
\]
For any $\nu_1,\ldots,\nu_d$, the definition of the tensor-product
basis in \eqref{eq:tensor-bspline} therefore yields
\begin{align*}
\prod_{l=1}^d\psi_{N,\nu_l}(x_l)
&=\prod_{l=1}^d\left\{
\sum_{j\in J_N^1}b_{N,\nu_l,j}\iota_{q,N,j}(x_l)\right\}\\
&=\sum_{\bl\in J_N}
\left(\prod_{l=1}^db_{N,\nu_l,\ell_l}\right)
\prod_{l=1}^d\iota_{q,N,\ell_l}(x_l)\\
&=\sum_{\bl\in J_N}
\left(\prod_{l=1}^db_{N,\nu_l,\ell_l}\right)
\omega_{N,\bl}(\mx)
\in\cV_N.
\end{align*}
Thus every product in the finite expansion of $A_Ng$ belongs to
$\cV_N$, and linearity of that space implies $A_Ng\in\cV_N$.
For $d=1$ the coordinate and tensor assertions are the univariate
ones.
\end{proof}

\begin{lemma}\label{lem:qi-err}
Let $0\le s\le q$, $0<\alpha\le1$, and
$g\in C([-1,1]^d)$. Suppose that its directional derivatives in
coordinate $l$ through order $s$ are continuous and that
\[
|\partial_l^sg(\mx)-\partial_l^sg(\mx')|
\le M|x_l-x_l'|^\alpha
\]
whenever $\mx$ and $\mx'$ differ only in coordinate $l$. Then
\[
\|g-A_N^{(l)}g\|_\infty\lesssim MN^{-(s+\alpha)}.
\]
If $s\ge1$, then
\[
\|\partial_l(g-A_N^{(l)}g)\|_\infty
\lesssim MN^{1-s-\alpha}.
\]
If $s+1\le q-1$, then
\begin{equation}\label{eq:qi-high}
\|\partial_l^{s+1}A_N^{(l)}g\|_\infty
\lesssim MN^{1-\alpha}.
\end{equation}
\end{lemma}

\begin{proof}
Fix the other coordinates and let $\varphi(u)=g(\mx^{(l\leftarrow u)})$.
By
\citet[Corollary~6.21, inequality (6.46), pp.~227--228]{schumaker2007spline},
with order $m=q+1$, smoothness index $\sigma=s+1$, and mesh width
$h_N=2/N$, there is $C_q\ge1$ such that
\begin{align*}
\|D^r(\varphi-A_N^1\varphi)\|_\infty
&\le C_qh_N^{s-r}\omega_{q+1-s}(D^s\varphi;h_N)_\infty,
\qquad r\in\{0,1\},\quad r\le s,\\
\|D^{s+1}A_N^1\varphi\|_\infty
&\le C_qh_N^{-1}\omega_1(D^s\varphi;h_N)_\infty,
\qquad s+1\le q-1.
\end{align*}
The first estimate uses $\sigma-1=s$ and
$m-\sigma+1=q+1-s$; the second uses derivative order $\sigma=s+1$.
All derivatives displayed here are classical, since their orders
on the spline are at most $q-1$.

For an integer $a\ge1$ and a real step $u$, set
$J_{a,u}:=\{x:x+\nu u\in[-1,1],\ 0\le\nu\le a\}$ and
$\Delta_u(D^s\varphi)(x):=D^s\varphi(x+u)-D^s\varphi(x)$. The finite-difference identity and
the directional H\"older condition imply
\begin{align*}
\Delta_u^a(D^s\varphi)(x)
&=\sum_{\nu=0}^{a-1}(-1)^{a-1-\nu}\binom{a-1}{\nu}
\{D^s\varphi(x+(\nu+1)u)-D^s\varphi(x+\nu u)\},\\
|\Delta_u^a(D^s\varphi)(x)|
&\le\sum_{\nu=0}^{a-1}\binom{a-1}{\nu}
|D^s\varphi(x+(\nu+1)u)-D^s\varphi(x+\nu u)|\\
&\le M|u|^\alpha\sum_{\nu=0}^{a-1}\binom{a-1}{\nu}
=2^{a-1}M|u|^\alpha,\\
\omega_a(D^s\varphi;h_N)_\infty
&=\sup_{|u|\le h_N}\sup_{x\in J_{a,u}}|\Delta_u^a(D^s\varphi)(x)|
\le2^{a-1}Mh_N^\alpha.
\end{align*}
Using $h_N=2/N$, the cited bounds therefore yield
\begin{align*}
\|D^r(\varphi-A_N^1\varphi)\|_\infty
&\lesssim MN^{r-s-\alpha},
&&r\in\{0,1\},\quad r\le s,\\
\|D^{s+1}A_N^1\varphi\|_\infty
&\lesssim MN^{1-\alpha},
&&s+1\le q-1.
\end{align*}
These bounds are uniform over $\mx_{-l}$, $0<\alpha\le1$, and the
finite set $0\le s\le q$. Taking the supremum over the remaining
coordinates proves all three directional assertions.
\end{proof}

\begin{lemma}\label{lem:jackson}
For every
$g\in\cH^{\beta'}([-1,1]^d,B')$, $\beta'>0$, one has
\[
A_Ng\in\cV_N,
\qquad
\|g-A_Ng\|_\infty\lesssim B'N^{-\min\{\beta',q+1\}}.
\]
\end{lemma}

\begin{proof}
We first check the directional H\"older hypotheses. If
$\beta'\le q+1$, set $s=\lceil\beta'\rceil-1$ and
$\alpha=\beta'-s\in(0,1]$. For $0\le r\le s$ and any fixed
$\mx_{-l}$,
\begin{align*}
\frac{\mathrm d^r}{\mathrm du^r}g(\mx^{(l\leftarrow u)})
&=\partial_l^rg(\mx^{(l\leftarrow u)}),\\
|\partial_l^sg(\mx^{(l\leftarrow u)})-\partial_l^sg(\mx^{(l\leftarrow v)})|
&\le B'\|\mx^{(l\leftarrow u)}-\mx^{(l\leftarrow v)}\|_2^\alpha\\
&=B'|u-v|^\alpha,
\qquad s+\alpha=\beta'.
\end{align*}
If $\beta'>q+1$, the H\"older ball gives continuous directional
derivatives through order $q+1$ with
$\|\partial_l^{q+1}g\|_\infty\le B'$. Set $s=q$ and $\alpha=1$.
The fundamental theorem of calculus gives
\begin{align*}
\partial_l^qg(\mx^{(l\leftarrow u)})-\partial_l^qg(\mx^{(l\leftarrow v)})
&=\int_v^u\partial_l^{q+1}g(\mx^{(l\leftarrow w)})\,\mathrm dw,\\
|\partial_l^qg(\mx^{(l\leftarrow u)})-\partial_l^qg(\mx^{(l\leftarrow v)})|
&\le\int_{\min\{u,v\}}^{\max\{u,v\}}
|\partial_l^{q+1}g(\mx^{(l\leftarrow w)})|\,\mathrm dw\\
&\le B'|u-v|,
\qquad s+\alpha=q+1.
\end{align*}
Thus in both cases Lemma \ref{lem:qi-err} gives
\[
\|g-A_N^{(l)}g\|_\infty
\lesssim B'N^{-\min\{\beta',q+1\}}.
\]
The telescoping identity, with empty products interpreted as the
identity, is
\begin{equation}\label{eq:qi-telescope}
g-A_Ng
=\sum_{l=1}^dA_N^{(1)}\cdots A_N^{(l-1)}
(g-A_N^{(l)}g).
\end{equation}
The coordinate stability of Lemma \ref{lem:qi}, applied to each
summand, gives
\[
\|g-A_Ng\|_\infty\lesssim
\sum_{l=1}^d\|g-A_N^{(l)}g\|_\infty
\lesssim B'N^{-\min\{\beta',q+1\}}.
\]
The range inclusion follows from the finite tensor-product
representation in Lemma \ref{lem:qi}.
\end{proof}

\begin{lemma}\label{lem:projection-sup}
The Lebesgue orthogonal projector $\cQ_N$ onto $\cV_N$ satisfies
\[
\|\cQ_Ng\|_\infty\lesssim\|g\|_\infty.
\]
For $v\in\cV_N$,
\[
\|\cQ_Ng-v\|_\infty\lesssim\|g-v\|_\infty,
\qquad
\|g-\cQ_Ng\|_\infty\lesssim\|g-v\|_\infty.
\]
\end{lemma}

\begin{proof}
Lemma \ref{lem:bspline-calc} identifies $\cV_N^1$ with the full
spline space of order $q+1$, simple interior knots, and no boundary
conditions. Thus \citet[Theorem~I, p.~61]{shadrin2001projector}
applies to its Lebesgue orthogonal projector $\cQ_N^1$ and gives
\[
\sup_N\|\cQ_N^1\|_{L^\infty(-1,1)\to L^\infty(-1,1)}
\lesssim1.
\]
We derive the tensor conclusion for the same Lebesgue inner product.
Choose an orthonormal basis $e_{N,1},\ldots,e_{N,N+q}$ of
$\cV_N^1$ and put
$E_{N,\boldsymbol r}(\mx)=\prod_{l=1}^de_{N,r_l}(x_l)$ for
$\boldsymbol r\in\{1,\ldots,N+q\}^d$. Fubini and univariate
orthonormality give
\begin{align*}
\langle E_{N,\boldsymbol r},E_{N,\boldsymbol r'}\rangle
&=\int_{[-1,1]^d}\prod_{l=1}^d
 e_{N,r_l}(x_l)e_{N,r_l'}(x_l)\,\mathrm d\mx\\
&=\prod_{l=1}^d\int_{-1}^1
 e_{N,r_l}(u)e_{N,r_l'}(u)\,\mathrm du\\
&=\prod_{l=1}^d\delta_{r_lr_l'}
=\delta_{\boldsymbol r\boldsymbol r'}.
\end{align*}
There are $(N+q)^d$ such functions, they belong to $\cV_N$, and
Lemma \ref{lem:bspline-calc}(iv) gives that same dimension.
They therefore form an orthonormal basis of $\cV_N$.
For each coordinate define
\[
\cQ_N^{(l)}g(\mx)
=\sum_{r=1}^{N+q}e_{N,r}(x_l)
\int_{-1}^1e_{N,r}(u)g(\mx^{(l\leftarrow u)})\,\mathrm du.
\]
Expanding these finite sums and using Fubini gives
\begin{align*}
\cQ_N^{(1)}\cdots\cQ_N^{(d)}g(\mx)
&=\sum_{\boldsymbol r\in\{1,\ldots,N+q\}^d}
\left\{\int_{[-1,1]^d}g(\mathbf u)
\prod_{l=1}^de_{N,r_l}(u_l)\,\mathrm d\mathbf u\right\}
\prod_{l=1}^de_{N,r_l}(x_l)\\
&=\sum_{\boldsymbol r\in\{1,\ldots,N+q\}^d}
\langle g,E_{N,\boldsymbol r}\rangle E_{N,\boldsymbol r}(\mx)\\
&=\cQ_Ng(\mx).
\end{align*}
This identifies the product with the projector for the unweighted
Lebesgue inner product used in the link conditions. The univariate
bound applies on almost every section, so
\[
\|\cQ_N^{(l)}g\|_\infty\lesssim\|g\|_\infty,
\qquad
\|\cQ_Ng\|_\infty
=\|\cQ_N^{(1)}\cdots\cQ_N^{(d)}g\|_\infty
\lesssim\|g\|_\infty.
\]
For $v\in\cV_N$, use $\cQ_Nv=v$ to obtain
\[
\|\cQ_Ng-v\|_\infty
=\|\cQ_N(g-v)\|_\infty\lesssim\|g-v\|_\infty;
\]
the remaining assertion follows by the triangle inequality.
\end{proof}

Under Assumption \ref{ass:x}, the penalty in \eqref{eq:sobolev}
controls the pure derivatives through
\begin{equation}\label{eq:kbeta}
\left\{\sum_{j=1}^d
\|\partial_j^{k_\beta}g\|_{L^2(\mathrm d\mx)}\right\}^2
\le d\sum_{j=1}^d
\|\partial_j^{k_\beta}g\|_{L^2(\mathrm d\mx)}^2
\le\frac{d}{\alpha C_x}\cR(g).
\end{equation}

\begin{lemma}
\label{lem:tail}
Let $k\in\{2,\ldots,q+1\}$, $N\in\bN$, and
$g\in C^k([-1,1]^d)$. The Lebesgue orthogonal projection $\cQ_N$ satisfies
\begin{equation}\label{eq:tail-L2}
\|g-\cQ_Ng\|_{L^2(\mathrm d\mx)}
\le N^{-k}\sum_{j=1}^d\|\partial_j^kg\|_{L^2(\mathrm d\mx)}.
\end{equation}

\end{lemma}

\begin{proof}
We apply \citet[Theorem~6, Corollary~5 and Example~13]{sande2020explicit}.
In their notation, take the interval $[-1,1]$ in every coordinate,
degree $p_j=q$, maximal smoothness $q-1$, and break points
$\Xi_j=\{t_{N,i}:0\le i\le N\}$. Lemma
\ref{lem:bspline-calc} identifies each of their univariate spaces
with $\cV_N^1$. Hence their tensor-product orthogonal projector
is precisely $\cQ_N$, with coordinate mesh widths
\[
h_j=\max_{0\le i<N}(t_{N,i+1}-t_{N,i})=2/N,
\qquad j=1,\ldots,d.
\]
The regularity index $r=k$ is admissible because $q\ge k-1$ and
$g\in C^k([-1,1]^d)$. In particular, for every
$|\bgam|_1\le k$,
\[
\int_{[-1,1]^d}|\partial^{\bgam}g(\mx)|^2\,\mathrm d\mx
\le2^d\|\partial^{\bgam}g\|_\infty^2<\infty,
\]
so $g\in H^k((-1,1)^d)$, as required by the cited result.
Its pure-directional estimate specializes to
\[
\|g-\cQ_Ng\|_{L^2(\mathrm d\mx)}
\le\sum_{j=1}^d\left(\frac{2}{\pi N}\right)^k
\|\partial_j^kg\|_{L^2(\mathrm d\mx)}
\le N^{-k}\sum_{j=1}^d\|\partial_j^kg\|_{L^2(\mathrm d\mx)},
\]
which proves \eqref{eq:tail-L2}.
\end{proof}

\begin{lemma}
\label{lem:grad-interpolation}
Let $k\in\{2,\ldots,q+1\}$ and $g\in C^k([-1,1]^d)$.  Then
\begin{equation}\label{eq:grad-interpolation}
\|\nabla g\|_{L^2(\mathrm d\mx)}^2
\lesssim\left[
\|g\|_{L^2(\mathrm d\mx)}^{2-2/k}
\left\{\sum_{j=1}^d
\|\partial_j^kg\|_{L^2(\mathrm d\mx)}^2\right\}^{1/k}
+\|g\|_{L^2(\mathrm d\mx)}^2\right].
\end{equation}
Consequently, for every $N\in\bN$,
\begin{equation}\label{eq:grad-inverse}
\|\nabla g\|_{L^2(\mathrm d\mx)}
\lesssim\left[
N\|g\|_{L^2(\mathrm d\mx)}
+N^{1-k}\sum_{j=1}^d\|\partial_j^kg\|_{L^2(\mathrm d\mx)}\right].
\end{equation}
\end{lemma}

\begin{proof}
The one-dimensional Gagliardo--Nirenberg inequality on $[-1,1]$
\citep[Lecture II, inequality (2.2) and Remark 5]{nirenberg1959elliptic}
gives, for $v\in C^k([-1,1])$,
\begin{equation}\label{eq:GN-interval}
\|v'\|_{L^2}^2\lesssim
\|v\|_{L^2}^{2-2/k}\|v^{(k)}\|_{L^2}^{2/k}+\|v\|_{L^2}^2.
\end{equation}
Apply this to each section $x_j\mapsto g(\mx)$. Fubini and
H\"older's inequality in the remaining coordinates, with conjugate
exponents $k/(k-1)$ and $k$, give
\[
\|\partial_jg\|_{L^2(\mathrm d\mx)}^2
\lesssim\|g\|_{L^2(\mathrm d\mx)}^{2-2/k}
\|\partial_j^kg\|_{L^2(\mathrm d\mx)}^{2/k}
+\|g\|_{L^2(\mathrm d\mx)}^2.
\]
Summing over $j$ and using
$\sum_{j=1}^d a_j^{1/k}\le d^{1-1/k}(\sum_{j=1}^d a_j)^{1/k}$ for $a_j\ge0$
proves \eqref{eq:grad-interpolation}.

Taking square roots and using
$\{\sum_{j=1}^d\|\partial_j^kg\|_{L^2(\mathrm d\mx)}^2\}^{1/2}
\le\sum_{j=1}^d\|\partial_j^kg\|_{L^2(\mathrm d\mx)}$ gives
\[
\|\nabla g\|_{L^2(\mathrm d\mx)}\lesssim
\|g\|_{L^2(\mathrm d\mx)}^{1-1/k}
\left\{\sum_{j=1}^d\|\partial_j^kg\|_{L^2(\mathrm d\mx)}\right\}^{1/k}
+\|g\|_{L^2(\mathrm d\mx)}.
\]
For $N\ge1$, weighted Young's inequality yields
\begin{align*}
&\|g\|_{L^2(\mathrm d\mx)}^{1-1/k}
\left\{\sum_{j=1}^d\|\partial_j^kg\|_{L^2(\mathrm d\mx)}\right\}^{1/k}\\
&\quad=
\{N\|g\|_{L^2(\mathrm d\mx)}\}^{1-1/k}
\left\{N^{1-k}\sum_{j=1}^d\|\partial_j^kg\|_{L^2(\mathrm d\mx)}\right\}^{1/k}\\
&\quad\le\left(1-\frac1k\right)N\|g\|_{L^2(\mathrm d\mx)}
+\frac1kN^{1-k}\sum_{j=1}^d\|\partial_j^kg\|_{L^2(\mathrm d\mx)}.
\end{align*}
Together with $\|g\|_{L^2(\mathrm d\mx)}\le N\|g\|_{L^2(\mathrm d\mx)}$,
this proves \eqref{eq:grad-inverse}. Uniformity over $2\le k\le q+1$
follows because this is a finite set of derivative orders.
\end{proof}

\subsection{Conditional risks and marginal norm equivalence}

The upper-bound analysis uses the class and tuning of Theorem
\ref{thm:grad}. Unless stated otherwise, we condition on
$\cD_{\mathrm{flow}}$. For any bounded measurable $f$ on $[-1,1]^d$,
the unpenalized population risks corresponding to
\eqref{eq:risk1}--\eqref{eq:risk3} are
\begin{align*}
\cL_{\cT}(f)
&:=\bE_{\mz}|\cT f(\mz)-m_y(\mz)|^2,\\
\ov\cL_{\cT}(f)
&:=\bE_{\mz}|\ov\cT f(\mz)-\ov m_y^\Pi(\mz)|^2,\\
\wt\cL_{\cT}(f)
&:=\bE_{\mz}\bE_{\mathrm{MC}}
\bigl|\wt\cT f(\mz)-\wt m_y^\Pi(\mz)\bigr|^2.
\end{align*}
Here $\bE_{\mathrm{MC}}$ averages over fresh draws from both fitted
samplers at the given $\mz$. Using the realized particle batches
in \eqref{eq:risk4} gives the empirical loss
\[
\wh\cL_{\cT}(f)
:=\frac1{\ns}\sum_{i=1}^{\ns}
\bigl|\wt\cT f(\mz_i)-\wt m_y^\Pi(\mz_i)\bigr|^2.
\]

Let $\cQ_N$ denote the $L^2([-1,1]^d,\mathrm d\mx)$ orthogonal
projection onto $\cV_N$, with inner product
$\langle g,v\rangle=\int_{[-1,1]^d}gv\,\mathrm d\mx$.
The following lemma compares Lebesgue and marginal norms.

\begin{lemma}\label{lem:marginal}
Under Assumptions \ref{ass:x} and \ref{ass:xsmooth}, the law $P_{\mx}$
has the Lebesgue density
$p(\mx)=\int p(\mx\mid\mz)\,P_{\mz}(\mathrm{d}\mz)$ on $[-1,1]^d$ and
vanishes outside $[-1,1]^d$, with $C_x\le p(\mx)\le C_u$ for every
$\mx\in[-1,1]^d$.  Consequently, for every bounded measurable
$g:[-1,1]^d\to\bR$,
\begin{equation}\label{eq:norm-equiv}
C_x\,\|g\|^2_{L^2(\mathrm{d}\mx)}\le\|g\|_{L^2(P_{\mx})}^2
\le C_u\,\|g\|^2_{L^2(\mathrm{d}\mx)}\le C_u\,2^{d}\|g\|_\infty^2 ,
\qquad
\|g\|_{L^2(P_{\mx})}\le\|g\|_\infty .
\end{equation}
\end{lemma}

\begin{proof}
Tonelli's theorem gives, for every Borel set $A$,
\[
\bP(\mx\in A)=\int_{A\cap[-1,1]^d}
\left\{\int p(\mx\mid\mz)P_{\mz}(\mathrm d\mz)\right\}\mathrm d\mx.
\]
The conditional density bounds pass to the mixture.  Integrating
$g^2$ against these bounds gives \eqref{eq:norm-equiv}.
\end{proof}

\subsection{Conditional-law and Monte Carlo errors}\label{sec:bridges}

\begin{lemma}\label{lem:op-gap}
Let $f:[-1,1]^d\to\bR$ be continuously differentiable and satisfy
\[
\|f\|_\infty\le\cB,\qquad
\max_{1\le j\le d}\|\pj f\|_\infty\le\cB'.
\]
Every $f\in\cF_n$ satisfies these conditions by Assumption
\ref{ass:stage2class}. Then for
every $\mz\in[-1,1]^p$,
\[
\bigl|\ov\cT f(\mz)-\cT f(\mz)\bigr|
\le\sqrt d\,\cB'\,W_2\bigl(\wh P_{\mx\mid\mz},P_{\mx\mid\mz}\bigr),
\qquad
\bigl|\ov m_y^\Pi(\mz)-m_y(\mz)\bigr|
\le W_2\bigl(\wh P_{y\mid\mz},P_{y\mid\mz}\bigr),
\]
where $\Pi=\Pi_{[-1,1]^d}$.
Consequently, every such $f$ satisfies
\begin{align*}
\max\{\cL_{\cT}(f)-2\ov\cL_{\cT}(f),\ov\cL_{\cT}(f)-2\cL_{\cT}(f)\}
&\le4d(\cB')^2\bE_{\mz}W_2^2(\wh P_{\mx\mid\mz},P_{\mx\mid\mz}) +4\bE_{\mz}W_2^2(\wh P_{y\mid\mz},P_{y\mid\mz}).
\end{align*}
\end{lemma}

\begin{proof}
The mean value theorem and the $1$-Lipschitz property of $\Pi$ give
\[
|f(\Pi(a))-f(\Pi(b))|
\le\sup_{[-1,1]^d}\|\nabla f\|_2\,\|\Pi(a)-\Pi(b)\|_2
\le\sqrt d\,\cB'\|a-b\|_2.
\]
Fix $\mz$ and couple $(\wh{\mathbf X},\mathbf X)$ with marginal laws
$\wh P_{\mx\mid\mz}$ and $P_{\mx\mid\mz}$.  Since
$\Pi(\mathbf X)=\mathbf X$ almost surely, Cauchy--Schwarz gives
\begin{align*}
|\ov\cT f(\mz)-\cT f(\mz)|
&=\left|\bE\{f(\Pi(\wh{\mathbf X}))-f(\Pi(\mathbf X))\}\right|\\
&\le\sqrt d\,\cB'\bE\|\wh{\mathbf X}-\mathbf X\|_2\\
&\le\sqrt d\,\cB'\bigl(\bE\|\wh{\mathbf X}-\mathbf X\|_2^2\bigr)^{1/2}.
\end{align*}
Taking the infimum over couplings proves the operator bound. Since
$m_y(\mz)\in[-\bar C_y,\bar C_y]$, any coupling $(\wh Y,Y)$ of the
two outcome laws satisfies
\begin{align*}
|\ov m_y^\Pi(\mz)-m_y(\mz)|
&=\bigl|\Pi_{[-\bar C_y,\bar C_y]}(\ov m_y(\mz))
-\Pi_{[-\bar C_y,\bar C_y]}(m_y(\mz))\bigr|\\
&\le|\ov m_y(\mz)-m_y(\mz)|
=|\bE(\wh Y-Y)|\\
&\le\bigl(\bE|\wh Y-Y|^2\bigr)^{1/2},
\end{align*}
by the $1$-Lipschitz property of interval projection. Taking the
infimum proves the conditional-mean bound.

The two pointwise bounds give
\begin{align*}
2\bE_{\mz}\left|(\cT f-m_y)-(\ov\cT f-\ov m_y^\Pi)\right|^2
&\le4\bE_{\mz}|\cT f-\ov\cT f|^2
+4\bE_{\mz}|\ov m_y^\Pi-m_y|^2\\
&\le4d(\cB')^2\bE_{\mz}W_2^2(\wh P_{\mx\mid\mz},P_{\mx\mid\mz})
+4\bE_{\mz}W_2^2(\wh P_{y\mid\mz},P_{y\mid\mz}).
\end{align*}
Applying $|a+b|^2\le2|a|^2+2|b|^2$ in both directions yields
\begin{align*}
&\max\{\cL_{\cT}(f)-2\ov\cL_{\cT}(f),
\ov\cL_{\cT}(f)-2\cL_{\cT}(f)\} \le2\bE_{\mz}\left|(\cT f-m_y)-(\ov\cT f-\ov m_y^\Pi)\right|^2.
\end{align*}
Combining these inequalities proves the result.
\end{proof}

\begin{lemma}\label{lem:mc-gap}
Let the $y$-particles be generated by the Euler sampler of Algorithm
\ref{alg:flow}, with $T_y<1$ and $|\wh v_y|\le K_y$.
\begin{enumerate}[(i)]
\item For every $\mz$,
\[
\bE_{\mathrm{MC}}[\wh y_{j,\mz}^2\mid\mz]\le2+2K_y^2,
\qquad
\bE_{\mathrm{MC}}\bigl[(\wt m_y(\mz)-\ov m_y(\mz))^2\mid\mz\bigr]
\le\frac{2+2K_y^2}{M_y}.
\]
\item For every fixed $f$ with $\|f\circ\Pi\|_\infty\le\cB$,
\begin{align*}
\ov\cL_{\cT}(f)&\le2\wt\cL_{\cT}(f)
+\frac{4\cB^2}{M_{\mx}}+\frac{8(1+K_y^2)}{M_y},\\
\wt\cL_{\cT}(f)&\le2\ov\cL_{\cT}(f)
+\frac{4\cB^2}{M_{\mx}}+\frac{8(1+K_y^2)}{M_y}.
\end{align*}
Both inequalities hold for every $f\in\cF_n$ and hence
pathwise at $f=\wh f_n^\lambda$.
\end{enumerate}
\end{lemma}

\begin{proof}
The Euler recursion gives
\begin{align*}
|\wh y_{j,\mz}|
&\le|\xi_y|+h_y\sum_{k=0}^{K_y^{\rm eu}-1}
|\wh v_y(t_{y,k},\wt Y^{(k)}_{\mz},\mz)|
\le|\xi_y|+T_yK_y,\\
\bE_{\mathrm{MC}}[\wh y_{j,\mz}^2\mid\mz]
&\le2\bE\xi_y^2+2T_y^2K_y^2\le2+2K_y^2.
\end{align*}
Conditional independence and the identity
$\bE_{\mathrm{MC}}[\wh y_{j,\mz}\mid\mz]=\ov m_y(\mz)$ imply
\begin{align*}
\bE_{\mathrm{MC}}[(\wt m_y-\ov m_y)^2\mid\mz]
&=\frac1{M_y^2}\sum_{j,l=1}^{M_y}
\bE_{\mathrm{MC}}
[(\wh y_{j,\mz}-\ov m_y)(\wh y_{l,\mz}-\ov m_y)\mid\mz]\\
&=\frac{\Var_{\mathrm{MC}}(\wh y_{1,\mz}\mid\mz)}{M_y}
\le\frac{2+2K_y^2}{M_y},
\end{align*}
which proves (i). Similarly, the covariate evaluations are conditionally
i.i.d., have mean $\ov\cT f(\mz)$ and are bounded by $\cB$. Thus
\begin{align*}
\bE_{\mathrm{MC}}[(\wt\cT f-\ov\cT f)^2\mid\mz]
&=\frac{\Var_{\mathrm{MC}}(f(\Pi(\wh\mx_{1,\mz}))\mid\mz)}{M_{\mx}}
\le\frac{\cB^2}{M_{\mx}},\\
\bE_{\mathrm{MC}}[(\wt m_y^\Pi-\ov m_y^\Pi)^2\mid\mz]
&\le\bE_{\mathrm{MC}}[(\wt m_y-\ov m_y)^2\mid\mz]
\le\frac{2+2K_y^2}{M_y}.
\end{align*}
Consequently,
\begin{equation}\label{eq:UV-gap}
\begin{aligned}
\bE_{\mathrm{MC}}
\left[\left|(\wt\cT f-\wt m_y^\Pi)-(\ov\cT f-\ov m_y^\Pi)\right|^2
\mid\mz\right]
&\le2\bE_{\mathrm{MC}}[(\wt\cT f-\ov\cT f)^2\mid\mz]
+2\bE_{\mathrm{MC}}[(\wt m_y^\Pi-\ov m_y^\Pi)^2\mid\mz]\\
&\le\frac{2\cB^2}{M_{\mx}}+\frac{4(1+K_y^2)}{M_y}.
\end{aligned}
\end{equation}
The inequality $|a+b|^2\le2|a|^2+2|b|^2$ gives both comparisons:
\begin{align*}
\ov\cL_{\cT}(f)-2\wt\cL_{\cT}(f)
&\le2\bE_{\mz}\bE_{\mathrm{MC}}
\left|(\wt\cT f-\wt m_y^\Pi)-(\ov\cT f-\ov m_y^\Pi)\right|^2,\\
\wt\cL_{\cT}(f)-2\ov\cL_{\cT}(f)
&\le2\bE_{\mz}\bE_{\mathrm{MC}}
\left|(\wt\cT f-\wt m_y^\Pi)-(\ov\cT f-\ov m_y^\Pi)\right|^2.
\end{align*}
Insert \eqref{eq:UV-gap} and integrate over $\mz$ to prove (ii).
The bounds hold for all $f\in\cF_n$, so they also apply pathwise to
the fitted network.
\end{proof}

\subsection{Covering numbers and statistical error for structural estimation}\label{sec:stat-II}

Conditionally on $\cD_{\mathrm{flow}}$, the observations
$(\mx_i,\mz_i)$ and their independently generated particle batches are
independent across $i$. For every fixed $f\in\cF_n$, taking expectations
of the squared loss and the penalty in \eqref{eq:risk4} separately gives
\begin{align*}
\bE_{\cD_{\mathrm{s}},\mathrm{MC}}\wh\cL_{\cT}(f)
&=\frac1{\ns}\sum_{i=1}^{\ns}\bE_{\mz_i}\bE_{\mathrm{MC}}
\bigl|\wt\cT f(\mz_i)-\wt m_y^\Pi(\mz_i)\bigr|^2
=\wt\cL_{\cT}(f),\\
\bE_{\cD_{\mathrm{s}}}\wh\cR(f)
&=\frac1{\ns}\sum_{i=1}^{\ns}\bE_{\mx_i}
\left[|f(\mx_i)|^2+\alpha\sum_{j=1}^d
|\partial_j^{k_\beta} f(\mx_i)|^2\right]=\cR(f),\\
\bE_{\cD_{\mathrm{s}},\mathrm{MC}}\wh\cL_{\cT}^{\lambda}(f)
&=\wt\cL_{\cT}(f)+\lambda\cR(f)=\wt\cL_{\cT}^{\lambda}(f).
\end{align*}
The loss and penalty at the same observation may be dependent.
We bound their empirical deviations separately.

\begin{lemma}\label{lem:stage2-covers}
Let $\cF_n$ consist of the networks specified in Section
\ref{sec:represent}, with the envelopes of Assumption
\ref{ass:stage2class} and the parameter bound
$\|\theta\|_\infty\le\cB_{\theta,f}\lesssim N_f$.
View $|\wt\cT f-\wt m_y^\Pi|^2$ as the deterministic function of an
instrument and its raw particle values given by \eqref{eq:MCplug},
with the fitted flows fixed. For $0<\delta\le(\cB+\bar C_y)^2$,
\begin{equation}\label{eq:s2cover-card}
\begin{aligned}
&\log\cN\left(\delta,
\left\{|\wt\cT f-\wt m_y^\Pi|^2:f\in\cF_n\right\},
\|\cdot\|_{L^\infty([-1,1]^p\times(\bR^d)^{M_{\mx}}\times\bR^{M_y})}\right)\\
&\qquad\lesssim N_f^d
\log\left(2+\frac{(N_f+1)(\cB+\bar C_y)^2}{\delta}\right).
\end{aligned}
\end{equation}
The covers are internal.
\end{lemma}

\begin{proof}
For every particle batch and $f,g\in\cF_n$, we have
$|\wt\cT f|,|\wt\cT g|\le\cB$ and $|\wt m_y^\Pi|\le\bar C_y$.
The averaging formula \eqref{eq:MCplug} therefore gives
\begin{equation}\label{eq:s2centers}
\begin{aligned}
|\wt\cT f-\wt\cT g|
&\le\frac1{M_{\mx}}\sum_{j=1}^{M_{\mx}}
|f(\Pi(\wh\mx_{j,\mz}))-g(\Pi(\wh\mx_{j,\mz}))|
\le\|f-g\|_{L^\infty([-1,1]^d)},\\
\left||\wt\cT f-\wt m_y^\Pi|^2-|\wt\cT g-\wt m_y^\Pi|^2\right|
&\le2(\cB+\bar C_y)\|f-g\|_{L^\infty([-1,1]^d)}.
\end{aligned}
\end{equation}
Apply Lemma \ref{lem:deriv-net} with $k=0$ and radius
$\min\{1,\delta/[2(\cB+\bar C_y)]\}$.
If $g_1,\ldots,g_J\in\cF_n$ are its centers, then
$|\wt\cT g_l-\wt m_y^\Pi|^2$, $1\le l\le J$, form an internal
cover of the loss class on the entire particle domain by
\eqref{eq:s2centers}.
The number $P_f$ of available parameter coordinates and the sparsity
budget satisfy
\[
P_f\le(d+1)(\max\{d,\cW\}+1)^2\lesssim(N_f+1)^{2d},
\qquad\cS\lesssim N_f^d.
\]
Hence $\cS\log(eP_f/\cS)\lesssim N_f^d\log(N_f+1)$.
The parameter-grid term of \eqref{eq:deriv-cover}, together with
\eqref{eq:stage2class-bounds}, now gives
\[
\log J\lesssim N_f^d
\log\left(2+(N_f+1)
\max\left\{1,\frac{2(\cB+\bar C_y)}{\delta}\right\}\right)
\lesssim N_f^d
\log\left(2+\frac{(N_f+1)(\cB+\bar C_y)^2}{\delta}\right),
\]
which proves \eqref{eq:s2cover-card}.
\end{proof}

\begin{lemma}\label{lem:pen-covers}
Let $\cF_n$ have the network parameters and envelopes of
Lemma \ref{lem:stage2-covers}. For every $f\in\cF_n$ and
$\mx\in[-1,1]^d$,
\[
0\le |f(\mx)|^2+\alpha\sum_{j=1}^d
|\partial_j^{k_\beta}f(\mx)|^2
\le\cB^2+\alpha d(\cB'')^2N_f^{2k_\beta}.
\]
For $0<\delta\le\cB^2+\alpha d(\cB'')^2N_f^{2k_\beta}$,
\begin{equation}\label{eq:pen-cover-prod}
\begin{aligned}
&\log\cN\left(\delta,
\left\{|f|^2+\alpha\sum_{j=1}^d|\partial_j^{k_\beta}f|^2:
 f\in\cF_n\right\},\|\cdot\|_{L^\infty([-1,1]^d)}\right)\\
&\qquad\lesssim N_f^d\log\left(
2+\frac{(N_f+1)\{\cB^2+\alpha d(\cB'')^2N_f^{2k_\beta}\}}{\delta}
\right).
\end{aligned}
\end{equation}
The cover is internal.
\end{lemma}

\begin{proof}
The first bound follows directly from the function and derivative
envelopes. For $f,g\in\cF_n$, the difference-of-squares identity yields
\begin{align*}
&\left\||f|^2-|g|^2+\alpha\sum_{j=1}^d
\bigl(|\partial_j^{k_\beta}f|^2-|\partial_j^{k_\beta}g|^2\bigr)
\right\|_{L^\infty([-1,1]^d)}\\
&\quad\le2\cB\|f-g\|_{L^\infty([-1,1]^d)}
+2\alpha\cB''N_f^{k_\beta}\sum_{j=1}^d
\|\partial_j^{k_\beta}(f-g)\|_{L^\infty([-1,1]^d)}\\
&\quad\le2(\cB+\alpha d\cB''N_f^{k_\beta})
\max_{1\le j\le d}\max_{0\le r\le k_\beta}
\|\partial_j^r(f-g)\|_{L^\infty([-1,1]^d)}.
\end{align*}
Apply Lemma \ref{lem:deriv-net} at radius
$\min\{1,\delta/[2(\cB+\alpha d\cB''N_f^{k_\beta})]\}$
to cover each function and its pure derivatives simultaneously.
The displayed inequality sends each center $g_l\in\cF_n$ to the
penalty function $|g_l|^2+\alpha\sum_{j=1}^d|\partial_j^{k_\beta}g_l|^2$
and gives an internal $\delta$-cover. Since
\[
\cB+\alpha d\cB''N_f^{k_\beta}
\lesssim\cB^2+\alpha d(\cB'')^2N_f^{2k_\beta},
\]
\eqref{eq:deriv-cover} and \eqref{eq:stage2class-bounds} imply
\eqref{eq:pen-cover-prod}.
\end{proof}

\begin{lemma}\label{prop:sto-II}
Condition on $\cD_{\mathrm{flow}}$, let $\wh f_n^\lambda$ be the estimator
\eqref{eq:erm2} with $\lambda\ge0$, and let $\bar f\in\cF_n$ be fixed.
Then
\begin{align*}
&\bE_{\cD_{\mathrm{s}},\mathrm{MC}}
\bigl[\wt\cL_{\cT}(\wh f_n^\lambda)+\lambda\cR(\wh f_n^\lambda)\bigr]
-2\wt\cL_{\cT}(\bar f)-2\lambda\cR(\bar f)\\
&\quad\lesssim
\left[(\cB+\bar C_y)^2
+\lambda\{\cB^2+\alpha d(\cB'')^2N_f^{2k_\beta}\}\right]
\frac{N_f^d\log(2+\ns(N_f+1))}{\ns}.
\end{align*}
\end{lemma}

\begin{proof}
For each sample realization, \eqref{eq:risk4} and \eqref{eq:erm2} give
\[
\wh\cL_{\cT}(\wh f_n^\lambda)+\lambda\wh\cR(\wh f_n^\lambda)
=\wh\cL_{\cT}^{\lambda}(\wh f_n^\lambda)
\le\wh\cL_{\cT}^{\lambda}(\bar f)
=\wh\cL_{\cT}(\bar f)+\lambda\wh\cR(\bar f).
\]
Hence
\begin{equation}\label{eq:stoII-dec}
\begin{aligned}
&\wt\cL_{\cT}(\wh f_n^\lambda)+\lambda\cR(\wh f_n^\lambda)\\
&=\bigl[\wt\cL_{\cT}(\wh f_n^\lambda)
-2\wh\cL_{\cT}(\wh f_n^\lambda)\bigr]
+\lambda\bigl[\cR(\wh f_n^\lambda)-2\wh\cR(\wh f_n^\lambda)\bigr]
+2\wh\cL_{\cT}^{\lambda}(\wh f_n^\lambda)\\
&\le\sup_{f\in\cF_n}\{\wt\cL_{\cT}(f)-2\wh\cL_{\cT}(f)\}
+\lambda\sup_{f\in\cF_n}\{\cR(f)-2\wh\cR(f)\}
+2\wh\cL_{\cT}(\bar f)+2\lambda\wh\cR(\bar f).
\end{aligned}
\end{equation}
Because $\bar f$ is fixed and the observations with their particle
batches are identically distributed,
\begin{equation}\label{eq:stoII-comp}
\bE_{\cD_{\mathrm{s}},\mathrm{MC}}\wh\cL_{\cT}(\bar f)
=\wt\cL_{\cT}(\bar f),
\qquad
\bE_{\cD_{\mathrm{s}}}\wh\cR(\bar f)=\cR(\bar f).
\end{equation}

The squared residuals lie in $[0,(\cB+\bar C_y)^2]$, and the penalty summands lie in
$[0,\cB^2+\alpha d(\cB'')^2N_f^{2k_\beta}]$ by Lemma
\ref{lem:pen-covers}. Apply Lemma \ref{lem:offset} to each class,
using its envelope divided by $\ns$ as the covering radius.
With the function-space covers \eqref{eq:s2cover-card} and
\eqref{eq:pen-cover-prod}, this yields
\begin{equation}\label{eq:stoII-sup}
\begin{aligned}
\bE_{\cD_{\mathrm{s}},\mathrm{MC}}
\sup_{f\in\cF_n}\{\wt\cL_{\cT}(f)-2\wh\cL_{\cT}(f)\}
&\lesssim(\cB+\bar C_y)^2
\frac{N_f^d\log(2+\ns(N_f+1))}{\ns},\\
\bE_{\cD_{\mathrm{s}}}
\sup_{f\in\cF_n}\{\cR(f)-2\wh\cR(f)\}
&\lesssim\{\cB^2+\alpha d(\cB'')^2N_f^{2k_\beta}\}
\frac{N_f^d\log(2+\ns(N_f+1))}{\ns}.
\end{aligned}
\end{equation}
Taking expectations in \eqref{eq:stoII-dec} and substituting
\eqref{eq:stoII-comp}--\eqref{eq:stoII-sup} proves the result.
\end{proof}

\begin{lemma}\label{thm:comparator-gr}
Let Assumptions \ref{ass:f0}, \ref{ass:x}, \ref{ass:xsmooth},
\ref{ass:stage2class} and \ref{ass:link} hold, and take $\cF_n$ as in
Section \ref{sec:represent}. Let $\bar f_n^{\rm gr}=\cQ_{N_f}f_0$. Then
\begin{enumerate}[(i)]
\item $\|\bar f_n^{\rm gr}-f_0\|_{L^2(\mathrm d\mx)}\lesssim BN_f^{-\beta}$;
\item $\max_j\|\partial_j(\bar f_n^{\rm gr}-f_0)\|_{L^2(\mathrm d\mx)}
\lesssim BN_f^{1-\beta}$;
\item $\max_j\|\partial_j^{k_\beta}\bar f_n^{\rm gr}\|_{L^2(\mathrm d\mx)}
\lesssim BN_f^{k_\beta-\beta}$;
\item $\|\cT(\bar f_n^{\rm gr}-f_0)\|_{L^2(P_{\mz})}
\lesssim BN_f^{-(\beta+a)}$;
\item $\|\bar f_n^{\rm gr}-f_0\|_\infty\lesssim BN_f^{-\beta}$ and
$\max_j\|\partial_j(\bar f_n^{\rm gr}-f_0)\|_\infty\lesssim BN_f^{1-\beta}$.
\end{enumerate}
There is a fixed $N_1$ such that, for every $N_f\ge N_1$,
$\bar f_n^{\rm gr}\in\cF_n$ and
\[
\cR(\bar f_n^{\rm gr})\lesssim\cB^2+\alpha dB^2N_f^{2(k_\beta-\beta)}.
\]
\end{lemma}

\begin{proof}
With $s=k_\beta-1$, the assumptions give
$s\ge1$, $\beta-s\in(0,1]$ and $k_\beta\le q-1$.
All Lebesgue norms below are on $[-1,1]^d$.

\noindent\textbf{Directional approximation and tensorization.}
Let $A_{N_f}=\prod_{l=1}^dA_{N_f}^{(l)}$ be the quasi-interpolant of
Lemma \ref{lem:qi}.  Each coordinate section of $f_0$ satisfies
\[
\left|\partial_l^sf_0(\mx^{(l\leftarrow u)})
-\partial_l^sf_0(\mx^{(l\leftarrow v)})\right|
\le B|u-v|^{\beta-s}.
\]
The directional estimates of Lemma \ref{lem:qi-err} therefore give
\begin{align*}
\|f_0-A_{N_f}^{(l)}f_0\|_\infty&\lesssim BN_f^{-\beta},&
\|\partial_l(f_0-A_{N_f}^{(l)}f_0)\|_\infty&\lesssim BN_f^{1-\beta},\\
\|\partial_l^{k_\beta}A_{N_f}^{(l)}f_0\|_\infty&\lesssim BN_f^{k_\beta-\beta}.
\end{align*}
Coordinate stability and the telescoping identity imply
\begin{equation}\label{eq:cmp-qi0}
f_0-A_{N_f}f_0
=\sum_{r=1}^d\left(\prod_{i<r}A_{N_f}^{(i)}\right)
(f_0-A_{N_f}^{(r)}f_0),
\qquad \|f_0-A_{N_f}f_0\|_\infty\lesssim BN_f^{-\beta}.
\end{equation}
For a fixed $l$, put $A_{N_f}^{(-l)}=\prod_{i\ne l}A_{N_f}^{(i)}$.
The same argument gives
$\|f_0-A_{N_f}^{(-l)}f_0\|_\infty\lesssim BN_f^{-\beta}$; when $d=1$
this residual is zero.  Since the coordinate operators commute,
\[
\partial_l(f_0-A_{N_f}f_0)
=\partial_l(f_0-A_{N_f}^{(l)}f_0)
+\partial_lA_{N_f}^{(l)}(f_0-A_{N_f}^{(-l)}f_0).
\]
The second term is the derivative of a univariate spline in $x_l$.
The inverse inequality and coordinate stability consequently yield
\begin{equation}\label{eq:cmp-qi1}
\|\partial_l(f_0-A_{N_f}f_0)\|_\infty
\lesssim BN_f^{1-\beta}
+N_f\|f_0-A_{N_f}^{(-l)}f_0\|_\infty
\lesssim BN_f^{1-\beta}.
\end{equation}

\noindent\textbf{Projection errors.}
Since $A_{N_f}f_0\in\cV_{N_f}$, orthogonality gives
\[
\|f_0-A_{N_f}f_0\|_2^2
=\|f_0-\bar f_n^{\rm gr}\|_2^2+\|\bar f_n^{\rm gr}-A_{N_f}f_0\|_2^2.
\]
Thus both terms on the right are $\lesssim B^2N_f^{-2\beta}$.
Applying the spline inverse inequality to $\bar f_n^{\rm gr}-A_{N_f}f_0$, and
then \eqref{eq:cmp-qi1}, gives
\[
\|\partial_j(\bar f_n^{\rm gr}-f_0)\|_2
\lesssim N_f\|\bar f_n^{\rm gr}-A_{N_f}f_0\|_2
+\|\partial_j(A_{N_f}f_0-f_0)\|_2
\lesssim BN_f^{1-\beta}.
\]
For the uniform bounds, the tensor projection stability in Lemma
\ref{lem:projection-sup} gives
\begin{align*}
\bar f_n^{\rm gr}-A_{N_f}f_0&=\cQ_{N_f}(f_0-A_{N_f}f_0),&
\|\bar f_n^{\rm gr}-A_{N_f}f_0\|_\infty&\lesssim BN_f^{-\beta},\\
\|\bar f_n^{\rm gr}-f_0\|_\infty&\lesssim BN_f^{-\beta},&
\|\partial_j(\bar f_n^{\rm gr}-f_0)\|_\infty
&\lesssim N_f\|\bar f_n^{\rm gr}-A_{N_f}f_0\|_\infty+BN_f^{1-\beta}
\lesssim BN_f^{1-\beta}.
\end{align*}
These establish (i), (ii), and (v).

\noindent\textbf{High-order derivatives and weak-norm compatibility.}
The finite point-evaluation formula for $A_{N_f}^{(-j)}$ in Lemma
\ref{lem:qi} has coefficients depending only on $\mx_{-j}$.
It therefore commutes with $\partial_j^{k_\beta}$ on $A_{N_f}^{(j)}f_0$:
\[
\partial_j^{k_\beta}A_{N_f}f_0=A_{N_f}^{(-j)}\partial_j^{k_\beta}A_{N_f}^{(j)}f_0.
\]
These are classical derivatives, since the spline degree is $q$
and $k_\beta\le q-1$.  Coordinate stability and the directional estimate
then give $\|\partial_j^{k_\beta}A_{N_f}f_0\|_\infty\lesssim BN_f^{k_\beta-\beta}$.
Combining this with the inverse inequality on
$\bar f_n^{\rm gr}-A_{N_f}f_0$ proves (iii):
\[
\|\partial_j^{k_\beta}\bar f_n^{\rm gr}\|_2
\lesssim N_f^{k_\beta}\|\bar f_n^{\rm gr}-A_{N_f}f_0\|_2
+\|\partial_j^{k_\beta}A_{N_f}f_0\|_2
\lesssim BN_f^{k_\beta-\beta}.
\]
Finally the forward link applies to $f_0$ and its exact Lebesgue
projection, so norm equivalence yields
\[
\|\cT(\bar f_n^{\rm gr}-f_0)\|_{L^2(P_{\mz})}
\le c_{\cT}N_f^{-a}\|f_0-\cQ_{N_f}f_0\|_{L^2(P_{\mx})}
\lesssim BN_f^{-(\beta+a)}.
\]
This proves (iv).

\noindent\textbf{Class membership and penalty.}
Since $\beta>1$, the uniform function and first-derivative errors
are at most one for all sufficiently large $N_f$. Hence
$\|\bar f_n^{\rm gr}\|_\infty\le B+1\le\cB$ and
$\max_j\|\partial_j\bar f_n^{\rm gr}\|_\infty\le B+1=\cB'$.
Since $\bar f_n^{\rm gr}\in\cV_{N_f}$, the spline inverse inequality of Lemma
\ref{lem:inverse} gives
\[
\max_j\|\partial_j^{k_\beta}\bar f_n^{\rm gr}\|_\infty
\le(c_{\rm inv}N_f)^{k_\beta}\|\bar f_n^{\rm gr}\|_\infty
\le c_{\rm inv}^{k_\beta}\cB N_f^{k_\beta}.
\]
Thus the third envelope in Assumption \ref{ass:stage2class} holds.
Since $\|\bar f_n^{\rm gr}\|_\infty\le2B$, Lemma
\ref{thm:represent} gives an exact network representation with
\[
\|\theta_{\bar f_n^{\rm gr}}\|_\infty
\le\cB_{\theta,f}\lesssim N_f.
\]
Consequently $\bar f_n^{\rm gr}\in\cF_n$ under both the function envelopes and
the parameter constraint; \eqref{eq:stage2class} also gives
$\|\theta_{\bar f_n^{\rm gr}}\|_0\le\cS$.
The density upper bound and (iii) imply
\[
\cR(\bar f_n^{\rm gr})
\le\cB^2+\alpha C_u\sum_{j=1}^d\|\partial_j^{k_\beta}\bar f_n^{\rm gr}\|_2^2
\lesssim\cB^2+\alpha dB^2N_f^{2(k_\beta-\beta)}.
\qedhere
\]
\end{proof}

\subsection{The link conditions under the baseline
assumptions}\label{sec:link-auto}

\begin{lemma}\label{lem:link-auto}
Under Assumptions \ref{ass:x}, \ref{ass:xsmooth} and
\ref{ass:stage2class}, uniformly over $N\ge1$ and $f\in L^2(\mathrm d\mx)$,
\[
\|\cT(f-\cQ_Nf)\|_{L^2(P_{\mz})}
\lesssim N^{-\min\{\beta_{\mx},q+1\}}\|f-\cQ_Nf\|_{L^2(P_{\mx})}.
\]
\end{lemma}

\begin{proof}
Restricting the joint H\"older bounds to a fixed $\mz$ gives
$p(\cdot\mid\mz)\in\cH^{\beta_{\mx}}([-1,1]^d,B)$ uniformly in
$\mz$.  Lemma \ref{lem:jackson} supplies $v_{\mz}\in\cV_N$ such that
\begin{equation}\label{eq:density-approx}
\|p(\cdot\mid\mz)-v_{\mz}\|_\infty\lesssim BN^{-\min\{\beta_{\mx},q+1\}}.
\end{equation}
Orthogonality, Cauchy--Schwarz and norm equivalence
therefore imply
\begin{align*}
\cT(f-\cQ_Nf)(\mz)
&=\int_{[-1,1]^d}(f-\cQ_Nf)(\mx)
\{p(\mx\mid\mz)-v_{\mz}(\mx)\}\,\mathrm d\mx,\\
|\cT(f-\cQ_Nf)(\mz)|
&\le\|f-\cQ_Nf\|_{L^2(\mathrm d\mx)}
\|p(\cdot\mid\mz)-v_{\mz}\|_{L^2(\mathrm d\mx)}
\lesssim N^{-\min\{\beta_{\mx},q+1\}}\|f-\cQ_Nf\|_{L^2(P_{\mx})}.
\end{align*}
Integrating the uniform bound gives
\[
\begin{aligned}
\|\cT(f-\cQ_Nf)\|_{L^2(P_{\mz})}
&\le\sup_{\mz}|\cT(f-\cQ_Nf)(\mz)|\\
&\lesssim N^{-\min\{\beta_{\mx},q+1\}}\|f-\cQ_Nf\|_{L^2(P_{\mx})}.
\end{aligned}
\]
\end{proof}

\begin{lemma}
\label{lem:link-cap}
Under Assumptions \ref{ass:x}, \ref{ass:link} and \ref{ass:reverse},
with the link inequalities imposed for every integer $N\ge1$,
one necessarily has $a\le q+1$.
\end{lemma}

\begin{proof}
Conditional Jensen and the marginal density bound imply, for
$h\in L^2([-1,1]^d,\mathrm d\mx)$,
\begin{align*}
\|\cT h\|_{L^2(P_{\mz})}^2
&=\bE_{\mz}|\bE[h(\mx)\mid\mz]|^2\\*
&\le\bE_{\mz}\bE[|h(\mx)|^2\mid\mz]
=\int |h(\mx)|^2p_{\mx}(\mx)\,\mathrm d\mx\\*
&\le C_u\int|h(\mx)|^2\,\mathrm d\mx
=C_u\|h\|_{L^2(\mathrm d\mx)}^2.
\end{align*}
Hence $\cT:L^2(\mathrm d\mx)\to L^2(P_{\mz})$ is bounded.
For $h\in\cH^\beta([-1,1]^d)$, the forward link gives
\begin{align*}
\|\cT(I-\cQ_N)h\|_{L^2(P_{\mz})}
&\le c_{\cT}N^{-a}\|(I-\cQ_N)h\|_{L^2(P_{\mx})}\\*
&\le c_{\cT}\sqrt{C_u}N^{-a}\|(I-\cQ_N)h\|_{L^2(\mathrm d\mx)}\\*
&\le c_{\cT}\sqrt{C_u}N^{-a}\|h\|_{L^2(\mathrm d\mx)}.
\end{align*}
Given arbitrary $h\in L^2(\mathrm d\mx)$, take smooth functions $h_j\to h$ in $L^2(\mathrm d\mx)$.
Both $\cT$ and $I-\cQ_N$ are bounded, so
\begin{align*}
\|\cT(I-\cQ_N)h\|_{L^2(P_{\mz})}
&\le\|\cT(I-\cQ_N)(h-h_j)\|_{L^2(P_{\mz})}
+\|\cT(I-\cQ_N)h_j\|_{L^2(P_{\mz})}\\*
&\le\sqrt{C_u}\|h-h_j\|_{L^2(\mathrm d\mx)}
+c_{\cT}\sqrt{C_u}N^{-a}\|h_j\|_{L^2(\mathrm d\mx)}\\*
&\longrightarrow c_{\cT}\sqrt{C_u}N^{-a}\|h\|_{L^2(\mathrm d\mx)}.
\end{align*}
This extends the operator inequality to all of $L^2(\mathrm d\mx)$.
Let $\cT^\dagger:L^2(P_{\mz})\to L^2(\mathrm d\mx)$ be the adjoint for these Hilbert spaces.
Self-adjointness of $\cQ_N$ and Hilbert-space duality give
\begin{align*}
\|(I-\cQ_N)\cT^\dagger b\|_{L^2(\mathrm d\mx)}
&=\sup_{\|h\|_{L^2(\mathrm d\mx)}\le1}
|\langle(I-\cQ_N)\cT^\dagger b,h\rangle_{L^2(\mathrm d\mx)}|\\*
&=\sup_{\|h\|_{L^2(\mathrm d\mx)}\le1}
|\langle b,\cT(I-\cQ_N)h\rangle_{L^2(P_{\mz})}|\\*
&\le\|b\|_{L^2(P_{\mz})}\sup_{\|h\|_{L^2(\mathrm d\mx)}\le1}
\|\cT(I-\cQ_N)h\|_{L^2(P_{\mz})}\\*
&\le c_{\cT}\sqrt{C_u}N^{-a}\|b\|_{L^2(P_{\mz})}.
\end{align*}
Thus
\begin{equation}\label{eq:adjoint-saturation}
\|(I-\cQ_N)\cT^\dagger b\|_{L^2(\mathrm d\mx)}
\le c_{\cT}\sqrt{C_u}N^{-a}\|b\|_{L^2(P_{\mz})},
\qquad b\in L^2(P_{\mz}),\quad N\in\bN.
\end{equation}
Suppose, for contradiction, that $a>q+1$.
We use the uniform-partition saturation result: if the best $L^2$
approximation of a univariate function by degree-$q$ piecewise
polynomials on the $N$ equal subintervals is $o(N^{-(q+1)})$
as $N$ ranges over all positive integers, that function is a
polynomial of degree at most $q$
\citep[p.~957]{butler1972saturation}.
An affine change of variable gives the same result on $[-1,1]$.
The all-integer quantifier in the link condition is used here.
Fix $b\in L^2(P_{\mz})$ and set $u=\cT^\dagger b$.
When $d\ge2$, fix a coordinate $j$ and
$\eta\in L^2([-1,1]^{d-1})$, and define
\begin{align*}
u_\eta(x_j)
&:=\int_{[-1,1]^{d-1}}u(\mx)\eta(\mx_{-j})\,\mathrm d\mx_{-j},\\*
v_{N,\eta}(x_j)
&:=\int_{[-1,1]^{d-1}}(\cQ_Nu)(\mx)
\eta(\mx_{-j})\,\mathrm d\mx_{-j}.
\end{align*}
Cauchy--Schwarz shows that these functions belong to $L^2([-1,1])$.
The second is a degree-$q$ spline on the uniform $N$-cell partition.
Applying Cauchy--Schwarz again and then
\eqref{eq:adjoint-saturation},
\begin{align*}
\|u_\eta-v_{N,\eta}\|_{L^2([-1,1])}^2
&=\int_{-1}^1\left|\int_{[-1,1]^{d-1}}
(u-\cQ_Nu)(\mx)\eta(\mx_{-j})\,\mathrm d\mx_{-j}\right|^2
\,\mathrm dx_j\\
&\le\int_{-1}^1\left\{\int_{[-1,1]^{d-1}}
|(u-\cQ_Nu)(\mx)|^2\,\mathrm d\mx_{-j}\right\}
\|\eta\|_2^2\,\mathrm dx_j\\
&=\|u-\cQ_Nu\|_{L^2(\mathrm d\mx)}^2\|\eta\|_2^2\\
&\le c_{\cT}^2C_uN^{-2a}\|b\|_{L^2(P_{\mz})}^2\|\eta\|_2^2,\\
N^{q+1}\|u_\eta-v_{N,\eta}\|_{L^2([-1,1])}
&\le c_{\cT}\sqrt{C_u}\|b\|_{L^2(P_{\mz})}\|\eta\|_2
N^{q+1-a}\longrightarrow0.
\end{align*}
The saturation result implies that every $u_\eta$ is a polynomial
of degree at most $q$.  When $d=1$, the same conclusion for $u$
follows directly from \eqref{eq:adjoint-saturation}.

Put $\Pi_q([-1,1]):=\{p|_{[-1,1]}:p\in\Pi_q\}$, and let
$P_q:L^2([-1,1])\to\Pi_q([-1,1])$ be the orthogonal
projection.  Under the Hilbert tensor-product identification
$L^2([-1,1]^d)=L^2([-1,1])^{\otimes d}$, define
\[
\Pi_j:=I^{\otimes(j-1)}\otimes P_q\otimes I^{\otimes(d-j)},
\qquad j=1,\ldots,d,
\]
where $I$ is the identity on $L^2([-1,1])$.
For $d\ge2$, $\varphi\in L^2([-1,1])$ and
$\eta\in L^2([-1,1]^{d-1})$, Fubini and self-adjointness give
\begin{align*}
\langle(I-\Pi_j)u,\varphi(x_j)\eta(\mx_{-j})\rangle_{L^2(\mathrm d\mx)}
&=\langle u,[(I-P_q)\varphi](x_j)
\eta(\mx_{-j})\rangle_{L^2(\mathrm d\mx)}\\*
&=\langle u_\eta,(I-P_q)\varphi\rangle_{L^2([-1,1])}\\*
&=\langle(I-P_q)u_\eta,\varphi\rangle_{L^2([-1,1])}=0.
\end{align*}
Finite sums of these product functions are dense in $L^2(\mathrm d\mx)$, so
$(I-\Pi_j)u=0$.  This identity also holds for $d=1$ by the preceding
univariate conclusion.  Define
\begin{align*}
\cW_q
&:=\operatorname{span}\bigl\{(\mx\mapsto\mx^{\balp})|_{[-1,1]^d}:
\balp\in\{0,\ldots,q\}^{d}\bigr\}\\*
&=\Pi_q([-1,1])^{\otimes d},
\qquad \dim\cW_q=(q+1)^d.
\end{align*}
The coordinate projections commute and their product has range
$\cW_q$.  Hence
\[
u=\Pi_1\cdots\Pi_du\in\cW_q.
\]
We have proved $\operatorname{ran}(\cT^\dagger)\subseteq\cW_q$.
For $v\in\cW_q^\perp$ it follows that
\begin{align*}
\|\cT v\|_{L^2(P_{\mz})}
&=\sup_{\|b\|_{L^2(P_{\mz})}\le1}|\langle\cT v,b\rangle_{L^2(P_{\mz})}|\\*
&=\sup_{\|b\|_{L^2(P_{\mz})}\le1}|\langle v,\cT^\dagger b\rangle_{L^2(\mathrm d\mx)}|=0.
\end{align*}
Finally, $\dim\cV_2=(q+2)^d>(q+1)^d=\dim\cW_q$, so there is
$0\ne v\in\cV_2\cap\cW_q^\perp$.
The lower density bound and the reverse link at $N=2$ imply
\begin{align*}
0<\sqrt{C_x}\|v\|_{L^2(\mathrm d\mx)}
&\le\|v\|_{L^2(P_{\mx})}
\le\tau_\star2^a\|\cT v\|_{L^2(P_{\mz})}=0,
\end{align*}
a contradiction. Hence $a\le q+1$.
\end{proof}


\begin{lemma}\label{thm:oracle}
Suppose that Assumptions \ref{ass:x}--\ref{ass:appy},
\ref{ass:f0}, \ref{ass:stage2class} and \ref{ass:link} hold.
Take $\cF_n$ as in Section \ref{sec:represent}, with
the envelopes of Assumption \ref{ass:stage2class} and parameter
bound $\|\theta\|_\infty\le\cB_{\theta,f}\lesssim N_f$, and take
$N_f\ge N_1$ from Lemma
\ref{thm:comparator-gr}. Use the conditional-flow classes and tuning of
Theorems \ref{thm:yflow} and \ref{thm:xflow}.
Let $\lambda\ge0$. For sufficiently large $m,n,\ns$, the estimator
\eqref{eq:erm2} satisfies
\begin{align*}
&\bE_{\cD_{\mathrm{flow}},\cD_{\mathrm{s}}}\bE_{\mathrm{MC}}
\left[\|\cT(\wh f_n^\lambda-f_0)\|_{L^2(P_{\mz})}^2
+\lambda\cR(\wh f_n^\lambda)\right]\\
&\quad\lesssim
 d(\cB')^2m^{-\frac{2\beta_{\mx}}{2\beta_{\mx}+d+p}}(\log m)^6
+n^{-\frac{2\beta_y}{2\beta_y+p}}(\log n)^7
+\frac{\cB^2}{M_{\mx}}+\frac{1+K_y^2}{M_y}\\
&\qquad+\frac{N_f^d\log(2+\ns(N_f+1))}{\ns}
+B^2N_f^{-2(\beta+a)}
+\lambda\{\cB^2+\alpha dB^2N_f^{2(k_\beta-\beta)}\}\\
&\qquad+\lambda\{\cB^2+\alpha d(\cB'')^2N_f^{2k_\beta}\}
\frac{N_f^d\log(2+\ns(N_f+1))}{\ns}.
\end{align*}
The two flow terms include the discretization contributions under
$K_{\mx}^{\rm eu}\ge m^2$ and $K_y^{\rm eu}\ge n^2$.
\end{lemma}

\begin{proof}
First condition on the fitted flows. The function-space covers and
empirical minimizing inequality have already been combined in Lemma
\ref{prop:sto-II}. It remains to compare its particle risk with the
true conditional-moment risk and bound the comparator terms.
Lemmas \ref{lem:op-gap} and \ref{lem:mc-gap} hold simultaneously for
every $f\in\cF_n$, so
\begin{align*}
&\cL_{\cT}(\wh f_n^\lambda)+4\lambda\cR(\wh f_n^\lambda)\\
&\quad\le4\{\wt\cL_{\cT}(\wh f_n^\lambda)+\lambda\cR(\wh f_n^\lambda)\}
+\frac{8\cB^2}{M_{\mx}}+\frac{16(1+K_y^2)}{M_y}\\
&\qquad+4d(\cB')^2\bE_{\mz}W_2^2(\wh P_{\mx\mid\mz},P_{\mx\mid\mz})
+4\bE_{\mz}W_2^2(\wh P_{y\mid\mz},P_{y\mid\mz}),\\
&\wt\cL_{\cT}(\bar f_n^{\rm gr})
\le4\cL_{\cT}(\bar f_n^{\rm gr})
+\frac{4\cB^2}{M_{\mx}}+\frac{8(1+K_y^2)}{M_y}\\
&\qquad+8d(\cB')^2\bE_{\mz}W_2^2(\wh P_{\mx\mid\mz},P_{\mx\mid\mz})
+8\bE_{\mz}W_2^2(\wh P_{y\mid\mz},P_{y\mid\mz}).
\end{align*}
Here $\bar f_n^{\rm gr}\in\cF_n$ is the fixed comparator of Lemma
\ref{thm:comparator-gr}. Apply Lemma \ref{prop:sto-II} in the first
comparison and use the second comparison for its comparator risk.
Since $\lambda\cR\ge0$, we obtain
\begin{equation}\label{eq:oracle-master}
\begin{aligned}
&\bE_{\cD_{\mathrm{s}},\mathrm{MC}}
\{\cL_{\cT}(\wh f_n^\lambda)+\lambda\cR(\wh f_n^\lambda)\}\\
&\quad\lesssim
\left[(\cB+\bar C_y)^2+
\lambda\{\cB^2+\alpha d(\cB'')^2N_f^{2k_\beta}\}\right]
\frac{N_f^d\log(2+\ns(N_f+1))}{\ns}\\
&\qquad+\cL_{\cT}(\bar f_n^{\rm gr})+\lambda\cR(\bar f_n^{\rm gr})
+\frac{\cB^2}{M_{\mx}}+\frac{1+K_y^2}{M_y}\\
&\qquad+d(\cB')^2\bE_{\mz}W_2^2(\wh P_{\mx\mid\mz},P_{\mx\mid\mz})
+\bE_{\mz}W_2^2(\wh P_{y\mid\mz},P_{y\mid\mz}).
\end{aligned}
\end{equation}
Lemma \ref{thm:comparator-gr} and \eqref{eq:target-identity} give
\[
\cL_{\cT}(\bar f_n^{\rm gr})\lesssim B^2N_f^{-2(\beta+a)},
\qquad
\cR(\bar f_n^{\rm gr})\lesssim\cB^2+\alpha dB^2N_f^{2(k_\beta-\beta)}.
\]
Finally, the squared-distance bounds \eqref{eq:flow-squared-main}
imply
\begin{align*}
&d(\cB')^2\bE_{\cD_{\mx}}\bE_{\mz}
W_2^2(\wh P_{\mx\mid\mz},P_{\mx\mid\mz})
+\bE_{\cD_y}\bE_{\mz}W_2^2(\wh P_{y\mid\mz},P_{y\mid\mz})\\
&\quad\lesssim d(\cB')^2m^{-\frac{2\beta_{\mx}}{2\beta_{\mx}+d+p}}(\log m)^6
+n^{-\frac{2\beta_y}{2\beta_y+p}}(\log n)^7.
\end{align*}
Take expectation over $\cD_{\mathrm{flow}}$ in \eqref{eq:oracle-master}
and insert these bounds. Equation \eqref{eq:target-identity} identifies
$\cL_{\cT}(\wh f_n^\lambda)$ with the projected risk in the statement.
\end{proof}

The remaining arguments convert projected error into structural and
gradient error and establish the matching lower bounds.

\subsection{Approximate operator inversion on the structural network class}
\label{sec:inversion-proof}

\begin{lemma}\label{prop:inversion}
Let Assumptions \ref{ass:x}, \ref{ass:xsmooth}, \ref{ass:link} and
\ref{ass:reverse} hold, let $k$ be an integer with
$\max\{2,\beta\}\le k\le q+1$, $N\in\bN$, and
$g\in C^{k}([-1,1]^d)$.  Then
\begin{equation}\label{eq:inversion}
\|g\|_{L^2(P_{\mx})}
\lesssim\tau_\star N^{a}\|\cT g\|_{L^2(P_{\mz})}
+\bigl(\tau_\star c_{\cT}+1\bigr)
N^{-k}\sum_{j=1}^d\|\partial_j^kg\|_{L^2(\mathrm d\mx)} .
\end{equation}
\end{lemma}

\begin{proof}
Put $s=\lceil\beta\rceil-1$ and
$\zeta=\beta-s\in(0,1]$.  Since $s+1\le k$, the mean value theorem
on the compact cube gives, for $|\bgam|_1=s$,
\[
\sup_{\mx\ne\mx'}
\frac{|\partial^{\bgam}g(\mx)-\partial^{\bgam}g(\mx')|}
{\|\mx-\mx'\|_2^\zeta}
\lesssim\max_{|\boldsymbol\delta|_1\le s+1}
\|\partial^{\boldsymbol\delta}g\|_\infty<\infty.
\]
Thus $g\in\cH^\beta$ with a finite, possibly sample-dependent norm.
The forward link is imposed on the entire H\"older space and
therefore applies to $g-\cQ_Ng$.
The reverse link applies to $\cQ_Ng\in\cV_N$.
By linearity, norm equivalence, and Lemma \ref{lem:tail},
\begin{align*}
\|g\|_{L^2(P_{\mx})}
&=\|\cQ_Ng+(g-\cQ_Ng)\|_{L^2(P_{\mx})}\\
&\le\|\cQ_Ng\|_{L^2(P_{\mx})}+\|g-\cQ_Ng\|_{L^2(P_{\mx})}\\
&\le\tau_\star N^a\|\cT\cQ_Ng\|_{L^2(P_{\mz})}
+\|g-\cQ_Ng\|_{L^2(P_{\mx})}\\
&=\tau_\star N^a\|\cT g-\cT(g-\cQ_Ng)\|_{L^2(P_{\mz})}
+\|g-\cQ_Ng\|_{L^2(P_{\mx})}\\
&\le\tau_\star N^a\|\cT g\|_{L^2(P_{\mz})}
+\tau_\star N^a\|\cT(g-\cQ_Ng)\|_{L^2(P_{\mz})}
+\|g-\cQ_Ng\|_{L^2(P_{\mx})}\\
&\le\tau_\star N^a\|\cT g\|_{L^2(P_{\mz})}
+\tau_\star N^ac_{\cT}N^{-a}\|g-\cQ_Ng\|_{L^2(P_{\mx})}
+\|g-\cQ_Ng\|_{L^2(P_{\mx})}\\
&=\tau_\star N^a\|\cT g\|_{L^2(P_{\mz})}
+(1+\tau_\star c_{\cT})\|g-\cQ_Ng\|_{L^2(P_{\mx})}\\
&\le\tau_\star N^a\|\cT g\|_{L^2(P_{\mz})}
+(1+\tau_\star c_{\cT})\sqrt{C_u}\|g-\cQ_Ng\|_{L^2(\mathrm d\mx)}\\
&\lesssim\tau_\star N^a\|\cT g\|_{L^2(P_{\mz})}
+(1+\tau_\star c_{\cT})N^{-k}\sum_{j=1}^d\|\partial_j^kg\|_{L^2(\mathrm d\mx)}.
\end{align*}
This is \eqref{eq:inversion}.
\end{proof}

\subsection{Proof of Theorem \ref{thm:grad}}\label{sec:grad-proof}

\begin{proof}[Proof of Theorem \ref{thm:grad}]
Choose
\[
N_f=\lceil n^{\frac{1}{2\beta+2a+d}}\rceil,
\qquad
M_{\mx}=\lceil n^{\frac{2\beta+2a}{2\beta+2a+d}}\rceil,
\qquad M_y=\lceil n^{\frac{2\beta+2a}{2\beta+2a+d}}\log n\rceil.
\]
Taking $N=N_f$ in Lemma \ref{thm:represent}, we obtain
\[
\begin{aligned}
\cD&=\cO(\log n),\\
\cW,\cS
&\lesssim N_f^d
\lesssim n^{\frac{d}{2\beta+2a+d}},\\
\cB_{\theta,f}
&\lesssim N_f
\lesssim n^{\frac{1}{2\beta+2a+d}}.
\end{aligned}
\]
By \eqref{eq:maxsmooth-ineq} and the choice of
$\vartheta_{\mx}$,
\[
\frac{2\beta_y}{2\beta_y+p}\ge\frac{2\beta+2a}{2\beta+2a+d},
\qquad
\frac{2\vartheta_{\mx}\beta_{\mx}}{2\beta_{\mx}+d+p}
>\frac{2\beta+2a}{2\beta+2a+d}.
\]

\noindent\textbf{Projected error and derivative penalty.}
The chosen resolution satisfies $N_f\asymp n^{\frac{1}{2\beta+2a+d}}$ and tends
to infinity, so Lemma \ref{thm:comparator-gr} supplies an admissible
comparator for sufficiently large $n$.  The flow training sizes also
satisfy
\[
m^{-\frac{2\beta_{\mx}}{2\beta_{\mx}+d+p}}(\log m)^6
\lesssim n^{-\frac{2\vartheta_{\mx}\beta_{\mx}}{2\beta_{\mx}+d+p}}(\log n)^6=o(n^{-\frac{2\beta+2a}{2\beta+2a+d}}).
\]

Since $\ns\ge n$ and $N_f\asymp n^{\frac{1}{2\beta+2a+d}}$, monotonicity of
$x\mapsto\log(2+(N_f+1)x)/x$ gives
\[
\frac{\log(2+\ns(N_f+1))}{\ns}
\lesssim\frac{\log n}{n},
\qquad 1+K_y^2\lesssim\log n.
\]
The chosen particle counts therefore make the Monte Carlo
contributions $\lesssim n^{-\frac{2\beta+2a}{2\beta+2a+d}}$. Since
$\cB^2+\alpha d(\cB'')^2N_f^{2k_\beta}\lesssim N_f^{2k_\beta}$,
the statistical penalty contribution satisfies
\[
\lambda\{\cB^2+\alpha d(\cB'')^2N_f^{2k_\beta}\}
\frac{N_f^d\log(2+\ns(N_f+1))}{\ns}
\lesssim n^{-\frac{2\beta+2a}{2\beta+2a+d}}N_f^{2\beta+d}\frac{\log n}{n}
\lesssim n^{-\frac{2\beta+4a}{2\beta+2a+d}}\log n.
\]
Inserting these estimates into Lemma \ref{thm:oracle} yields
\begin{equation}\label{eq:proj-final}
\begin{aligned}
\bE\{\cL_{\cT}(\wh f_n^\lambda)+\lambda\cR(\wh f_n^\lambda)\}
&\lesssim n^{-\frac{2\beta+2a}{2\beta+2a+d}}(\log n)^7
+\frac{N_f^d\log n}{n}+N_f^{-2(\beta+a)}\\
&\quad+\lambda\{1+N_f^{2(k_\beta-\beta)}\}
+n^{-\frac{2\beta+4a}{2\beta+2a+d}}\log n\\
&\lesssim n^{-\frac{2\beta+2a}{2\beta+2a+d}}(\log n)^7.
\end{aligned}
\end{equation}
Nonnegativity proves \eqref{eq:grad-proj}; dividing
the penalty term by $\lambda$ also gives
\begin{equation}\label{eq:pen-final}
\bE\cR(\wh f_n^\lambda)
\lesssim N_f^{2(k_\beta-\beta)}(\log n)^7.
\end{equation}

\noindent\textbf{Structural error through approximate inversion.}
Both $\wh f_n^\lambda$ and $\bar f_n^{\rm gr}$ are pure RePU networks
with $q\ge k_\beta+1$, so their difference belongs to $C^{k_\beta}([-1,1]^d)$.
Density equivalence, Cauchy--Schwarz, and the quadratic penalty give
\begin{equation}\label{eq:h-seminorm}
\left\{\sum_{j=1}^d\|\partial_j^{k_\beta}(\wh f_n^\lambda-\bar f_n^{\rm gr})\|_{L^2(\mathrm d\mx)}\right\}^2
\le d\sum_{j=1}^d\|\partial_j^{k_\beta}(\wh f_n^\lambda-\bar f_n^{\rm gr})\|_{L^2(\mathrm d\mx)}^2
\le\frac{2d}{\alpha C_x}
\{\cR(\wh f_n^\lambda)+\cR(\bar f_n^{\rm gr})\}.
\end{equation}
Apply Lemma \ref{prop:inversion} at $N=N_f$.  Since
$\tau_\star\ge1$ and $c_{\cT}$ is fixed, its squared bound becomes
\begin{equation}\label{eq:h-sq}
\|\wh f_n^\lambda-\bar f_n^{\rm gr}\|_{L^2(P_{\mx})}^2
\lesssim\tau_\star^2\left[
N_f^{2a}\|\cT(\wh f_n^\lambda-\bar f_n^{\rm gr})\|_{L^2(P_{\mz})}^2
+N_f^{-2k_\beta}\{\cR(\wh f_n^\lambda)+\cR(\bar f_n^{\rm gr})\}\right].
\end{equation}
By linearity and the weak-norm comparator estimate,
\begin{equation}\label{eq:Th-sq}
\|\cT(\wh f_n^\lambda-\bar f_n^{\rm gr})\|_{L^2(P_{\mz})}^2
\lesssim\cL_{\cT}(\wh f_n^\lambda)+B^2N_f^{-2(\beta+a)}.
\end{equation}
Taking expectations in \eqref{eq:h-sq} and using
\eqref{eq:proj-final}--\eqref{eq:pen-final} and Lemma
\ref{thm:comparator-gr} gives
\begin{equation}\label{eq:h-final}
\begin{aligned}
\bE\|\wh f_n^\lambda-\bar f_n^{\rm gr}\|_{L^2(P_{\mx})}^2
&\lesssim\tau_\star^2\left[
N_f^{2a}n^{-\frac{2\beta+2a}{2\beta+2a+d}}(\log n)^7+N_f^{-2\beta}
+N_f^{-2k_\beta}\{1+N_f^{2(k_\beta-\beta)}(\log n)^7\}\right]\\
&\lesssim\tau_\star^2n^{-\frac{2\beta}{2\beta+2a+d}}(\log n)^7.
\end{aligned}
\end{equation}
The last step uses $N_f\asymp n^{\frac{1}{2\beta+2a+d}}$ and $k_\beta\ge\beta$.
Adding the comparator's squared $L^2(P_{\mx})$ error,
which is $\lesssim N_f^{-2\beta}$, proves \eqref{eq:grad-L2}.

\noindent\textbf{Gradient error by interpolation.}
Norm equivalence and \eqref{eq:h-final} imply
\begin{equation}\label{eq:grad-U}
\bE\|\wh f_n^\lambda-\bar f_n^{\rm gr}\|_{L^2(\mathrm d\mx)}^2
\lesssim\tau_\star^2n^{-\frac{2\beta}{2\beta+2a+d}}(\log n)^7.
\end{equation}
Moreover, \eqref{eq:pen-final} and the comparator penalty bound give
\begin{equation}\label{eq:grad-V}
\begin{aligned}
\bE\sum_{j=1}^d\|\partial_j^{k_\beta}(\wh f_n^\lambda-\bar f_n^{\rm gr})\|_{L^2(\mathrm d\mx)}^2
&\le\frac{2}{\alpha C_x}
\{\bE\cR(\wh f_n^\lambda)+\cR(\bar f_n^{\rm gr})\}\\
&\lesssim n^{\frac{2(k_\beta-\beta)}{2\beta+2a+d}}(\log n)^7.
\end{aligned}
\end{equation}
Apply Lemma \ref{lem:grad-interpolation} to $(\wh f_n^\lambda-\bar f_n^{\rm gr})$, followed by
H\"older's inequality with conjugate exponents $k_\beta/(k_\beta-1)$ and $k_\beta$:
\begin{align*}
&\bE\|\nabla(\wh f_n^\lambda-\bar f_n^{\rm gr})\|_{L^2(P_{\mx})}^2\\
&\quad\lesssim
\left(\bE\|\wh f_n^\lambda-\bar f_n^{\rm gr}\|_{L^2(\mathrm d\mx)}^2\right)^{1-1/k_\beta}
\left(\bE\sum_{j=1}^d\|\partial_j^{k_\beta}(\wh f_n^\lambda-\bar f_n^{\rm gr})\|_{L^2(\mathrm d\mx)}^2\right)^{1/k_\beta}\\
&\qquad+\bE\|\wh f_n^\lambda-\bar f_n^{\rm gr}\|_{L^2(\mathrm d\mx)}^2\\
&\lesssim\tau_\star^{2-2/k_\beta}n^{-\frac{2(\beta-1)}{2\beta+2a+d}}(\log n)^7
+\tau_\star^2n^{-\frac{2\beta}{2\beta+2a+d}}(\log n)^7\\
&\lesssim\tau_\star^2n^{-\frac{2(\beta-1)}{2\beta+2a+d}}(\log n)^7.
\end{align*}
Finally, Lemma \ref{thm:comparator-gr}(ii) and the density bound give
$\|\nabla\bar f_n^{\rm gr}-\nabla f_0\|_{L^2(P_{\mx})}^2
\lesssim N_f^{-2(\beta-1)}$.  Decomposing around this comparator
proves \eqref{eq:grad-grad}.
\end{proof}

\subsection{Rescaled bumps and the image condition}
\label{sec:bumps}

Both the compatibility lemma and the lower bound use functions of the
form $\epsilon N^{-\beta}\sum_{\iota=1}^{m_0}\omega_\iota\,\phi_\iota$ with
$m_0$ bumps and $|\omega_\iota|\le1$, where the $\phi_\iota$ are rescalings at the
mesh width of a fixed profile and have supports with disjoint interiors.
Recall $s=\lceil\beta\rceil-1$ and $\beta-s\in(0,1]$.

\begin{lemma}\label{lem:bump-holder}
Let $N\in\bN$, $A\ge1$, $\epsilon>0$, and let $g\in C^{s+1}([-1,1]^d)$
satisfy
\[
\max_{|\bgam|_1=\iota}\ \sup_{\mx\in[-1,1]^d}|\partial^{\bgam}g(\mx)|
\le\epsilon\,A\,N^{\iota-\beta},
\qquad 0\le\iota\le s+1 .
\]
Then $g\in\cH^{\beta}([-1,1]^d,\,2\sqrt d\,A\,\epsilon)$.  The same
holds, with the same proof, when $(d,\beta,s)$ is replaced by
$(p,\beta_y,\lceil\beta_y\rceil-1)$.
\end{lemma}

\begin{proof}
For $|\bgam|_1\le s$, since $N\ge1$ and $|\bgam|_1-\beta<0$,
\begin{align*}
\sup|\partial^{\bgam}g|&\le\epsilon AN^{|\bgam|_1-\beta}\\
&\le\epsilon A\\
&\le2\sqrt d\,A\epsilon .
\end{align*}
For $|\bgam|_1=s$ and $\mx\ne\mx'$ in the convex set $[-1,1]^d$, the mean
value theorem, the Cauchy--Schwarz inequality, and the inequality
$\min\{u,v\}\le u^{1-\theta}v^{\theta}$ for $u,v\ge0$ with
$\theta:=\beta-s\in(0,1]$ give
\begin{align*}
|\partial^{\bgam}g(\mx)-\partial^{\bgam}g(\mx')|
&\le\min\Bigl\{2\sup|\partial^{\bgam}g|,\
\sqrt d\,\max_{l}\sup|\partial_l\partial^{\bgam}g|\,\|\mx-\mx'\|_2\Bigr\}\\
&\le\epsilon A\min\bigl\{2N^{s-\beta},\ \sqrt d\,N^{s+1-\beta}\|\mx-\mx'\|_2\bigr\}\\
&\le\epsilon A\,\bigl(2N^{s-\beta}\bigr)^{1-\theta}
\bigl(\sqrt d\,N^{s+1-\beta}\|\mx-\mx'\|_2\bigr)^{\theta}\\
&=\epsilon A\,2^{1-\theta}d^{\theta/2}\,N^{(s-\beta)(1-\theta)+(s+1-\beta)\theta}\,\|\mx-\mx'\|_2^{\theta}\\
&=\epsilon A\,2^{1-\theta}d^{\theta/2}\,N^{s-\beta+\theta}\,\|\mx-\mx'\|_2^{\beta-s}\\
&\le2\sqrt d\,A\epsilon\,\|\mx-\mx'\|_2^{\beta-s},
\end{align*}
because $s-\beta+\theta=0$.
\end{proof}

\begin{lemma}\label{lem:compat}
Suppose that Assumptions \ref{ass:x}, \ref{ass:xsmooth} and
\ref{ass:reverse} hold, that $q\ge k_\beta+1$, and that for every
$B'>0$,
\[
\cT[\cH^\beta([-1,1]^d,B')]
\subseteq\cH^{\beta_y}([-1,1]^p,C_{\cT,\mz}B').
\]
Then
\[
\frac{\beta_y}{p}\le\frac{\beta+a}{d}.
\]
If \eqref{eq:maxsmooth-ineq} also holds, then \eqref{eq:maxsmooth}
holds and $a\ge d+\max\{1,d/p\}\beta_{\mx}$.
\end{lemma}

\begin{proof}
\noindent\textbf{Local splines with vanishing moments.}
Let $r=\lceil\beta_{\mx}\rceil$ and use the mesh $h_N=2/N$ of
\eqref{eq:bspline-scaled}. For $N\ge 2(q+1+r)$ take
\[
\cJ'=\bigl\{(q+1+r)\bj:\ \bj\in
\{0,\ldots,\lfloor N/(q+1+r)\rfloor-1\}^d\bigr\},
\qquad m_0=|\cJ'|\asymp N^d .
\]
For $\bl\in\cJ'$, with $\mathbf e_1=(1,0,\ldots,0)$, put
\[
b_{\bl}=\sum_{j=0}^r(-1)^j\binom rj\omega_{N,\bl+j\mathbf e_1}\in\cV_N,
\qquad
\mx_{\bl}=(t_{N,\ell_1},\ldots,t_{N,\ell_d}).
\]
By \eqref{eq:tensor-bspline} and Lemma \ref{lem:bspline-basic},
\begin{align*}
\operatorname{supp} b_{\bl}
&\subseteq\mx_{\bl}+[0,(q+1+r)h_N]^d\subseteq[-1,1]^d,\\
b_{\bl}(\mx_{\bl}+h_N\mathbf u)
&=\prod_{l=1}^d\frac{u_l^q}{q!},\qquad \mathbf u\in(0,1)^d.
\end{align*}
The displayed cubes have disjoint interiors. Hence
\begin{equation}\label{eq:compat-local}
\begin{aligned}
\|b_{\bl}\|_{L^1(\mathrm d\mx)}
&\le ((q+1+r)h_N)^d\,2^r\|\iota_q\|_\infty^d\lesssim N^{-d},\\
\|b_{\bl}\|_{L^2(\mathrm d\mx)}^2
&\ge h_N^d\left(\int_0^1\frac{u^{2q}}{(q!)^2}\,\mathrm du\right)^d
=\frac{h_N^d}{((2q+1)(q!)^2)^d}.
\end{aligned}
\end{equation}
For any polynomial $P$ of total degree at most $r-1$, translation and
\eqref{eq:fwd-diff} give
\begin{align*}
\int_{[-1,1]^d} b_{\bl}(\mx)P(\mx)\,\mathrm d\mx
&=\int_{\bR^d}\omega_{N,\bl}(\mx)
\sum_{j=0}^r(-1)^j\binom rj P(\mx+jh_N\mathbf e_1)\,\mathrm d\mx\\
&=0,
\end{align*}
where
\[
\deg_t P(\mx+th_N\mathbf e_1)<r
\quad\Longrightarrow\quad
\sum_{j=0}^r(-1)^j\binom rjP(\mx+jh_N\mathbf e_1)
=(-1)^r\left.\Delta_t^r P(\mx+th_N\mathbf e_1)\right|_{t=0}=0 .
\]
With $P=T^{r-1}_{\mx_{\bl}}p(\cdot\mid\mz)$ in
Lemma \ref{lem:taylor}, we obtain
\begin{align*}
|\cT b_{\bl}(\mz)|
&=\left|\int_{[-1,1]^d}b_{\bl}(\mx)
\{p(\mx\mid\mz)-T^{r-1}_{\mx_{\bl}}p(\mx\mid\mz)\}\,\mathrm d\mx\right|\\
&\lesssim B\|b_{\bl}\|_{L^1(\mathrm d\mx)}
       \bigl(\sqrt d\,(q+1+r)h_N\bigr)^{\beta_{\mx}}
\lesssim N^{-d-\beta_{\mx}} .
\end{align*}

\noindent\textbf{A common approximation in the instrument coordinates.}
Use $A_M$ of Lemma \ref{lem:qi} on $[-1,1]^p$ with auxiliary
spline degree $q'=\max\{r,\lceil\beta_y\rceil\}$. This degree is used
only for approximation in $\mz$. The structural sieve retains degree $q$.
By Lemmas \ref{lem:bspline-calc}(iv), \ref{lem:qi} and
\ref{lem:jackson}, for $\gamma\in\{\beta_{\mx},\beta_y\}$,
\begin{align*}
\operatorname{rank}(A_M)&\le(M+q')^p,\\
\|(I-A_M)g\|_\infty
&\lesssim\min\bigl\{\|g\|_\infty,\,
M^{-\gamma}\|g\|_{\cH^\gamma([-1,1]^p)}\bigr\}.
\end{align*}
For sufficiently large $N$ choose $M=\lfloor(m_0/2)^{1/p}\rfloor-q'$.
Then $M\asymp N^{d/p}$ and $(M+q')^p\le m_0/2$.
Set $R_{\bl}=(I-A_M)\cT b_{\bl}$. By the finite point-value
formula \eqref{eq:qi-point} in each coordinate and \eqref{eq:Tdef},
\begin{align*}
(A_M\cT b_{\bl})(\mz)
&=\sum_{\bj\in[M_M]^p}\Bigl(\prod_{l=1}^p\psi_{M,j_l}(z_l)\Bigr)
\int_{[-1,1]^d}b_{\bl}(\mx)\,
p(\mx\mid \xi_{M,j_1},\ldots,\xi_{M,j_p})\,\mathrm d\mx\\
&=\int_{[-1,1]^d}b_{\bl}(\mx)\,[A_M p(\mx\mid\cdot)](\mz)\,\mathrm d\mx,\\
R_{\bl}(\mz)
&=\int_{[-1,1]^d}b_{\bl}(\mx)\,[(I-A_M)p(\mx\mid\cdot)](\mz)\,\mathrm d\mx .
\end{align*}
By Assumption \ref{ass:xsmooth} and \eqref{eq:compat-local},
\begin{align*}
\|R_{\bl}\|_\infty
&\lesssim\|\cT b_{\bl}\|_\infty\lesssim N^{-d-\beta_{\mx}},\\
\|R_{\bl}\|_\infty
&\le\int_{[-1,1]^d}|b_{\bl}(\mx)|
\|(I-A_M)p(\mx\mid\cdot)\|_\infty\,\mathrm d\mx\\
&\lesssim BM^{-\beta_{\mx}}\|b_{\bl}\|_{L^1(\mathrm d\mx)}
\lesssim N^{-d-(d/p)\beta_{\mx}} .
\end{align*}
Consequently,
\begin{equation}\label{eq:compat-uniform}
\max_{\bl\in\cJ'}\|R_{\bl}\|_\infty
\lesssim N^{-d}\min\{N^{-\beta_{\mx}},N^{-(d/p)\beta_{\mx}}\}
=N^{-d-\max\{1,d/p\}\beta_{\mx}}.
\end{equation}

\noindent\textbf{Using the image bound for all signs.}
For $\varepsilon\in\{-1,1\}^{\cJ'}$ write
$g_\varepsilon=\sum_{\bl\in\cJ'}\varepsilon_{\bl}b_{\bl}$.
By disjointness of the interiors, continuity and Lemma
\ref{lem:inverse}, for $|\bgam|_1\le k_\beta\le q-1$,
\begin{align*}
\|g_\varepsilon\|_\infty&\le 2^r\|\iota_q\|_\infty^d,\\
\|\partial^{\bgam}(N^{-\beta}g_\varepsilon)\|_\infty
&\le N^{-\beta}(c_{\rm inv}N)^{|\bgam|_1}\|g_\varepsilon\|_\infty
\lesssim N^{|\bgam|_1-\beta}.
\end{align*}
Lemma \ref{lem:bump-holder} and the assumed inclusion yield
\[
\max_\varepsilon\|\cT g_\varepsilon\|_{\cH^{\beta_y}([-1,1]^p)}
\le C_{\cT,\mz}\max_\varepsilon
\|g_\varepsilon\|_{\cH^\beta([-1,1]^d)}
\lesssim N^\beta .
\]
Thus for each $\mz\in[-1,1]^p$,
\begin{equation}\label{eq:compat-image}
\begin{aligned}
\sum_{\bl\in\cJ'}|R_{\bl}(\mz)|
&=\max_\varepsilon\left|\sum_{\bl\in\cJ'}\varepsilon_{\bl}R_{\bl}(\mz)\right|
=\max_\varepsilon\big|[(I-A_M)\cT g_\varepsilon](\mz)\big|\\
&\lesssim M^{-\beta_y}\max_\varepsilon
\|\cT g_\varepsilon\|_{\cH^{\beta_y}([-1,1]^p)}
\lesssim N^{\beta-d\beta_y/p}.
\end{aligned}
\end{equation}

\noindent\textbf{Comparison with the reverse link.}
Take a Euclidean orthonormal basis $u^{(1)},\ldots,u^{(L)}$
of the kernel of the linear map
\[
u\in\bR^{\cJ'}\longmapsto
A_M\cT\left(\sum_{\bl\in\cJ'}u_{\bl} b_{\bl}\right).
\]
Then $L\ge m_0-\operatorname{rank}(A_M)\ge m_0/2$. For each $j\le L$,
\begin{align*}
v_j&=\sum_{\bl\in\cJ'}u^{(j)}_{\bl}b_{\bl}\in\cV_N,\qquad
\sum_{\bl\in\cJ'}u^{(j)}_{\bl}R_{\bl}=(I-A_M)\cT v_j=\cT v_j,\\
\|v_j\|_{L^2(P_{\mx})}^2
&\ge C_x\int_{[-1,1]^d}
\left|\sum_{\bl\in\cJ'}u^{(j)}_{\bl}b_{\bl}(\mx)\right|^2\mathrm d\mx\\
&= C_x\sum_{\bl\in\cJ'}|u^{(j)}_{\bl}|^2
\|b_{\bl}\|_{L^2(\mathrm d\mx)}^2
\gtrsim N^{-d}\|u^{(j)}\|_2^2=N^{-d}.
\end{align*}
Bessel's inequality in $\bR^{\cJ'}$ and Assumption \ref{ass:reverse} give
\begin{equation}\label{eq:compat-bessel}
\begin{aligned}
\sum_{\bl\in\cJ'}\|R_{\bl}\|_{L^2(P_{\mz})}^2
&\ge\int\sum_{j=1}^L
\left|\sum_{\bl\in\cJ'}u^{(j)}_{\bl}R_{\bl}(\mz)\right|^2
P_{\mz}(\mathrm d\mz)\\
&=\sum_{j=1}^L\|\cT v_j\|_{L^2(P_{\mz})}^2
\ge\tau_\star^{-2}N^{-2a}\sum_{j=1}^L\|v_j\|_{L^2(P_{\mx})}^2\\
&\gtrsim LN^{-d-2a}\gtrsim N^{-2a}.
\end{aligned}
\end{equation}
Combining \eqref{eq:compat-image} and \eqref{eq:compat-bessel} gives
\begin{align*}
N^{-2a}
&\lesssim \int\sum_{\bl\in\cJ'}|R_{\bl}(\mz)|^2\,P_{\mz}(\mathrm d\mz)\\
&\le\int\left(\sum_{\bl\in\cJ'}|R_{\bl}(\mz)|\right)^2 P_{\mz}(\mathrm d\mz)
\lesssim N^{2\beta-2d\beta_y/p},\\
N^{2(d\beta_y/p-\beta-a)}&\lesssim1
\quad\Longrightarrow\quad\frac{\beta_y}{p}\le\frac{\beta+a}{d}.
\end{align*}
Under \eqref{eq:maxsmooth-ineq}, $\beta_y/p=(\beta+a)/d$ and
$\beta-d\beta_y/p=-a$. Consequently,
\[
\frac{2\beta_y}{2\beta_y+p}
=\frac{2\beta_y/p}{2\beta_y/p+1}
=\frac{2(\beta+a)/d}{2(\beta+a)/d+1}
=\frac{2\beta+2a}{2\beta+2a+d}.
\]
Using \eqref{eq:compat-uniform}--\eqref{eq:compat-bessel},
\begin{align*}
N^{-2a}
&\lesssim \int\sum_{\bl\in\cJ'}|R_{\bl}(\mz)|^2\,P_{\mz}(\mathrm d\mz)\\
&\le \max_{\bl\in\cJ'}\|R_{\bl}\|_\infty
\int\sum_{\bl\in\cJ'}|R_{\bl}(\mz)|\,P_{\mz}(\mathrm d\mz)\\
&\lesssim N^{-d-\max\{1,d/p\}\beta_{\mx}}N^{-a},\\
N^{d+\max\{1,d/p\}\beta_{\mx}-a}&\lesssim1
\quad\Longrightarrow\quad a\ge d+\max\{1,d/p\}\beta_{\mx}.
\end{align*}
Together with Lemma \ref{lem:link-cap} under Assumption
\ref{ass:link}, this proves \eqref{eq:link-range}.
\end{proof}

\subsection{A fixed outcome submodel}\label{sec:tilt-model}

\begin{lemma}\label{lem:tilt-model}
Let $R_0,\delta_y,\cG_y$ and $P_g$ be as in
\eqref{eq:tilt-radius}--\eqref{eq:tilt-model}.
For every $g\in\cG_y$, $P_g$ satisfies Assumption \ref{ass:y} and
$\bE_{P_g}[y\mid\mz]=g(\mz)$.  Moreover, for $g,h\in\cG_y$,
\begin{equation}\label{eq:tilt-KL}
K(P_g,P_h)\le\frac{3}{C_\ell R_0^2}
\|g-h\|_{L^2(P_{\mz})}^2,
\end{equation}
where $K$ denotes Kullback--Leibler divergence.
\end{lemma}

\begin{proof}
Let $\pi_0(\mathrm dw)=(2R_0)^{-1}\1_{[-R_0,R_0]}(w)\,\mathrm dw$
and $\psi(w)=3w/R_0^2$ on this interval.  Extend $\psi$ by zero
outside it, so that the likelihood ratio is also defined on $[-R,R]$.
Symmetry and direct integration give
\begin{align*}
\int\psi(w)\,\pi_0(\mathrm dw)
&=\frac{3}{2R_0^3}\int_{-R_0}^{R_0}w\,\mathrm dw=0,\\*
\int w\psi(w)\,\pi_0(\mathrm dw)
&=\frac{3}{2R_0^3}\int_{-R_0}^{R_0}w^2\,\mathrm dw
=\frac{3}{2R_0^3}\frac{2R_0^3}{3}=1,\\*
\int\psi(w)^2\,\pi_0(\mathrm dw)
&=\frac{9}{2R_0^5}\int_{-R_0}^{R_0}w^2\,\mathrm dw
=\frac{3}{R_0^2},\qquad
\|\psi\|_\infty=\frac3{R_0}.
\end{align*}
Consequently, with $\varrho_g(w\mid\mz)=1+\psi(w)g(\mz)$,
\begin{align*}
\int\varrho_g(w\mid\mz)\,\pi_0(\mathrm dw)
&=1+g(\mz)\int\psi\,\mathrm d\pi_0=1,\\
\varrho_g(w\mid\mz)
&\ge1-\|\psi\|_\infty\|g\|_\infty
\ge1-\frac{3\delta_y}{R_0}\ge C_\ell,\\
\|\varrho_g(w\mid\cdot)\|_{\cH^{\beta_y}}
&\le1+|\psi(w)|\|g\|_{\cH^{\beta_y}}
\le1+\frac{3\delta_y}{R_0}\le B,\\
\bE_{P_g}[y\mid\mz]
&=\int w\{1+\psi(w)g(\mz)\}\,\pi_0(\mathrm dw)
+\sigma_\varepsilon\bE\varepsilon\\
&=\int w\,\pi_0(\mathrm dw)
+g(\mz)\int w\psi(w)\,\pi_0(\mathrm dw)=g(\mz).
\end{align*}
Here $|w|\le R_0\le R$, and the Gaussian variable is independent by
construction.  These identities verify all parts of Assumption
\ref{ass:y}.

Define
\[
p_0(y):=\int\varphi_{\sigma_\varepsilon}(y-w)\,\pi_0(\mathrm dw),
\qquad
b(y):=\int\varphi_{\sigma_\varepsilon}(y-w)\psi(w)\,\pi_0(\mathrm dw).
\]
The conditional densities satisfy
\begin{align*}
p_g(y\mid\mz)
&=\int\varphi_{\sigma_\varepsilon}(y-w)
\{1+\psi(w)g(\mz)\}\,\pi_0(\mathrm dw)
=p_0(y)+g(\mz)b(y),\\*
p_g(y\mid\mz)-p_h(y\mid\mz)
&=\{g(\mz)-h(\mz)\}b(y),\\*
p_h(y\mid\mz)
&\ge C_\ell\int\varphi_{\sigma_\varepsilon}(y-w)\,\pi_0(\mathrm dw)
=C_\ell p_0(y)>0.
\end{align*}
Cauchy--Schwarz and Tonelli's theorem imply
\begin{align*}
b(y)^2
&=\left\{\int \sqrt{\varphi_{\sigma_\varepsilon}(y-w)}
\sqrt{\varphi_{\sigma_\varepsilon}(y-w)}\psi(w)\,\pi_0(\mathrm dw)\right\}^2\\*
&\le p_0(y)\int\varphi_{\sigma_\varepsilon}(y-w)
\psi(w)^2\,\pi_0(\mathrm dw),\\*
\int_{\bR}\frac{b(y)^2}{p_0(y)}\,\mathrm dy
&\le\int_{\bR}\int\varphi_{\sigma_\varepsilon}(y-w)
\psi(w)^2\,\pi_0(\mathrm dw)\,\mathrm dy\\*
&=\int\psi(w)^2
\left\{\int_{\bR}\varphi_{\sigma_\varepsilon}(y-w)\,\mathrm dy\right\}
\pi_0(\mathrm dw)=\frac3{R_0^2}.
\end{align*}
For probability densities $p,q$ with $q>0$, the inequality
$\log x\le x-1$ yields
\begin{align*}
\int p\log(p/q)
&\le\int p(p/q-1)
=\int\frac{p^2-pq}{q}\\*
&=\int\frac{(p-q)^2}{q}+\int(p-q)
=\int\frac{(p-q)^2}{q}.
\end{align*}
Applying this inequality conditionally on $\mz$ gives
\begin{align*}
K(P_g,P_h)
&=\int\!\int p_g(y\mid\mz)
\log\frac{p_g(y\mid\mz)}{p_h(y\mid\mz)}\,\mathrm dy\,P_{\mz}(\mathrm d\mz)\\*
&\le\int\!\int\frac{\{p_g(y\mid\mz)-p_h(y\mid\mz)\}^2}
{p_h(y\mid\mz)}\,\mathrm dy\,P_{\mz}(\mathrm d\mz)\\*
&\le\frac1{C_\ell}\int|g(\mz)-h(\mz)|^2P_{\mz}(\mathrm d\mz)
\int\frac{b(y)^2}{p_0(y)}\,\mathrm dy\\*
&\le\frac{3}{C_\ell R_0^2}\|g-h\|_{L^2(P_{\mz})}^2.
\end{align*}
This proves \eqref{eq:tilt-KL}.
\end{proof}

\begin{lemma}
\label{lem:tilt-local}
Suppose that Assumption \ref{ass:outcome-richness} holds.  For
$g\in\cG_y$, define
\[
A_{\mathrm{app},y}(g):=
\sup_{\substack{\wt n\in\bN\\\wt n\ge2}}
N_y(\wt n)^{\beta_y}
\left\{\inf_{v\in\cF_{v,y}}
\frac1{T_y}\int_0^{T_y}\bE_{P_g}\bigl|v(t,Y_t,\mz)-v_g^*(t,Y_t,\mz)\bigr|^2\,\mathrm dt\right\}^{1/2},
\]
where $T_y=T_y(\wt n)$ is the sequence in \eqref{eq:flow-assembly-tuning}.
There exist $g_\circ\in\cH^{\beta_y}([-1,1]^p)$,
$\delta_{y,\circ}>0$ and $A_{y,\star}\ge1$ such that
\begin{equation}\label{eq:local-y-interface}
\begin{aligned}
\|g_\circ\|_{\cH^{\beta_y}}+\delta_{y,\circ}&\le\delta_y,\\
\sup_{\|g-g_\circ\|_{\cH^{\beta_y}}\le\delta_{y,\circ}}
A_{\mathrm{app},y}(g)&\le A_{y,\star}<\infty.
\end{aligned}
\end{equation}
If Assumption \ref{ass:Tsmooth} also holds, put
\[
B_0:=\min\{B/2,\delta_y/(2C_{\cT,\mz})\},
\qquad
\cF_0:=\cH^\beta([-1,1]^d,B_0).
\]
There likewise exist $f_{\mathrm{ctr}}\in\cH^\beta([-1,1]^d)$,
$\delta_{f,\mathrm{ctr}}>0$ and $A_{f,\star}\ge1$ such that
\begin{equation}\label{eq:local-f-interface}
\begin{aligned}
\|f_{\mathrm{ctr}}\|_{\cH^\beta}+\delta_{f,\mathrm{ctr}}&\le B_0,\\
\sup_{\|f-f_{\mathrm{ctr}}\|_{\cH^\beta}\le\delta_{f,\mathrm{ctr}}}
A_{\mathrm{app},y}(\cT f)&\le A_{f,\star}<\infty.
\end{aligned}
\end{equation}
\end{lemma}

\begin{proof}
We first prove continuity of each approximation error, then apply
Baire's theorem in the two H\"older spaces separately.

\noindent\textbf{Dependence of the velocity on the conditional mean.}
Use the fixed mixing law $\pi_0$ and profile $\psi$ from Lemma
\ref{lem:tilt-model}, and the Gaussian variance $s_t^2$ in
\eqref{eq:st-def}. For a constant function with value
$c\in[-\delta_y,\delta_y]$, Bayes' formula gives
\[
\bE_{P_c}[w\mid Y_t=u,\mz]
=\frac{\int w\{1+\psi(w)c\}\varphi_{s_t}(u-tw)\,\pi_0(\mathrm dw)}
{\int\{1+\psi(w)c\}\varphi_{s_t}(u-tw)\,\pi_0(\mathrm dw)}.
\]
The denominator is positive because
$1+\psi(w)c\ge1-3\delta_y/R_0\ge3/4$. Differentiating this quotient
with respect to $c$ yields
\begin{align*}
\frac{\partial}{\partial c}\bE_{P_c}[w\mid Y_t=u,\mz]
&=\bE_{P_c}\left[\frac{w\psi(w)}{1+\psi(w)c}\Bigm|Y_t=u,\mz\right]\\
&\quad-\bE_{P_c}[w\mid Y_t=u,\mz]
\bE_{P_c}\left[\frac{\psi(w)}{1+\psi(w)c}\Bigm|Y_t=u,\mz\right],\\
\left|\frac{\partial}{\partial c}\bE_{P_c}[w\mid Y_t=u,\mz]\right|
&\le2R_0\sup_{|w|\le R_0}\frac{|\psi(w)|}{1+\psi(w)c}
\le12.
\end{align*}
For the law $P_g$, the same conditional mean is obtained by setting
$c=g(\mz)$. Thus \eqref{eq:vy-J3}, the lower bound for $s_t^2$ in
\eqref{eq:st-bounds}, and the mean value theorem imply
\begin{equation}\label{eq:tilt-velocity-continuity}
|v_g^*(t,u,\mz)-v_h^*(t,u,\mz)|
\le\frac{12(1-t)}{s_t^2}|g(\mz)-h(\mz)|
\lesssim\|g-h\|_\infty.
\end{equation}
\noindent\textbf{Continuity of the approximation error.}
For $T\in(0,1)$, let $\nu_{g,T}$ be the law of $(t,Y_t,\mz)$ under
$P_g$ when $t$ is independent and uniform on $[0,T]$. Its conditional density is
\begin{align*}
k_g(t,u,\mz)
&=\int\varphi_{s_t}(u-tw)\{1+\psi(w)g(\mz)\}\,\pi_0(\mathrm dw),\\
\nu_{g,T}(\mathrm dt\,\mathrm du\,\mathrm d\mz)
&=\frac{\1_{[0,T]}(t)}{T}k_g(t,u,\mz)
\,\mathrm dt\,\mathrm du\,P_{\mz}(\mathrm d\mz).
\end{align*}
The density for $g=0$ is positive, and
\begin{align*}
k_h(t,u,\mz)&\ge C_\ell k_0(t,u,\mz)>0,\\
|k_g(t,u,\mz)-k_h(t,u,\mz)|
&\le |g(\mz)-h(\mz)|
\int\varphi_{s_t}(u-tw)|\psi(w)|\,\pi_0(\mathrm dw)\\
&\le\|\psi\|_\infty\|g-h\|_\infty k_0(t,u,\mz),\\
\left|\frac{\mathrm d\nu_{g,T}}{\mathrm d\nu_{h,T}}-1\right|
&=\frac{|k_g-k_h|}{k_h}
\le\frac{\|\psi\|_\infty}{C_\ell}\|g-h\|_\infty.
\end{align*}
Conditionally on $w,\mz$, $Y_t$ is Gaussian with mean $tw$ and
variance $s_t^2$. For every $g\in\cG_y$ and $T\in(0,1)$,
\begin{align*}
\int(1+|u|)^2\,\mathrm d\nu_{g,T}
&=\frac1T\int_0^T\bE_{P_g}(1+|Y_t|)^2\,\mathrm dt\\
&\le2+\frac2T\int_0^T\bE_{P_g}|Y_t|^2\,\mathrm dt\\
&\le2+\frac2T\int_0^T\{t^2R_0^2+s_t^2\}\,\mathrm dt\\
&\le2+2R_0^2+2\max\{1,\sigma_\varepsilon^2\}<\infty.
\end{align*}
Fix $\wt n\ge2$, put $T=T_y(\wt n)$, and take $v\in\cF_{v,y}$.
The preceding bounds, Lemma \ref{prop:vy-reg}(i),
\eqref{eq:tilt-velocity-continuity}, and the envelope
$|v|\le K_y(\wt n)$ give
\begin{align*}
&\left|\int|v-v_g^*|^2\,\mathrm d\nu_{g,T}
-\int|v-v_h^*|^2\,\mathrm d\nu_{h,T}\right|\\
&\quad\le\int |v_g^*-v_h^*|(2|v|+|v_g^*|+|v_h^*|)
\,\mathrm d\nu_{g,T}
+\int |v-v_h^*|^2
\left|\frac{\mathrm d\nu_{g,T}}{\mathrm d\nu_{h,T}}-1\right|
\,\mathrm d\nu_{h,T}\\
&\quad\lesssim\|g-h\|_\infty
\left[\int\{K_y(\wt n)+1+|u|\}\,\mathrm d\nu_{g,T}
+\int\{K_y(\wt n)^2+(1+|u|)^2\}\,\mathrm d\nu_{h,T}\right]\\
&\quad\lesssim\{1+K_y(\wt n)^2\}\|g-h\|_\infty.
\end{align*}
The class is nonempty by Assumption \ref{ass:outcome-richness}.
Taking infima and interchanging $g,h$ gives
\begin{align*}
&\left|\begin{aligned}
&\inf_{v\in\cF_{v,y}}
\frac1T\int_0^T\bE_{P_g}|v(t,Y_t,\mz)-v_g^*(t,Y_t,\mz)|^2\,\mathrm dt-\inf_{v\in\cF_{v,y}}
\frac1T\int_0^T\bE_{P_h}|v(t,Y_t,\mz)-v_h^*(t,Y_t,\mz)|^2\,\mathrm dt
\end{aligned}\right|\\
&\qquad\lesssim\{1+K_y(\wt n)^2\}\|g-h\|_{\cH^{\beta_y}}.
\end{align*}
Thus, for each fixed $\wt n$, the infimum of the integrated
squared approximation error at $T_y(\wt n)$ is continuous in $g$. For every integer
$j\ge1$, the level set
\begin{equation}\label{eq:closed-interface-level}
\begin{aligned}
E_j&:=\{g\in\cG_y:A_{\mathrm{app},y}(g)\le j\}\\
&=\bigcap_{\substack{\wt n\in\bN\\\wt n\ge2}}
\left\{g\in\cG_y:
\inf_{v\in\cF_{v,y}}
\frac1{T_y}\int_0^{T_y}\bE_{P_g}|v(t,Y_t,\mz)-v_g^*(t,Y_t,\mz)|^2\,\mathrm dt
\le j^2N_y(\wt n)^{-2\beta_y}\right\}
\end{aligned}
\end{equation}
is relatively closed, with $T_y=T_y(\wt n)$ in each set of the intersection.

\noindent\textbf{Completeness and the local uniform bound.}
The H\"older spaces used here are Banach spaces under the norm
specified in Definition \ref{sec:prelim-holder}.  To verify this directly,
let $(u_l)$ be a Cauchy sequence in $\cH^\gamma([-1,1]^r)$ and put
$s=\lceil\gamma\rceil-1$.  For $|\balp|_1\le s$, the sequence
$\partial^{\balp}u_l$ converges uniformly to a continuous function
$h_{\balp}$.  If $|\balp|_1<s$ and the coordinate segment is in the
cube, the fundamental theorem of calculus gives
\begin{align*}
h_{\balp}(\mx+t\mathbf e_j)-h_{\balp}(\mx)
&=\lim_{l\to\infty}
\{\partial^{\balp}u_l(\mx+t\mathbf e_j)-\partial^{\balp}u_l(\mx)\}\\*
&=\lim_{l\to\infty}\int_0^t
\partial^{\balp+\mathbf e_j}u_l(\mx+a\mathbf e_j)\,\mathrm da\\*
&=\int_0^t h_{\balp+\mathbf e_j}(\mx+a\mathbf e_j)\,\mathrm da.
\end{align*}
Consequently $u:=h_{\mathbf0}$ satisfies
$\partial^{\balp}u=h_{\balp}$ for $|\balp|_1\le s$.
Passing to the limit in the top-order difference quotients yields,
for each $l$,
\begin{align*}
\|u_l-u\|_{\cH^\gamma}
&\le\liminf_{k\to\infty}\|u_l-u_k\|_{\cH^\gamma},\\*
\lim_{l\to\infty}\|u_l-u\|_{\cH^\gamma}&=0.
\end{align*}
The same argument with $s=0$ applies without derivative identities.
In particular, each closed H\"older ball is a complete metric space.

Let $\mathbb B$ be a Banach space and
$F=\{u\in\mathbb B:\|u\|_{\mathbb B}\le R_*\}$ with $R_*>0$.
If $F=\bigcup_{j\ge1}F_j$ with each $F_j$ relatively closed, Baire's
theorem provides $j_*$, $u_*\in F$ and $\eta>0$ such that
\[
\{u\in F:\|u-u_*\|_{\mathbb B}<\eta\}\subseteq F_{j_*}.
\]
Choose $\theta\in(0,1)$ with $\theta\|u_*\|_{\mathbb B}<\eta/2$,
and set
\begin{align*}
u_\circ&:=(1-\theta)u_*,
\qquad \|u_\circ-u_*\|_{\mathbb B}=\theta\|u_*\|_{\mathbb B}<\eta/2,\\*
r_*&:=\tfrac12\min\{R_*-\|u_\circ\|_{\mathbb B},\,\eta-\|u_\circ-u_*\|_{\mathbb B}\}>0.
\end{align*}
For $\|u-u_\circ\|_{\mathbb B}\le r_*$,
\begin{align*}
\|u\|_{\mathbb B}
&\le\|u_\circ\|_{\mathbb B}+r_*\le R_*,\\*
\|u-u_*\|_{\mathbb B}
&\le r_*+\|u_\circ-u_*\|_{\mathbb B}
\le(\eta+\|u_\circ-u_*\|_{\mathbb B})/2<\eta.
\end{align*}
Thus the closed ball of radius $r_*$ about $u_\circ$ lies in
$F_{j_*}$ and $\|u_\circ\|_{\mathbb B}+r_*\le R_*$.

Assumption \ref{ass:outcome-richness} gives
$A_{\mathrm{app},y}(g)\le A_g<\infty$ for every $g\in\cG_y$; hence
\[
\cG_y=\bigcup_{j=1}^{\infty}E_j.
\]
Apply the preceding construction with
$\mathbb B=\cH^{\beta_y}([-1,1]^p)$, $F=\cG_y$, $R_*=\delta_y$
and $F_j=E_j$.  It gives a center $g_\circ$, a radius
$\delta_{y,\circ}>0$ and an integer $A_{y,\star}\ge1$ satisfying
\eqref{eq:local-y-interface}.

\noindent\textbf{Local uniformity in the structural space.}
Assumption \ref{ass:Tsmooth} and linearity of $\cT$ imply
\begin{align*}
\|\cT f-\cT h\|_{\cH^{\beta_y}}
&=\|\cT(f-h)\|_{\cH^{\beta_y}}
\le C_{\cT,\mz}\|f-h\|_{\cH^\beta},\\*
\sup_{f\in\cF_0}\|\cT f\|_{\cH^{\beta_y}}
&\le C_{\cT,\mz}B_0\le\delta_y/2.
\end{align*}
Thus $\cT:\cF_0\to\cG_y$ is continuous and, for $j\ge1$,
\[
F_j:=\{f\in\cF_0:A_{\mathrm{app},y}(\cT f)\le j\}
=\cF_0\cap\cT^{-1}(E_j)
\]
is relatively closed.  The pointwise approximation assumption gives
\[
\cF_0=\bigcup_{j=1}^{\infty}F_j.
\]
Apply the same closed-cover argument in
$\mathbb B=\cH^\beta([-1,1]^d)$ with $R_*=B_0$.
It yields a center $f_{\mathrm{ctr}}$, a radius $\delta_{f,\mathrm{ctr}}>0$ and an
integer $A_{f,\star}\ge1$ satisfying \eqref{eq:local-f-interface}.
\end{proof}

\subsection{Proof of Theorem \ref{thm:lower}}\label{sec:lower-proof}

\begin{proof}[Proof of Theorem \ref{thm:lower}]
We use a fixed-operator testing construction, as in
\citet{chen2011rate,kim2025optimality}.  Apply Lemma
\ref{lem:tilt-local} in the structural H\"older space and fix
$f_{\mathrm{ctr}},\delta_{f,\mathrm{ctr}},A_{f,\star}$ as in
\eqref{eq:local-f-interface}.  These quantities are chosen before
the testing resolution or any sample size is chosen.

\noindent\textbf{Identification.}
Suppose $g\in\cH^\beta([-1,1]^d)$ and $\cT g=0$.
The reverse link applies to $\cQ_Ng\in\cV_N$, and the forward link
applies to $g-\cQ_Ng$.  Thus, for every $N\in\bN$,
\begin{align*}
\|g\|_{L^2(P_{\mx})}
&\le\|\cQ_Ng\|_{L^2(P_{\mx})}
+\|g-\cQ_Ng\|_{L^2(P_{\mx})}\\
&\le\tau_\star N^a\|\cT\cQ_Ng\|_{L^2(P_{\mz})}
+\|g-\cQ_Ng\|_{L^2(P_{\mx})}\\
&=\tau_\star N^a\|\cT(g-\cQ_Ng)\|_{L^2(P_{\mz})}
+\|g-\cQ_Ng\|_{L^2(P_{\mx})}\\
&\le(1+\tau_\star c_{\cT})\|g-\cQ_Ng\|_{L^2(P_{\mx})}\\
&\le(1+\tau_\star c_{\cT})\sqrt{C_u}
\|g-A_Ng\|_{L^2(\mathrm d\mx)}\\
&\lesssim(1+\tau_\star c_{\cT})
\|g\|_{\cH^\beta}N^{-\beta}\longrightarrow0.
\end{align*}
The last two inequalities use best approximation and Lemma
\ref{lem:jackson}; $q+1\ge\beta$ follows from
Assumption \ref{ass:stage2class}.
Hence $g=0$ in $L^2(P_{\mx})$.
Since $p_{\mx}\ge C_x>0$ and $g$ is continuous, it vanishes
throughout the cube.  Applying this to the difference of two
solutions proves that $f_{0,P}$ is well defined.

\noindent\textbf{Smooth functions orthogonal to the spline sieve.}
Choose a nonzero $\eta_0\in C^\infty(\bR)$ that is positive on
$(0,1)$, supported on $[0,1]$, and flat at the endpoints.
Let $s=\lceil\beta\rceil-1$ and define
\begin{align*}
\phi_0(\mathbf t)&:=\prod_{l=1}^d\eta_0^{(q+1)}(t_l),\\*
A_0&:=\max\{1,\max_{|\bgam|_1\le s+1}
\|\partial^{\bgam}\phi_0\|_\infty\},\\*
\nu_0&:=\int_{[0,1]^d}\phi_0(\mathbf t)^2\,\mathrm d\mathbf t>0,
\qquad
\nu_1:=\int_{[0,1]^d}\|\nabla\phi_0(\mathbf t)\|_2^2
\,\mathrm d\mathbf t>0.
\end{align*}
The positivity holds because a nonzero compactly supported smooth
function cannot have its $(q+1)$st derivative identically zero,
and a nonzero compactly supported smooth function cannot be constant.
For $0\le j\le q$, integration by parts $q+1$ times gives
\begin{equation}\label{eq:moments}
\begin{aligned}
\int_0^1\eta_0^{(q+1)}(t)t^j\,\mathrm dt
&=(-1)^{q+1}\int_0^1\eta_0(t)
\frac{\mathrm d^{q+1}}{\mathrm dt^{q+1}}t^j\,\mathrm dt=0.
\end{aligned}
\end{equation}
Every boundary term is zero by flatness.

For $N\in\bN$, put $h=2/N$, $m_0=N^d$, and let
$\mathbf t_{N,\bj}$ be the lower corner of the cell $I_{N,\bj}$.
For $\omega\in\{0,1\}^{m_0}$ define
\[
\phi_{\bj}(\mx):=\phi_0((\mx-\mathbf t_{N,\bj})/h),
\qquad
b_{\omega,N}(\mx):=\epsilon_0BN^{-\beta}
\sum_{\bj\in\{0,\ldots,N-1\}^d}\omega_{\bj}\phi_{\bj}(\mx),
\qquad f_\omega:=f_{\mathrm{ctr}}+b_{\omega,N}.
\]
The interiors of the supports are disjoint, and every derivative
vanishes at cell boundaries.  For $|\bgam|_1\le s+1$,
\begin{align*}
\partial^{\bgam}b_{\omega,N}(\mx)
&=\epsilon_0BN^{-\beta}h^{-|\bgam|_1}
\sum_{\bj\in\{0,\ldots,N-1\}^d}\omega_{\bj}
(\partial^{\bgam}\phi_0)((\mx-\mathbf t_{N,\bj})/h),\\*
\|\partial^{\bgam}b_{\omega,N}\|_\infty
&\le\epsilon_0BN^{-\beta}(N/2)^{|\bgam|_1}A_0
\le\epsilon_0BA_0N^{|\bgam|_1-\beta}.
\end{align*}
Lemma \ref{lem:bump-holder} therefore gives
\begin{equation}\label{eq:lb-holder}
\|b_{\omega,N}\|_{\cH^\beta}\le2\sqrt d A_0\epsilon_0B.
\end{equation}
For $v\in\cV_N$, its restriction to each cell has coordinate
degree at most $q$.  Write
$v(\mathbf t_{N,\bj}+h\mathbf t)
=\sum_{\boldsymbol\alpha\in\{0,\ldots,q\}^d}a_{\bj,\boldsymbol\alpha}\mathbf t^{\boldsymbol\alpha}$.
Changing variables and using \eqref{eq:moments} gives
\begin{align*}
\int_{I_{N,\bj}}\phi_{\bj}(\mx)v(\mx)\,\mathrm d\mx
&=h^d\sum_{\boldsymbol\alpha\in\{0,\ldots,q\}^d}a_{\bj,\boldsymbol\alpha}
\int_{[0,1]^d}\phi_0(\mathbf t)\mathbf t^{\boldsymbol\alpha}
\,\mathrm d\mathbf t\\*
&=h^d\sum_{\boldsymbol\alpha\in\{0,\ldots,q\}^d}a_{\bj,\boldsymbol\alpha}
\prod_{l=1}^d\int_0^1\eta_0^{(q+1)}(t)t^{\alpha_l}\,\mathrm dt=0,\\*
\langle f_\omega-f_{\omega'},v\rangle_{L^2(\mathrm d\mx)}
&=\epsilon_0BN^{-\beta}\sum_{\bj\in\{0,\ldots,N-1\}^d}
(\omega_{\bj}-\omega'_{\bj})
\int_{I_{N,\bj}}\phi_{\bj}v\,\mathrm d\mx=0.
\end{align*}
It follows that $\cQ_N(f_\omega-f_{\omega'})=0$.

\noindent\textbf{Strong separation and weak distance.}
Let $\rho_H$ denote Hamming distance.  Since
$(\omega_{\bj}-\omega'_{\bj})^2=|\omega_{\bj}-\omega'_{\bj}|$,
\begin{align*}
\|f_\omega-f_{\omega'}\|_{L^2(\mathrm d\mx)}^2
&=\epsilon_0^2B^2N^{-2\beta}
\sum_{\bj\in\{0,\ldots,N-1\}^d}(\omega_{\bj}-\omega'_{\bj})^2
\int_{I_{N,\bj}}\phi_{\bj}(\mx)^2\,\mathrm d\mx\\
&=\epsilon_0^2B^2N^{-2\beta}h^d\nu_0
\sum_{\bj\in\{0,\ldots,N-1\}^d}|\omega_{\bj}-\omega'_{\bj}|\\
&=2^d\nu_0\epsilon_0^2B^2N^{-2\beta-d}
\rho_H(\omega,\omega'),\\
\|\nabla f_\omega-\nabla f_{\omega'}\|_{L^2(\mathrm d\mx)}^2
&=\epsilon_0^2B^2N^{-2\beta}
\sum_{\bj\in\{0,\ldots,N-1\}^d}(\omega_{\bj}-\omega'_{\bj})^2
h^{d-2}\int_{[0,1]^d}\|\nabla\phi_0(\mathbf t)\|_2^2\,\mathrm d\mathbf t\\
&=2^{d-2}\nu_1\epsilon_0^2B^2N^{2-2\beta-d}
\rho_H(\omega,\omega').
\end{align*}
Applying the lower density bound to these two identities yields
\begin{align}
\|f_\omega-f_{\omega'}\|_{L^2(P_{\mx})}^2
&\ge C_x2^d\nu_0\epsilon_0^2B^2N^{-2\beta-d}
\rho_H(\omega,\omega'),\label{eq:lb-sepL2}\\
\|\nabla f_\omega-\nabla f_{\omega'}\|_{L^2(P_{\mx})}^2
&\ge C_x2^{d-2}\nu_1\epsilon_0^2B^2N^{2-2\beta-d}
\rho_H(\omega,\omega').\label{eq:lb-sepgrad}
\end{align}
The forward link, orthogonality and the upper density bound give
\begin{align*}
\|\cT(f_\omega-f_{\omega'})\|_{L^2(P_{\mz})}^2
&=\|\cT(I-\cQ_N)(f_\omega-f_{\omega'})\|_{L^2(P_{\mz})}^2\\
&\le c_{\cT}^2N^{-2a}\|f_\omega-f_{\omega'}\|_{L^2(P_{\mx})}^2\\
&\le c_{\cT}^2C_uN^{-2a}
\|f_\omega-f_{\omega'}\|_{L^2(\mathrm d\mx)}^2\\
&=c_{\cT}^2C_u2^d\nu_0\epsilon_0^2B^2
N^{-2(\beta+a)-d}\rho_H(\omega,\omega')\\
&\le c_{\cT}^2C_u2^d\nu_0\epsilon_0^2B^2N^{-2(\beta+a)}.
\end{align*}
We record the last bound as
\begin{equation}\label{eq:lb-weak}
\|\cT(f_\omega-f_{\omega'})\|_{L^2(P_{\mz})}^2
\le c_{\cT}^2C_u2^d\nu_0\epsilon_0^2B^2N^{-2(\beta+a)}.
\end{equation}

\noindent\textbf{Membership in one fixed statistical model.}
Choose the constants
\begin{align*}
C_{\rm KL}&:=\frac{3c_{\cT}^2C_u2^d\nu_0B^2}{C_\ell R_0^2},\\*
\epsilon_0&:=\min\left\{1,
\frac{\delta_{f,\mathrm{ctr}}}{2\sqrt d A_0B},
\left(\frac{\log2}{128C_{\rm KL}}\right)^{1/2}\right\}>0.
\end{align*}
By \eqref{eq:lb-holder}, \eqref{eq:local-f-interface} and
Assumption \ref{ass:Tsmooth},
\begin{align*}
\|f_\omega-f_{\mathrm{ctr}}\|_{\cH^\beta}
&=\|b_{\omega,N}\|_{\cH^\beta}
\le2\sqrt d A_0\epsilon_0B\le\delta_{f,\mathrm{ctr}},\\*
\|f_\omega\|_{\cH^\beta}
&\le\|f_{\mathrm{ctr}}\|_{\cH^\beta}+\delta_{f,\mathrm{ctr}}\le B_0\le B,\\*
\|\cT f_\omega\|_{\cH^{\beta_y}}
&\le C_{\cT,\mz}\|f_\omega\|_{\cH^\beta}
\le C_{\cT,\mz}B_0\le\delta_y.
\end{align*}
Thus $g_\omega:=\cT f_\omega\in\cG_y$ for every $N,\omega$.
Draw $(\mx,\mz)$ from the fixed $P_{\mx\mz}$ and, conditionally on
$(\mx,\mz)$, draw $w$ with law
$\{1+\psi(w)g_\omega(\mz)\}\pi_0(\mathrm dw)$ and then the
independent Gaussian component.  Denote the resulting triple law
by $P_\omega$.  Lemmas \ref{lem:tilt-model} and
\ref{lem:tilt-local} imply, for this same law and every
$\wt n\ge2$, with $T_y=T_y(\wt n)$,
\begin{align*}
\inf_{v\in\cF_{v,y}}\frac1{T_y}\int_0^{T_y}\bE_{P_\omega}\bigl|v(t,Y_t,\mz)-v_{g_\omega}^*(t,Y_t,\mz)\bigr|^2\,\mathrm dt
&\le A_{\mathrm{app},y}(\cT f_\omega)^2N_y(\wt n)^{-2\beta_y}\\*
&\le A_{f,\star}^2N_y(\wt n)^{-2\beta_y}
\le A_y^2N_y(\wt n)^{-2\beta_y},\\*
\bE_{P_\omega}[y-f_\omega(\mx)\mid\mz]
&=g_\omega(\mz)-\cT f_\omega(\mz)=0.
\end{align*}
The covariate interface is unchanged because $P_{\mx\mz}$ is
unchanged.  We have therefore established
\[
P_\omega\in\cP^\star,\qquad f_{0,P_\omega}=f_\omega,
\qquad N\in\bN,\quad\omega\in\{0,1\}^{N^d}.
\]
This membership holds for every testing resolution $N$, with the
velocity classes and approximation budgets fixed.

\noindent\textbf{Divergence of the full observation experiment.}
Let $S$ contain the three observed samples and an independent random
seed $U$, and let $Q_\omega$ be its law. The two covariate--instrument
samples and $U$ have a common product law $\Lambda$ independent of
the outcome sample.  Writing $P_\omega^{y\mz}$ for the latter's
one-observation law, we obtain
\begin{align*}
Q_\omega&=\Lambda\otimes(P_\omega^{y\mz})^{\otimes n},\\
K(Q_\omega,Q_{\omega'})
&=\int\log\left\{\prod_{i=1}^n
\frac{p_{g_\omega}(y_i\mid\mz_i)}
{p_{g_{\omega'}}(y_i\mid\mz_i)}\right\}\,Q_\omega(\mathrm dS)\\
&=\sum_{i=1}^n\bE_{P_\omega}
\log\frac{p_{g_\omega}(y_i\mid\mz_i)}
{p_{g_{\omega'}}(y_i\mid\mz_i)}\\
&=nK(P_\omega^{y\mz},P_{\omega'}^{y\mz})\\
&\le\frac{3n}{C_\ell R_0^2}
\|g_\omega-g_{\omega'}\|_{L^2(P_{\mz})}^2\\
&\le C_{\rm KL}\epsilon_0^2nN^{-2(\beta+a)}.
\end{align*}
Consequently, 
\begin{equation}\label{eq:lb-KL}
\max_{\omega,\omega'}K(Q_\omega,Q_{\omega'})
\le C_{\rm KL}\epsilon_0^2nN^{-2(\beta+a)}.
\end{equation}
\noindent\textbf{Testing and the three risks.}
Take $N=\lceil n^{\frac{1}{2\beta+2a+d}}\rceil$ and
choose $n_{\rm lb}$ so that $N^d\ge32$ for $n\ge n_{\rm lb}$.
Lemma \ref{lem:vg} supplies $\omega^{(0)}=0,\ldots,\omega^{(M)}$
with pairwise Hamming distance at least $N^d/8$ and
$\log M\ge N^d\log2/8$.
Let $V$ be uniform on these $M+1$ hypotheses, and write
$\overline Q=(M+1)^{-1}\sum_{j=0}^M Q_{\omega^{(j)}}$.
Expanding the logarithms shows that
\begin{align*}
\frac1{M+1}\sum_{j=0}^M K(Q_{\omega^{(j)}},Q_{\omega^{(0)}})
&=\frac1{M+1}\sum_{j=0}^M\int
\left(\log\frac{\mathrm dQ_{\omega^{(j)}}}{\mathrm d\overline Q}
+\log\frac{\mathrm d\overline Q}{\mathrm dQ_{\omega^{(0)}}}\right)
\,\mathrm dQ_{\omega^{(j)}}\\*
&=\frac1{M+1}\sum_{j=0}^M K(Q_{\omega^{(j)}},\overline Q)
+K(\overline Q,Q_{\omega^{(0)}})\\*
&=I(V;S)+K(\overline Q,Q_{\omega^{(0)}})\ge I(V;S).
\end{align*}
Using \eqref{eq:lb-KL} and $n\le N^{2\beta+2a+d}$ gives
\begin{align*}
I(V;S)
&\le\frac1{M+1}\sum_{j=0}^M K(Q_{\omega^{(j)}},Q_{\omega^{(0)}})\\*
&\le C_{\rm KL}\epsilon_0^2nN^{-2(\beta+a)}
\le\frac1{16}\log(M+1),\\*
\frac{\log2}{\log(M+1)}&\le\frac14.
\end{align*}
Equations \eqref{eq:lb-sepL2}--\eqref{eq:lb-sepgrad} give squared
separations at least
\[
\varepsilon_N^2:=C_x2^{d-3}\nu_0\epsilon_0^2B^2N^{-2\beta},
\qquad
(\varepsilon'_N)^2:=C_x2^{d-5}\nu_1\epsilon_0^2B^2N^{-2(\beta-1)}.
\]
\noindent\textbf{Separation in the projected norm.}
The forward link gave an upper bound for the KL divergence.
For a projected-risk lower bound, we also need a lower bound for
projected distances. The selected hypotheses satisfy
\[
\|f_\omega-f_{\omega'}\|_{\cH^\beta}\lesssim\epsilon_0B,
\qquad
\|f_\omega-f_{\omega'}\|_{L^2(P_{\mx})}
\gtrsim\epsilon_0BN^{-\beta},\qquad \omega\ne\omega'.
\]
Let $\kappa_0\ge1$ and put
$L_N=\lceil\kappa_0N\rceil$. Jackson approximation and norm
equivalence give
\[
\|(I-\cQ_{L_N})(f_\omega-f_{\omega'})\|_{L^2(P_{\mx})}
\lesssim\epsilon_0B L_N^{-\beta}.
\]
Choose $\kappa_0$ so that
\[
(1+\tau_\star c_{\cT})
\|(I-\cQ_{L_N})(f_\omega-f_{\omega'})\|_{L^2(P_{\mx})}
\le\tfrac12\|f_\omega-f_{\omega'}\|_{L^2(P_{\mx})}
\]
for every pair of selected hypotheses and every $N$. The reverse
link at $L_N$ and the forward link yield
\begin{align*}
&\|f_\omega-f_{\omega'}\|_{L^2(P_{\mx})}\\
&\quad\le\tau_\star L_N^a
\|\cT\cQ_{L_N}(f_\omega-f_{\omega'})\|_{L^2(P_{\mz})}
+\|(I-\cQ_{L_N})(f_\omega-f_{\omega'})\|_{L^2(P_{\mx})}\\
&\quad\le\tau_\star L_N^a
\|\cT(f_\omega-f_{\omega'})\|_{L^2(P_{\mz})}
+(1+\tau_\star c_{\cT})
\|(I-\cQ_{L_N})(f_\omega-f_{\omega'})\|_{L^2(P_{\mx})}.
\end{align*}
Absorbing the residual gives a fixed $c_w>0$ such that
\[
\|\cT(f_\omega-f_{\omega'})\|_{L^2(P_{\mz})}
\ge c_w\epsilon_0BN^{-(\beta+a)}=:\varepsilon_N^{\rm proj}.
\]
The finer sieve is used only for this separation argument; orthogonality
at the testing resolution $N$ and \eqref{eq:lb-KL} are unchanged.

\noindent\textbf{Conversion of testing error to risk.}
For any structural estimator $\wt f$, choose a nearest hypothesis
$\widehat V_f$ in $L^2(P_{\mx})$, with ties resolved by index.
If $\widehat V_f\ne j$, the triangle inequality and its definition imply
\begin{align*}
\varepsilon_N
&\le\|f_{\omega^{(\widehat V_f)}}-f_{\omega^{(j)}}\|_{L^2(P_{\mx})}\\*
&\le\|f_{\omega^{(\widehat V_f)}}-\wt f\|_{L^2(P_{\mx})}
+\|\wt f-f_{\omega^{(j)}}\|_{L^2(P_{\mx})}\\*
&\le2\|\wt f-f_{\omega^{(j)}}\|_{L^2(P_{\mx})}.
\end{align*}
Fano's inequality \citep[Theorem 1]{scarlett2019introductory}
therefore gives the complete risk comparison
\begin{align*}
\sup_{P\in\cP^\star}\bE_P\|\wt f-f_{0,P}\|_{L^2(P_{\mx})}^2
&\ge\max_{0\le j\le M}\bE_{Q_{\omega^{(j)}}}
\|\wt f-f_{\omega^{(j)}}\|_{L^2(P_{\mx})}^2\\
&\ge\frac1{M+1}\sum_{j=0}^M\bE_{Q_{\omega^{(j)}}}
\|\wt f-f_{\omega^{(j)}}\|_{L^2(P_{\mx})}^2\\
&\ge\frac{\varepsilon_N^2}{4(M+1)}
\sum_{j=0}^M Q_{\omega^{(j)}}(\widehat V_f\ne j)\\
&=\frac{\varepsilon_N^2}{4}\bP(\widehat V_f\ne V)\\
&\ge\frac{\varepsilon_N^2}{4}
\left\{1-\frac{I(V;S)+\log2}{\log(M+1)}\right\}\\
&\ge\frac{\varepsilon_N^2}{4}(1-1/16-1/4)
\ge\frac{\varepsilon_N^2}{8}\\
&\ge C_x2^{d-6-2\beta}\nu_0\epsilon_0^2B^2
n^{-\frac{2\beta}{2\beta+2a+d}}.
\end{align*}
For a gradient estimator $\wt g$, choose a nearest gradient
$\nabla f_{\omega^{(\widehat V_g)}}$ in $L^2(P_{\mx})^d$.
On $\{\widehat V_g\ne j\}$ the same triangle argument gives
$\|\wt g-\nabla f_{\omega^{(j)}}\|_{L^2(P_{\mx})}\ge\varepsilon'_N/2$.
Thus
\begin{align*}
\sup_{P\in\cP^\star}\bE_P\|\wt g-\nabla f_{0,P}\|_{L^2(P_{\mx})}^2
&\ge\frac1{M+1}\sum_{j=0}^M\bE_{Q_{\omega^{(j)}}}
\|\wt g-\nabla f_{\omega^{(j)}}\|_{L^2(P_{\mx})}^2\\
&\ge\frac{(\varepsilon'_N)^2}{4}\bP(\widehat V_g\ne V)\\
&\ge\frac{(\varepsilon'_N)^2}{4}
\left\{1-\frac{I(V;S)+\log2}{\log(M+1)}\right\}\\
&\ge\frac{(\varepsilon'_N)^2}{8}\\
&=C_x2^{d-8}\nu_1\epsilon_0^2B^2N^{-2(\beta-1)}\\
&\ge C_x2^{d-6-2\beta}\nu_1\epsilon_0^2B^2
n^{-\frac{2(\beta-1)}{2\beta+2a+d}}.
\end{align*}
For an arbitrary projected estimator $\wh m_y$, let $\widehat V_{m_y}$
index a nearest $\cT f_{\omega^{(j)}}$ in $L^2(P_{\mz})$.
On $\{\widehat V_{m_y}\ne j\}$,
\begin{align*}
\varepsilon_N^{\rm proj}
&\le\|\cT f_{\omega^{(\widehat V_{m_y})}}-\cT f_{\omega^{(j)}}\|_{L^2(P_{\mz})}\\
&\le\|\cT f_{\omega^{(\widehat V_{m_y})}}-\wh m_y\|_{L^2(P_{\mz})}
+\|\wh m_y-\cT f_{\omega^{(j)}}\|_{L^2(P_{\mz})}\\
&\le2\|\wh m_y-\cT f_{\omega^{(j)}}\|_{L^2(P_{\mz})}.
\end{align*}
The same information bound therefore gives
\begin{align*}
\sup_{P\in\cP^\star}\bE_P
\|\wh m_y-\cT f_{0,P}\|_{L^2(P_{\mz})}^2
&\ge\frac{(\varepsilon_N^{\rm proj})^2}{4}
\bP(\widehat V_{m_y}\ne V)\\
&\ge\frac{(\varepsilon_N^{\rm proj})^2}{4}
\left\{1-\frac{I(V;S)+\log2}{\log(M+1)}\right\}\\
&\ge\frac{c_w^2\epsilon_0^2B^2}{8}N^{-2(\beta+a)}\\
&\ge\frac{c_w^2\epsilon_0^2B^2}{8\,2^{2(\beta+a)}}
n^{-\frac{2(\beta+a)}{2\beta+2a+d}}.
\end{align*}
The final inequalities use $N\le2n^{\frac{1}{2\beta+2a+d}}$ and $\beta>1$.
Taking the infima over the three estimator classes proves the three
lower bounds.
\end{proof}

\section{Proofs for inference}\label{sec:proofs-inference}

This appendix states and proves the technical decomposition, intermediate central limit theorems and IJ approximation results used to establish Theorem~\ref{thm:studentized} in Section~\ref{sec:inference}. Throughout Appendix~\ref{sec:proofs-inference}, fix the nonrandom point $\mx_0$ and use the three independent samples and refitting scheme of Section~\ref{sec:inference-method}. In each row the subset sizes and tuning are deterministic. Conditional on the augmented parent samples, the subset triples and fitting randomness are independent across refits.

\subsection{Multi-sample Hoeffding decomposition}\label{app:proof-hoeffding}

For $I_k\subset[n_k]$ with $|I_k|=n_k^{\rm sub}$, define the prediction kernel and its conditional mean by
\begin{equation}\label{eq:random-kernel}
  \mathcal K_{\boldsymbol n^{\rm sub};\mx_0}
  (\mathsf O_{I_1}^{(1)};\mathsf O_{I_2}^{(2)};
   \mathsf O_{I_3}^{(3)};\omega)
  :=\wh f_{I_1,I_2,I_3}(\mx_0;\omega),
\end{equation}
\begin{equation}\label{eq:averaged-kernel}
  \ov{\mathcal K}_{\boldsymbol n^{\rm sub};\mx_0}
  :=\bE_\omega\!\left[
  \mathcal K_{\boldsymbol n^{\rm sub};\mx_0}
  \mid\mathsf O_{I_1}^{(1)},\mathsf O_{I_2}^{(2)},
  \mathsf O_{I_3}^{(3)}\right].
\end{equation}
Here $\omega$ collects particle simulation and any randomized choice of minimizers. The conditional-mean kernel is separately symmetric in the observations from each group. Averaging it over all subset triples of the sizes in \eqref{eq:sizes} gives the complete statistic
\begin{equation}
 U_{\boldsymbol n}(\mx_0)
 :=\prod_{k=1}^3\binom{n_k}{n_k^{\rm sub}}^{-1}
   \sum_{\substack{I_k\subset[n_k],\, |I_k|=n_k^{\rm sub}\\ k=1,2,3}}
   \overline{\mathcal K}_{\boldsymbol n^{\rm sub};\mx_0}
   (\mathsf O_{I_1}^{(1)};\mathsf O_{I_2}^{(2)};\mathsf O_{I_3}^{(3)}).
 \label{eq:complete-U}
\end{equation}
For every fixed triple of the prescribed sizes, independence and
identical sampling within each group give
\[
\begin{aligned}
\bE U_{\boldsymbol n}(\mx_0)
 &=\bE\!\left[\ov{\mathcal K}_{\boldsymbol n^{\rm sub};\mx_0}
       (\mathsf O_{I_1}^{(1)};\mathsf O_{I_2}^{(2)};\mathsf O_{I_3}^{(3)})\right]\\
 &=\bE[\wh f_{I_1,I_2,I_3}(\mx_0;\omega)]
  =\bar f_{\mathrm{ens},\boldsymbol n^{\rm sub}}(\mx_0).
\end{aligned}
\]
For $I_k=[n_k^{\rm sub}]$, $k=1,2,3$, the first-order projection in group $k$ is
\begin{equation}\label{eq:first-projection}
 \mathrm{IF}_{k;\boldsymbol n^{\rm sub}}(w;\mx_0)
 :=\mathbb E[\overline{\mathcal K}_{\boldsymbol n^{\rm sub};\mx_0}
              \mid\mathsf O_1^{(k)}=w]
    -\bar f_{\mathrm{ens},\boldsymbol n^{\rm sub}}(\mx_0).
\end{equation}
Since $\mathsf O_1^{(k)}$ is among these fixed rows, the tower property gives
\[
\begin{aligned}
\bE[\ov{\mathcal K}_{\boldsymbol n^{\rm sub};\mx_0}\mid\mathsf O_1^{(k)}]
 &=\bE[\wh f_{I_1,I_2,I_3}(\mx_0;\omega)\mid\mathsf O_1^{(k)}],\\
\bE[\mathrm{IF}_{k;\boldsymbol n^{\rm sub}}(\mathsf O_1^{(k)};\mx_0)]
 &=\bE[\ov{\mathcal K}_{\boldsymbol n^{\rm sub};\mx_0}]
   -\bar f_{\mathrm{ens},\boldsymbol n^{\rm sub}}(\mx_0)=0,\\
\Var\!\left(\mathrm{IF}_{k;\boldsymbol n^{\rm sub}}(\mathsf O_1^{(k)};\mx_0)\right)
 &=\tau_{k;\boldsymbol n^{\rm sub}}^2(\mx_0).
\end{aligned}
\]
For the random subsets in \eqref{eq:incomplete-U}, the inclusion indicator
$J_{kb1}$ is independent of $\mathsf O_1^{(k)}$. By within-group symmetry
and independence of the unselected observations,
\[
\begin{aligned}
\bP(J_{kb1}=1\mid\mathsf O_1^{(k)})
 &=\frac{\binom{n_k-1}{n_k^{\rm sub}-1}}{\binom{n_k}{n_k^{\rm sub}}}
 =\frac{n_k^{\rm sub}}{n_k},\\
\bE[\wh f^{(b)}(\mx_0)\mid\mathsf O_1^{(k)},J_{kb1}=1]
 &=\bE[\wh f_{I_1,I_2,I_3}(\mx_0;\omega)\mid\mathsf O_1^{(k)}],\\
\bE[\wh f^{(b)}(\mx_0)\mid\mathsf O_1^{(k)},J_{kb1}=0]
 &=\bar f_{\mathrm{ens},\boldsymbol n^{\rm sub}}(\mx_0).
\end{aligned}
\]
Conditioning on the two values of $J_{kb1}$ yields
\[
\begin{aligned}
 &\bE[\wh f^{(b)}(\mx_0)\mid\mathsf O_1^{(k)}]
   -\bar f_{\mathrm{ens},\boldsymbol n^{\rm sub}}(\mx_0)\\
 &\quad=\frac{n_k^{\rm sub}}{n_k}\bE[\wh f_{I_1,I_2,I_3}(\mx_0;\omega)\mid\mathsf O_1^{(k)}]
 +\left(1-\frac{n_k^{\rm sub}}{n_k}\right)\bar f_{\mathrm{ens},\boldsymbol n^{\rm sub}}(\mx_0)
 -\bar f_{\mathrm{ens},\boldsymbol n^{\rm sub}}(\mx_0)\\
 &\quad=\frac{n_k^{\rm sub}}{n_k}
 \left\{\bE[\wh f_{I_1,I_2,I_3}(\mx_0;\omega)\mid\mathsf O_1^{(k)}]
       -\bar f_{\mathrm{ens},\boldsymbol n^{\rm sub}}(\mx_0)\right\}\\
 &\quad=\frac{n_k^{\rm sub}}{n_k}
        \mathrm{IF}_{k;\boldsymbol n^{\rm sub}}(\mathsf O_1^{(k)};\mx_0),\\
 &\Var\!\left(\bE[\wh f^{(b)}(\mx_0)\mid\mathsf O_1^{(k)}]\right)
  =\left(\frac{n_k^{\rm sub}}{n_k}\right)^2\tau_{k;\boldsymbol n^{\rm sub}}^2(\mx_0).
\end{aligned}
\]
Summing over the $n_k$ independent rows of each group recovers
\[
\sum_{k=1}^3\sum_{i=1}^{n_k}
\Var\!\left(\bE[\wh f^{(b)}(\mx_0)\mid\mathsf O_i^{(k)}]\right)
=\sum_{k=1}^3\frac{(n_k^{\rm sub})^2}{n_k}
 \tau_{k;\boldsymbol n^{\rm sub}}^2(\mx_0)
=\sigma_{\boldsymbol n}^2(\mx_0).
\]
For empty groups in the following decomposition, $[0]=\varnothing$
and $\mathsf O_{1:0}^{(k)}$ is the empty tuple.

\begin{lemma}[Multi-sample Hoeffding decomposition]\label{lem:hoeffding}
Fix one element of the joint asymptotic sequence.
Let $\ov{\mathcal K}_{\boldsymbol n^{\rm sub};\mx_0}$ have orders
$(n_1^{\rm sub},n_2^{\rm sub},n_3^{\rm sub})$ and expectation $\ov f_{\mathrm{ens},\boldsymbol n^{\rm sub}}(\mx_0)$. For each $\bm a=(a_1,a_2,a_3)$ with
$0\le a_k\le n_k^{\rm sub}$, there is a canonical kernel $\mathcal K_{\bm a}$ such that
\begin{equation}\label{eq:kernel-hoeffding}
 \ov{\mathcal K}_{\boldsymbol n^{\rm sub};\mx_0}-\ov f_{\mathrm{ens},\boldsymbol n^{\rm sub}}(\mx_0)
 =\sum_{\substack{0\le a_k\le n_k^{\rm sub},\ k=1,2,3\\a_1+a_2+a_3\ge1}}
 \ \sum_{\substack{A_k\subseteq[n_k^{\rm sub}]\\|A_k|=a_k,\ k=1,2,3}}
 \mathcal K_{\bm a}(\mathsf O_{A_1}^{(1)};
 \mathsf O_{A_2}^{(2)};\mathsf O_{A_3}^{(3)}).
\end{equation}
Distinct projection terms are orthogonal. With
\[
 \tau_{\bm a}^2:=\bE\left[
 \mathcal K_{\bm a}(\mathsf O_{1:a_1}^{(1)};
 \mathsf O_{1:a_2}^{(2)};\mathsf O_{1:a_3}^{(3)})^2\right],
\]
\begin{equation}\label{eq:kernel-variance}
 \Var(\ov{\mathcal K}_{\boldsymbol n^{\rm sub};\mx_0})
 =\sum_{\substack{0\le a_k\le n_k^{\rm sub},\ k=1,2,3\\a_1+a_2+a_3\ge1}}
 \prod_{k=1}^3\binom{n_k^{\rm sub}}{a_k}\tau_{\bm a}^2.
\end{equation}
Moreover,
\begin{equation}\label{eq:U-hoeffding}
 U_{\boldsymbol n}(\mx_0)-\ov f_{\mathrm{ens},\boldsymbol n^{\rm sub}}(\mx_0)
 =\sum_{\substack{0\le a_k\le n_k^{\rm sub},\ k=1,2,3\\a_1+a_2+a_3\ge1}}
 \prod_{k=1}^3\frac{\binom{n_k^{\rm sub}}{a_k}}{\binom{n_k}{a_k}}
 \sum_{\substack{A_k\subseteq[n_k]\\|A_k|=a_k,\ k=1,2,3}}
 \mathcal K_{\bm a}(\mathsf O_{A_1}^{(1)};
 \mathsf O_{A_2}^{(2)};\mathsf O_{A_3}^{(3)}),
\end{equation}
and the variance of the component indexed by $\bm a$ is
\begin{equation}\label{eq:U-component-variance}
 \prod_{k=1}^3\frac{\binom{n_k^{\rm sub}}{a_k}^2}{\binom{n_k}{a_k}}
 \tau_{\bm a}^2.
\end{equation}
For the $k$th coordinate vector $\bm a$, the canonical kernel equals
$\mathrm{IF}_{k;\boldsymbol n^{\rm sub}}$.
\end{lemma}

\begin{proof}[Proof of Lemma~\ref{lem:hoeffding}]
For an ordered collection containing $a_k$ observations from group $k$, define
\begin{equation}\label{eq:recursive-projection}
\begin{split}
 \mathcal K_{\bm a}(w_{1:a_1}^{(1)};w_{1:a_2}^{(2)};w_{1:a_3}^{(3)})
 &:= \bE\!\left[ \ov{\mathcal K}_{\boldsymbol n^{\rm sub};\mx_0}\given \mathsf O_{1:a_k}^{(k)}=w_{1:a_k}^{(k)},\ k=1,2,3 \right]-\ov f_{\mathrm{ens},\boldsymbol n^{\rm sub}}(\mx_0)\\
 &~~~~~~~
 -\sum_{\substack{0\le b_k\le a_k,\ k=1,2,3\\b_1+b_2+b_3\ge1\\
                  \bm b\ne\bm a}}
 \ \sum_{\substack{B_k\subseteq[a_k]\\|B_k|=b_k,\ k=1,2,3}}
 \mathcal K_{\bm b}(w_{B_1}^{(1)};w_{B_2}^{(2)};w_{B_3}^{(3)}).
\end{split}
\end{equation}
This recursion starts with the three first-order conditional expectations and is well-defined by increasing total order $a_1+a_2+a_3$. Taking conditional expectation of \eqref{eq:recursive-projection} with respect to all variables except one specified argument shows, by induction, that the result is zero. Thus every projection is canonical.

Apply \eqref{eq:recursive-projection} at $(a_1,a_2,a_3)=(n_1^{\rm sub},n_2^{\rm sub},n_3^{\rm sub})$ and rearrange. This gives \eqref{eq:kernel-hoeffding}.  If two projection terms use different collections of observations, one term contains an observation absent from the other unless their multi-indices and all their observation sets coincide. Conditioning on all other observations and using canonicality makes the cross moment zero.  This proves orthogonality. Counting the $\prod_k\binom{n_k^{\rm sub}}{a_k}$ occurrences of a projection with multi-index $\bm a$ in \eqref{eq:kernel-hoeffding} proves \eqref{eq:kernel-variance}.

Average \eqref{eq:kernel-hoeffding} over all triples of subsets in \eqref{eq:complete-U}. A fixed collection containing $a_k$ observations from group $k$ is contained in
\[
 \binom{n_k-a_k}{n_k^{\rm sub}-a_k}
\]
size-$n_k^{\rm sub}$ subsets. Since
\[
 \frac{\binom{n_k-a_k}{n_k^{\rm sub}-a_k}}{\binom{n_k}{n_k^{\rm sub}}}
 =\frac{\binom{n_k^{\rm sub}}{a_k}}{\binom{n_k}{a_k}},
\]
the averaged identity is \eqref{eq:U-hoeffding}. Canonicality again makes distinct terms orthogonal. There are $\prod_k\binom{n_k}{a_k}$ terms for a fixed multi-index, giving \eqref{eq:U-component-variance}. Finally, when exactly one coordinate $a_k$ equals one and $a_1+a_2+a_3=1$ holds, the recursion \eqref{eq:recursive-projection} is precisely \eqref{eq:first-projection}.
\end{proof}

\subsection{First-order approximation and the complete-statistic CLT}\label{app:proof-remainder-lindeberg}

We next show that the first-order terms in Lemma~\ref{lem:hoeffding} determine the fluctuations of the complete statistic. Define the first-order component
\[
 U_{\boldsymbol n}^{(1)}(\mx_0)
 :=\sum_{k=1}^3\frac{n_k^{\rm sub}}{n_k}
 \sum_{i=1}^{n_k}
 \mathrm{IF}_{k;\boldsymbol n^{\rm sub}}
 (\mathsf O_i^{(k)};\mx_0).
\]
The network envelope implies
\begin{equation}\label{eq:kernel-bound}
 |\mathcal K_{\boldsymbol n^{\rm sub};\mx_0}|
 \le\mathcal B,\qquad
 |\ov{\mathcal K}_{\boldsymbol n^{\rm sub};\mx_0}|
 \le\mathcal B.
\end{equation}
\begin{lemma}[Higher-order remainder]\label{lem:remainder}
For all sufficiently large elements of the joint asymptotic sequence,
\begin{equation}\label{eq:remainder-bound}
 \bE\left|U_{\boldsymbol n}(\mx_0)
 -\ov f_{\mathrm{ens},\boldsymbol n^{\rm sub}}(\mx_0)
 -U_{\boldsymbol n}^{(1)}(\mx_0)\right|^2
 \le\varrho_{\rm sub}^2\Var(\ov{\mathcal K}_{\boldsymbol n^{\rm sub};\mx_0})
 \le\mathcal B^2\varrho_{\rm sub}^2.
\end{equation}
Under Assumption~\ref{ass:first-order}, the remainder is
$o_p\left(\sigma_{\boldsymbol n}(\mx_0)\right)$.
\end{lemma}

\begin{proof}[Proof of Lemma~\ref{lem:remainder}]
For $0\le j<a_k\le n_k^{\rm sub}$,
\[
\frac{n_k^{\rm sub}}{n_k}-\frac{n_k^{\rm sub}-j}{n_k-j}
=\frac{j(n_k-n_k^{\rm sub})}{n_k(n_k-j)}\ge0.
\]
Thus, with empty products equal to one, for $|\bm a|_1\ge2$,
\begin{equation}\label{eq:ratio-component}
\begin{aligned}
\prod_{k=1}^3\frac{\binom{n_k^{\rm sub}}{a_k}}{\binom{n_k}{a_k}}
&=\prod_{k=1}^3\prod_{j=0}^{a_k-1}
\frac{n_k^{\rm sub}-j}{n_k-j}
\le \prod_{k=1}^3\left(\frac{n_k^{\rm sub}}{n_k}\right)^{a_k}
\le\varrho_{\rm sub}^{|\bm a|_1}\le\varrho_{\rm sub}^2.
\end{aligned}
\end{equation}
By \eqref{eq:U-component-variance}, \eqref{eq:ratio-component}
and \eqref{eq:kernel-variance},
\begin{align*}
&\bE\left|U_{\boldsymbol n}(\mx_0)
-\bar f_{\mathrm{ens},\boldsymbol n^{\rm sub}}(\mx_0)
-U_{\boldsymbol n}^{(1)}(\mx_0)\right|^2\\
&\quad=\sum_{\substack{0\le a_k\le n_k^{\rm sub},\ k=1,2,3\\|\bm a|_1\ge2}}
\left\{\prod_{k=1}^3\frac{\binom{n_k^{\rm sub}}{a_k}}{\binom{n_k}{a_k}}\right\}
\left\{\prod_{k=1}^3\binom{n_k^{\rm sub}}{a_k}\right\}\tau_{\bm a}^2\\
&\quad\le \varrho_{\rm sub}^2
\sum_{\substack{0\le a_k\le n_k^{\rm sub},\ k=1,2,3\\|\bm a|_1\ge1}}
\left\{\prod_{k=1}^3\binom{n_k^{\rm sub}}{a_k}\right\}\tau_{\bm a}^2\\
&\quad=\varrho_{\rm sub}^2\Var(\ov{\mathcal K}_{\boldsymbol n^{\rm sub};\mx_0})
\le\varrho_{\rm sub}^2\bE[\ov{\mathcal K}_{\boldsymbol n^{\rm sub};\mx_0}^2]
\le\mathcal B^2\varrho_{\rm sub}^2 .
\end{align*}
For every $\epsilon>0$, \eqref{eq:first-order-condition} yields
\[
\bP\!\left(\left|U_{\boldsymbol n}(\mx_0)
-\bar f_{\mathrm{ens},\boldsymbol n^{\rm sub}}(\mx_0)
-U_{\boldsymbol n}^{(1)}(\mx_0)\right|>\epsilon\sigma_{\boldsymbol n}(\mx_0)\right)
\le\frac{\mathcal B^2\varrho_{\rm sub}^2}
{\epsilon^2\sigma_{\boldsymbol n}^2(\mx_0)}
\longrightarrow0 .
\]
\end{proof}

\begin{lemma}[Triangular-array central limit theorem]\label{lem:lindeberg}
Under Assumption~\ref{ass:first-order},
\begin{equation}\label{eq:linear-clt}
 \frac{U_{\boldsymbol n}^{(1)}(\mx_0)}{\sigma_{\boldsymbol n}(\mx_0)}
 \ \Longrightarrow\ N(0,1).
\end{equation}
\end{lemma}

\begin{proof}[Proof of Lemma~\ref{lem:lindeberg}]
The variables
\[
 \left\{
 \frac{n_k^{\rm sub}}{n_k}\mathrm{IF}_{k;\boldsymbol n^{\rm sub}}(\mathsf O_i^{(k)};\mx_0):
 1\le k\le3,\ 1\le i\le n_k
 \right\}
\]
are independent and centered. Their total variance is $\sigma_{\boldsymbol n}^2(\mx_0)$ by \eqref{eq:linear-variance}. From \eqref{eq:kernel-bound}, we have $|\mathrm{IF}_{k;\boldsymbol n^{\rm sub}}(\mathsf O_i^{(k)};\mx_0)|\le2\mathcal B$. Hence under Assumption \ref{ass:first-order}, the largest normalized summand of $\frac{U_{\boldsymbol n}^{(1)}(\mx_0)}{\sigma_{\boldsymbol n}(\mx_0)}$ is bounded by
\[
 \frac{2\mathcal B\varrho_{\rm sub}}{\sigma_{\boldsymbol n}(\mx_0)}\longrightarrow0.
\]
For every $\varepsilon>0$, the indicator in the Lindeberg sum is therefore identically zero for all sufficiently advanced elements of the asymptotic sequence. The Lindeberg--Feller theorem thus gives \eqref{eq:linear-clt}.
\end{proof}

\begin{lemma}[Complete three-sample CLT]\label{thm:complete-clt}
Under Assumption~\ref{ass:first-order},
\begin{equation}\label{eq:complete-clt}
 \frac{U_{\boldsymbol n}(\mx_0)
 -\ov f_{\mathrm{ens},\boldsymbol n^{\rm sub}}(\mx_0)}
 {\sigma_{\boldsymbol n}(\mx_0)}
 \ \Longrightarrow\ N(0,1).
\end{equation}
\end{lemma}
\begin{proof}
Lemma~\ref{lem:remainder} makes the higher-order Hoeffding remainder
negligible after normalization, and Lemma~\ref{lem:lindeberg} gives the
limit of the first-order component.  Slutsky's theorem proves the claim.
\end{proof}

\subsection{Incomplete-ensemble approximation}\label{app:proof-incomplete}

The complete statistic averages every subset triple and the algorithmic randomness. The implemented estimator uses only $B_{\rm ens}$ randomized refits. The next lemma controls this additional Monte Carlo error.
\begin{lemma}[Incomplete and randomized ensemble error]\label{lem:incomplete}
Conditional on the three full data sets,
\begin{equation}\label{eq:incomplete-conditional}
 \bE[\wh f_{B_{\mathrm{ens}}}(\mx_0)\mid\cD_1,\cD_2,\cD_3]
 =U_{\boldsymbol n}(\mx_0),
\end{equation}
and
\begin{equation}\label{eq:incomplete-mse}
 \bE\!\left[\left(\wh f_{B_{\mathrm{ens}}}(\mx_0)-U_{\boldsymbol n}(\mx_0)\right)^2
 \given\cD_1,\cD_2,\cD_3\right]
 \le\frac{4\mathcal B^2}{B_{\mathrm{ens}}}.
\end{equation}
Under Assumption~\ref{ass:B},
$\wh f_{B_{\mathrm{ens}}}(\mx_0)-U_{\boldsymbol n}(\mx_0)
=o_p(\sigma_{\boldsymbol n}(\mx_0))$.
\end{lemma}

\begin{proof}[Proof of Lemma~\ref{lem:incomplete}]
The proof of \eqref{eq:incomplete-conditional} is straightforward. Having this, we get immediately
\begin{equation*}
\begin{aligned}
    \bE\!\left[\left( \wh f_{B_{\mathrm{ens}}}(\mx_0)-U_{\boldsymbol n}(\mx_0) \right)^2\given\cD_1,\cD_2,\cD_3 \right]
    &= \operatorname{Var}\left[ \widehat f_{B_{\mathrm{ens}}}(\mx_0)\mid\mathcal D_1,\mathcal D_2,\mathcal D_3 \right]\\
    &= \frac1{B_{\mathrm{ens}}} \operatorname{Var}\left[ \widehat f^{(b)}(\mx_0)\mid\mathcal D_1,\mathcal D_2,\mathcal D_3 \right]\\
    &= \frac1{B_{\mathrm{ens}}} \bE\!\left[\left( \wh f^{(b)}(\mx_0)-U_{\boldsymbol n}(\mx_0) \right)^2\given\cD_1,\cD_2,\cD_3 \right]\\
    &\le \frac{4\mathcal B^2}{B_{\mathrm{ens}}}.
\end{aligned}
\end{equation*}
Finally, applying Markov's inequality with $B_{\mathrm{ens}}\sigma_{\boldsymbol n}^2(\mx_0)\to\infty$ proves the last assertion.
\end{proof}

\begin{lemma}[Incomplete-ensemble CLT around its kernel target]
\label{thm:theta-clt}
Under Assumptions~\ref{ass:first-order} and \ref{ass:B},
\begin{equation}\label{eq:theta-clt}
 \frac{\wh f_{B_{\mathrm{ens}}}(\mx_0)
 -\ov f_{\mathrm{ens},\boldsymbol n^{\rm sub}}(\mx_0)}
 {\sigma_{\boldsymbol n}(\mx_0)}
 \ \Longrightarrow\ N(0,1).
\end{equation}
\end{lemma}
\begin{proof}
Add and subtract $U_{\boldsymbol n}(\mx_0)$. The complete-statistic term
converges by Lemma \ref{thm:complete-clt}, while Lemma~\ref{lem:incomplete} makes the randomized incomplete-ensemble
term negligible. Slutsky's theorem proves the result.
\end{proof}


\subsection{Centering at the structural function}\label{app:structural-centering}

Lemma~\ref{thm:theta-clt} centers the ensemble at the mean of one refit. We now characterize exactly when this center can be replaced by the structural target $f_0(\mx_0)$.

\begin{theorem}[Pointwise CLT centered at the structural function]\label{thm:structural-clt}
Under the sampling and refitting conditions of Section~\ref{sec:inference} and Assumptions~\ref{ass:first-order} and~\ref{ass:B}, the following convergence holds if and only if Assumption~\ref{ass:bias-rate} holds:
\begin{equation}\label{eq:structural-clt}
 \frac{\wh f_{B_{\mathrm{ens}}}(\mx_0)-f_0(\mx_0)}{\sigma_{\boldsymbol n}(\mx_0)}
 \ \Longrightarrow\ N(0,1).
\end{equation}
\end{theorem}
\begin{proof}
Write the two terms in the change of center as
\begin{align*}
 Z_{\boldsymbol n}
 &=\frac{\widehat f_{B_{\mathrm{ens}}}(\mx_0)-\bar f_{\mathrm{ens},\boldsymbol n^{\rm sub}}(\mx_0)}
         {\sigma_{\boldsymbol n}(\mx_0)},&
 b_{\boldsymbol n}
 &=\frac{\bar f_{\mathrm{ens},\boldsymbol n^{\rm sub}}(\mx_0)-f_0(\mx_0)}
         {\sigma_{\boldsymbol n}(\mx_0)} .
\end{align*}
The statistic in \eqref{eq:structural-clt} equals $Z_{\boldsymbol n}+b_{\boldsymbol n}$, and $Z_{\boldsymbol n}\Rightarrow N(0,1)$ by Lemma~\ref{thm:theta-clt}. If $b_{\boldsymbol n}\to0$, Slutsky's theorem gives \eqref{eq:structural-clt}.

Conversely, suppose \eqref{eq:structural-clt} holds. Then both $Z_{\boldsymbol n}$ and $Z_{\boldsymbol n}+b_{\boldsymbol n}$ converge in distribution to $N(0,1)$. Fix $\varepsilon>0$ and let $\Phi$ denote the standard normal distribution function. Since $b_{\boldsymbol n}$ is deterministic,
\[
\begin{aligned}
\mathbb P(Z_{\boldsymbol n}\le -\varepsilon)
  &\longrightarrow \Phi(-\varepsilon)<\tfrac12,\\
\mathbb P(Z_{\boldsymbol n}\le -b_{\boldsymbol n})
  &=\mathbb P(Z_{\boldsymbol n}+b_{\boldsymbol n}\le 0)
    \longrightarrow \tfrac12,\\
\mathbb P(Z_{\boldsymbol n}\le \varepsilon)
  &\longrightarrow \Phi(\varepsilon)>\tfrac12.
\end{aligned}
\]
Thus, for all sufficiently large rows, the middle probability lies strictly between the other two. By monotonicity of the distribution function of $Z_{\boldsymbol n}$, its threshold must satisfy $-\varepsilon<-b_{\boldsymbol n}<\varepsilon$. Since $\varepsilon>0$ was arbitrary, $b_{\boldsymbol n}\to0$.
\end{proof}

\subsection{Population and finite-ensemble IJ approximation}\label{app:ij}

We now connect the variance in \eqref{eq:linear-variance} to the inclusion covariances estimated by \eqref{eq:IJ-k}. Conditional on the three parent samples, let $\bE_*$ and $\Cov_*$ refer to a fresh subset triple $(I_1,I_2,I_3)$ and its independent fitting randomness. Write $J_{ki}:=\1\{i\in I_k\}$ and define
\begin{equation}\label{eq:M-averaged}
 C_{ki}(\mx_0)
 :=\Cov_*\!\left(J_{ki},
 \mathcal K_{\boldsymbol n^{\rm sub};\mx_0}
 \right)
 =\Cov_*\!\left(J_{ki},
 \ov{\mathcal K}_{\boldsymbol n^{\rm sub};\mx_0}
 \right).
\end{equation}

\begin{lemma}[Leading part of the population inclusion covariance]
\label{lem:M-leading}
For each $k$ and $i$,
\begin{equation}\label{eq:M-decomposition}
 C_{ki}(\mx_0)
 =\frac{n_k^{\rm sub}(n_k-n_k^{\rm sub})}{n_k(n_k-1)}
 \left(
 \mathrm{IF}_{k;\boldsymbol n^{\rm sub}}
 (\mathsf O_i^{(k)};\mx_0)
 -\ov{\mathrm{IF}}_{k;\boldsymbol n^{\rm sub}}
 (\mx_0)\right)
 +\mathrm{Rem}_{ki}(\mx_0),
\end{equation}
where
\[
 \ov{\mathrm{IF}}_{k;\boldsymbol n^{\rm sub}}
 (\mx_0)
 :=\frac{1}{n_k}\sum_{j=1}^{n_k}
 \mathrm{IF}_{k;\boldsymbol n^{\rm sub}}
 (\mathsf O_j^{(k)};\mx_0).
\]
Moreover, if $\varrho_{\rm sub}\le 1/4$, then
\begin{equation}\label{eq:M-remainder}
 \bE\!\left[\sum_{k=1}^3\frac{n_k(n_k-1)}{(n_k-n_k^{\rm sub})^2}
 \sum_{i=1}^{n_k}\mathrm{Rem}_{ki}^2(\mx_0)\right]
 \le C\varrho_{\rm sub}^2\Var(\ov{\mathcal K}_{\boldsymbol n^{\rm sub};\mx_0}).
\end{equation}
\end{lemma}

\begin{proof}[Proof of Lemma~\ref{lem:M-leading}]
Fix $k$ and set $\pi=n_k^{\rm sub}/n_k$. Insert the
kernel decomposition \eqref{eq:kernel-hoeffding} into \eqref{eq:M-averaged}. Consider first the group-$k$ first-order term \[
\sum_{j\in I_k}\mathrm{IF}_{k;\boldsymbol n^{\rm sub}}(\mathsf O_j^{(k)};\mx_0)
\]. Fixed-size sampling gives
\begin{align}
    \bE_*[J_{ki}]&=\frac{\binom{n_k-1}{n_k^{\rm sub}-1}}{\binom{n_k}{n_k^{\rm sub}}}=\pi,\label{eq:incl0}\\
    \bE_*[(J_{ki}-\pi)J_{ki}]&=\pi(1-\pi),\label{eq:incl1}\\
    \bE_*[(J_{ki}-\pi)J_{kj}]
    &=\frac{n_k^{\rm sub}(n_k^{\rm sub}-1)}{n_k(n_k-1)}-\frac{(n_k^{\rm sub})^2}{n_k^2}
    =-\frac{\pi(1-\pi)}{n_k-1},\qquad j\ne i.\label{eq:incl2}
\end{align}
Consequently, conditional on the three full data sets, the covariance with respect to a fresh subset draw between $J_{ki}$ and the group-$k$ component of the first-order Hoeffding part of \[
\ov{\mathcal K}_{\boldsymbol n^{\rm sub};\mx_0}(\mathsf O_{I_1}^{(1)};\mathsf O_{I_2}^{(2)};\mathsf O_{I_3}^{(3)})
\] is precisely
\begin{align*}
 &\bE_*\left[ (J_{ki}-\pi)\sum_{j\in I_k}\mathrm{IF}_{k;\boldsymbol n^{\rm sub}}(\mathsf O_j^{(k)};\mx_0) \right]\\
 &= \bE_*\left[ (J_{ki}-\pi)\sum_{j=1}^{n_k} J_{kj}\mathrm{IF}_{k;\boldsymbol n^{\rm sub}}(\mathsf O_j^{(k)};\mx_0) \right]\\
 &= \sum_{j=1}^{n_k} \mathrm{IF}_{k;\boldsymbol n^{\rm sub}}(\mathsf O_j^{(k)};\mx_0)\bE_*\left[ (J_{ki}-\pi)J_{kj} \right]\\
 &= \pi(1-\pi)
 \left( \mathrm{IF}_{k;\boldsymbol n^{\rm sub}}(\mathsf O_i^{(k)};\mx_0)-\frac1{n_k-1}\sum_{\substack{j=1\\j\ne i}}^{n_k}\mathrm{IF}_{k;\boldsymbol n^{\rm sub}}(\mathsf O_j^{(k)};\mx_0) \right)\\
 &= \frac{n_k^{\rm sub}(n_k-n_k^{\rm sub})}{n_k(n_k-1)}
 \left( \mathrm{IF}_{k;\boldsymbol n^{\rm sub}}(\mathsf O_i^{(k)};\mx_0)-\ov{\mathrm{IF}}_{k;\boldsymbol n^{\rm sub}}(\mx_0) \right).
\end{align*}
First-order terms from the other two sample groups have zero covariance with $J_{ki}$, because their subset draws are independent of $I_k$.

For $a_k=0$, $\1\{A_k\subseteq I_k\}=1$ and $\bE_*[J_{ki}-\pi]=0$.
For $a_k\ge1$ the inclusion probabilities are
\[
\begin{aligned}
\bP_*(A_k\subseteq I_k)&=
\frac{\binom{n_k-a_k}{n_k^{\rm sub}-a_k}}{\binom{n_k}{n_k^{\rm sub}}}
=\frac{\binom{n_k^{\rm sub}}{a_k}}{\binom{n_k}{a_k}},\\
\bP_*(i\in I_k\mid A_k\subseteq I_k)-\pi
&=\begin{cases}
1-\pi,&i\in A_k,\\
\dfrac{n_k^{\rm sub}-a_k}{n_k-a_k}-\dfrac{n_k^{\rm sub}}{n_k}
=-\dfrac{a_k(n_k-n_k^{\rm sub})}{n_k(n_k-a_k)},&i\notin A_k.
\end{cases}
\end{aligned}
\]
Multiplying the two expressions gives
\begin{equation}\label{eq:incl-general}
 \bE_*\left[ (J_{ki}-\pi)\1\{A_k\subseteq I_k\} \right]
 =
 \begin{cases}
 \displaystyle
 \frac{\binom{n_k-a_k}{n_k^{\rm sub}-a_k}}{\binom{n_k}{n_k^{\rm sub}}}(1-\pi),
 &i\in A_k,\\[2ex]
 \displaystyle
 -\frac{\binom{n_k-a_k}{n_k^{\rm sub}-a_k}}{\binom{n_k}{n_k^{\rm sub}}}
 \frac{a_k(n_k-n_k^{\rm sub})}{n_k(n_k-a_k)},
 &i\notin A_k.
 \end{cases}
\end{equation}
Since the subsets $I_1,I_2,I_3$ are independent, we have
\begin{equation*}
\begin{aligned}
\mathbb E_* \left[ (J_{ki}-\pi)\prod_{\ell=1}^3 \1\{A_\ell\subseteq I_\ell\} \right]
&= \mathbb E_*
\left[ (J_{ki}-\pi)\1\{A_k\subseteq I_k\} \right]
\prod_{\ell\ne k}\mathbb P_*(A_\ell\subseteq I_\ell)\\
&= \mathbb E_* \left[ (J_{ki}-\pi)\1\{A_k\subseteq I_k\} \right] \prod_{\ell\ne k}\frac{\binom{n_\ell-a_\ell}{n_\ell^{\rm sub}-a_\ell}}{\binom{n_\ell}{n_\ell^{\rm sub}}}.
\end{aligned}
\end{equation*}
For $\boldsymbol A=(A_1,A_2,A_3)$, write
\[
 \mathcal K_{\bm a,\boldsymbol A}
 :=\mathcal K_{\bm a}
   (\mathsf O_{A_1}^{(1)};\mathsf O_{A_2}^{(2)};\mathsf O_{A_3}^{(3)}),
 \qquad
 c_{ki}(\boldsymbol A)
 :=\bE_*\!\left[(J_{ki}-\pi)
      \prod_{\ell=1}^3\1\{A_\ell\subseteq I_\ell\}\right].
\]
By \eqref{eq:kernel-hoeffding} and \eqref{eq:M-averaged},
\[
\mathrm{Rem}_{ki}(\mx_0)=
\sum_{\substack{0\le a_\ell\le n_\ell^{\rm sub},\ \ell=1,2,3\\|\bm a|_1\ge2}}
\ \sum_{\substack{A_\ell\subseteq[n_\ell]\\|A_\ell|=a_\ell,\ \ell=1,2,3}}
c_{ki}(\boldsymbol A)\mathcal K_{\bm a,\boldsymbol A}.
\]
For fixed $(\bm a,\boldsymbol A)$, summing separately over $i\in A_k$
and $i\notin A_k$ gives
\begin{align*}
\sum_{i=1}^{n_k}c_{ki}(\boldsymbol A)^2
&=\left\{\prod_{\ell=1}^3
 \frac{\binom{n_\ell^{\rm sub}}{a_\ell}}{\binom{n_\ell}{a_\ell}}\right\}^{2}
 \frac{(n_k-n_k^{\rm sub})^2}{n_k^2}
 \left\{a_k+(n_k-a_k)\frac{a_k^2}{(n_k-a_k)^2}\right\}\\
&=\left\{\prod_{\ell=1}^3
 \frac{\binom{n_\ell^{\rm sub}}{a_\ell}}{\binom{n_\ell}{a_\ell}}\right\}^{2}
 \frac{(n_k-n_k^{\rm sub})^2 a_k}{n_k(n_k-a_k)}.
\end{align*}
It follows that
\[
\begin{aligned}
&\sum_{k=1}^3\frac{n_k(n_k-1)}{(n_k-n_k^{\rm sub})^2}
 \sum_{i=1}^{n_k}\bigl(c_{ki}(\boldsymbol A)\mathcal K_{\bm a,\boldsymbol A}\bigr)^2\\
&\quad=\left\{\prod_{\ell=1}^3
 \frac{\binom{n_\ell^{\rm sub}}{a_\ell}}{\binom{n_\ell}{a_\ell}}\right\}^{2}
 \sum_{k=1}^3\frac{a_k(n_k-1)}{n_k-a_k}\,\mathcal K_{\bm a,\boldsymbol A}^2.
\end{aligned}
\]
Using orthogonality of the Hoeffding canonical projections, the exact unconditional IJ-weighted squared norm of all higher-order contributions is
\begin{equation*}
\begin{aligned}
&\bE\left[ \sum_{k=1}^3 \frac{n_k(n_k-1)}{(n_k-n_k^{\rm sub})^2} \sum_{i=1}^{n_k}\mathrm{Rem}_{ki}^2(\mx_0) \right]\\
&=
\sum_{\substack{0\le a_k\le n_k^{\rm sub},\ k=1,2,3\\a_1+a_2+a_3\ge2}}
\prod_{\ell=1}^3\binom{n_\ell}{a_\ell}
\left\{ \prod_{\ell=1}^3\frac{\binom{n_\ell^{\rm sub}}{a_\ell}^2}{\binom{n_\ell}{a_\ell}^2} \right\}
\left\{ \sum_{\substack{k=1\\a_k\ge1}}^3\frac{a_k(n_k-1)}{n_k-a_k} \right\}
\tau_{\bm a}^2\\
&= \sum_{\substack{0\le a_k\le n_k^{\rm sub},\ k=1,2,3\\a_1+a_2+a_3\ge2}}
\left\{ \prod_{\ell=1}^3\frac{\binom{n_\ell^{\rm sub}}{a_\ell}^2}{\binom{n_\ell}{a_\ell}} \right\}
\left\{ \sum_{\substack{k=1\\a_k\ge1}}^3\frac{a_k(n_k-1)}{n_k-a_k} \right\}
\tau_{\bm a}^2,
\end{aligned}
\end{equation*}
where $\tau_{\bm a}^2$ is as in Lemma~\ref{lem:hoeffding}.
If $|\bm a|_1=a_1+a_2+a_3\ge2$ and $\varrho_{\rm sub}\le1/4$,
then $0\le a_k\le n_k^{\rm sub}\le n_k/4$. Thus
\[
\frac{a_k(n_k-1)}{n_k-a_k}
\le\frac{a_kn_k}{n_k-n_k^{\rm sub}}\le\frac43a_k .
\]
By \eqref{eq:ratio-component} and
$|\bm a|_1=\binom{|\bm a|_1}{1}\le 2^{|\bm a|_1}$,
\[
\begin{aligned}
&\left\{\prod_{\ell=1}^3
 \frac{\binom{n_\ell^{\rm sub}}{a_\ell}}{\binom{n_\ell}{a_\ell}}\right\}
 \left\{\sum_{\substack{k=1\\a_k\ge1}}^3
           \frac{a_k(n_k-1)}{n_k-a_k}\right\}\\
&\qquad\le\frac43|\bm a|_1\varrho_{\rm sub}^{|\bm a|_1}
 \le\frac{16}{3}\varrho_{\rm sub}^2
           (2\varrho_{\rm sub})^{|\bm a|_1-2}
 \le\frac{16}{3}\varrho_{\rm sub}^2 .
\end{aligned}
\]

Combining this bound with \eqref{eq:kernel-variance} gives
\begin{equation*}
\begin{aligned}
&\bE\left[ \sum_{k=1}^3 \frac{n_k(n_k-1)}{(n_k-n_k^{\rm sub})^2} \sum_{i=1}^{n_k}\mathrm{Rem}_{ki}^2(\mx_0) \right]\\
&= \sum_{\substack{0\le a_k\le n_k^{\rm sub},\ k=1,2,3\\a_1+a_2+a_3\ge2}}
\left\{ \prod_{\ell=1}^3\frac{\binom{n_\ell^{\rm sub}}{a_\ell}^2}{\binom{n_\ell}{a_\ell}} \right\} \left\{ \sum_{\substack{k=1\\a_k\ge1}}^3\frac{a_k(n_k-1)}{n_k-a_k} \right\} \tau_{\bm a}^2\\
&= \sum_{\substack{0\le a_k\le n_k^{\rm sub},\ k=1,2,3\\a_1+a_2+a_3\ge2}}
\prod_{\ell=1}^3\binom{n_\ell^{\rm sub}}{a_\ell}\tau_{\bm a}^2\cdot
\left\{
\prod_{\ell=1}^3 \frac{\binom{n_\ell^{\rm sub}}{a_\ell}}{\binom{n_\ell}{a_\ell}}
\right\}
\left\{
\sum_{\substack{k=1\\a_k\ge1}}^3\frac{a_k(n_k-1)}{n_k-a_k}
\right\}\\
&\le C\varrho_{\rm sub}^2\sum_{\substack{0\le a_k\le n_k^{\rm sub},\ k=1,2,3\\a_1+a_2+a_3\ge2}}
\prod_{\ell=1}^3\binom{n_\ell^{\rm sub}}{a_\ell}\tau_{\bm a}^2\\
&\le C\varrho_{\rm sub}^2\Var(\ov{\mathcal K}_{\boldsymbol n^{\rm sub};\mx_0}).
\end{aligned}
\end{equation*}
The proof is complete.
\end{proof}

\begin{lemma}[Consistency of the infinite-ensemble IJ]
\label{lem:infinite-IJ}
Under Assumption~\ref{ass:first-order},
\begin{equation}\label{eq:infinite-IJ}
 \sum_{k=1}^3\frac{n_k(n_k-1)}{(n_k-n_k^{\rm sub})^2}
 \sum_{i=1}^{n_k}C_{ki}^2(\mx_0)
 =\sigma_{\boldsymbol n}^2(\mx_0)
 +o_p\left(\sigma_{\boldsymbol n}^2(\mx_0)\right).
\end{equation}
\end{lemma}

\begin{proof}[Proof of Lemma~\ref{lem:infinite-IJ}]
Denote the leading term of \eqref{eq:M-decomposition} by
\begin{equation*}
    L_{ki}(\mx_0):=\frac{n_k^{\rm sub}(n_k-n_k^{\rm sub})}{n_k(n_k-1)}
 \left( \mathrm{IF}_{k;\boldsymbol n^{\rm sub}}(\mathsf O_i^{(k)};\mx_0)-\ov{\mathrm{IF}}_{k;\boldsymbol n^{\rm sub}}(\mx_0) \right).
\end{equation*}
Then we rewrite $C_{ki}(\mx_0)$ as $C_{ki}(\mx_0)=L_{ki}(\mx_0)+\mathrm{Rem}_{ki}(\mx_0)$. After multiplication by the IJ factor, we calculate for the $k$-th group,
\begin{equation*}
\begin{aligned}
&~~~~\sum_{k=1}^3\frac{n_k(n_k-1)}{(n_k-n_k^{\rm sub})^2}\sum_{i=1}^{n_k}C_{ki}^2(\mx_0)\\
&= \sum_{k=1}^3\frac{n_k(n_k-1)}{(n_k-n_k^{\rm sub})^2}\sum_{i=1}^{n_k} \left( L_{ki}^2(\mx_0)+\mathrm{Rem}_{ki}^2(\mx_0)+2L_{ki}(\mx_0)\mathrm{Rem}_{ki}(\mx_0) \right)\\
&= \underbrace{\sum_{k=1}^3\frac{n_k(n_k-1)}{(n_k-n_k^{\rm sub})^2}\sum_{i=1}^{n_k}L_{ki}^2(\mx_0)}_{(A)}
+ \underbrace{\sum_{k=1}^3\frac{n_k(n_k-1)}{(n_k-n_k^{\rm sub})^2}\sum_{i=1}^{n_k}\mathrm{Rem}_{ki}^2(\mx_0)}_{(B)}\\
&\quad+ \underbrace{\sum_{k=1}^3\frac{2n_k(n_k-1)}{(n_k-n_k^{\rm sub})^2}\sum_{i=1}^{n_k}L_{ki}(\mx_0)\mathrm{Rem}_{ki}(\mx_0)}_{(C)}.
\end{aligned}
\end{equation*}
We next tackle the three terms separately.

For part $(A)$, substituting the first term of \eqref{eq:M-decomposition}
gives
\begin{align*}
&\mathcal V^{(1)}_k(\mx_0)
 :=\frac{n_k(n_k-1)}{(n_k-n_k^{\rm sub})^2}\sum_{i=1}^{n_k}L_{ki}^2(\mx_0)\\
&\quad=\frac{n_k(n_k-1)}{(n_k-n_k^{\rm sub})^2}
 \left\{\frac{n_k^{\rm sub}(n_k-n_k^{\rm sub})}{n_k(n_k-1)}\right\}^2\\
&\qquad\quad{}\times\sum_{i=1}^{n_k}\left(
 \mathrm{IF}_{k;\boldsymbol n^{\rm sub}}(\mathsf O_i^{(k)};\mx_0)
 -\ov{\mathrm{IF}}_{k;\boldsymbol n^{\rm sub}}(\mx_0)\right)^2\\
&\quad=\frac{(n_k^{\rm sub})^2}{n_k(n_k-1)}
 \left\{\sum_{i=1}^{n_k}
 \mathrm{IF}_{k;\boldsymbol n^{\rm sub}}^2(\mathsf O_i^{(k)};\mx_0)
 -n_k\ov{\mathrm{IF}}_{k;\boldsymbol n^{\rm sub}}^2(\mx_0)\right\}.
\end{align*}
By \eqref{eq:first-projection} and independence within group $k$,
\[
\begin{aligned}
 \bE\!\left[\ov{\mathrm{IF}}_{k;\boldsymbol n^{\rm sub}}^2(\mx_0)\right]
 &=\frac1{n_k^2}\sum_{i=1}^{n_k}
     \bE[\mathrm{IF}_{k;\boldsymbol n^{\rm sub}}^2(\mathsf O_i^{(k)};\mx_0)]
 =\frac{\tau_{k;\boldsymbol n^{\rm sub}}^2(\mx_0)}{n_k},\\
 \bE[\mathcal V_k^{(1)}(\mx_0)]
 &=\frac{(n_k^{\rm sub})^2}{n_k(n_k-1)}
  \left(n_k\tau_{k;\boldsymbol n^{\rm sub}}^2(\mx_0)
        -n_k\bE[\ov{\mathrm{IF}}_{k;\boldsymbol n^{\rm sub}}^2(\mx_0)]\right)\\
 &=\frac{(n_k^{\rm sub})^2}{n_k}\tau_{k;\boldsymbol n^{\rm sub}}^2(\mx_0).
\end{aligned}
\]
Consequently,
\begin{equation*}
    \bE[(A)]
    = \bE\left[\sum_{k=1}^3\mathcal V^{(1)}_k(\mx_0)\right]
    = \sum_{k=1}^3\frac{(n_k^{\rm sub})^2}{n_k}\tau_{k;\boldsymbol n^{\rm sub}}^2(\mx_0)
    = \sigma_{\boldsymbol n}^2(\mx_0).
\end{equation*}
For the variance, expand the square of the group average to get
\begin{align*}
\frac{n_k^2}{(n_k^{\rm sub})^2}\mathcal V_k^{(1)}(\mx_0)
&=\sum_{i=1}^{n_k}\mathrm{IF}_{k;\boldsymbol n^{\rm sub}}^2(\mathsf O_i^{(k)};\mx_0)\\
&\quad-\frac{2}{n_k-1}\sum_{1\le i<j\le n_k}
\mathrm{IF}_{k;\boldsymbol n^{\rm sub}}(\mathsf O_i^{(k)};\mx_0)
\mathrm{IF}_{k;\boldsymbol n^{\rm sub}}(\mathsf O_j^{(k)};\mx_0).
\end{align*}
Independence and centering imply, for $i<j$ and $l<r$,
\begin{align*}
\Cov\!\left(\mathrm{IF}_{k;\boldsymbol n^{\rm sub}}^2(\mathsf O_l^{(k)};\mx_0),
 \prod_{t\in\{i,j\}}\mathrm{IF}_{k;\boldsymbol n^{\rm sub}}(\mathsf O_t^{(k)};\mx_0)\right)&=0,\\
\bE\!\left[
 \prod_{t\in\{i,j\}}\mathrm{IF}_{k;\boldsymbol n^{\rm sub}}(\mathsf O_t^{(k)};\mx_0)
 \prod_{t\in\{l,r\}}\mathrm{IF}_{k;\boldsymbol n^{\rm sub}}(\mathsf O_t^{(k)};\mx_0)
\right]
&=\1_{\{(i,j)=(l,r)\}}\tau_{k;\boldsymbol n^{\rm sub}}^4(\mx_0).
\end{align*}
Hence for $n_k\ge3$, using $|\mathrm{IF}_{k;\boldsymbol n^{\rm sub}}|\le2\mathcal B$,
\begin{align*}
&\frac{n_k^4}{(n_k^{\rm sub})^4}\Var(\mathcal V_k^{(1)}(\mx_0))\\
&\quad=n_k\left\{\bE[\mathrm{IF}_{k;\boldsymbol n^{\rm sub}}^4(\mathsf O_1^{(k)};\mx_0)]
 -\tau_{k;\boldsymbol n^{\rm sub}}^4(\mx_0)\right\}
 +\frac{4\binom{n_k}{2}}{(n_k-1)^2}\tau_{k;\boldsymbol n^{\rm sub}}^4(\mx_0)\\
&\quad=n_k\left\{\bE[\mathrm{IF}_{k;\boldsymbol n^{\rm sub}}^4(\mathsf O_1^{(k)};\mx_0)]
 -\frac{n_k-3}{n_k-1}\tau_{k;\boldsymbol n^{\rm sub}}^4(\mx_0)\right\}\\
&\quad\le 4n_k\mathcal B^2\tau_{k;\boldsymbol n^{\rm sub}}^2(\mx_0),\\
&\Var(\mathcal V_k^{(1)}(\mx_0))
 \le 4\mathcal B^2\left(\frac{n_k^{\rm sub}}{n_k}\right)^2
 \frac{(n_k^{\rm sub})^2}{n_k}\tau_{k;\boldsymbol n^{\rm sub}}^2(\mx_0).
\end{align*}
Summing over $k$, combined with Assumption~\ref{ass:first-order} we get
\[
    \Var\left(\sum_{k=1}^3\mathcal V_k^{(1)}(\mx_0)\right)
    \le 4\mathcal B^2\varrho_{\rm sub}^2\sigma_{\boldsymbol n}^2(\mx_0)
    = o\left(\sigma_{\boldsymbol n}^4(\mx_0)\right).
\]
Thus Chebyshev's inequality applies, and for any $\epsilon>0$,
\begin{equation*}
\begin{aligned}
    \mathbb P\left( \left|\sum_{k=1}^3\mathcal V_k^{(1)}(\mx_0)-\sigma_{\boldsymbol n}^2(\mx_0)\right|\ge \epsilon\sigma_{\boldsymbol n}^2(\mx_0) \right)
    &\le \frac{\Var\left(\sum_{k=1}^3\mathcal V_k^{(1)}(\mx_0)\right)}{\epsilon^2\sigma_{\boldsymbol n}^4(\mx_0)}
    \to 0.
\end{aligned}
\end{equation*}
In other words, $\sum_{k=1}^3\mathcal V_k^{(1)}(\mx_0)=\sigma_{\boldsymbol n}^2(\mx_0)+o_p(\sigma_{\boldsymbol n}^2(\mx_0))$.

For part $(B)$, Lemma~\ref{lem:M-leading} already yields
\begin{equation*}
\bE\left[ \sum_{k=1}^3 \frac{n_k(n_k-1)}{(n_k-n_k^{\rm sub})^2} \sum_{i=1}^{n_k}\mathrm{Rem}_{ki}^2(\mx_0) \right]
\le C\varrho_{\rm sub}^2\Var(\ov{\mathcal K}_{\boldsymbol n^{\rm sub};\mx_0}).
\end{equation*}
Applying Markov's inequality with $|\ov{\mathcal K}_{\boldsymbol n^{\rm sub};\mx_0}|\le\mathcal B$, we thus get for any $K>0$
\begin{equation*}
\begin{aligned}
    \mathbb P\left(\sum_{k=1}^3 \frac{n_k(n_k-1)}{(n_k-n_k^{\rm sub})^2} \sum_{i=1}^{n_k}\mathrm{Rem}_{ki}^2(\mx_0) \ge K\varrho_{\rm sub}^2\right)
    &\le \frac{\bE\left[ \sum_{k=1}^3 \frac{n_k(n_k-1)}{(n_k-n_k^{\rm sub})^2} \sum_{i=1}^{n_k}\mathrm{Rem}_{ki}^2(\mx_0) \right]}{K\varrho_{\rm sub}^2}\\
    &\le \frac{C\varrho_{\rm sub}^2\mathcal B^2}{K\varrho_{\rm sub}^2}
    = \frac{C\mathcal B^2}{K},
\end{aligned}
\end{equation*}
which implies $(B)=O_p(\varrho_{\rm sub}^2)=o_p(\sigma_{\boldsymbol n}^2(\mx_0))$.

For the cross product $(C)$, apply Cauchy-Schwarz inequality to get
\begin{equation*}
\begin{aligned}
    |(C)/2| &= \left| \sum_{k=1}^3\frac{n_k(n_k-1)}{(n_k-n_k^{\rm sub})^2}\sum_{i=1}^{n_k}L_{ki}(\mx_0)\mathrm{Rem}_{ki}(\mx_0) \right|\\
    &= \left| \sum_{k=1}^3\sum_{i=1}^{n_k} \left(\sqrt{\frac{n_k(n_k-1)}{(n_k-n_k^{\rm sub})^2}}L_{ki}(\mx_0)\right)\cdot\left(\sqrt{\frac{n_k(n_k-1)}{(n_k-n_k^{\rm sub})^2}}\mathrm{Rem}_{ki}(\mx_0)\right) \right|\\
    &\le \left(\sum_{k=1}^3\frac{n_k(n_k-1)}{(n_k-n_k^{\rm sub})^2}\sum_{i=1}^{n_k}L_{ki}^2(\mx_0)\right)^{\frac{1}{2}}
    \cdot \left(\sum_{k=1}^3\frac{n_k(n_k-1)}{(n_k-n_k^{\rm sub})^2}\sum_{i=1}^{n_k}\mathrm{Rem}_{ki}^2(\mx_0)\right)^{\frac{1}{2}}\\
    &= O_p\left(\sigma_{\boldsymbol n}(\mx_0)\right)
    \cdot O_p\left(\varrho_{\rm sub}\right)\\
    &= o_p(\sigma_{\boldsymbol n}^2(\mx_0)).
\end{aligned}
\end{equation*}
Combine the three terms and the proof is complete.
\end{proof}

\begin{lemma}[Finite-ensemble approximation of the IJ target]
\label{lem:finite-IJ}
Suppose $B_{\mathrm{ens}}\ge2$, $\varrho_{\rm sub}\to0$,
and the subset triples are independent across ensemble replicates. Each refit satisfies $|\widehat f^{(b)}(\mx_0)|\le\mathcal B$. Then
\begin{equation}\label{eq:finite-IJ-error}
 \wh{\mathcal V}_k(\mx_0)
 -\frac{n_k(n_k-1)}{(n_k-n_k^{\rm sub})^2}
 \sum_{i=1}^{n_k}C_{ki}^2(\mx_0)
 =O_p\!\left(
 \frac{(n_k^{\rm sub})^{3/2}}{n_k\sqrt{B_{\mathrm{ens}}}}
 +\frac{n_k^{\rm sub}}{B_{\mathrm{ens}}^{3/2}}\right).
\end{equation}
\end{lemma}

\begin{proof}[Proof of Lemma~\ref{lem:finite-IJ}]
Fix $k$ and condition on the three full data sets. All expectations, variances and stochastic bounds in this finite-ensemble calculation are conditional until the group index is restored. The constants are uniform over the realized parent data by the kernel envelope. To avoid subscripts in this proof, write $J_{bi}=J_{kbi}$. We suppress the fixed group index $k$ on the inclusion indicators and covariances and the common argument $\mx_0$ on the individual fits. The inclusion probability is $\pi=n_k^{\rm sub}/n_k$ as in \eqref{eq:incl0}. Recall that by definition, $\bE_*[J_{bi}]=\pi$ and $\bE_*[\wh f^{(b)}]=U_{\boldsymbol n}(\mx_0)$. Define the population-centered covariance observations
\begin{equation}\label{eq:Xbi}
    \chi_{bi}^{\circ}:=(J_{bi}-\pi)\left(\wh f^{(b)}-U_{\boldsymbol n}(\mx_0)\right),\qquad
    C_i:=\bE_*[\chi_{bi}^{\circ}]=\Cov_*\left(J_{bi},\wh f^{(b)}\right),\qquad
    \varepsilon_{bi}:=\chi_{bi}^{\circ}-C_i.
\end{equation}
They are i.i.d. over $b$, conditional on the data.

Denote $S:=\sum_{i=1}^{n_k} C_i^2$. Because $\Cov_*(J_{bi},\wh f^{(b)})$ is unavailable, we use the sample mean $\ov\chi_i^{\circ}:=\frac{1}{B_{\mathrm{ens}}}\sum_{b=1}^{B_{\mathrm{ens}}} \chi_{bi}^{\circ}$ to estimate it. In fact, $\ov\chi_i^{\circ}$ is an unbiased estimator of $C_i$, because
\begin{equation*}
    \bE_*\left[\ov\chi_i^{\circ}\right]=\frac{1}{B_{\mathrm{ens}}}\sum_{b=1}^{B_{\mathrm{ens}}} \bE_*[\chi_{bi}^{\circ}]=C_i.
\end{equation*}
But $\sum_{i=1}^{n_k} (\ov\chi_i^{\circ})^2$ cannot directly serve as an unbiased estimator of $S=\sum_{i=1}^{n_k} C_i^2$. To be more clear, by definition we have
\begin{equation*}
    \ov\chi_i^{\circ} = C_i + \ov \varepsilon_i,\qquad
    \ov \varepsilon_i:=\frac{1}{B_{\mathrm{ens}}}\sum_{b=1}^{B_{\mathrm{ens}}} \varepsilon_{bi}.
\end{equation*}
which yields
\begin{equation*}
    \bE_*\left[(\ov\chi_i^{\circ})^2\right] - C_i^2
    = \bE_*\left[ C_i^2 + \ov\varepsilon_i^2 + 2C_i\ov\varepsilon_i \right]-C_i^2
    = \frac{1}{B_{\mathrm{ens}}}\bE_*\left[\varepsilon_{bi}^2\right]
    = \frac{1}{B_{\mathrm{ens}}}\Var_*(\varepsilon_{bi})
    = \frac{1}{B_{\mathrm{ens}}}\Var_*(\chi_{bi}^{\circ}).
\end{equation*}
Using the sample variance to estimate $\Var_*$, we define a corrected estimator for $\sum_{i=1}^{n_k} C_i^2$:
\begin{equation*}
\begin{aligned}
    \wt S
    :=&\ \sum_{i=1}^{n_k}\left\{ (\ov\chi_i^{\circ})^2-\frac{1}{B_{\mathrm{ens}}(B_{\mathrm{ens}}-1)}\sum_{b=1}^{B_{\mathrm{ens}}} \left( \chi_{bi}^{\circ}-\ov\chi_i^{\circ} \right)^2 \right\}\\
    =&\ \sum_{i=1}^{n_k}(\ov\chi_i^{\circ})^2-\frac{1}{B_{\mathrm{ens}}(B_{\mathrm{ens}}-1)}\sum_{i=1}^{n_k}\sum_{b=1}^{B_{\mathrm{ens}}} \left( \chi_{bi}^{\circ}-\ov\chi_i^{\circ} \right)^2.
\end{aligned}
\end{equation*}
With the group index suppressed, \eqref{eq:Z}--\eqref{eq:IJ-k} give
\begin{gather*}
    \wh C_{i}:=\frac1{B_{\mathrm{ens}}}\sum_{b=1}^{B_{\mathrm{ens}}}\chi_{bi}\triangleq \ov\chi_i,
    \qquad
    \chi_{bi}:=(J_{bi}-\ov J_{i})\left( \wh f^{(b)}-\wh f_{B_{\mathrm{ens}}} \right)\\
    \wh{S}:=\sum_{i=1}^{n_k}\ov\chi_i^2 - \frac1{B_{\mathrm{ens}}(B_{\mathrm{ens}}-1)}\sum_{i=1}^{n_k}\sum_{b=1}^{B_{\mathrm{ens}}}\left( \chi_{bi}-\ov\chi_i \right)^2.
\end{gather*}
The empirical correction $\wh S$ replaces
$(\chi_{bi}^{\circ},\ov\chi_i^{\circ})$ in $\wt S$ by
$(\chi_{bi},\ov\chi_i)$. For the auxiliary quantity $\wt S$, we have
\begin{equation*}
\begin{aligned}
    \wt S
    &= \sum_{i=1}^{n_k}\left\{ (\ov\chi_i^{\circ})^2-\frac{1}{B_{\mathrm{ens}}(B_{\mathrm{ens}}-1)}\sum_{b=1}^{B_{\mathrm{ens}}} \left( \chi_{bi}^{\circ}-\ov\chi_i^{\circ} \right)^2 \right\}\\
    &= \sum_{i=1}^{n_k}\left\{ (\ov\chi_i^{\circ})^2-\frac{1}{B_{\mathrm{ens}}(B_{\mathrm{ens}}-1)}\left(\sum_{b=1}^{B_{\mathrm{ens}}} (\chi_{bi}^{\circ})^2-B_{\mathrm{ens}}(\ov\chi_i^{\circ})^2\right) \right\}\\
    &= \sum_{i=1}^{n_k}\left\{ \frac{B_{\mathrm{ens}}}{B_{\mathrm{ens}}-1}(\ov\chi_i^{\circ})^2-\frac{1}{B_{\mathrm{ens}}(B_{\mathrm{ens}}-1)}\sum_{b=1}^{B_{\mathrm{ens}}} (\chi_{bi}^{\circ})^2 \right\}\\
    &= \sum_{i=1}^{n_k}\left\{ \frac{B_{\mathrm{ens}}}{B_{\mathrm{ens}}-1}\cdot\frac{1}{B_{\mathrm{ens}}^2}\left(\sum_{b=1}^{B_{\mathrm{ens}}}(\chi_{bi}^{\circ})^2+\sum_{\substack{b,b'=1\\b\ne b'}}^{B_{\mathrm{ens}}}\chi_{bi}^{\circ}\chi_{b'i}^{\circ}\right)-\frac{1}{B_{\mathrm{ens}}(B_{\mathrm{ens}}-1)}\sum_{b=1}^{B_{\mathrm{ens}}} (\chi_{bi}^{\circ})^2 \right\}\\
    &= \frac{1}{B_{\mathrm{ens}}(B_{\mathrm{ens}}-1)}\sum_{i=1}^{n_k}\sum_{\substack{b,b'=1\\b\ne b'}}^{B_{\mathrm{ens}}}\chi_{bi}^{\circ}\chi_{b'i}^{\circ}.
\end{aligned}
\end{equation*}
Since different replicates indexed by $b$ and $b'$ are independent, we have
\begin{equation*}
    \mathbb E_*[\chi_{bi}^{\circ}\chi_{b'i}^{\circ}]
    =\mathbb E_*[\chi_{bi}^{\circ}]\mathbb E_*[\chi_{b'i}^{\circ}]
    =C_i^2,
\end{equation*}
which implies 
\begin{equation*}
    \bE_*\left[\wt S\right]
    =\frac{1}{B_{\mathrm{ens}}(B_{\mathrm{ens}}-1)}\sum_{i=1}^{n_k} 2\binom{B_{\mathrm{ens}}}{2}C_i^2
    =\sum_{i=1}^{n_k} C_i^2=S.
\end{equation*}

Using these notations, we next bound the gap between $\wh S$ and $S$ after doing the following decomposition:
\begin{equation*}
    \wh S-S=\underbrace{\left(\wh S-\wt S\right)}_{(A)} + \underbrace{\left(\wt S-S\right)}_{(B)}.
\end{equation*}
We bound the two terms separately.

First, we bound term $(B)$. To do so, we first calculate and do a decomposition.
\begin{equation*}
\begin{aligned}
\wt S-S 
&= \frac{1}{B_{\mathrm{ens}}(B_{\mathrm{ens}}-1)}\sum_{i=1}^{n_k}\sum_{\substack{b,b'=1\\b\ne b'}}^{B_{\mathrm{ens}}}\left(C_i+\varepsilon_{bi}\right)\left(C_i+\varepsilon_{b'i}\right)-S\\
&= \frac{1}{B_{\mathrm{ens}}(B_{\mathrm{ens}}-1)}\sum_{i=1}^{n_k}\sum_{\substack{b,b'=1\\b\ne b'}}^{B_{\mathrm{ens}}}\left(C_i^2+C_i\varepsilon_{bi}+C_i\varepsilon_{b'i}+\varepsilon_{bi}\varepsilon_{b'i}\right)-\sum_{i=1}^{n_k} C_i^2\\
&= \frac{1}{B_{\mathrm{ens}}(B_{\mathrm{ens}}-1)}\sum_{i=1}^{n_k}\sum_{\substack{b,b'=1\\b\ne b'}}^{B_{\mathrm{ens}}}C_i\varepsilon_{bi}\\
&\quad+\frac{1}{B_{\mathrm{ens}}(B_{\mathrm{ens}}-1)}\sum_{i=1}^{n_k}\sum_{\substack{b,b'=1\\b\ne b'}}^{B_{\mathrm{ens}}}C_i\varepsilon_{b'i}\\
&\quad+\frac{1}{B_{\mathrm{ens}}(B_{\mathrm{ens}}-1)}\sum_{i=1}^{n_k}\sum_{\substack{b,b'=1\\b\ne b'}}^{B_{\mathrm{ens}}}\varepsilon_{bi}\varepsilon_{b'i}\\
&= \underbrace{\frac2{B_{\mathrm{ens}}}\sum_{b=1}^{B_{\mathrm{ens}}}\sum_{i=1}^{n_k}C_i\varepsilon_{bi}}_{\Delta_1} + \underbrace{\frac1{B_{\mathrm{ens}}(B_{\mathrm{ens}}-1)}\sum_{\substack{b,b'=1\\b\ne b'}}^{B_{\mathrm{ens}}}\sum_{i=1}^{n_k}\varepsilon_{bi}\varepsilon_{b'i}}_{\Delta_2}.
\end{aligned}
\end{equation*}
For $\Delta_1$, notice that
\begin{equation*}
\begin{aligned}
    \sum_{i=1}^{n_k} C_i\varepsilon_{bi}
    &= \sum_{i=1}^{n_k} C_i \chi_{bi}^{\circ} - \sum_{i=1}^{n_k} C_i^2\\
    &= \left(\wh f^{(b)}-U_{\boldsymbol n}(\mx_0)\right)\sum_{i=1}^{n_k} C_i(J_{bi}-\pi)-S\\
    &= \left(\wh f^{(b)}-U_{\boldsymbol n}(\mx_0)\right)\sum_{i=1}^{n_k} C_i J_{bi}-S,
\end{aligned}
\end{equation*}
where the last equality uses $ \sum_{i=1}^{n_k} C_i=\Cov_*(\sum_{i=1}^{n_k}J_{bi},\wh f^{(b)})=\Cov_*(n_k^{\rm sub},\wh f^{(b)})=0$. Combining this identity with the bound $|\wh f^{(b)}-U_{\boldsymbol n}(\mx_0)|\le2\mathcal B$, we get
\begin{equation*}
    \Var_*(\Delta_1)
    \le \frac{4}{B_{\mathrm{ens}}}\Var_*\left(\left(\wh f^{(1)}-U_{\boldsymbol n}(\mx_0)\right)\sum_{i=1}^{n_k} C_i J_{1i}\right)
    \le \frac{16\mathcal B^2}{B_{\mathrm{ens}}}\Var_*\left(\sum_{i=1}^{n_k} C_i J_{1i}\right).
\end{equation*}
While $\bE_*[\sum_{i=1}^{n_k} C_i J_{1i}]=\pi\sum_{i=1}^{n_k} C_i=0$, we derive
\begin{equation}\label{eq:Var sum_i M_i J_1i}
\begin{aligned}
    \Var_*\left(\sum_{i=1}^{n_k} C_i J_{1i}\right)
    &= \bE_*\left[\left(\sum_{i=1}^{n_k} C_i J_{1i}\right)^2\right]\\
    &= \sum_{i=1}^{n_k} C_i^2\bE_*\left[J_{1i}^2\right] + \sum_{\substack{i,j=1\\i\ne j}}^{n_k} C_iC_j\bE_*\left[J_{1i}J_{1j}\right]\\
    &= \left(\pi(1-\pi)+\pi^2\right)\sum_{i=1}^{n_k} C_i^2 - \bE_*\left[J_{1i}J_{1j}\right]\sum_{i=1}^{n_k} C_i^2\\
    &= \left(\pi(1-\pi)+\pi^2\right)\sum_{i=1}^{n_k} C_i^2 - \left(\pi^2-\frac{\pi(1-\pi)}{n_k-1}\right)\sum_{i=1}^{n_k} C_i^2\\
    &= \frac{n_k^{\rm sub}(n_k-n_k^{\rm sub})}{n_k(n_k-1)}S
    \le C\frac{n_k^{\rm sub}}{n_k}S.
\end{aligned}
\end{equation}
Hence we bound the variance of $\Delta_1$ by
\begin{equation*}
\begin{aligned}
    \Var_*(\Delta_1)
    &\le \frac{C}{B_{\mathrm{ens}}}\frac{n_k^{\rm sub}}{n_k}S\\
    &\le \frac{C}{B_{\mathrm{ens}}}\frac{n_k^{\rm sub}}{n_k}\sum_{i=1}^{n_k} \bE_*\left[|J_{bi}-\pi||\wh f^{(b)}-U_{\boldsymbol n}(\mx_0)|\right]^2\\
    &\le \frac{C}{B_{\mathrm{ens}}}\frac{n_k^{\rm sub}}{n_k}\cdot n_k\left(4\mathcal B \pi\right)^2\\
    &\le \frac{C}{B_{\mathrm{ens}}}\frac{n_k^{\rm sub}}{n_k}\cdot \frac{(n_k^{\rm sub})^2}{n_k}
    = C\frac{(n_k^{\rm sub})^3}{n_k^2B_{\mathrm{ens}}}.
\end{aligned}
\end{equation*}
Applying Chebyshev's inequality with $\bE_*[\Delta_1]=0$ gives $\Delta_1=O_p\left( \frac{(n_k^{\rm sub})^{3/2}}{n_k\sqrt{B_{\mathrm{ens}}}} \right)$.

For $\Delta_2$, denote $\bm\varepsilon_b=(\varepsilon_{b1},\dots,\varepsilon_{b,n_k})^\top$, then
\begin{equation*}
    \Delta_2
    =\frac{1}{B_{\mathrm{ens}}(B_{\mathrm{ens}}-1)}\sum_{\substack{b,b'=1\\b\ne b'}}^{B_{\mathrm{ens}}}\sum_{i=1}^{n_k} \varepsilon_{bi}\varepsilon_{b'i}
    =\frac{1}{B_{\mathrm{ens}}(B_{\mathrm{ens}}-1)}\sum_{\substack{b,b'=1\\b\ne b'}}^{B_{\mathrm{ens}}}\bm\varepsilon_b^\top \bm\varepsilon_{b'}.
\end{equation*}
Notice first that $\bE_*[\Delta_2]=0$, this is because when $b\neq b'$, $\bE_*\left[\varepsilon_{bi}\varepsilon_{b'i}\right]=\bE_*[\varepsilon_{bi}]\bE_*[\varepsilon_{b'i}]=0$. Similarly we try to bound the second moment of $\Delta_2$. Denote $\Gamma:=\bE_*[\bm\varepsilon_{b}\bm\varepsilon_{b}^\top]$ for any $b$, then
\begin{equation*}
\begin{aligned}
&    \bE_*\left[\left(\bm\varepsilon_1^\top \bm\varepsilon_{2}\right)^2\right]\\
    &= \bE_*\left[\bE_*\left[\bm\varepsilon_1^\top \left(\bm\varepsilon_{2}\bm\varepsilon_{2}^\top\right)\bm\varepsilon_{1}\mid\bm\varepsilon_1\right]\right]\\
    &= \bE_*\left[\bm\varepsilon_1^\top\Gamma\bm\varepsilon_1\right]\\
    &= \tr\left(\Gamma\bE_*[\bm\varepsilon_1\bm\varepsilon_1^\top]\right)\\
    &= \tr\left(\Gamma^2\right).
\end{aligned}
\end{equation*}
Since $\Gamma$ is positive semidefinite, we have $\tr\left(\Gamma^2\right) \le \|\Gamma\|_{\mathrm{op}}\tr\left(\Gamma\right)$. Thus we need to bound $\|\Gamma\|_{\mathrm{op}}$ and $\tr(\Gamma)$. For any $a=(a_1,\dots,a_{n_k})^\top\in\mathbb R^{n_k}$, with $\ov a=n_k^{-1}\sum_{i=1}^{n_k}a_i$,
\begin{equation*}
\begin{aligned}
    a^\top\Gamma a
    &= \bE_*\left[(a^\top\bm\varepsilon_1)^2\right]
     = \Var_*\left(a^\top \bm{\chi}_1^{\circ}\right)\\
    &\le \bE_*\left[\left(a^\top \bm{\chi}_1^{\circ}\right)^2\right]\\
    &= \bE_*\left[\left(\left(\wh f^{(1)}-U_{\boldsymbol n}(\mx_0)\right)\sum_{i=1}^{n_k} a_i(J_{1i}-\pi)\right)^2\right]\\
    &\le 4\mathcal B^2 \left( \sum_{i=1}^{n_k} a_i^2\Var_*(J_{1i})+\sum_{\substack{i,j=1\\i\ne j}}^{n_k}a_ia_j\Cov_*(J_{1i},J_{1j}) \right)\\
    &= 4\mathcal B^2 \pi(1-\pi)\left( \sum_{i=1}^{n_k} a_i^2-\frac{1}{n_k-1}\sum_{\substack{i,j=1\\i\ne j}}^{n_k}a_ia_j \right)\\
    &= 4\mathcal B^2 \pi(1-\pi)\frac{n_k}{n_k-1}\sum_{i=1}^{n_k}\left( a_i-\ov a \right)^2\\
    &\le C\frac{n_k^{\rm sub}}{n_k}\|a\|_2^2.
\end{aligned}
\end{equation*}
This implies $\|\Gamma\|_\mathrm{op}\le C\frac{n_k^{\rm sub}}{n_k}$. To bound $\tr(\Gamma)$, we calculate
\begin{equation*}
\begin{aligned}
    \tr(\Gamma)
    &= \sum_{i=1}^{n_k}\bE_*\left[\varepsilon_{bi}^2\right]
    = \sum_{i=1}^{n_k}\Var_*(\chi_{bi}^{\circ})\\
    &\le \sum_{i=1}^{n_k}\bE_*\left[(\chi_{bi}^{\circ})^2\right]\\
    &= \sum_{i=1}^{n_k}\bE_*\left[(J_{bi}-\pi)^2(\wh f^{(b)}-U_{\boldsymbol n}(\mx_0))^2\right]\\
    &\le 4\mathcal B^2 n_k \pi(1-\pi)
    \le C n_k^{\rm sub}.
\end{aligned}
\end{equation*}
As a result, we can finally bound $\Var_*(\Delta_2)$ by
\begin{equation*}
\begin{aligned}
    \Var_*(\Delta_2)
    &= \frac{4}{B_{\mathrm{ens}}^2(B_{\mathrm{ens}}-1)^2}\cdot \binom{B_{\mathrm{ens}}}{2}\Var_*(\bm\varepsilon_1^\top\bm\varepsilon_2)\\
    &= \frac{2}{B_{\mathrm{ens}}(B_{\mathrm{ens}}-1)}\bE_*\left[\left(\bm\varepsilon_1^\top\bm\varepsilon_2\right)^2\right]\\
    &\le C\frac{(n_k^{\rm sub})^2}{B_{\mathrm{ens}}^2n_k}.
\end{aligned}
\end{equation*}
Applying Chebyshev's inequality gives $\Delta_2=O_p\left(\frac{n_k^{\rm sub}}{B_{\mathrm{ens}}\sqrt{n_k}}\right)$. Combining these results, we obtain the bound for term $(B)$ as
\begin{equation}\label{eq:part (B) bound}
    (B)=\wt S-S=O_p\left(\frac{(n_k^{\rm sub})^{3/2}}{n_k\sqrt{B_{\mathrm{ens}}}} + \frac{n_k^{\rm sub}}{B_{\mathrm{ens}}\sqrt{n_k}}\right).
\end{equation}

Second, we bound term $(A)$. Denote
\begin{equation*}
    \Delta J_{bi}:=J_{bi}-\pi,\qquad
    \Delta f_b:=\wh f^{(b)}-U_{\boldsymbol n}(\mx_0),
\end{equation*}
Thus $\chi_{bi}^{\circ}=\Delta f_b\Delta J_{bi}$. Correspondingly denote
\begin{equation*}
    \ov{\Delta J}_i:=\frac{1}{B_{\mathrm{ens}}}\sum_{b=1}^{B_{\mathrm{ens}}} \Delta J_{bi},\qquad
    \ov{\Delta f}:=\frac{1}{B_{\mathrm{ens}}}\sum_{b=1}^{B_{\mathrm{ens}}} \Delta f_b,\qquad
    \ov\chi_i^{\circ}:=\frac{1}{B_{\mathrm{ens}}}\sum_{b=1}^{B_{\mathrm{ens}}} \chi_{bi}^{\circ}.
\end{equation*}
Thus $\ov{\Delta J}_i=\ov J_{i}-\pi$ and $\chi_{bi}=(J_{bi}-\ov J_i)(\wh f^{(b)}-\wh f_{B_{\mathrm{ens}}}(\mx_0))=(\Delta J_{bi}-\ov{\Delta J}_i)(\Delta f_b-\ov{\Delta f})$. Then we rewrite term $(A)$ as
\begin{equation}\label{eq:wh S-wt S decompose_1}
\begin{aligned}
    \wh S-\wt S
    &= \left\{ \sum_{i=1}^{n_k} \ov\chi_i^2 - \frac{1}{B_{\mathrm{ens}}(B_{\mathrm{ens}}-1)}\sum_{i=1}^{n_k}\sum_{b=1}^{B_{\mathrm{ens}}}\left(\chi_{bi}-\ov\chi_i\right)^2 \right\}\\
    &\quad- \left\{ \sum_{i=1}^{n_k} (\ov\chi_i^{\circ})^2 - \frac{1}{B_{\mathrm{ens}}(B_{\mathrm{ens}}-1)}\sum_{i=1}^{n_k}\sum_{b=1}^{B_{\mathrm{ens}}}\left(\chi_{bi}^{\circ}-\ov\chi_i^{\circ}\right)^2 \right\}\\
    &= \left\{ \frac{B_{\mathrm{ens}}}{B_{\mathrm{ens}}-1}\sum_{i=1}^{n_k} \ov\chi_i^2-\frac{1}{B_{\mathrm{ens}}(B_{\mathrm{ens}}-1)}\sum_{b=1}^{B_{\mathrm{ens}}}\sum_{i=1}^{n_k} \chi_{bi}^2 \right\}\\
    &\quad- \left\{ \frac{B_{\mathrm{ens}}}{B_{\mathrm{ens}}-1}\sum_{i=1}^{n_k} (\ov\chi_i^{\circ})^2-\frac{1}{B_{\mathrm{ens}}(B_{\mathrm{ens}}-1)}\sum_{b=1}^{B_{\mathrm{ens}}}\sum_{i=1}^{n_k} (\chi_{bi}^{\circ})^2 \right\}\\
    &= \frac{B_{\mathrm{ens}}}{B_{\mathrm{ens}}-1}\sum_{i=1}^{n_k} \left(\ov\chi_i^2-(\ov\chi_i^{\circ})^2 \right)
    - \frac{1}{B_{\mathrm{ens}}(B_{\mathrm{ens}}-1)}\sum_{b=1}^{B_{\mathrm{ens}}}\sum_{i=1}^{n_k}\left(\chi_{bi}^2-(\chi_{bi}^{\circ})^2\right).
\end{aligned}
\end{equation}
Here we have
\begin{equation*}
\begin{aligned}
    \chi_{bi}
    &= \left(J_{bi}-\ov J_i\right)\left(\wh f^{(b)}-\wh f_{B_{\mathrm{ens}}}(\mx_0)\right)\\
    &= \left((J_{bi}-\pi)+(\pi-\ov J_i)\right)\left((\wh f^{(b)}-U_{\boldsymbol n}(\mx_0))+(U_{\boldsymbol n}(\mx_0)-\wh f_{B_{\mathrm{ens}}}(\mx_0))\right)\\
    &= \chi_{bi}^{\circ}-\Delta J_{bi}\ov{\Delta f}-\ov{\Delta J}_i \Delta f_b+\ov{\Delta J}_i \ov{\Delta f},
\end{aligned}
\end{equation*}
and
\begin{equation*}
    \ov\chi_i
    = \ov\chi_i^{\circ} - \ov{\Delta J}_i \ov{\Delta f} - \ov{\Delta J}_i \ov{\Delta f} + \ov{\Delta J}_i \ov{\Delta f}
    = \ov\chi_i^{\circ} - \ov{\Delta J}_i \ov{\Delta f}.
\end{equation*}
Thus
\begin{equation*}
\begin{aligned}
&    \ov\chi_i^2-(\ov\chi_i^{\circ})^2\\
    &= \left(\ov\chi_i^{\circ} - \ov{\Delta J}_i \ov{\Delta f}\right)^2-(\ov\chi_i^{\circ})^2\\
    &= \ov{\Delta J}_i^2 \ov{\Delta f}^2 - 2\ov\chi_i^{\circ}\ov{\Delta J}_i\ov{\Delta f}.
\end{aligned}
\end{equation*}
Also, notice that
\begin{equation*}
\begin{aligned}
    \sum_{b=1}^{B_{\mathrm{ens}}}\sum_{i=1}^{n_k} (\chi_{bi}^{\circ})^2
    &= \sum_{b=1}^{B_{\mathrm{ens}}} \Delta f_b^2\sum_{i=1}^{n_k} \Delta J_{bi}^2\\
    &= \sum_{b=1}^{B_{\mathrm{ens}}} \Delta f_b^2\left\{ n_k^{\rm sub}(1-\pi)^2+(n_k-n_k^{\rm sub})\pi^2 \right\}\\
    &= n_k^{\rm sub}(1-\pi)\sum_{b=1}^{B_{\mathrm{ens}}} \Delta f_b^2,
\end{aligned}
\end{equation*}
and
\begin{equation*}
\begin{aligned}
    \sum_{b=1}^{B_{\mathrm{ens}}}\sum_{i=1}^{n_k} \chi_{bi}^2
    &= \sum_{b=1}^{B_{\mathrm{ens}}}\sum_{i=1}^{n_k} \left(\Delta J_{bi}-\ov{\Delta J}_i\right)^2\left(\Delta f_b-\ov{\Delta f}\right)^2\\
    &= \sum_{b=1}^{B_{\mathrm{ens}}}\left(\Delta f_b-\ov{\Delta f}\right)^2\sum_{i=1}^{n_k}
    \left\{ \Delta J_{bi}^2-2\Delta J_{bi}\ov{\Delta J}_i + \ov{\Delta J}_i^2 \right\}\\
    &= n_k^{\rm sub}(1-\pi)\sum_{b=1}^{B_{\mathrm{ens}}}\left(\Delta f_b-\ov{\Delta f}\right)^2\\
    &\quad- 2\sum_{i=1}^{n_k}\ov{\Delta J}_i\sum_{b=1}^{B_{\mathrm{ens}}}\Delta J_{bi}\left(\Delta f_b-\ov{\Delta f}\right)^2\\
    &\quad+ \sum_{b=1}^{B_{\mathrm{ens}}}\left(\Delta f_b-\ov{\Delta f}\right)^2\sum_{i=1}^{n_k}\ov{\Delta J}_i^2\\
    &= n_k^{\rm sub}(1-\pi)\sum_{b=1}^{B_{\mathrm{ens}}}\Delta f_b^2-n_k^{\rm sub}(1-\pi)B_{\mathrm{ens}}\ov{\Delta f}^2 \\
    &\quad - 2\sum_{i=1}^{n_k}\ov{\Delta J}_i\sum_{b=1}^{B_{\mathrm{ens}}}\Delta J_{bi}\left(\Delta f_b-\ov{\Delta f}\right)^2\\
    &\quad+ \sum_{b=1}^{B_{\mathrm{ens}}}\left(\Delta f_b-\ov{\Delta f}\right)^2\sum_{i=1}^{n_k}\ov{\Delta J}_i^2.
\end{aligned}
\end{equation*}
Therefore
\begin{equation*}
\begin{aligned}
    \sum_{b=1}^{B_{\mathrm{ens}}}\sum_{i=1}^{n_k} \chi_{bi}^2-\sum_{b=1}^{B_{\mathrm{ens}}}\sum_{i=1}^{n_k} (\chi_{bi}^{\circ})^2
    &= -n_k^{\rm sub}(1-\pi)B_{\mathrm{ens}}\ov{\Delta f}^2 \\
    &\quad - 2\sum_{i=1}^{n_k}\ov{\Delta J}_i\sum_{b=1}^{B_{\mathrm{ens}}}\Delta J_{bi}\left(\Delta f_b-\ov{\Delta f}\right)^2\\
    &\quad+ \sum_{b=1}^{B_{\mathrm{ens}}}\left(\Delta f_b-\ov{\Delta f}\right)^2\sum_{i=1}^{n_k}\ov{\Delta J}_i^2.
\end{aligned}
\end{equation*}
Substituting these into $\eqref{eq:wh S-wt S decompose_1}$ yields
\begin{equation}\label{eq:wh S-wt S decompose_2}
\begin{aligned}
    \wh S-\wt S
    &= \frac{B_{\mathrm{ens}}}{B_{\mathrm{ens}}-1}\sum_{i=1}^{n_k}\left(\ov{\Delta J}_i^2 \ov{\Delta f}^2 - 2\ov\chi_i^{\circ}\ov{\Delta J}_i\ov{\Delta f}\right)\\
    &\quad- \frac{1}{B_{\mathrm{ens}}(B_{\mathrm{ens}}-1)}\Bigg\{ -n_k^{\rm sub}(1-\pi)B_{\mathrm{ens}}\ov{\Delta f}^2 \\
    &\qquad - 2\sum_{i=1}^{n_k}\ov{\Delta J}_i\sum_{b=1}^{B_{\mathrm{ens}}}\Delta J_{bi}\left(\Delta f_b-\ov{\Delta f}\right)^2\\
    &\qquad+ \sum_{b=1}^{B_{\mathrm{ens}}}\left(\Delta f_b-\ov{\Delta f}\right)^2\sum_{i=1}^{n_k}\ov{\Delta J}_i^2 \Bigg\}\\
    &= \underbrace{\frac{B_{\mathrm{ens}}}{B_{\mathrm{ens}}-1}\ov{\Delta f}^2\sum_{i=1}^{n_k}\ov{\Delta J}_i^2}_{\text{(I)}} 
    - \underbrace{\frac{2B_{\mathrm{ens}}}{B_{\mathrm{ens}}-1}\ov{\Delta f}\sum_{i=1}^{n_k}\ov\chi_i^{\circ}\ov{\Delta J}_i}_{\text{(II)}}
    + \underbrace{\frac{n_k^{\rm sub}(1-\pi)}{B_{\mathrm{ens}}-1}\ov{\Delta f}^2}_{\text{(III)}}\\
    &~~~~ + \underbrace{\frac{2}{B_{\mathrm{ens}}(B_{\mathrm{ens}}-1)}\sum_{i=1}^{n_k}\ov{\Delta J}_i\sum_{b=1}^{B_{\mathrm{ens}}}\Delta J_{bi}\left(\Delta f_b-\ov{\Delta f}\right)^2}_{\text{(IV)}} \\
    &\quad- \underbrace{\frac{1}{B_{\mathrm{ens}}(B_{\mathrm{ens}}-1)}\sum_{b=1}^{B_{\mathrm{ens}}}\left(\Delta f_b-\ov{\Delta f}\right)^2\sum_{i=1}^{n_k}\ov{\Delta J}_i^2}_{\text{(V)}}.
\end{aligned}
\end{equation}
We next bound the five parts separately.

For part (I), first note that $\bE_*[\ov{\Delta f}]=\bE_*[\Delta f_b]=0$ and $\bE_*[\ov{\Delta f}^2]=\frac{1}{B_{\mathrm{ens}}}\bE_*[\Delta f_b^2]\le \frac{C}{B_{\mathrm{ens}}}$. Thus applying Chebyshev's inequality we get $\ov{\Delta f}=O_p(B_{\mathrm{ens}}^{-1/2})$. Similarly, we have $\bE_*[\ov{\Delta J}_i]=\bE_*[\Delta J_{bi}]=0$ and 
\begin{equation*}
\begin{aligned}
    \bE_*\left[\sum_{i=1}^{n_k}\ov{\Delta J}_i^2\right]
    &= \bE_*\left[ \sum_{i=1}^{n_k}\left(\frac{1}{B_{\mathrm{ens}}}\sum_{b=1}^{B_{\mathrm{ens}}} \Delta J_{bi}\right)^2 \right]\\
    &= \frac{1}{B_{\mathrm{ens}}^2}\bE_*\left[ \sum_{i=1}^{n_k} \sum_{b=1}^{B_{\mathrm{ens}}} \Delta J_{bi}^2 \right]\\
    &= \frac{1}{B_{\mathrm{ens}}}\bE_*\left[ \sum_{i=1}^{n_k} \Delta J_{bi}^2 \right]\\
    &= \frac{n_k^{\rm sub}(1-\pi)}{B_{\mathrm{ens}}}
    \le \frac{n_k^{\rm sub}}{B_{\mathrm{ens}}},
\end{aligned}
\end{equation*}
which implies $\sum_{i=1}^{n_k}\ov{\Delta J}_i^2=O_p\left(\frac{n_k^{\rm sub}}{B_{\mathrm{ens}}}\right)$ by Markov's inequality. Combining these two bounds, we get
\begin{equation}\label{eq:part I bound}
     \text{(I)}
     = \frac{B_{\mathrm{ens}}}{B_{\mathrm{ens}}-1}\ov{\Delta f}^2\sum_{i=1}^{n_k}\ov{\Delta J}_i^2
     = O_p\left( \frac{1}{B_{\mathrm{ens}}}\cdot\frac{n_k^{\rm sub}}{B_{\mathrm{ens}}} \right)
     = O_p\left(\frac{n_k^{\rm sub}}{B_{\mathrm{ens}}^2}\right).
\end{equation}

For part (II), it remains to bound $\sum_{i=1}^{n_k}\ov\chi_i^{\circ}\ov{\Delta J}_i$. We decompose it as
\begin{equation*}
\begin{aligned}
    \sum_{i=1}^{n_k}\ov\chi_i^{\circ}\ov{\Delta J}_i
    &= \sum_{i=1}^{n_k}\left(C_i+\frac{1}{B_{\mathrm{ens}}}\sum_{b=1}^{B_{\mathrm{ens}}}\varepsilon_{bi}\right)\ov{\Delta J}_i\\
    &= \sum_{i=1}^{n_k} C_i\ov{\Delta J}_i + \frac{1}{B_{\mathrm{ens}}}\sum_{i=1}^{n_k} \ov{\Delta J}_i \sum_{b=1}^{B_{\mathrm{ens}}}\varepsilon_{bi}\\
    &= \frac{1}{B_{\mathrm{ens}}}\sum_{b=1}^{B_{\mathrm{ens}}}\sum_{i=1}^{n_k} C_i\Delta J_{bi} + \frac{1}{B_{\mathrm{ens}}}\sum_{i=1}^{n_k} \ov{\Delta J}_i \sum_{b=1}^{B_{\mathrm{ens}}}\varepsilon_{bi}.
\end{aligned}
\end{equation*}
For the first term, $\bE_*[C_i\Delta J_{bi}]=C_i\bE_*[\Delta J_{bi}]=0$ and
\begin{equation*}
\begin{aligned}
&    \bE_*\left[\left(\frac{1}{B_{\mathrm{ens}}}\sum_{b=1}^{B_{\mathrm{ens}}}\sum_{i=1}^{n_k} C_i\Delta J_{bi}\right)^2\right]\\
    &= \frac{1}{B_{\mathrm{ens}}}\Var_*\left(\sum_{i=1}^{n_k} C_i\Delta J_{bi}\right)\\
    &= \frac{1}{B_{\mathrm{ens}}}\Var_*\left(\sum_{i=1}^{n_k} C_iJ_{bi}\right) \\
    &\le C\frac{n_k^{\rm sub}}{B_{\mathrm{ens}}n_k}S \\
    &\le C\frac{(n_k^{\rm sub})^3}{n_k^2B_{\mathrm{ens}}},
\end{aligned}
\end{equation*}
where we used the result of \eqref{eq:Var sum_i M_i J_1i} that we derived before. Thus we get $\frac{1}{B_{\mathrm{ens}}}\sum_{b=1}^{B_{\mathrm{ens}}}\sum_{i=1}^{n_k} C_i\Delta J_{bi}=O_p\left( \frac{(n_k^{\rm sub})^{3/2}}{n_k\sqrt{B_{\mathrm{ens}}}} \right)$. For the second term, we have
\begin{equation}\label{eq:diagonal-nondiagonal decompose}
\begin{aligned}
&\sum_{i=1}^{n_k}\ov{\Delta J}_i \left(\frac1{B_{\mathrm{ens}}}\sum_{b'=1}^{B_{\mathrm{ens}}}\varepsilon_{b'i}\right)\\
&= \frac1{B_{\mathrm{ens}}^2}\sum_{b=1}^{B_{\mathrm{ens}}}\sum_{i=1}^{n_k}\Delta J_{bi}\varepsilon_{bi}\\
&\quad+ \frac1{B_{\mathrm{ens}}^2}\sum_{\substack{b,b'=1\\b\ne b'}}^{B_{\mathrm{ens}}}\sum_{i=1}^{n_k}\Delta J_{bi}\varepsilon_{b'i}.
\end{aligned}
\end{equation}
The diagonal term satisfies
\begin{equation*}
\begin{aligned}
    \bE_*\left[\sum_{i=1}^{n_k}\Delta J_{bi}\varepsilon_{bi}\right]
    &= \bE_*\left[\sum_{i=1}^{n_k}\Delta J_{bi}(\chi_{bi}^{\circ}-C_i)\right]\\
    &= \bE_*\left[\Delta f_b\sum_{i=1}^{n_k}\Delta J_{bi}^2\right] - \sum_{i=1}^{n_k} C_i\bE_*\left[\Delta J_{bi}\right]\\
    &= n_k^{\rm sub}(1-\pi)\bE_*[\Delta f_b]
    =0.
\end{aligned}
\end{equation*}
Also, we have
\begin{gather*}
    \sum_{i=1}^{n_k}\Delta J_{bi}^2 = n_k^{\rm sub}(1-\pi)\le n_k^{\rm sub},\\
    \sum_{i=1}^{n_k}\varepsilon_{bi}^2
    \le 2\sum_{i=1}^{n_k} (\chi_{bi}^{\circ})^2 + 2\sum_{i=1}^{n_k} C_i^2
    = 2\Delta f_b^2\sum_{i=1}^{n_k} \Delta J_{bi}^2 + 2S
    \le 8\mathcal B^2n_k^{\rm sub} + C\frac{(n_k^{\rm sub})^2}{n_k}
    \le C n_k^{\rm sub}.
\end{gather*}
Thus we apply the Cauchy--Schwarz inequality to obtain
\begin{equation*}
\begin{aligned}
&    \bE_*\left[\left( \sum_{i=1}^{n_k}\Delta J_{bi}\varepsilon_{bi} \right)^2\right]\\
    &\le \bE_*\left[ \left(\sum_{i=1}^{n_k}\Delta J_{bi}^2\right)\left(\sum_{i=1}^{n_k}\varepsilon_{bi}^2\right) \right]\\
    &\le C(n_k^{\rm sub})^2,
\end{aligned}
\end{equation*}
which then yields
\begin{equation*}
    \bE_*\left[ \left(\frac{1}{B_{\mathrm{ens}}^2}\sum_{b=1}^{B_{\mathrm{ens}}}\sum_{i=1}^{n_k}\Delta J_{bi}\varepsilon_{bi}\right)^2 \right]
    \le C\frac{(n_k^{\rm sub})^2}{B_{\mathrm{ens}}^3}.
\end{equation*}
This shows that the diagonal term is of order $O_p\left(\frac{n_k^{\rm sub}}{B_{\mathrm{ens}}^{3/2}}\right)$. For the non-diagonal term, we have $\bE_*[\Delta J_{bi}\varepsilon_{b'i}]=0$ for any $b\neq b'$ and thus the expectation of the term is zero. More precisely, independence between replicates and the identities $\bE_*[\Delta J_{bi}]=0$ and $\bE_*[\varepsilon_{bi}]=0$ imply $\bE_*[\sum_{i=1}^{n_k}\Delta J_{bi}\varepsilon_{b'i}\mid(\Delta J_{bi})_{i}]=0$ and $\bE_*[\sum_{i=1}^{n_k}\Delta J_{bi}\varepsilon_{b'i}\mid(\varepsilon_{b'i})_{i}] = 0$. Therefore two terms in the expanded second
moment are uncorrelated unless their ordered index pairs are identical or reversed. We then derive
\begin{equation*}
\begin{aligned}
    &\bE_*\left[ \left(\frac{1}{B_{\mathrm{ens}}^2}\sum_{\substack{b,b'=1\\b\ne b'}}^{B_{\mathrm{ens}}}\sum_{i=1}^{n_k}\Delta J_{bi}\varepsilon_{b'i}\right)^2 \right]\\
    &= \frac{B_{\mathrm{ens}}(B_{\mathrm{ens}}-1)}{B_{\mathrm{ens}}^4}\cdot\Bigg\{\bE_*\left[ \left(\sum_{i=1}^{n_k}\Delta J_{1i}\varepsilon_{2i}\right)^2 \right]\\
    &\qquad\qquad\qquad\qquad\qquad\qquad
    +\bE_*\left[ \left(\sum_{i=1}^{n_k}\Delta J_{1i}\varepsilon_{2i}\right)\left(\sum_{i=1}^{n_k}\Delta J_{2i}\varepsilon_{1i}\right) \right]\Bigg\}\\
    &\le \frac{2B_{\mathrm{ens}}(B_{\mathrm{ens}}-1)}{B_{\mathrm{ens}}^4} \bE_*\left[ \left(\sum_{i=1}^{n_k}\Delta J_{1i}\varepsilon_{2i}\right)^2 \right]\\
    &\le \frac{2}{B_{\mathrm{ens}}^2} \bE_*\left[ \bE_*\left[ \left.\left(\sum_{i=1}^{n_k}\Delta J_{1i}\varepsilon_{2i}\right)^2 \right| (\varepsilon_{2i})_{i=1}^{n_k} \right] \right],
\end{aligned}
\end{equation*}
where we used
\begin{equation*}
\begin{aligned}
    \left|\bE_*\left[ \left(\sum_{i=1}^{n_k}\Delta J_{1i}\varepsilon_{2i}\right)\left(\sum_{i=1}^{n_k}\Delta J_{2i}\varepsilon_{1i}\right) \right]\right|
    &\le \bE_*\left[ \left(\sum_{i=1}^{n_k}\Delta J_{1i}\varepsilon_{2i}\right)^2 \right]^{\frac{1}{2}}\bE_*\left[ \left(\sum_{i=1}^{n_k}\Delta J_{2i}\varepsilon_{1i}\right)^2 \right]^{\frac{1}{2}}\\
    &= \bE_*\left[ \left(\sum_{i=1}^{n_k}\Delta J_{1i}\varepsilon_{2i}\right)^2 \right].
\end{aligned}
\end{equation*}
While
\begin{equation*}
\begin{aligned}
    \bE_*\left[ \left.\left(\sum_{i=1}^{n_k}\Delta J_{1i}\varepsilon_{2i}\right)^2 \right| (\varepsilon_{2i})_{i=1}^{n_k} \right]
    &= \sum_{i=1}^{n_k}\varepsilon_{2i}^2\Var_*\left(\Delta J_{1i}\right) + \sum_{\substack{i,j=1\\i\ne j}}^{n_k}\varepsilon_{2i}\varepsilon_{2j}\Cov_*\left(\Delta J_{1i},\Delta J_{1j}\right)\\
    &= \pi(1-\pi)\sum_{i=1}^{n_k}\varepsilon_{2i}^2 - \frac{\pi(1-\pi)}{n_k-1}\sum_{\substack{i,j=1\\i\ne j}}^{n_k}\varepsilon_{2i}\varepsilon_{2j}\\
    &= \pi(1-\pi)\sum_{i=1}^{n_k}\varepsilon_{2i}^2 - \frac{\pi(1-\pi)}{n_k-1}\left\{ \left(\sum_{i=1}^{n_k}\varepsilon_{2i}\right)^2-\sum_{i=1}^{n_k}\varepsilon_{2i}^2 \right\}\\
    &\le \left(\pi(1-\pi)+\frac{\pi(1-\pi)}{n_k-1}\right)\sum_{i=1}^{n_k}\varepsilon_{2i}^2\\
    &= \frac{n_k^{\rm sub}(n_k-n_k^{\rm sub})}{n_k(n_k-1)}\sum_{i=1}^{n_k}\varepsilon_{2i}^2
    \le C\frac{(n_k^{\rm sub})^2}{n_k},
\end{aligned}
\end{equation*}
we derive
\begin{equation*}
    \bE_*\left[ \left(\frac{1}{B_{\mathrm{ens}}^2}\sum_{\substack{b,b'=1\\b\ne b'}}^{B_{\mathrm{ens}}}\sum_{i=1}^{n_k}\Delta J_{bi}\varepsilon_{b'i}\right)^2 \right]
    \le C\frac{(n_k^{\rm sub})^2}{B_{\mathrm{ens}}^2n_k},
\end{equation*}
which implies the non-diagonal term is of order $O_p\left(\frac{n_k^{\rm sub}}{B_{\mathrm{ens}}\sqrt{n_k}}\right)$. Substituting these results into \eqref{eq:diagonal-nondiagonal decompose} and then into part (II), we get
\begin{equation}\label{eq:part II bound}
\begin{aligned}
    \text{(II)}
    &= \frac{2B_{\mathrm{ens}}}{B_{\mathrm{ens}}-1}\ov{\Delta f}\sum_{i=1}^{n_k}\ov\chi_i^{\circ}\ov{\Delta J}_i\\
    &=  \frac{2B_{\mathrm{ens}}}{B_{\mathrm{ens}}-1} \cdot O_p\left(\frac{1}{\sqrt{B_{\mathrm{ens}}}}\cdot
    \left\{ \frac{(n_k^{\rm sub})^{3/2}}{n_k\sqrt{B_{\mathrm{ens}}}} + \left(\frac{n_k^{\rm sub}}{B_{\mathrm{ens}}^{3/2}} + \frac{n_k^{\rm sub}}{B_{\mathrm{ens}}\sqrt{n_k}}\right) \right\}\right)\\
    &=O_p\left( \frac{(n_k^{\rm sub})^{3/2}}{n_k B_{\mathrm{ens}}} + \frac{n_k^{\rm sub}}{B_{\mathrm{ens}}^2} + \frac{n_k^{\rm sub}}{B_{\mathrm{ens}}^{3/2}\sqrt{n_k}} \right).
\end{aligned}
\end{equation}

For part (III), use the bound we've derived and get
\begin{equation}\label{eq:part III bound}
    \text{(III)} = \frac{n_k^{\rm sub}(1-\pi)}{B_{\mathrm{ens}}-1}\ov{\Delta f}^2
    = O_p\left(\frac{n_k^{\rm sub}}{B_{\mathrm{ens}}}\cdot\frac{1}{B_{\mathrm{ens}}}\right)
    = O_p\left(\frac{n_k^{\rm sub}}{B_{\mathrm{ens}}^2}\right).
\end{equation}

Write $\overline{\bm{\Delta J}}=(\overline{\Delta J}_i)_{i=1}^{n_k}$; the bound for part (I) gives $\|\overline{\bm{\Delta J}}\|_2=O_p(\sqrt{n_k^{\rm sub}/B_{\mathrm{ens}}})$. For part (IV), define $\bm{\Delta J}_b:=(\Delta J_{b1},\cdots,\Delta J_{b,n_k})^T\in\mathbb R^{n_k}$. Then apply the Cauchy--Schwarz inequality to obtain
\begin{equation}\label{eq:part IV bound}
\begin{aligned}
    |\text{(IV)}|
    &= \left|\frac{2}{B_{\mathrm{ens}}(B_{\mathrm{ens}}-1)}\sum_{i=1}^{n_k}\ov{\Delta J}_i\sum_{b=1}^{B_{\mathrm{ens}}}\Delta J_{bi}\left(\Delta f_b-\ov{\Delta f}\right)^2\right|\\
    &\le \frac{C}{B_{\mathrm{ens}}^2}\left(\sum_{i=1}^{n_k}\ov{\Delta J}_i^2\right)^{\frac{1}{2}}\left(\sum_{i=1}^{n_k}\left(\sum_{b=1}^{B_{\mathrm{ens}}}\Delta J_{bi}(\Delta f_b-\ov{\Delta f})^2\right)^2\right)^{\frac{1}{2}}\\
    &= \frac{C}{B_{\mathrm{ens}}^2}\left(\sum_{i=1}^{n_k}\ov{\Delta J}_i^2\right)^{\frac{1}{2}}\left\| \sum_{b=1}^{B_{\mathrm{ens}}}(\Delta f_b-\ov{\Delta f})^2\bm{\Delta J}_b \right\|_2\\
    &\le \frac{C}{B_{\mathrm{ens}}^2}\left(\sum_{i=1}^{n_k}\ov{\Delta J}_i^2\right)^{\frac{1}{2}} \sum_{b=1}^{B_{\mathrm{ens}}}(\Delta f_b-\ov{\Delta f})^2\left\| \bm{\Delta J}_b \right\|_2\\
    &\le \frac{C}{B_{\mathrm{ens}}^2}\cdot\|\overline{\bm{\Delta J}}\|_2\cdot
    16\mathcal B^2\sum_{b=1}^{B_{\mathrm{ens}}}\left( \sum_{i=1}^{n_k}\Delta J_{bi}^2 \right)^{\frac{1}{2}}\\
    &= O_p\left( \frac{1}{B_{\mathrm{ens}}^2}\cdot\sqrt{\frac{n_k^{\rm sub}}{B_{\mathrm{ens}}}}\cdot B_{\mathrm{ens}}\sqrt{n_k^{\rm sub}} \right)
    = O_p\left( \frac{n_k^{\rm sub}}{B_{\mathrm{ens}}^{3/2}} \right).
\end{aligned}
\end{equation}

For part (V), we have
\begin{equation}\label{eq:part V bound}
    \text{(V)}
    = \frac{1}{B_{\mathrm{ens}}(B_{\mathrm{ens}}-1)}\sum_{b=1}^{B_{\mathrm{ens}}}\left(\Delta f_b-\ov{\Delta f}\right)^2\sum_{i=1}^{n_k}\ov{\Delta J}_i^2
    \le \frac{C}{B_{\mathrm{ens}}^2}\cdot B_{\mathrm{ens}}\sum_i\overline{\Delta J}_i^2
    = O_p\left( \frac{n_k^{\rm sub}}{B_{\mathrm{ens}}^2} \right).
\end{equation}
Combining \eqref{eq:part I bound} and \eqref{eq:part II bound}--\eqref{eq:part V bound}, we have
\begin{equation}\label{eq:part (A) bound}
    (A)=\wh S-\wt S
    = O_p\left( \frac{n_k^{\rm sub}}{B_{\mathrm{ens}}^2}+\frac{(n_k^{\rm sub})^{3/2}}{n_k B_{\mathrm{ens}}}+\frac{n_k^{\rm sub}}{B_{\mathrm{ens}}^{3/2}\sqrt{n_k}}+\frac{n_k^{\rm sub}}{B_{\mathrm{ens}}^{3/2}} \right).
\end{equation}

Finally, combining \eqref{eq:part (A) bound} and \eqref{eq:part (B) bound}, we get
\begin{equation*}
\begin{aligned}
    \wh S-S
    &= O_p\left( \frac{n_k^{\rm sub}}{B_{\mathrm{ens}}^2}+\frac{(n_k^{\rm sub})^{3/2}}{n_k B_{\mathrm{ens}}}+\frac{n_k^{\rm sub}}{B_{\mathrm{ens}}^{3/2}\sqrt{n_k}}+\frac{n_k^{\rm sub}}{B_{\mathrm{ens}}^{3/2}}+\frac{(n_k^{\rm sub})^{3/2}}{n_k\sqrt{B_{\mathrm{ens}}}} + \frac{n_k^{\rm sub}}{B_{\mathrm{ens}}\sqrt{n_k}} \right)\\
    &= O_p\left( \frac{(n_k^{\rm sub})^{3/2}}{n_k\sqrt{B_{\mathrm{ens}}}}+\frac{n_k^{\rm sub}}{B_{\mathrm{ens}}^{3/2}}+\frac{n_k^{\rm sub}}{B_{\mathrm{ens}}\sqrt{n_k}} \right)\\
    &= O_p\left( \frac{(n_k^{\rm sub})^{3/2}}{n_k\sqrt{B_{\mathrm{ens}}}}+\frac{n_k^{\rm sub}}{B_{\mathrm{ens}}^{3/2}} \right)\\
\end{aligned}
\end{equation*}
where in the second equality we use $B_{\mathrm{ens}}\ge 2$, which gives $\frac{1}{\sqrt{B_{\mathrm{ens}}}}\le 1$. And the last equality is owing to the fact that
\begin{equation*}
\begin{aligned}
    \frac{n_k^{\rm sub}}{B_{\mathrm{ens}}\sqrt{n_k}}
    =\frac{1}{(n_k^{\rm sub})^{1/4}} \sqrt{\frac{(n_k^{\rm sub})^{3/2}}{n_k\sqrt{B_{\mathrm{ens}}}}\cdot\frac{n_k^{\rm sub}}{B_{\mathrm{ens}}^{3/2}}}
    \le \frac{1}{2}\left(\frac{(n_k^{\rm sub})^{3/2}}{n_k\sqrt{B_{\mathrm{ens}}}}+\frac{n_k^{\rm sub}}{B_{\mathrm{ens}}^{3/2}}\right).
\end{aligned}
\end{equation*}

To complete the proof, note that $\frac{n_k(n_k-1)}{(n_k-n_k^{\rm sub})^2}=O(1)$ for any $k$ and $\wh{\mathcal V}_k=\frac{n_k(n_k-1)}{(n_k-n_k^{\rm sub})^2}\wh S$. Restoring the group index $k$ proves the result.
\end{proof}

The preceding two lemmas respectively control the population IJ target and its finite-ensemble approximation. Their combination gives consistency of the variance estimator used in \eqref{eq:CI}.

\begin{theorem}[Consistency of the three-sample corrected IJ]\label{thm:variance-consistency}
Under the sampling and refitting conditions of Section~\ref{sec:inference} and Assumptions~\ref{ass:first-order} and~\ref{ass:B},
\begin{align}
 \frac{\wh{\mathcal V}_{\mathrm{IJ}}(\mx_0)}{\sigma_{\boldsymbol n}^2(\mx_0)}
 &\xrightarrow{p}1,\label{eq:variance-consistency}\\
 \frac{\wh\sigma_{\mathrm{IJ}}(\mx_0)}{\sigma_{\boldsymbol n}(\mx_0)}
 &\xrightarrow{p}1.\label{eq:se-consistency}
\end{align}
\end{theorem}
\begin{proof}
Sum the three groupwise estimates in Lemma~\ref{lem:finite-IJ} and apply Lemma~\ref{lem:infinite-IJ} to their population target. By \eqref{eq:B-IJ-condition},
\[
 \frac{\wh{\mathcal V}_{\mathrm{IJ}}(\mx_0)-\sigma_{\boldsymbol n}^2(\mx_0)}
      {\sigma_{\boldsymbol n}^2(\mx_0)}
 =o_p(1)+O_p\!\left(\frac{1}{\sigma_{\boldsymbol n}^2(\mx_0)}
  \sum_{k=1}^3\left\{\frac{(n_k^{\rm sub})^{3/2}}{n_k\sqrt{B_{\mathrm{ens}}}}
                +\frac{n_k^{\rm sub}}{B_{\mathrm{ens}}^{3/2}}\right\}\right)
 =o_p(1).
\]
For $\sigma_{\boldsymbol n}(\mx_0)>0$, \eqref{eq:IJ-total} gives
\[
\begin{aligned}
\left|\frac{\wh\sigma_{\mathrm{IJ}}(\mx_0)}{\sigma_{\boldsymbol n}(\mx_0)}-1\right|
 &=\frac{\left|\left(\wh{\mathcal V}_{\mathrm{IJ}}(\mx_0)\right)_+
                     -\sigma_{\boldsymbol n}^2(\mx_0)\right|}
         {\sigma_{\boldsymbol n}(\mx_0)
          \left(\wh\sigma_{\mathrm{IJ}}(\mx_0)+\sigma_{\boldsymbol n}(\mx_0)\right)}\\
 &\le\frac{\left|\wh{\mathcal V}_{\mathrm{IJ}}(\mx_0)
                     -\sigma_{\boldsymbol n}^2(\mx_0)\right|}
          {\sigma_{\boldsymbol n}^2(\mx_0)}
 \xrightarrow{p}0 .
\end{aligned}
\]
\end{proof}


\subsection{Studentization and coverage}\label{app:studentization}

We finish by combining the centered central limit theorem with IJ consistency.
\begin{proof}[Proof of Theorem~\ref{thm:studentized}]
By Theorems~\ref{thm:structural-clt} and~\ref{thm:variance-consistency},
\[
 \frac{\wh f_{B_{\mathrm{ens}}}(\mx_0)-f_0(\mx_0)}
      {\sigma_{\boldsymbol n}(\mx_0)}
 \ \Longrightarrow\ N(0,1),
 \qquad
 \frac{\wh\sigma_{\mathrm{IJ}}(\mx_0)}
      {\sigma_{\boldsymbol n}(\mx_0)}
 \ \longrightarrow_p\ 1.
\]
Hence $\bP\{\wh\sigma_{\mathrm{IJ}}(\mx_0)=0\}\to0$. Assigning the studentized statistic any fixed value on this event, Slutsky's theorem gives \eqref{eq:studentized}. For fixed $0<\delta<1$,
\eqref{eq:CI} and \eqref{eq:studentized} then yield
\begin{align*}
 \bP\left(f_0(\mx_0)\in\mathrm{CI}_{1-\delta}(\mx_0)\right)
 &=
 \bP\left(
 \left|\frac{\wh f_{B_{\mathrm{ens}}}(\mx_0)-f_0(\mx_0)}
                  {\wh\sigma_{\mathrm{IJ}}(\mx_0)}\right|
 \le z_{1-\delta/2}\right)+o(1)\\
 &\longrightarrow
 \Phi(z_{1-\delta/2})-\Phi(-z_{1-\delta/2})
 =1-\delta,
\end{align*}
where $\Phi$ is the standard normal distribution function.
\end{proof}

\section{Auxiliary results}\label{sec:aux}

\begin{lemma}
\label{lem:clip}\label{lem:compose}\label{sec:clip}\label{sec:compose}
For $R>0$, the scalar projection onto $[-R,R]$ has the exact
Mixed RePUs realization
\begin{equation}\label{eq:bclip}
\Pi_{[-R,R]}(u)=\sigma_1(u+R)-\sigma_1(u-R)-R,\qquad u\in\bR.
\end{equation}
It uses two $\sigma_1$ units per coordinate. If $\wt g_\theta$ is
computed by a Mixed RePUs network with input dimension
$k_1+k_2$, depth $\cD_0$, width $\cW_0$ and
at most $\cS_0$ nonzero weights and biases, then
\[
(\mathbf u,w)\longmapsto
\wt g_\theta\bigl(\Pi_{[-R,R]^{k_1}}\mathbf u,w\bigr)
\]
is realized by a Mixed RePUs network with parameters bounded by
\[
\cD=\cD_0+1,\qquad
\cW=\max\{\cW_0,2(k_1+k_2)\},\qquad
\cS\le3\cS_0+4(k_1+k_2).
\]
Here,  $k_1\ge1$, $k_2\ge0$, and the output may be scalar or vector.
\end{lemma}

\begin{proof}
Evaluating separately at $u<-R$, $-R\le u\le R$, and $u>R$ gives
\eqref{eq:bclip}. For composition, use the $2(k_1+k_2)$ first-layer
units
\[
\sigma_1(u_j+R),\ \sigma_1(u_j-R)\quad(1\le j\le k_1),
\qquad
\sigma_1(w_r),\ \sigma_1(-w_r)\quad(1\le r\le k_2).
\]
Their differences recover the clipped coordinates and the unchanged
coordinates, using $w_r=\sigma_1(w_r)-\sigma_1(-w_r)$.
Substituting these expressions into the original first affine layer
doubles each nonzero input weight, while its bias absorbs the constant
$-R\sum_{j=1}^{k_1}a_j$ for the original clipped-input coefficients
$a_j$. Let $S_{\rm in}$ be the number of nonzero input weights.
At most $S_{\rm in}$ previously zero biases can become nonzero,
since each requires a nonzero clipped-input coefficient. The added
layer has at most $4(k_1+k_2)$ nonzero weights and biases, and all
subsequent layers are unchanged. Hence
\[
\cS\le\cS_0+2S_{\rm in}+4(k_1+k_2)
\le3\cS_0+4(k_1+k_2).
\]
The remaining descriptor bounds follow from the layer widths.
The clipping map is fixed throughout estimation.
\end{proof}

\begin{lemma}
\label{lem:bspline-coefficients}
For the basis in \eqref{eq:tensor-bspline}, write
$v=\sum_{\bl\in J_N}c_{\bl}\omega_{N,\bl}\in\cV_N$.
For every $N\ge1$,
\begin{equation}\label{eq:bspline-coefficients}
\|v\|_{L^\infty([-1,1]^d)}
\le\max_{\bl\in J_N}|c_{\bl}|
\lesssim\|v\|_{L^\infty([-1,1]^d)}.
\end{equation}
\end{lemma}
The local coefficient map and its inverse in
\citet{deboor1988condition}, specialized to equally spaced knots of
order $q+1$, give
\[
\max_{0\le r\le q}|a_r|
\lesssim\left\|\sum_{r=0}^q a_r\iota_q(\cdot+r)
\right\|_{L^\infty([0,1])}.
\]
Every grid cell has the same normalized knots after affine rescaling.
Applying this bound in each coordinate yields the tensor-product form
\[
\max_{\mathbf r\in\{0,\ldots,q\}^d}|c_{\bj-\mathbf r}|
\lesssim\|v\|_{L^\infty(I_{N,\bj})},
\qquad \bj\in\{0,\ldots,N-1\}^d.
\]
Every $\bl\in J_N$ is covered
by taking $j_l=\max\{0,\ell_l\}$ and $r_l=j_l-\ell_l\in\{0,\ldots,q\}$.
The first inequality in \eqref{eq:bspline-coefficients} follows from
nonnegativity and partition of unity.

\begin{lemma}\label{lem:offset}
Let $Z_1,\ldots,Z_n$ be i.i.d.\ random elements of a measurable space
$\cZ$, and let $\cG$ be a pointwise measurable class of measurable
functions $g:\cZ\to[0,B]$, where $B>0$. Write
$Pg=\bE g(Z_1)$ and $P_ng=n^{-1}\sum_{i=1}^ng(Z_i)$. For every $\delta>0$,
\[
\bE\sup_{g\in\cG}(Pg-2P_ng)
\le\frac{9B}{2n}\{1+\log\cN(\delta,\cG,\|\cdot\|_\infty)\}+5\delta,
\]
where the cover is on the whole space $\cZ$, as in
Definition \ref{def:ucover}.
\end{lemma}

\begin{proof}
We adapt Step (I), Eqs.\ (27)--(30), in the proof of Lemma 2 in
\citet{jiao2024convergence} to a bounded
nonnegative class and a deterministic supremum-norm cover. Put
$J=\cN(\delta,\cG,\|\cdot\|_\infty)$; the claim is immediate if
$J=\infty$. Choose an internal $\delta$-net $\{g_1,\ldots,g_J\}$.
Ghost-sample symmetrization, $g\ge g^2/B$, and discretization give
\[
\bE\sup_{g\in\cG}(Pg-2P_ng)
\le\bE_{Z,\varepsilon}\max_{j\le J}
\left\{\frac3n\sum_{i=1}^n\varepsilon_i g_j(Z_i)
-\frac1{Bn}\sum_{i=1}^ng_j(Z_i)^2\right\}+5\delta.
\]
Here the $\varepsilon_i$ are independent Rademacher variables;
the linear and quadratic terms contribute discretization errors
$3\delta$ and $2\delta$, respectively. Conditionally on the sample,
Hoeffding's inequality yields, for $t>0$,
\[
\bP_\varepsilon\left\{
\frac3n\sum_{i=1}^n\varepsilon_i g_j(Z_i)
-\frac1{Bn}\sum_{i=1}^n g_j(Z_i)^2>t\right\}
\le e^{-2nt/(9B)}.
\]
A union bound and integration of this tail from
$9B\log J/(2n)$ give the stated result.
\end{proof}

\begin{lemma}\label{lem:bl-hard}
Let $S\subset\bR^d$ be a compact convex set with nonempty interior
$S^{\circ}$, let $W:S\to\bR$ be Borel and bounded below on $S$, and
assume $W$ is twice continuously differentiable on $S^{\circ}$ with
\[
\nabla^2W(w)\succeq c\,I_d\qquad(w\in S^{\circ})
\]
for some $c>0$.  Let $\nu$ be the probability measure on $\bR^d$ with
density $Z_W^{-1}e^{-W}\mathbf 1_{S}$, where
$Z_W:=\int_Se^{-W(w)}\,\mathrm dw\in(0,\infty)$.  Then
\[
\Cov(\nu)\preceq c^{-1}I_d .
\]
\end{lemma}

Apply the covariance bound in
\citet[Lemma 2.1 and Eq.\ (2.2)]{gao2024gaussian}
on $S^{\circ}$ with potential
$W+\log Z_W$. The boundary of the full-dimensional convex set
$S$ has Lebesgue measure zero, and
$(\nabla^2W)^{-1}\preceq c^{-1}I_d$ on its interior.

We use the following consequences of Gr\"onwall's inequality
\citep[Chapter III, Theorem 1.1]{hartman2002ordinary}.
\begin{lemma}\label{lem:gronwall}
Let $0\le s<T<\infty$.
\begin{enumerate}[(i)]
\item If $u:[s,T]\to[0,\infty)$ is continuous, $a:[s,T]\to[0,\infty)$ is
nondecreasing, $c\ge0$, and
$u(t)\le a(t)+c\int_s^tu(r)\,\mathrm{d}r$ for all $t\in[s,T]$, then
$u(t)\le a(t)\,e^{c(t-s)}$ for all $t\in[s,T]$.
\item If $L:[0,T]\to[0,\infty)$ is continuous, piecewise continuously
differentiable with finitely many knots, and satisfies
$L'(t)\le\alpha L(t)+\beta(t)$ on each open subinterval between
consecutive knots, where $\alpha\ge0$ and $\beta\ge0$ is integrable on
$[0,T]$, then
$L(T)\le e^{\alpha T}\bigl(L(0)+\int_0^T\beta(t)\,\mathrm{d}t\bigr)$.
\end{enumerate}
\end{lemma}

The following bound follows from \citet[Theorem 2]{hoeffding1963probability}.
\begin{lemma}\label{lem:hoeffding-rad}
Let
$\varepsilon_1,\ldots,\varepsilon_n$ be independent Rademacher signs,
$\bP(\varepsilon_i=1)=\bP(\varepsilon_i=-1)=\frac12$, and let
$a_1,\ldots,a_n\in\bR$ with $\sum_{i=1}^na_i^2>0$. Then, for every
$u\ge0$,
\[
\bP\Bigl(\sum_{i=1}^n\varepsilon_ia_i>u\Bigr)\le\exp\Bigl(-\frac{u^2}{2\sum_{i=1}^na_i^2}\Bigr).
\]
\end{lemma}

We use the Varshamov--Gilbert bound in
\citet[Lemma 2.9]{tsybakov2009introduction}.
\begin{lemma}\label{lem:vg}
Let $m_0\ge8$. There are
$\omega^{(0)}=0,\omega^{(1)},\ldots,\omega^{(M)}\in\{0,1\}^{m_0}$ with
$\rho_H(\omega^{(i)},\omega^{(j)})\ge m_0/8$ for $i\ne j$ and
$M\ge2^{m_0/8}$, where $\rho_H$ is the Hamming distance.
\end{lemma}

The following maximal inequality is stated in
\citet[Lemma 9]{jiao2024convergence}.
\begin{lemma}\label{lem:maxsg}
Let $N\ge1$ and $\sigma\ge0$.  Let $\xi_1,\ldots,\xi_N$ be real random variables with
$\bE e^{\lambda\xi_j}\le e^{\lambda^2\sigma^2/2}$ for all $\lambda\in\bR$
and all $j$.  Then $\bE\max_{j\le N}\xi_j^2\le4\sigma^2(\log N+1)$.
\end{lemma}


\begin{thebibliography}{50}
\providecommand{\natexlab}[1]{#1}
\providecommand{\url}[1]{\texttt{#1}}

\bibitem[Ai and Chen(2003)]{ai2003efficient}
C.~Ai and X.~Chen.
\newblock Efficient estimation of models with conditional moment restrictions
  containing unknown functions.
\newblock \emph{Econometrica}, 71\penalty0 (6):\penalty0 1795--1843, 2003.

\bibitem[Belomestny et~al.(2023)Belomestny, Naumov, Puchkin, and
  Samsonov]{belomestny2023simultaneous}
D.~Belomestny, A.~Naumov, N.~Puchkin, and S.~Samsonov.
\newblock Simultaneous approximation of a smooth function and its derivatives
  by deep neural networks with piecewise-polynomial activations.
\newblock \emph{Neural Networks}, 161:\penalty0 242--253, 2023.

\bibitem[Bennett et~al.(2019)Bennett, Kallus, and Schnabel]{bennett2019deep}
A.~Bennett, N.~Kallus, and T.~Schnabel.
\newblock Deep generalized method of moments for instrumental variable
  analysis.
\newblock In \emph{Advances in Neural Information Processing Systems},
  volume~32, 2019.

\bibitem[Bennett et~al.(2023)Bennett, Kallus, Mao, Newey, Syrgkanis, and
  Uehara]{bennett2023source}
A.~Bennett, N.~Kallus, X.~Mao, W.~Newey, V.~Syrgkanis, and M.~Uehara.
\newblock Minimax instrumental variable regression and {$L_2$} convergence
  guarantees without identification or closedness.
\newblock In \emph{Proceedings of the Thirty-Sixth Conference on Learning
  Theory}, volume 195 of \emph{Proceedings of Machine Learning Research}, pages
  2291--2318, 2023.

\bibitem[Blundell et~al.(2007)Blundell, Chen, and Kristensen]{blundell2007semi}
R.~Blundell, X.~Chen, and D.~Kristensen.
\newblock Semi-nonparametric {IV} estimation of shape-invariant {E}ngel curves.
\newblock \emph{Econometrica}, 75\penalty0 (6):\penalty0 1613--1669, 2007.

\bibitem[Butler and Richards(1972)]{butler1972saturation}
G.~J. Butler and F.~B. Richards.
\newblock An {$L^p$} saturation theorem for splines.
\newblock \emph{Canadian Journal of Mathematics}, 24\penalty0 (5):\penalty0
  957--966, 1972.


\bibitem[Chang et~al.(2024)Chang, Ding, Jiao, Li, and Yang]{chang2024deep}
J.~Chang, Z.~Ding, Y.~Jiao, R.~Li, and J.~Z. Yang.
\newblock Deep conditional distribution learning via conditional {F}{\"o}llmer
  flow.
\newblock \emph{arXiv preprint arXiv:2402.01460}, 2024.

\bibitem[Chen and Christensen(2018)]{chen2018optimal}
X.~Chen and T.~M. Christensen.
\newblock Optimal sup-norm rates and uniform inference on nonlinear functionals
  of nonparametric {IV} regression.
\newblock \emph{Quantitative Economics}, 9\penalty0 (1):\penalty0 39--84, 2018.

\bibitem[Chen and Pouzo(2012)]{chen2012estimation}
X.~Chen and D.~Pouzo.
\newblock Estimation of nonparametric conditional moment models with possibly
  nonsmooth generalized residuals.
\newblock \emph{Econometrica}, 80\penalty0 (1):\penalty0 277--321, 2012.

\bibitem[Chen and Reiss(2011)]{chen2011rate}
X.~Chen and M.~Reiss.
\newblock On rate optimality for ill-posed inverse problems in econometrics.
\newblock \emph{Econometric Theory}, 27\penalty0 (3):\penalty0 497--521, 2011.

\bibitem[Chen et~al.(2025)Chen, Christensen, and Kankanala]{chen2025adaptive}
X.~Chen, T.~Christensen, and S.~Kankanala.
\newblock Adaptive estimation and uniform confidence bands for nonparametric
  structural functions and elasticities.
\newblock \emph{The Review of Economic Studies}, 92\penalty0 (1):\penalty0
  162--196, 2025.

\bibitem[Cheng et~al.(2026)Cheng, Jiao, Kang, Yang, and
  Zhong]{cheng2026conditionalflow}
H.~Cheng, Y.~Jiao, L.~Kang, J.~Z. Yang, and C.~Zhong.
\newblock Conditional flow models for offline maximum entropy reinforcement
  learning.
\newblock \emph{arXiv preprint arXiv:2610.32125}, 2026.

\bibitem[Darolles et~al.(2011)Darolles, Fan, Florens, and
  Renault]{darolles2011nonparametric}
S.~Darolles, Y.~Fan, J.-P. Florens, and E.~Renault.
\newblock Nonparametric instrumental regression.
\newblock \emph{Econometrica}, 79\penalty0 (5):\penalty0 1541--1565, 2011.

\bibitem[de~Boor(1988)]{deboor1988condition}
C.~de~Boor.
\newblock The condition of the {B}-spline basis for polynomials.
\newblock \emph{SIAM Journal on Numerical Analysis}, 25\penalty0 (1):\penalty0
  148--152, 1988.

\bibitem[Dikkala et~al.(2020)Dikkala, Lewis, Mackey, and
  Syrgkanis]{dikkala2020minimax}
N.~Dikkala, G.~Lewis, L.~Mackey, and V.~Syrgkanis.
\newblock Minimax estimation of conditional moment models.
\newblock In \emph{Advances in Neural Information Processing Systems},
  volume~33, pages 12248--12262, 2020.

\bibitem[Ding et~al.(2025)Ding, Duan, Jiao, and Yang]{jiao2024convergence}
Z.~Ding, C.~Duan, Y.~Jiao, and J.~Z. Yang.
\newblock Semi-supervised deep {S}obolev regression: Estimation and variable
  selection by {ReQU} neural network.
\newblock \emph{IEEE Transactions on Information Theory}, 71\penalty0
  (4):\penalty0 2955--2981, 2025.
\newblock Preprint: arXiv:2401.04535.

\bibitem[Feng et~al.(2024)Feng, He, Jiao, Kang, and
  Wang]{feng2024covariateshift}
X.~Feng, X.~He, Y.~Jiao, L.~Kang, and C.~Wang.
\newblock Deep nonparametric quantile regression under covariate shift.
\newblock \emph{Journal of Machine Learning Research}, 25\penalty0
  (385):\penalty0 1--50, 2024.

\bibitem[Feng et~al.(2026)Feng, Jiang, Jiao, Kang, and
  Liu]{feng2026conditional}
X.~Feng, X.~Jiang, Y.~Jiao, L.~Kang, and J.~Liu.
\newblock Conditional diffusion for nonparametric instrumental variable
  quantile regression.
\newblock \emph{arXiv preprint arXiv:2608.08204}, 2026.

\bibitem[Gao et~al.(2024{\natexlab{a}})Gao, Huang, and Jiao]{gao2024gaussian}
Y.~Gao, J.~Huang, and Y.~Jiao.
\newblock {Gaussian} interpolation flows.
\newblock \emph{Journal of Machine Learning Research}, 25\penalty0
  (253):\penalty0 1--52, 2024{\natexlab{a}}.

\bibitem[Gao et~al.(2024{\natexlab{b}})Gao, Huang, Jiao, and
  Zheng]{gao2024convergence}
Y.~Gao, J.~Huang, Y.~Jiao, and S.~Zheng.
\newblock Convergence of continuous normalizing flows for learning probability
  distributions.
\newblock \emph{arXiv preprint arXiv:2404.00551}, 2024{\natexlab{b}}.

\bibitem[Hall and Horowitz(2005)]{hall2005nonparametric}
P.~Hall and J.~L. Horowitz.
\newblock Nonparametric methods for inference in the presence of instrumental
  variables.
\newblock \emph{The Annals of Statistics}, 33\penalty0 (6):\penalty0
  2904--2929, 2005.

\bibitem[Hartford et~al.(2017)Hartford, Lewis, Leyton-Brown, and
  Taddy]{hartford2017deep}
J.~Hartford, G.~Lewis, K.~Leyton-Brown, and M.~Taddy.
\newblock Deep {IV}: A flexible approach for counterfactual prediction.
\newblock In \emph{Proceedings of the 34th International Conference on Machine
  Learning}, volume~70 of \emph{Proceedings of Machine Learning Research},
  pages 1414--1423. PMLR, 2017.

\bibitem[Hartman(2002)]{hartman2002ordinary}
P.~Hartman.
\newblock \emph{Ordinary Differential Equations}, volume~38 of \emph{SIAM
  Classics in Applied Mathematics}.
\newblock Society for Industrial and Applied Mathematics, Philadelphia, second
  edition, 2002.

\bibitem[Hoeffding(1963)]{hoeffding1963probability}
W.~Hoeffding.
\newblock Probability inequalities for sums of bounded random variables.
\newblock \emph{Journal of the American Statistical Association}, 58\penalty0
  (301):\penalty0 13--30, 1963.

\bibitem[Jiao et~al.(2023)Jiao, Shen, Lin, and Huang]{jiao2023regression}
Y.~Jiao, G.~Shen, Y.~Lin, and J.~Huang.
\newblock Deep nonparametric regression on approximate manifolds: Nonasymptotic
  error bounds with polynomial prefactors.
\newblock \emph{The Annals of Statistics}, 51\penalty0 (2):\penalty0 691--716,
  2023.

\bibitem[Kim et~al.(2025)Kim, Meunier, Gretton, Suzuki, and
  Li]{kim2025optimality}
J.~Kim, D.~Meunier, A.~Gretton, T.~Suzuki, and Z.~Li.
\newblock Optimality and adaptivity of deep neural features for instrumental
  variable regression.
\newblock In \emph{The Thirteenth International Conference on Learning
  Representations}, 2025.
\newblock Preprint: arXiv:2501.04898.

\bibitem[Li et~al.(2020{\natexlab{a}})Li, Tang, and Yu]{li2020better}
B.~Li, S.~Tang, and H.~Yu.
\newblock Better approximations of high dimensional smooth functions by deep
  neural networks with rectified power units.
\newblock \emph{Communications in Computational Physics}, 27\penalty0
  (2):\penalty0 379--411, 2020{\natexlab{a}}.

\bibitem[Li et~al.(2020{\natexlab{b}})Li, Tang, and Yu]{li2020powernet}
B.~Li, S.~Tang, and H.~Yu.
\newblock {PowerNet}: Efficient representations of polynomials and smooth
  functions by deep neural networks with rectified power units.
\newblock \emph{Journal of Mathematical Study}, 53\penalty0 (2):\penalty0
  159--191, 2020{\natexlab{b}}.
\newblock Preprint: arXiv:1909.05136.

\bibitem[Li et~al.(2024)Li, Lan, Syrgkanis, Wang, and
  Uehara]{li2024regularized}
Z.~Li, H.~Lan, V.~Syrgkanis, M.~Wang, and M.~Uehara.
\newblock Regularized {DeepIV} with model selection.
\newblock \emph{arXiv preprint arXiv:2403.04236}, 2024.

\bibitem[Liao et~al.(2020)Liao, Chen, Yang, Dai, Kolar, and
  Wang]{liao2020minimax}
L.~Liao, Y.-L. Chen, Z.~Yang, B.~Dai, M.~Kolar, and Z.~Wang.
\newblock Provably efficient neural estimation of structural equation models:
  An adversarial approach.
\newblock In \emph{Advances in Neural Information Processing Systems},
  volume~33, pages 8947--8958, 2020.

\bibitem[Lipman et~al.(2023)Lipman, Chen, Ben-Hamu, Nickel, and
  Le]{lipman2023flow}
Y.~Lipman, R.~T.~Q. Chen, H.~Ben-Hamu, M.~Nickel, and M.~Le.
\newblock Flow matching for generative modeling.
\newblock In \emph{The Eleventh International Conference on Learning
  Representations}, 2023.

\bibitem[Liu et~al.(2023)Liu, Gong, and Liu]{liu2023flow}
X.~Liu, C.~Gong, and Q.~Liu.
\newblock Flow straight and fast: Learning to generate and transfer data with
  rectified flow.
\newblock In \emph{The Eleventh International Conference on Learning
  Representations}, 2023.

\bibitem[Meng and Li(2026)]{meng2026inference}
X.~Meng and Y.~Li.
\newblock Inference for deep neural network estimators in generalized
  nonparametric models.
\newblock \emph{Journal of the American Statistical Association}, pages 1--13,
  2026.

\bibitem[Mentch and Hooker(2016)]{mentch2016quantifying}
L.~Mentch and G.~Hooker.
\newblock Quantifying uncertainty in random forests via confidence intervals
  and hypothesis tests.
\newblock \emph{Journal of Machine Learning Research}, 17\penalty0
  (26):\penalty0 1--41, 2016.

\bibitem[Meunier et~al.(2024)Meunier, Li, Christensen, and
  Gretton]{meunier2024kernel}
D.~Meunier, Z.~Li, T.~Christensen, and A.~Gretton.
\newblock Nonparametric instrumental regression via kernel methods is minimax
  optimal.
\newblock \emph{arXiv preprint arXiv:2411.19653}, 2024.

\bibitem[Newey and Powell(2003)]{newey2003instrumental}
W.~K. Newey and J.~L. Powell.
\newblock Instrumental variable estimation of nonparametric models.
\newblock \emph{Econometrica}, 71\penalty0 (5):\penalty0 1565--1578, 2003.

\bibitem[Nirenberg(1959)]{nirenberg1959elliptic}
L.~Nirenberg.
\newblock On elliptic partial differential equations.
\newblock \emph{Annali della Scuola Normale Superiore di Pisa - Scienze Fisiche
  e Matematiche}, 13\penalty0 (2):\penalty0 115--162, 1959.

\bibitem[Oko et~al.(2023)Oko, Akiyama, and Suzuki]{oko2023diffusion}
K.~Oko, S.~Akiyama, and T.~Suzuki.
\newblock Diffusion models are minimax optimal distribution estimators.
\newblock In \emph{Proceedings of the 40th International Conference on Machine
  Learning}, volume 202 of \emph{Proceedings of Machine Learning Research},
  pages 26517--26582. PMLR, 2023.

\bibitem[Sande et~al.(2020)Sande, Manni, and Speleers]{sande2020explicit}
E.~Sande, C.~Manni, and H.~Speleers.
\newblock Explicit error estimates for spline approximation of arbitrary
  smoothness in isogeometric analysis.
\newblock \emph{Numerische Mathematik}, 144\penalty0 (4):\penalty0 889--929,
  2020.

\bibitem[Scarlett and Cevher(2019)]{scarlett2019introductory}
J.~Scarlett and V.~Cevher.
\newblock An introductory guide to {Fano}'s inequality with applications in
  statistical estimation.
\newblock \emph{arXiv preprint arXiv:1901.00555}, 2019.

\bibitem[Schumaker(2007)]{schumaker2007spline}
L.~L. Schumaker.
\newblock \emph{Spline Functions: Basic Theory}.
\newblock Cambridge University Press, Cambridge, 3 edition, 2007.
\newblock ISBN 9780521705127.

\bibitem[Shadrin(2001)]{shadrin2001projector}
A.~Y. Shadrin.
\newblock The {$L^\infty$}-norm of the {$L^2$}-spline projector is bounded
  independently of the knot sequence: A proof of {de Boor}'s conjecture.
\newblock \emph{Acta Mathematica}, 187\penalty0 (1):\penalty0 59--137, 2001.

\bibitem[Shen et~al.(2024)Shen, Jiao, Lin, and Huang]{shen2024repu}
G.~Shen, Y.~Jiao, Y.~Lin, and J.~Huang.
\newblock Differentiable neural networks with {RePU} activation: with
  applications to score estimation and isotonic regression.
\newblock \emph{arXiv preprint arXiv:2305.00608v3}, 2024.

\bibitem[Singh et~al.(2019)Singh, Sahani, and Gretton]{singh2019kernel}
R.~Singh, M.~Sahani, and A.~Gretton.
\newblock Kernel instrumental variable regression.
\newblock In \emph{Advances in Neural Information Processing Systems},
  volume~32, 2019.

\bibitem[Tang et~al.(2025)Tang, Lin, and Yang]{tang2025conditional}
R.~Tang, L.~Lin, and Y.~Yang.
\newblock Conditional diffusion models are minimax-optimal and
  manifold-adaptive for conditional distribution estimation.
\newblock In \emph{The Thirteenth International Conference on Learning
  Representations}, 2025.
\newblock Preprint: arXiv:2409.20124.

\bibitem[Tsybakov(2009)]{tsybakov2009introduction}
A.~B. Tsybakov.
\newblock \emph{Introduction to Nonparametric Estimation}.
\newblock Springer Series in Statistics. Springer, New York, 2009.

\bibitem[Wager et~al.(2014)Wager, Hastie, and Efron]{wager2014confidence}
S.~Wager, T.~Hastie, and B.~Efron.
\newblock Confidence intervals for random forests: The jackknife and the
  infinitesimal jackknife.
\newblock \emph{Journal of Machine Learning Research}, 15\penalty0
  (48):\penalty0 1625--1651, 2014.

\bibitem[Xu et~al.(2021)Xu, Chen, Srinivasan, de~Freitas, Doucet, and
  Gretton]{xu2021learning}
L.~Xu, Y.~Chen, S.~Srinivasan, N.~de~Freitas, A.~Doucet, and A.~Gretton.
\newblock Learning deep features in instrumental variable regression.
\newblock In \emph{The Ninth International Conference on Learning
  Representations}, 2021.

\bibitem[Zhou et~al.(2023)Zhou, Jiao, Liu, and Huang]{zhou2023deep}
X.~Zhou, Y.~Jiao, J.~Liu, and J.~Huang.
\newblock A deep generative approach to conditional sampling.
\newblock \emph{Journal of the American Statistical Association}, 118\penalty0
  (543):\penalty0 1837--1848, 2023.

\bibitem[Zhou et~al.(2026)Zhou, Geng, Zhang, Jin, Chen, Xiao, Li, and
  Lu]{zhou2026ganiv}
Y.~Zhou, P.~Geng, S.~Zhang, W.~Jin, L.~Chen, F.~Xiao, Z.~Li, and Q.~Lu.
\newblock A two-stage {GAN}-based instrumental variable method for causal
  analysis of omics data.
\newblock \emph{Briefings in Bioinformatics}, 27\penalty0 (1):\penalty0
  bbag071, 2026.

\end{thebibliography}
\end{document}